%% file: main.tex
\PassOptionsToPackage{unicode}{hyperref}
\PassOptionsToPackage{hyphens}{url}
\PassOptionsToPackage{dvipsnames,svgnames,x11names}{xcolor}
\documentclass[11pt]{article}

\usepackage{amsmath,amssymb}
\usepackage[T1]{fontenc}
\usepackage[utf8]{inputenc}
\usepackage{lmodern}
\usepackage{microtype}
\UseMicrotypeSet[protrusion]{basicmath}
\usepackage{xcolor}
\usepackage[letterpaper,margin=1in]{geometry}
\usepackage{setspace}

\usepackage{booktabs}
\usepackage{multirow}
\usepackage{placeins}
\usepackage{graphicx}
\usepackage{caption}
\usepackage{subcaption}
\counterwithin{figure}{section}
\counterwithin{table}{section}
\renewcommand{\arraystretch}{1.25}
\makeatletter
\newcommand{\tablesetup}{%
  \def\@tempa{table}%
  \ifx\@captype\@tempa
    \small\setlength{\tabcolsep}{6pt}\renewcommand{\arraystretch}{1.15}%
  \fi}
\makeatother
\AddToHook{env/tabular/begin}{\tablesetup}
\AddToHook{env/tabular*/begin}{\tablesetup}
\newenvironment{tablenotes}
  {\par\vspace{3pt}\begin{minipage}{\textwidth}\footnotesize}
  {\end{minipage}}

\usepackage{amsthm}
\usepackage[mathscr]{eucal}
\usepackage{bbm}
\usepackage{upgreek}
\numberwithin{equation}{section}

\usepackage[round,authoryear]{natbib}
\usepackage{bibunits}
\defaultbibliographystyle{ecta-doi}
\usepackage{bookmark}
\usepackage{url}

\hypersetup{colorlinks=true,raiselinks=true,breaklinks=true,citecolor=blue}

\makeatletter
\newcommand{\IAcitelinks}{%
  \def\hyper@natlinkstart##1{\Hy@backout{##1}%
    \hyper@linkstart{cite}{cite.IA.##1}\def\hyper@nat@current{##1}}%
  \def\hyper@natlinkbreak##1##2{%
    \hyper@linkend##1\hyper@linkstart{cite}{cite.IA.##2}}%
  \def\hyper@natanchorstart##1{%
    \Hy@raisedlink{\hyper@anchorstart{cite.IA.##1}}}}
\makeatother

\newtheorem{theorem}{Theorem}[section]
\newtheorem{proposition}{Proposition}[section]
\newtheorem{assumption}{Assumption}[section]
\newtheorem{lemma}{Lemma}[section]
\newtheorem{corollary}{Corollary}[section]
\newtheorem{remark}{Remark}[section]
\newtheorem{definition}{Definition}[section]

\theoremstyle{definition}

\newcommand{\isdef}{\mathrel{\mathrel{\mathop:}=}}
\newcommand{\bs}{\boldsymbol}
\renewcommand{\d}{\operatorname{d}\!}
\newcommand{\op}{\text{op}}
\newcommand{\tr}{\text{tr}}
\newcommand{\Sig}{\mathnormal{\Sigma}}
\DeclareMathOperator*{\argmin}{\arg\!\min}

\def\Letters{A,B,C,D,E,F,G,H,I,J,K,L,M,N,O,P,Q,R,S,T,U,V,W,X,Y,Z}
\makeatletter
\@for \@l:=\Letters \do{%
  \expandafter\edef\csname\@l bb\endcsname{\noexpand\ensuremath{\noexpand\mathbb{\@l}}}%
  \expandafter\edef\csname\@l cal\endcsname{\noexpand\ensuremath{\noexpand\mathcal{\@l}}}%
  \expandafter\edef\csname\@l scr\endcsname{\noexpand\ensuremath{\noexpand\mathscr{\@l}}}%
}
\makeatother

\newif\ifanonymous
\anonymousfalse

\ifanonymous\else
\hypersetup{pdfauthor={Emanuele Luzzi; Paul Schneider; Rohan Sen}}
\fi

\begin{document}

{
  \title{\bf Optimal Variance Swaps}
  \ifanonymous
  \author{}
  \else
  \author{Emanuele Luzzi\textsuperscript{1,$*$}\\
    USI Lugano and Swiss Finance Institute\\
    \href{mailto:emanuele.luzzi@usi.ch}{emanuele.luzzi@usi.ch}
    \and
    Paul Schneider\textsuperscript{1}\\
    USI Lugano and Swiss Finance Institute\\
    \href{mailto:paul.schneider@usi.ch}{paul.schneider@usi.ch}
    \and
    Rohan Sen\textsuperscript{2}\\
    HKUST Business School\\
    \href{mailto:rohansen@ust.hk}{rohansen@ust.hk}}
  \fi
  \maketitle
  \ifanonymous\else
  \renewcommand{\thefootnote}{1}%
  \footnotetext{USI Lugano, Via Buffi 13, 6900 Lugano, Switzerland.}%
  \renewcommand{\thefootnote}{2}%
  \footnotetext{HKUST Business School, Clear Water Bay, Kowloon, Hong Kong.}%
  \renewcommand{\thefootnote}{$*$}%
  \footnotetext{Corresponding author.}%
  \fi
}

\bigskip
\input{abstract}


\vfill

\newpage
\onehalfspacing

\input{contents}

{\hypersetup{urlcolor=magenta}\bibliography{references}}

\appendix

\clearpage
\setcounter{page}{1}
\renewcommand{\thepage}{A-\arabic{page}}

\begin{center}
\onehalfspacing
{\LARGE\textbf{Appendix for Optimal Variance Swaps}}
\end{center}
\pdfbookmark[0]{Appendix}{appendixtitle}
\vspace{1em}

\setcounter{section}{0}
\begin{bibunit}
\IAcitelinks
\input{appendix}
\hypersetup{urlcolor=magenta}
\putbib[references]
\end{bibunit}

\end{document}

%% file: abstract.tex
\begin{abstract}

This paper develops a nonparametric estimator of the generalized variance swap with maximal Sharpe ratio. A single convex contract function sets both the weights of the replicating option strip and the delta hedge in the forward, so that the data determine where variance exposure accrues. The investment problem is a projection of the unit payoff onto the closed convex cone of attainable swap payoffs. We estimate the contract function in a reproducing kernel Hilbert space and derive finite-sample bounds under temporal dependence. The estimated payoff and its Sharpe ratio are consistent, even if no contract function attains the optimum and convexity is imposed on a finite grid. In S\&P 500 index options from 1997 to 2023, the gains accrue to the buyer of variance, and the monthly long contract earns an annualized out-of-sample Sharpe ratio of 0.81, against $-0.41$ for the VIX contract.
\end{abstract}

%% file: contents.tex

\section{Introduction}\label{sec:introduction}

Variance swaps enable investors to trade the premium associated with
bearing variance risk without taking an explicitly directional position in
the underlying asset. Their replication through static positions in
European options and dynamic trading in the underlying has established
variance as a tradable source of risk
\citep{neuberger1994log,DKKZ99,britten2000option} and underlies the CBOE
Volatility Index (VIX) \citep{CarrLee2009}. From an investment perspective,
however, the ability to trade variance raises a fundamental question:
\emph{how should investors allocate their exposure to variance across
market states?}

Investors pay a sizeable premium for protection against fluctuations in
equity markets \citep{BakshiKapadia2003,BollerslevTauchenZhou2009,carrwu08},
much of which has been attributed to the compensation for extreme downside
risk \citep{Todorov2010,BollerslevTodorov2011,AndersenFusariTodorov2015}.
Yet the variance swap associated with VIX allocates variance exposure
according to the measurement of realized variance rather than the
compensation for bearing it, with large weights on low-strike options whose
returns are exceptionally difficult to assess statistically
\citep{BroadieChernovJohannes2009UnderstandingIndexOptionReturns}.
Generalized variance swaps \citep{BONDARENKO201481,Schneider2018},
including weighted and corridor variance swaps
\citep{Lee2010weighted,CarrLewis2004,AndersenBondarenko2007,AndersenBondarenkoGonzalezPerez2015},
can concentrate variance exposure in selected regions of the state space,
but how investors should exploit this flexibility remains largely
unresolved. The regions in which it is attractive to buy variance need not
coincide with those in which it is attractive to sell it.

This problem of contract design differs from the allocation of wealth
across variance swap maturities in \citet{EgloffLeippoldWu2010} and
\citet{FilipovicGourierMancini2016}, and from optimal derivative payoffs
\citep{CarrJinMadan2001} or option portfolios \citep{FaiasSantaClara2017}.
For the investment to retain the economic properties of a variance swap,
the option positions and the dynamic trading strategy cannot be chosen
independently. In the framework of \citet{BONDARENKO201481}, a convex
contract function determines both through its slope and curvature, which
leaves considerable latitude as to where variation accrues. The divergence
swaps of \citet{Schneider2018}, based on the Cressie--Read family
\citep{CressieRead1984}, encompass the conventional variance swap and the
simple variance swap underlying the SVIX of \citet{martin16}, but
prescribing a functional form restricts the investor's opportunities
before their merits have been assessed.

Dispensing with a parametric specification raises its own difficulties.
The investor faces a different option cross-section in each holding
period, so that a function rather than a vector of weights must be
estimated, high-frequency data do not afford a commensurately large sample
of investment payoffs, and distinct contract functions may generate
identical payoffs. Our approach uses the scale invariance of the Sharpe
ratio to formulate the investment problem as a projection of the unit
payoff onto the closed convex cone of attainable variance swap payoffs,
extending the regression-based treatment of mean--variance efficiency in
\citet{BrittenJones1999}. We estimate the contract in a Sobolev
\emph{reproducing kernel Hilbert space} (RKHS) that supports the derivative
evaluations required by the trading strategy, and enforce convexity on a
finite grid through a quadratic program. Under temporal dependence, we
derive finite-sample bounds for payoff recovery that separate statistical
estimation, regularization and discretization errors. The optimal payoff
can be recovered consistently even if no individual contract function
attains it, and global convexity can be restored without sacrificing
consistency.

The curvature of the contract also governs how the tail risk of the
underlying enters the payoff. In the continuous-hedging limit, we bound the
conditional variance of the swap payoff by the maximal curvature of the
contract and the fourth moments of the underlying return and its
finite-variation component. Limiting the concentration of option positions
therefore need not improve tail properties, since it may redirect exposure
toward states with more prevalent extreme price movements. While the
literature on realized variation has studied sampling frequency from the
perspective of measurement
\citep{AndersenBollerslevDieboldLabys2003,BandiRussell2008,LiuPattonSheppard2015},
opposing positions in the same contract hedged at different frequencies
isolate a payoff generated entirely by forward trading. It is a momentum or
reversal strategy whose exposure to serial dependence is weighted by the
contract's curvature and which, for the quadratic contract, connects to the
variance-ratio approach of \citet{LoMacKinlay1988}.

Our empirical analysis of S\&P 500 index options from September 1997 to
December 2023 reveals a striking asymmetry between buying and selling
variance. Out of sample from August 2009, the estimated monthly contract
for the buyer achieves an annualized Sharpe ratio of 0.81, compared with
$-0.41$ and $-0.38$ for the VIX and SVIX contracts, and significantly
outperforms a chronologically tuned Cressie--Read contract. The negative
variance risk premium is thus not an intrinsic feature of buying variance.
Linear market exposure accounts for only 0.17 of the Sharpe ratio, and the
gains withstand option transaction costs, alternative estimation windows
and retraining schedules. The positive quarterly Sharpe ratio depends on
the COVID-19 episode, and for the seller we find no significant
improvement. The monthly long contract concentrates its exposure in calls
just above the forward while retaining some protection against severe
declines. Despite three times the maximal normalized curvature of the VIX
contract, it transmits considerably less of the variation permitted by its
curvature and displays substantially lower excess kurtosis, whereas
restricting its curvature increases excess kurtosis and diminishes
performance. The gains persist with 30- or 60-minute rebalancing, and the
hedging-frequency spreads earn significantly positive Sharpe ratios for
reversal strategies in both the estimated and the conventional long
contracts.

\paragraph{Related literature.}

Our paper relates first to the valuation of risks embedded in derivative
prices, building on \citet{BreedenLitzenberger1978}, \citet{CarrMadan1998}
and the aggregation properties of \citet{Neuberger2012}, exploited by
\citet{KozhanNeubergerSchneider2013} to relate variance and skewness risk
premia. Research on the variance risk premium has examined crash risk
\citep{Bates2000}, the dynamics and term structure of variance premia
\citep{BollerslevGibsonZhou2011,AitSahaliaKaramanMancini2020} and the
predictive content of tail risk
\citep{BollerslevTodorovXu2015,AndersenTodorovUbukata2021}. The valuation
of risk differs across the return distribution
\citep{AitSahaliaLo2000,Bondarenko2014puts,PattonSheppard2015,FeunouJahanParvarOkou2018}.
The profitability of our long contract contrasts with negative returns on
zero-beta straddles \citep{CovalShumway2001} and upside claims
\citep{BakshiMadanPanayotov2010}, while its concentration above the
forward is consistent with upside variance premia
\citep{Kilic2019,FeunouJahanParvarOkou2018}. Rather than treating upside
and downside variation as predetermined categories, we endogenize the
allocation of variance exposure.

Our analysis of tail-risk transmission and hedging frequency relates to
high-frequency econometrics, including option dynamics
\citep{AndersenBondarenkoTodorovTauchen2015}, leverage effects and co-jumps
\citep{BandiReno2012,BandiReno2016}, the separation of continuous and
discontinuous variation
\citep{CorsiPirinoReno2010,AndersenDobrevSchaumburg2012}, and higher-order
variation and transient drift
\citep{BollerslevPattonQuaedvlieg2016,ChristensenOomenReno2022}. Unlike the
literature on discrete hedging errors \citep{BertsimasKoganLo2000} and the
accuracy of realized measures \citep{BandiRussell2011,Patton2011}, we treat
rebalancing frequencies as investment opportunities, in line with evidence
linking hedging demand to intraday return predictability
\citep{BaltussenEtAl2021}.

Projecting a constant onto traded payoffs underlies the
Hansen--Jagannathan bound \citep{hansen1987conditioning,Hansen1991} and
\citet{BrittenJones1999}, whereas our opportunities form a convex cone
generated by contract functions. Our formulation also relates to the
direct estimation of portfolio policies
\citep{Brandt1999,AitSahaliaBrandt2001,BrandtSantaClaraValkanov2009} and
to weight restrictions \citep{JagannathanMa2003} and regularization
\citep{KozakNagelSantosh2020,CarrascoNokho2025} in portfolio choice.
Particularly close is \citet{Luzzi2025}, who exploit the duality between
the maximum-Sharpe portfolio and the minimum-variance stochastic discount
factor to recover the market's valuation of index-return states. The
present paper introduces the additional economic structure of variance
swaps, whereby admissible investment payoffs form a convex cone generated
by contract functions linking static option positions to dynamic forward
positions. In evaluating the
strategies, we acknowledge the sensitivity of performance measures to
nonlinear payoffs \citep{GoetzmannIngersollSpiegelWelch2007} and use
resampling methods related to \citet{LedoitWolf2008} and
\citet{PolitisRomano1994}.

Methodologically, shape restrictions
\citep{ChetverikovSantosShaikh2018,HorowitzLee2017} have been fruitful in
recovering state price densities
\citep{AitSahaliaDuarte2003,Bondarenko2003,YatchewHardle2006,BirkePilz2009,FenglerHin2015},
whereas convexity here characterizes the admissible instruments. Its
enforcement recalls constrained smoothing splines
\citep{VillalobosWahba1987,Wahba1990,MammenThomasAgnan1999} and recent RKHS
work on guaranteeing \citep{AubinFrankowskiSzabo2022} and testing
\citep{sen2025} shape restrictions, while we study the consequences of
relaxing a continuum of restrictions to a finite collection. Since the
contract function is not uniquely determined, our analysis also belongs to
the literature on inverse problems. Reproducing kernels
\citep{Aronszajn1950,Parzen1970} underpin efficient estimation with
continua of moments \citep{CarrascoFlorens2000,CarrascoFlorens2014} and
related methods \citep{CarrascoChernovFlorensGhysels2007,CarrascoKotchoni2017},
whereas we use an RKHS to represent the economic object being estimated,
as in applications to risk management \citep{BoudabsaFilipovic2022},
conditional moments \citep{FilipovicSchneider2024} and discount curves
\citep{FilipovicPelgerYe2026}. The derivative reproducing property
\citep{Zhou2008} accommodates the trading operations. The statistical
analysis draws upon regularization in inverse problems
\citep{CarrascoFlorensRenault2007,CarrascoFlorensRenault2014,Carrasco2012},
nonparametric estimation under weak dependence \citep{ChenChristensen2015},
regularized learning \citep{Caponnetto2006,BlanchardMucke2018} and
concentration inequalities for mixing processes
\citep{HangSteinwart2017,BlanchardZadorozhnyi2019}. Unlike in kernel
regression, our target solves an economically constrained optimization
problem, and enforcing the shape restrictions adds a layer of
approximation.

\paragraph{Outline.}
Section~\ref{sec:variance_swaps_tradable_investments} develops the economic
framework, Section~\ref{sec:nonparametric_estimation_and_recovery} the
estimator and its properties, and Section~\ref{sec:empirical_application}
the empirical analysis. Section~\ref{sec:conclusion} concludes. The
appendices contain supplementary results, a Black--Scholes simulation,
computational details and proofs.


\section{Variance swaps as tradable investments}
\label{sec:variance_swaps_tradable_investments}

A variance swap exchanges a measure of realized variation, the
\emph{floating leg}, for a predetermined amount, the \emph{fixed leg}.
Alternative measures of variation allocate variance exposure differently
across market states, and these allocations need not offer equally
attractive compensation for the risks they entail. We develop this idea
within the generalized variance swaps of \citet{BONDARENKO201481},
deriving their traded payoffs before formulating the choice of contract
function as a mean--variance investment problem.

\subsection{Tradable generalized variance swaps}
\label{subsec:tradable_generalized_variance_swaps}

Consider $T$ holding periods $t=0,\ldots,T-1$, and let trading within period
$t$ take place at the dates $t=t_0<t_1<\cdots<t_{n_R(t)}=t+1$. We observe the
strictly positive forward price process $\{F_{t_k}\}_{k=0}^{n_R(t)}$ and a
cross-section of European out-of-the-money (OTM) puts and calls expiring at
$t+1$. All random variables are defined on a filtered probability space
$(\Omega,\Gscr,(\Gscr_s)_{s\geq0},\Pbb)$, where $\Pbb$ is the physical measure
and $\Gscr_s$ is the information available at date $s$. Denote by
$O_{t,t+1}(K)$ the payoff of the OTM option with strike $K$, a put for
$K\leq F_t$ and a call for $K>F_t$, by $P_{t,t+1}(K)$ and $C_{t,t+1}(K)$
the time-$t$ put and call prices, by $p_{t,t+1}$ the price of the
zero-coupon bond maturing at $t+1$, and by $\Ebb_t^{\Qbb_{t+1}}$ the
conditional expectation under the associated forward measure
$\Qbb_{t+1}$. The forward price of the OTM option is
\begin{equation}\label{eq:option_prices}
    \Ocal_{t,t+1}(K)
    =
    \begin{cases}
        \Ebb_t^{\Qbb_{t+1}}[(K-F_{t+1})_+]
        =P_{t,t+1}(K)/p_{t,t+1}, & K\leq F_t,\\[3pt]
        \Ebb_t^{\Qbb_{t+1}}[(F_{t+1}-K)_+]
        =C_{t,t+1}(K)/p_{t,t+1}, & K>F_t.
    \end{cases}
\end{equation}
A variance exposure accrues from price movements in either direction. To
retain the quadratic character of realized variation while letting the
weight of each squared price movement depend on where it occurs, consider
a sufficiently smooth convex function $g$ and sum the deviations of $g$
from its first-order Taylor approximation over the trading
intervals,\footnote{Each summand in \eqref{eq:desired_payoff} is exactly
the \cite{BREGMAN1967} divergence \citep{Schneider2018}.}
\begin{equation}\label{eq:desired_payoff}
    \sum_{k=1}^{n_R(t)}
    \left\{
        g(F_{t_k})-g(F_{t_{k-1}})
        -g'(F_{t_{k-1}})(F_{t_k}-F_{t_{k-1}})
    \right\}.
\end{equation}
By Taylor's theorem, each summand equals
$\frac12 g''(\xi_k)(F_{t_k}-F_{t_{k-1}})^2$ for some $\xi_k$ between
$F_{t_{k-1}}$ and $F_{t_k}$. The payoff thus has no first-order exposure to
the forward and is locally quadratic. Convexity makes upward and downward
moves contribute nonnegatively, while the curvature of $g$ lets the
investor concentrate variance exposure in particular regions of the state
space. This realized $g$-divergence serves as the floating leg of a
generalized variance swap.

The floating leg can be replicated with traded instruments. The sum
$\sum_{k=1}^{n_R(t)}g'(F_{t_{k-1}})(F_{t_k}-F_{t_{k-1}})$ is the gain from a
self-financing strategy in the forward, while the remaining terms telescope
to a terminal claim that can be spanned by options and the forward.
Specifically, the representation of \citet{CarrMadan1998} gives
\begin{equation}\label{eq:options_1}
\begin{split}
    \sum_{k=1}^{n_R(t)}
    \bigl(g(F_{t_k})-g(F_{t_{k-1}})\bigr)
    &=
    g(F_{t+1})-g(F_t) \\
    &=
    g'(F_t)(F_{t+1}-F_t)
    +
    \int_0^\infty g''(K)\,O_{t,t+1}(K)\,\d K .
\end{split}
\end{equation}
Replication therefore requires a static holding of $g''(K)\,\d K$ OTM
options at each strike $K$ and a dynamically adjusted forward position.
Since the forward strategy has zero initial value, the fixed leg, in
time-$(t+1)$ units, is the time-$t$ forward price of the option strip. The
zero-cost payoff to the variance buyer, who receives the floating and pays
the fixed leg, is
\begin{equation}\label{eq:tradeable_net_payoff}
    \sum_{k=1}^{n_R(t)}
    \big(g'(F_t)-g'(F_{t_{k-1}})\big)
    (F_{t_k}-F_{t_{k-1}})
    +
    \int_0^\infty
    g''(K)\big(O_{t,t+1}(K)-\Ocal_{t,t+1}(K)\big)\,\d K.
\end{equation}
In practice, only the strikes $K_{t,1}<\cdots<K_{t,n_K(t)}$ listed at date
$t$ are available, and both the forward level and the strikes vary across
holding periods. To express a common trading rule, we normalize by the
initial forward price, with $r_{t,k}=F_{t_k}/F_t$, forward moneyness
$m_{t,j}=K_{t,j}/F_t$ and $h(x)\isdef g(F_t x)/F_t$, so that
$h'(x)=g'(F_t x)$ and $h''(x)=F_t g''(F_t x)$. Dividing
\eqref{eq:tradeable_net_payoff} by $F_t$, changing variables to $m=K/F_t$
and approximating the strike integral by the \emph{composite trapezoidal
quadrature} rule with weights $w_{t,j}$, we define the forward and option
returns
\begin{equation}\label{eq:returns}
    \pi^R_{t,k} \; \isdef \; r_{t,k}-r_{t,k-1},
    \qquad
    \pi^O_{t,j} \;
    \isdef \;
    \frac{O_{t,t+1}(K_{t,j})-\Ocal_{t,t+1}(K_{t,j})}{F_t}.
\end{equation}
For a twice continuously differentiable convex contract function $h$, the
market-feasible generalized variance swap payoff is
\begin{equation}\label{eq:variance_swap}
    Z_{t,t+1}(h)
    =
    \underbrace{
        \sum_{k=1}^{n_R(t)}
        \big(h'(1)-h'(r_{t,k-1})\big)\pi^R_{t,k}
    }_{\text{dynamic forward hedge}}
    +
    \underbrace{
        \sum_{j=1}^{n_K(t)}
        h''(m_{t,j})\,w_{t,j}\,\pi^O_{t,j}
    }_{\text{static OTM option strip}}.
\end{equation}
Holding $h$ fixed across holding periods defines a systematic investment
strategy with payoffs $\{Z_{t,t+1}(h)\}_{t=0}^{T-1}$. The curvature of $h$
distributes nonnegative positions among the option strikes, while its
slope controls how the forward position changes as the underlying moves.
Provided the positions are integrable, each payoff component has zero
conditional expectation under $\Qbb_{t+1}$, whereas its expectation under
$\Pbb$ reflects the compensation for the risks taken on.

The log contract of \citet{neuberger1994log} underlying the VIX has
$h''(x)=2/x^2$, so that along continuous paths variation accrues in
proportion to squared relative price changes, irrespective of the level of
the underlying \citep{DKKZ99}. The quadratic contract behind the SVIX of
\citet{martin16} has constant curvature and admits an option-based
valuation without continuous paths. Weighted and corridor variance swaps
\citep{Lee2010weighted,CarrLewis2004} vary the rate at which variance
accrues or confine its accrual to a prescribed range. We write the
strategy of the variance seller as
\begin{equation}\label{eq:strategy}
    \Rscr_{t,t+1}(h)\isdef -Z_{t,t+1}(h).
\end{equation}
For the variance buyer, $\Rscr_{t,t+1}(h)\isdef Z_{t,t+1}(h)$, and the
contract is designed separately under the same criterion.

\subsection{Optimal investment contract design}
\label{subsec:optimal_contract_design}

Selecting a contract function amounts to specifying an option portfolio
and its dynamic forward hedge. The central question is therefore:
\emph{which admissible contract built from traded instruments achieves the
highest Sharpe ratio?} Let $\Xcal\subset(0,\infty)$, the common domain of
the contract functions in forward-normalized coordinates, be a compact
interval with nonempty interior containing the normalized forward states
entering the dynamic hedge and the moneyness points of the listed options.
The \emph{admissible class} $\Fcal$ consists of twice continuously
differentiable convex functions $h\colon\Xcal\to\mathbb{R}$, each defining a
strategy through \eqref{eq:variance_swap} and \eqref{eq:strategy}.
We evaluate the investment performance of a
nondegenerate payoff $\Rscr\in L^2_\Pbb$, that is, one with
$\Vbb^\Pbb[\Rscr]>0$, by its Sharpe ratio
$\mathrm{SR}(\Rscr)\isdef\Ebb^\Pbb[\Rscr]/\Vbb^\Pbb[\Rscr]^{1/2}$.
Since rescaling a contract function leaves the Sharpe ratio unaltered, what
matters is the relative allocation of exposure, and the design problem can
be recast as the least-squares criterion
\begin{equation}\label{eq:proj_loss}
    \Ecal(h) \;
    \isdef \;
    \frac12
    \Ebb^\Pbb
    \left[
        \left(
            1-\Rscr_{t,t+1}(h)
        \right)^2
    \right].
\end{equation}
For a payoff profile with positive expected payoff, the criterion selects
the scale minimizing its mean squared distance from the unit payoff, and
comparing these minimized distances ranks profiles by their Sharpe
ratios.\footnote{The attainable
payoff class is a cone. If $h\in\Fcal$, then $ah\in\Fcal$ for every $a>0$, and
$\Rscr_{t,t+1}(ah)=a\Rscr_{t,t+1}(h)$. For any nondegenerate attainable payoff
$\Rscr$ with $\Ebb^\Pbb[\Rscr]>0$, minimizing $\frac12\Ebb^\Pbb[(1-a\Rscr)^2]$
over $a>0$ gives $a^\star=\Ebb^\Pbb[\Rscr]/\Ebb^\Pbb[\Rscr^2]$ and minimized
value $1/\{2(1+\mathrm{SR}^2(\Rscr))\}$.}

We assume that the first two moments of the payoff of any contract in
$\Fcal$ are invariant across holding periods, so that the criterion is
independent of $t$. Since it depends on $h$ only through the payoff, we
work with the attainable payoff set
$\Pscr_\Fcal\isdef\{\Rscr_{t,t+1}(h)\in L^2_\Pbb:h\in\Fcal\}$, a convex cone
by linearity of the payoff and convexity of $h$, and with its $L^2_\Pbb$
closure, which accommodates optimal payoffs approximated arbitrarily
closely by admissible contracts even if none attains them. Define
\begin{equation}\label{eq:payoff_projection_target}
    \Rscr^\star_{t,t+1}
    \isdef
    \argmin_{\Rscr\in\overline{\Pscr_\Fcal}}
    \frac12\,\Ebb^\Pbb[(1-\Rscr)^2],
    \qquad
    \Ecal^\star
    \isdef
    \frac12\,
    \Ebb^\Pbb
    \left[
        \left(
            1-\Rscr^\star_{t,t+1}
        \right)^2
    \right]
    =
    \inf_{h\in\Fcal}\Ecal(h).
\end{equation}
The population-optimal payoff is thus the \emph{metric projection} of the
unit payoff onto the closed convex cone of attainable payoffs.

\begin{proposition}[Population payoff projection and maximum Sharpe ratio]
\label{prop:population_projection}
Let $\Rscr^\star_{t,t+1}$ and $\Ecal^\star$ be defined as in
\eqref{eq:payoff_projection_target}. Then, for every $h\in\Fcal$,
\begin{equation}\label{eq:main_projection_inequality}
    \Ebb^\Pbb\left[
    \big(\Rscr_{t,t+1}(h)-\Rscr^\star_{t,t+1}\big)^2
    \right] \;
    \leq \;
    2\left\{
    \Ecal(h)-\Ecal^\star
    \right\}.
\end{equation}
If $\Rscr^\star_{t,t+1}$ is nondegenerate, then it maximizes the Sharpe
ratio over the nondegenerate payoffs in $\overline{\Pscr_\Fcal}$ and
\begin{equation}\label{eq:projection_sharpe_identity}
    \mathrm{SR}^2(\Rscr_{t,t+1}^\star)
    =
    \frac{1}{2\Ecal^\star}-1.
\end{equation}
Moreover, $\mathrm{SR}(\Rscr^\star_{t,t+1})$ is the supremum of the Sharpe
ratio over nondegenerate payoffs in $\Pscr_\Fcal$.
\end{proposition}
\noindent The proof is in Appendix~\ref{appendix:proofs_and_derivations}.

Besides establishing the equivalence between the projection criterion and
Sharpe-ratio maximization, inequality \eqref{eq:main_projection_inequality}
ensures that contracts approaching the minimum of the population criterion
generate payoffs approaching the optimal payoff in mean square, so that
the least-squares formulation recovers the investment payoff itself rather
than merely its optimal Sharpe ratio.


\subsection{Contract curvature and tail-risk transmission}
\label{subsec:contract_curvature_and_payoff_risk}

We now examine how the allocation of variance exposure governs the
transmission of market risk to the investment payoff. The mechanism is
most transparent in the continuous-hedging limit, for which we consider
twice continuously differentiable convex contract functions on
$(0,\infty)$.

Let $X_s\isdef F_s/F_t$, $s\in[t,t+1]$, be the normalized forward in continuous
time, so that $X_t=1$ and $X_{t_k}=r_{t,k}$ at the trading dates. The forward
and its left limits are strictly positive, so that $X$ and its left limits
take values in $(0,\infty)$. As the trading grid becomes arbitrarily fine
and the option strip converges to its continuum-of-strikes limit, the
discrete divergence converges in probability to its continuous-time
counterpart \citep{Schneider2018}, which It\^o's formula for c\`adl\`ag
semimartingales expresses as
\begin{equation*}
    \mathrm{ID}_{t,t+1}^h(X)
    \isdef
    \frac12\int_t^{t+1}h''(X_s)\,\d[X,X]^c_s
    +
    \sum_{t<s\leq t+1}
    \left\{
        h(X_s)-h(X_{s-})-h'(X_{s-})(X_s-X_{s-})
    \right\},
\end{equation*}
where $[X,X]^c$ denotes the continuous part of quadratic variation.
Continuous price fluctuations are weighted by the curvature encountered
along the forward path, whereas a jump contributes according to the
behavior of the contract function over the interval it traverses. The
payoff to the variance seller is the swap price fixed at time $t$ minus
$\mathrm{ID}_{t,t+1}^h(X)$, so that its conditional risk originates
entirely from the floating leg.

Under the physical measure, we assume that $X$ is a special $\Pbb$-semimartingale with canonical
decomposition $X_s-1=N_s+B_s$, $s\in[t,t+1]$, where $N$ is a local
$\Pbb$-martingale and $B$ is a predictable continuous finite-variation
process, both null at $s=t$, so that $[X,X]=[N,N]$. We write
$\Ebb_t^\Pbb$ and $\Vbb_t^\Pbb$ for the conditional mean and variance under
$\Pbb$ given $\Gscr_t$. In the remainder of this subsection,
$\Rscr_{t,t+1}(h)$ denotes the continuous-hedging payoff rather than the
market-feasible payoff \eqref{eq:strategy}.

\begin{proposition}[Pathwise and second-moment bounds]
\label{prop:second_moment}
Suppose $h$ is twice continuously differentiable and convex on
$(0,\infty)$, with $L_h\isdef\sup_{x\in(0,\infty)}h''(x)<\infty$.
Then, $\Pbb$-a.s.,
\begin{equation}\label{eq:ID_pathwise_bound_main}
    0 \;
    \leq \;
    \mathrm{ID}_{t,t+1}^h(X) \;
    \leq \;
    \frac{L_h}{2}
    \big([X,X]_{t+1}-[X,X]_t\big).
\end{equation}
If, in addition, $N$ is a
true $\Pbb$-martingale on $[t,t+1]$ with
$\Ebb_t^\Pbb[N_{t+1}^4]<\infty$, then there exists a universal constant $C>0$
such that
\begin{equation}\label{eq:bdg_bound}
    \Ebb_t^\Pbb\!\left[\mathrm{ID}_{t,t+1}^h(X)^2\right]
    \;\leq\;
    \frac{C L_h^2}{4}\,\Ebb_t^\Pbb[N_{t+1}^4].
\end{equation}
\end{proposition}
Irrespective of the trajectory of the forward, the floating leg thus
cannot exceed the variation collected by a constant-curvature contract with
curvature $L_h$.

\begin{corollary}[Variance and conditional Sharpe-ratio bounds under $\Pbb$]
\label{cor:variance_bound}
Under the hypotheses of Proposition~\ref{prop:second_moment}, including the
martingale and fourth-moment conditions on $N$, suppose
additionally that $\Ebb_t^\Pbb[B_{t+1}^4]<\infty$. Then
\begin{equation}\label{eq:variance_load}
    \Vbb_t^\Pbb[\Rscr_{t,t+1}(h)] \;
    \leq \;
    2C L_h^2
    \left\{
        \Ebb_t^\Pbb[(X_{t+1}-1)^4]
        +
        \Ebb_t^\Pbb[B_{t+1}^4]
    \right\}.
\end{equation}
If, in addition, $\Ebb_t^\Pbb[\Rscr_{t,t+1}(h)]\geq0$ and
$\Vbb_t^\Pbb[\Rscr_{t,t+1}(h)]>0$, then
\begin{equation}\label{eq:sr_lower_OA}
    \mathrm{SR}_t(\Rscr_{t,t+1}(h))
    \isdef
    \frac{\Ebb_t^\Pbb[\Rscr_{t,t+1}(h)]}
    {\sqrt{\Vbb_t^\Pbb[\Rscr_{t,t+1}(h)]}} \;
    \geq \;
    \frac{\Ebb_t^\Pbb[\Rscr_{t,t+1}(h)]}
    {L_h\sqrt{
        2C\left\{
            \Ebb_t^\Pbb[(X_{t+1}-1)^4]
            +
            \Ebb_t^\Pbb[B_{t+1}^4]
        \right\}
    }}.
\end{equation}
\end{corollary}

\noindent The proofs, and the special case $B\equiv0$, are provided in
Appendix~\ref{appendix:proofs_and_derivations}.

The variance bound \eqref{eq:variance_load} separates a feature of the
contract, its maximal curvature, from the fourth moments of the underlying
return and its finite-variation component, which capture the potential for
extreme movements. At a given positive conditional expected payoff and
given fourth moments, lower maximal curvature raises the lower bound on
the conditional Sharpe ratio. Since the Sharpe ratio is invariant to
positive rescaling, the economically meaningful restriction bounds maximal
curvature relative to its average over a prescribed interval, limiting the
concentration of option positions without prescribing the size of the
investment.

Maximal curvature, however, captures only part of the risk. A contract may
be strongly curved in a narrow region and almost flat elsewhere. If
continuous variation occurs mostly outside that region and jumps traverse
intervals of low curvature, even large market fluctuations contribute
little to the floating leg. Conversely, tightening the curvature bound may
redistribute exposure toward states in which extreme movements are more
frequent and worsen the tail behavior of the investment. A curvature
restriction thus controls potential exposure but need not improve
performance, which Section~\ref{subsec:contract_curvature} examines
empirically. Since the curvature of the log contract,
$h''_{\mathrm{VIX}}(x)=2/x^2$, is unbounded on $(0,\infty)$ but bounded
along any forward path bounded away from zero, the empirical analysis uses
a discrete counterpart of \eqref{eq:ID_pathwise_bound_main} based on the
maximal curvature over the range visited by the forward in each holding
period. Comparing the realized floating leg with this bound reveals how
much of the potential exposure materializes under each contract.

\subsection{Hedging-frequency spreads}
\label{subsec:hedging_frequency_spreads}

For a given contract function, the frequency with which the forward
position is rebalanced determines which price fluctuations enter the
floating leg and which offset one another before the hedge is adjusted.
\emph{Does the compensation for bearing variance risk depend on the
frequency at which that risk is traded?} Generalized variance swaps are a
convenient setting for this question, since their static option positions
are unaffected by the hedging frequency.

Denote by $Z^{c}_{t,t+1}(h)$ and $Z^{f}_{t,t+1}(h)$ the payoffs
\eqref{eq:variance_swap} of the same contract with the forward hedge
rebalanced on a coarse and on a fine grid, respectively. The fine grid
$t=s_0<s_1<\cdots<s_{n_f}=t+1$ contains every coarse date, and $\tau(s)$
denotes the last coarse date at or before $s$. Let $X$ be the normalized
forward introduced in Section~\ref{subsec:contract_curvature_and_payoff_risk}.
Taking the difference between the two payoffs eliminates the option strip,
even for a finite cross-section of strikes, while the $h'(1)$ terms sum
to $h'(1)(X_{t+1}-1)$ on both grids. Splitting each coarse increment into
its constituent fine increments gives
\begin{equation}\label{eq:frequency_spread}
    Z^{c}_{t,t+1}(h)-Z^{f}_{t,t+1}(h)
    =
    \sum_{l=1}^{n_f}
    \big(h'(X_{s_{l-1}})-h'(X_{\tau(s_{l-1})})\big)
    \big(X_{s_l}-X_{s_{l-1}}\big).
\end{equation}
In terms of the floating legs, this is the three-point identity of Bregman
divergences \citep{ChenTeboulle1993}, applied within each coarse interval.

The spread is an investment in the forward alone, with its position reset
to zero at every coarse rebalancing date. By the mean value theorem, each
summand equals
\begin{equation*}
    h''(\xi_l)
    \big(X_{s_{l-1}}-X_{\tau(s_{l-1})}\big)
    \big(X_{s_l}-X_{s_{l-1}}\big),
\end{equation*}
for some $\xi_l$ between $X_{\tau(s_{l-1})}$ and $X_{s_{l-1}}$. By
convexity, the spread is long the forward after an increase since the last
coarse date and short after a decrease. Buying the coarsely hedged swap and
selling its finely hedged counterpart is therefore a momentum trade,
whereas the opposite position trades price reversals, in both cases with
exposure weighted by the curvature of the contract, so that the investor
trades serial dependence selectively across market states.

For a quadratic contract with $h''\equiv2$ and a doubled hedging
frequency, the spread \eqref{eq:frequency_spread} reduces to twice the
sum of products of the two half-step moves within each coarse interval,
the realized counterpart of the first-order autocovariance in the
variance ratio of \citet{LoMacKinlay1988}. Although the spread has zero
value at inception under the pricing measure, as reflected in the
aggregation property of \citet{Neuberger2012}, its expected payoff under
$\Pbb$ depends on the serial dependence of forward price movements and the
market states in which the contract weights them.

Section~\ref{subsec:investment_timing} therefore re-estimates the optimal
contracts at different hedging frequencies, to determine whether the
opportunities uncovered at one frequency remain available when the hedge
is adjusted less often, and trades the spread between hedging schedules
for a fixed contract, isolating the payoff attributable to the timing of
the forward hedge. It also examines the entry date, which, unlike the
hedging frequency, affects both legs of the contract, since entering on
the expiration day or the following trading day means trading options
under potentially different pricing conditions.

\section{Nonparametric estimation and recovery}
\label{sec:nonparametric_estimation_and_recovery}

Although the options available to the investor differ from one holding
period to another, a single contract function prescribes how positions are
taken in each prevailing option market and subsequently adjusted in the
forward. The statistical challenge is to learn from past opportunities an
allocation of variance exposure that remains attractive in markets not yet
observed. We let the data determine where exposure is concentrated, subject
to convexity, while controlling the sensitivity of the trading strategy to
features of the historical sample that are unlikely to recur. We show that
the function space employed for estimation preserves the
population-optimal payoff, develop a regularized estimator with finitely
many coefficients, and quantify how regularization, computational
approximation and sampling uncertainty affect recovery of the optimal
payoff.

\subsection{Nonparametric contract representation}
\label{subsec:nonparametric_contract_representation}

Let $\Xcal\subset(0,\infty)$ denote the common compact
forward-normalized domain over which the contract is evaluated,
containing both the normalized forward states entering the dynamic
hedge and the moneyness points of the listed options. Recall that
the admissible contract class $\Fcal$ consists of twice continuously
differentiable convex functions $h\colon\Xcal\to\Rbb$.

To estimate the contract without specifying a parametric functional
form, we model $h$ in a Sobolev \emph{reproducing kernel Hilbert space}\footnote{The Sobolev structure provides the smoothness required for the first- and second-order derivative evaluations that determine the forward and option positions. It is a large function space that contains, in particular, (log) polynomials, sufficiently smooth splines and many other functional forms.}
(RKHS) $\Hscr$ on $\Xcal$ that can approximate the contract functions in
$\Fcal$. In an RKHS, point evaluation is a bounded linear functional with
\emph{reproducing representation} $h(x)=\langle h,\phi(x)\rangle_\Hscr$,
where the \emph{canonical feature map} $\phi(x)=\Kcal(x,\cdot)$ is given by
the \emph{reproducing kernel} $\Kcal$ of $\Hscr$. Under additional
smoothness conditions, this property extends to derivative evaluations
\citep{Zhou2008}. For our kernel specification
(Appendix~\ref{appendix_subsec:rkhs_specification}),
\begin{equation*}
    h^{(s)}(x)
    =
    \left\langle h,\phi^{(s)}(x)\right\rangle_{\Hscr}, \qquad  \phi^{(s)}(x)
    \isdef
    \partial_1^s\Kcal(x,\cdot) \qquad \text{for} \; s \in \{0,1,2\}, \; x\in \Xcal, \; h \in \Hscr,
\end{equation*}
where $\partial_1^s$ denotes the derivative of order $s$ with respect to
the first argument. Applying this property to $h'$ and $h''$ in
\eqref{eq:variance_swap}, with $\phi'\isdef\phi^{(1)}$ and
$\phi''\isdef\phi^{(2)}$, gives the payoff representation
\begin{equation}\label{eq:payoff_representer}
    \Rscr_{t,t+1}(h)
    =
    \langle h,\psi_t\rangle_{\Hscr},
\end{equation}
where, for the seller of variance,
\begin{equation}\label{eq:psi_t}
    \psi_t
    \isdef
    \sum_{k=1}^{n_R(t)}
    \big(
        \phi'(r_{t,k-1})-\phi'(1)
    \big)\pi^R_{t,k}
    -
    \sum_{j=1}^{n_K(t)}
    \phi''(m_{t,j})\,w_{t,j}\,\pi^O_{t,j}.
\end{equation}
The corresponding representer for the buyer of variance is $-\psi_t$.
To retain convexity, we restrict attention to
\begin{equation}\label{eq:convex_rkhs_class}
    \Hscr_{\mathrm{conv}}
    \isdef
    \Hscr\cap\Fcal.
\end{equation}
As we establish in Section~\ref{subsec:payoff_recovery}, the closure of
the payoff class generated by $\Hscr_{\mathrm{conv}}$ coincides with that
generated by $\Fcal$, so that the RKHS introduces no approximation error in
the population-optimal payoff. The population criterion
\eqref{eq:payoff_projection_target} identifies the \emph{traded payoff},
not a unique contract function, since adding an affine function to $h$
leaves $h'(1)-h'(r)$ and $h''$, and hence the payoff
\eqref{eq:variance_swap}, unchanged. Our recovery results are therefore
formulated in terms of payoff error.

A finite history of payoffs provides limited information about the
contract away from the observed market states, and the flexibility of the
RKHS may render the forward and option positions excessively sensitive to
the estimation sample. Following
\citet{CarrascoChernovFlorensGhysels2007,KozakNagelSantosh2020}, we
penalize the RKHS norm, which controls the derivative evaluations
determining these positions. For $\lambda>0$, define
\begin{equation}\label{eq:regularized_population_objective}
    \Ecal_\lambda(h)
    \isdef
    \Ecal(h)
    +
    \frac{\lambda}{2}\|h\|_{\Hscr}^2,
\end{equation}
and let
\begin{equation}\label{eq:population_problem}
    h_\lambda
    \in
    \argmin_{h\in\Hscr_{\mathrm{conv}}}
    \Ecal_\lambda(h).
\end{equation}
The regularized population optimizer $h_\lambda$ balances portfolio fit
with stability of the resulting positions. It is the unique contract of
minimum RKHS norm in $\Hscr_{\mathrm{conv}}$ generating the payoff
$\Rscr_{t,t+1}(h_\lambda)$
(Appendix~\ref{appendix_subsec:regularized_optimizers}), and the mean
squared difference between this payoff and $\Rscr^\star_{t,t+1}$
constitutes the regularization error.

\subsection{Finite-grid estimation}
\label{subsec:finite_grid_estimation}

Enforcing $h''(x)\geq0$ at every $x\in\Xcal$ amounts to infinitely many
inequality constraints. For computation, we impose convexity only on a
prespecified finite grid
$\Zcal_n\isdef\{z_1,\ldots,z_n\}\subset\Xcal$, distinct from the
option-moneyness grid of
Section~\ref{subsec:tradable_generalized_variance_swaps}.
Accordingly, define the grid-constrained class
\begin{equation}\label{eq:grid_convex_rkhs_class}
    \Hscr_n
    \isdef
    \left\{
        h\in\Hscr:
        h''(z_i)\geq0,\;
        i=1,\ldots,n
    \right\}.
\end{equation}
To separate the effect of relaxing convexity from that of sampling, let
\begin{equation}\label{eq:grid_population_problem}
    h_{\lambda,n}
    \in
    \argmin_{h\in\Hscr_n}
    \Ecal_\lambda(h)
\end{equation}
be the grid-constrained population optimizer. Given $T$ observed holding
periods, the empirical criterion and its regularized version are
\begin{equation}\label{eq:empirical_projection_loss}
    \widehat{\Ecal}_T(h)
    \isdef
    \frac{1}{2T}\sum_{t=0}^{T-1}
    \left(1-\Rscr_{t,t+1}(h)\right)^2,
    \qquad
    \widehat{\Ecal}_{\lambda,T}(h)
    \isdef
    \widehat{\Ecal}_T(h)+\frac{\lambda}{2}\|h\|_{\Hscr}^2.
\end{equation}
Imposing the finite-grid convexity restriction gives our estimator
\begin{equation}\label{eq:relaxed_empirical_problem}
    \widehat h_{\lambda,T,n}
    \in
    \argmin_{h\in\Hscr_n}\widehat{\Ecal}_{\lambda,T}(h).
\end{equation}
Although the optimization takes place in $\Hscr$, the empirical loss and
the convexity constraints depend on the contract only through finitely many
bounded linear functionals. By \eqref{eq:payoff_representer} and the
derivative reproducing property
(Appendix~\ref{appendix:computational_details}), the empirical payoff
operator $\widehat J_T\colon\Hscr\to\Rbb^T$ and the curvature-evaluation
operator $D_n\colon\Hscr\to\Rbb^n$ and their adjoints are
\begin{align}
    \widehat J_T h
    &\isdef
    \big(\Rscr_{0,1}(h),\ldots,\Rscr_{T-1,T}(h)\big)^\top,
    &
    \widehat J_T^\ast\bs a
    &=
    \sum_{t=0}^{T-1}a_t\,\psi_t,
    \label{eq:empirical_payoff_operator}
    \\
    D_nh
    &\isdef
    \big(h''(z_1),\ldots,h''(z_n)\big)^\top,
    &
    D_n^\ast\bs b
    &=
    \sum_{i=1}^{n}b_i\,\phi''(z_i),
    \label{eq:grid_curvature_operator}
\end{align}
for $\bs a\in\Rbb^T$ and $\bs b\in\Rbb^n$, where
$\Rscr_{t,t+1}(h)=\langle h,\psi_t\rangle_\Hscr$ and
$h''(z_i)=\langle h,\phi''(z_i)\rangle_\Hscr$.
With these operators, the grid-constrained empirical optimization
problem \eqref{eq:relaxed_empirical_problem} can be written as
\begin{equation}\label{eq:grid_empirical_operator_problem}
    \widehat h_{\lambda,T,n}
    \in
    \argmin_{h\in\Hscr}
    \left\{
        \frac{1}{2T}
        \left\|
            \bs 1_T-\widehat J_T h
        \right\|_2^2
        +
        \frac{\lambda}{2}\|h\|_{\Hscr}^2
    \right\}
    \quad
    \text{subject to}
    \quad
    D_nh\geq\bs 0,
\end{equation}
where $\bs 1_T$ denotes the $T$-vector of ones. The solution lies in the
subspace generated by the payoff and curvature-evaluation representers.

\begin{theorem}[Finite-dimensional representation]
\label{thm:finite_dimensional_representation}
For $\lambda>0$, problem \eqref{eq:relaxed_empirical_problem}
has a unique solution satisfying
\begin{equation*}
    \widehat h_{\lambda,T,n}
    \in
    \operatorname{Range}(\widehat J_T^\ast)
    +
    \operatorname{Range}(D_n^\ast).
\end{equation*}
In particular, there exist $\widehat{\bs a}_{\lambda,T,n}\in\Rbb^T$ and
$\widehat{\bs b}_{\lambda,T,n}\in\Rbb^n$ such that
\begin{equation}\label{eq:finite_dimensional_representer_expansion}
    \widehat h_{\lambda,T,n}
    =
    \sum_{t=0}^{T-1}
    [\widehat{\bs a}_{\lambda,T,n}]_t\,\psi_t
    +
    \sum_{i=1}^{n}
    [\widehat{\bs b}_{\lambda,T,n}]_i\,\phi''(z_i).
\end{equation}
\end{theorem}
The proof is given in Appendix~\ref{appendix_subsec:finite_dimensional_representation}.

\medskip \noindent \textit{Quadratic program.}\quad Unlike in kernel
ridge regression, the representation involves representers associated not
only with the observed payoffs but also with the convexity grid. Define
\begin{equation*}
    \bs\Psi
    \isdef
    [\psi_0,\ldots,\psi_{T-1}],
    \qquad
    \bs\Phi_{\Zcal}
    \isdef
    [\phi''(z_1),\ldots,\phi''(z_n)],
\end{equation*}
and the corresponding Gram matrices
\begin{align*}
    \bs G
    \isdef
    \left\langle
        \bs\Psi^\top,\bs\Psi
    \right\rangle_{\Hscr}
    \in\Rbb^{T\times T}, \qquad 
    \bs C
    \isdef
    \left\langle
        \bs\Psi^\top,\bs\Phi_{\Zcal}
    \right\rangle_{\Hscr}
    \in\Rbb^{T\times n},\qquad
    \bs G_{\Zcal}
    \isdef
    \left\langle
        \bs\Phi_{\Zcal}^\top,\bs\Phi_{\Zcal}
    \right\rangle_{\Hscr}
    \in\Rbb^{n\times n}.
\end{align*}
These blocks form the joint Gram matrix
\begin{equation*}
    \bs H
    \isdef
    \begin{pmatrix}
        \bs G & \bs C\\
        \bs C^\top & \bs G_{\Zcal}
    \end{pmatrix}
    =
    \begin{pmatrix}
        \bs P\\
        \bs D
    \end{pmatrix}
    \in\Rbb^{(T+n)\times(T+n)},
\end{equation*}
where $\bs P\in \Rbb^{T\times (T+n)}$ and $\bs D \in \Rbb^{n \times(T+n)}$. For any contract of the form
$h=\bs\Psi\bs a+\bs\Phi_{\Zcal}\bs b$, writing
$\bs c=
{\renewcommand{\arraystretch}{0.65}
\begin{bmatrix}
    \bs a\\
    \bs b
\end{bmatrix}}$, we have
\begin{equation*}
    \widehat J_Th=\bs P\bs c,
    \qquad
    D_nh=\bs D\bs c,
    \qquad
    \|h\|_{\Hscr}^2
    =
    \bs c^\top\bs H\bs c.
\end{equation*}
Consequently, the empirical optimization problem
\eqref{eq:grid_empirical_operator_problem} is equivalent to
the convex quadratic program
\begin{equation}\label{eq:finite_dimensional_qp}
    \widehat{\bs c}_{\lambda,T,n}
    \in
    \argmin_{\bs c\in\Rbb^{T+n}}
    \left\{
        \frac{1}{2T}
        \left\|
            \bs 1_T-\bs P\bs c
        \right\|_2^2
        +
        \frac{\lambda}{2}
        \bs c^\top\bs H\bs c
    \right\}
    \quad
    \text{subject to}
    \quad
    \bs D\bs c\geq\bs 0,
\end{equation}
and the estimated contract function is given by
\begin{equation}\label{eq:qp_fitted_contract}
    \widehat h_{\lambda,T,n}
    =
    \bs\Psi\widehat{\bs a}_{\lambda,T,n}
    +
    \bs\Phi_{\Zcal}\widehat{\bs b}_{\lambda,T,n}.
\end{equation}
All matrices can be computed explicitly once the kernel and the grid are
specified, and the reformulation introduces no approximation beyond the
grid relaxation and the numerical accuracy of the solver. Even if $\bs H$
is singular, every minimizing coefficient vector yields the same contract,
whose derivatives follow directly from the kernel representation.

\medskip\noindent\textit{Optimality conditions.}\quad
The Karush--Kuhn--Tucker (KKT) conditions characterize how convexity
modifies the unconstrained kernel ridge estimator. Since $q(x)=x^2/2$
belongs to $\Hscr$ (Appendix~\ref{appendix_subsec:rkhs_specification}) and
satisfies $q''(z_i)=1$, Slater's condition holds, and by
\citet[Proposition~27.21]{Bauschke2017} there exist multipliers
$\bs\beta\in\Rbb^n_+$ such that
\begin{equation*}
    \widehat h_{\lambda,T,n}
    =
    \frac{1}{\lambda T}\sum_{t=0}^{T-1}
    \big(1-\Rscr_{t,t+1}(\widehat h_{\lambda,T,n})\big)\psi_t
    +
    \frac{1}{\lambda}\sum_{i=1}^{n}\beta_i\,\phi''(z_i),
\end{equation*}
with complementary slackness
$\beta_i\,\widehat h''_{\lambda,T,n}(z_i)=0$, $i=1,\ldots,n$. The first
term retains the residual-weighted structure of kernel ridge regression,
with payoff representers replacing evaluation representers, while the
second accounts for convexity. Only grid points with vanishing estimated
curvature can have nonzero multipliers, although the kernel propagates the
adjustments beyond these points, and if all multipliers vanish, the
estimator coincides with unconstrained kernel ridge regression. These
conditions give one, not necessarily unique, choice of coefficients in
\eqref{eq:finite_dimensional_representer_expansion}.
Appendix~\ref{appendix_subsec:finite_dimensional_representation} provides
explicit Gram matrices and further computational details.

\subsection{Payoff recovery}
\label{subsec:payoff_recovery}

We now examine how accurately the payoff of $\widehat h_{\lambda,T,n}$
recovers the population-optimal payoff $\Rscr^\star_{t,t+1}$ of
Section~\ref{subsec:optimal_contract_design}, measuring errors in the mean
squared sense, under the following assumptions.

\begin{assumption}[Finite-market boundedness]
\label{assumption:finite_market_boundedness}
Almost surely for every $t$, the normalized forward states $r_{t,k}$,
$k=0,\ldots,n_R(t)$, and the moneyness points $m_{t,j}$,
$j=1,\ldots,n_K(t)$, lie in $\Xcal$. Moreover, there exist finite
constants $\bar n_R$, $\bar\pi_R$ and $\bar\pi_O$ such that, 
for every $t$, every hedge date $k$ and every quoted strike $j$,
\begin{equation}\label{eq:finite_market_boundedness}
    n_R(t)\leq\bar n_R,
    \qquad
    |\pi^R_{t,k}|\leq\bar\pi_R,
    \qquad
    |\pi^O_{t,j}|\leq\bar\pi_O \quad \text{almost surely}.
\end{equation}
\end{assumption}

\begin{assumption}[Strict stationarity]
\label{assumption:strict_stationarity}
The payoff-representer process $(\psi_t)_{t\in\Zbb}$ is strictly
stationary.
\end{assumption}

\begin{assumption}[Polynomial $\tau$-mixing]
\label{assumption:tau_mixing}
The payoff-representer process $(\psi_t)_{t\in\Zbb}$ is polynomially
$\tau$-mixing, i.e., there exist constants $c_\tau>0$ and $\gamma_\tau>0$ such that 
\begin{equation}\label{eq:tau_mixing_OVS}
    \tau_\psi(m)
    \leq
    c_\tau m^{-\gamma_\tau},
    \qquad
    m\in\Nbb,
\end{equation}
where
$\tau_\psi(m)$ is the $\tau$-mixing coefficient of $(\psi_t)$ at lag
$m$.\footnote{See Appendix~\ref{appendix_subsec:statistical_estimation_error} for further details.}
\end{assumption}

\noindent Assumption~\ref{assumption:finite_market_boundedness} ensures
$\|\psi_t\|_{\Hscr}\leq\psi_{\max}$ almost surely for a finite constant
$\psi_{\max}$ (see \eqref{eq:kappa_definition} in the Appendix).
Assumption~\ref{assumption:strict_stationarity} makes the population
criterion invariant across holding periods, and
Assumption~\ref{assumption:tau_mixing}, required only for the statistical
estimation error, accounts for serial dependence. The kernel is held fixed
throughout.

\medskip
\noindent\textit{RKHS approximation.}\quad
We first establish that restricting $\Fcal$ to $\Hscr_{\mathrm{conv}}$
does not alter the population-optimal payoff. Denote by
$\Pscr_{\Hscr_{\mathrm{conv}}}$ the payoff class generated by
$\Hscr_{\mathrm{conv}}$.

\begin{proposition}[Payoff-class equivalence]
\label{prop:rkhs_approximation}

Suppose Assumption~\ref{assumption:finite_market_boundedness}
holds.
\begin{enumerate}
    \item[(i)] For every $h\in\Fcal$, there exists a sequence $(h_m)_{m\in\Nbb}$
    in $\Hscr_{\mathrm{conv}}$ such that $h_m\to h$ in
    $\Ccal^2(\Xcal)$ and
    $\Rscr_{t,t+1}(h_m)\to\Rscr_{t,t+1}(h)$ in $L^2_\Pbb$,
    uniformly in $t$. Hence, for every $t$,
    \begin{equation}\label{eq:rkhs_payoff_equivalence}
        \overline{\Pscr_{\Hscr_{\mathrm{conv}}}}
        =
        \overline{\Pscr_{\Fcal}}
        \quad
        \text{in} \; L^2_\Pbb.
    \end{equation}

    \item[(ii)] If, in addition,
    Assumption~\ref{assumption:strict_stationarity} holds,
    then $\Ecal(h)$ does not depend on $t$ for any $h\in\Fcal$,
    \begin{equation}\label{eq:rkhs_approximation_zero}
        \inf_{h\in\Hscr_{\mathrm{conv}}}\Ecal(h)
        =
        \Ecal^\star,
    \end{equation}
    and there exists a sequence $(g_m)_{m\in\Nbb}$ in
    $\Hscr_{\mathrm{conv}}$, not depending on $t$, such that
    $\Rscr_{t,t+1}(g_m)\to\Rscr^\star_{t,t+1}$ in $L^2_\Pbb$
    for every $t$.
\end{enumerate}
\end{proposition}
The remaining departures from the population-optimal payoff therefore
arise from regularization, the grid relaxation of convexity and sampling.
For a data-dependent contract, the mean squared payoff error is evaluated
with the contract held fixed and is random through the estimation sample.
The intermediate optimizers of
Sections~\ref{subsec:nonparametric_contract_representation}
and~\ref{subsec:finite_grid_estimation} yield the decomposition
\begin{align}
    \Ebb^\Pbb
    \left[
        \left(
            \Rscr_{t,t+1}(\widehat h_{\lambda,T,n})
            -
            \Rscr^\star_{t,t+1}
        \right)^2
    \right]
    &\leq
    3\Bigg(
    \underbrace{
        \Ebb^\Pbb
        \left[
            \left(
                \Rscr_{t,t+1}(\widehat h_{\lambda,T,n})
                -
                \Rscr_{t,t+1}(h_{\lambda,n})
            \right)^2
        \right]
    }_{\text{statistical estimation error}}
    \notag\\[5pt]
    &\qquad+
    \underbrace{
        \Ebb^\Pbb
        \left[
            \left(
                \Rscr_{t,t+1}(h_{\lambda,n})
                -
                \Rscr_{t,t+1}(h_\lambda)
            \right)^2
        \right]
    }_{\text{grid-relaxation error}}
    \notag\\[5pt]
    &\qquad+
    \underbrace{
        \Ebb^\Pbb
        \left[
            \left(
                \Rscr_{t,t+1}(h_\lambda)
                -
                \Rscr^\star_{t,t+1}
            \right)^2
        \right]
    }_{\text{regularization error}}
    \Bigg).
    \label{eq:payoff_error_decomposition}
\end{align}

\medskip
\noindent\textit{Grid-relaxation error.}\quad
The contracts $h_{\lambda,n}$ and $h_\lambda$ minimize the same objective
over different convexity sets. The density of $\Zcal_n$ in $\Xcal$ is
measured by its \emph{fill distance} \citep{Wen05}, and the grid-constrained
residual is bounded by $R_{\lambda,n}$,
\begin{align}
    \Delta_{\Zcal_n,\Xcal}
    &\isdef
    \sup_{x\in\Xcal}\min_{1\leq i\leq n}|x-z_i|,
    \label{eq:fill_distance}
    \\
    |1-\Rscr_{t,t+1}(h_{\lambda,n})|
    &\leq
    R_{\lambda,n}
    \isdef
    1+\psi_{\max}\|h_{\lambda,n}\|_{\Hscr}
    \quad\text{almost surely}.
    \label{eq:R_lambda_n}
\end{align}

\begin{proposition}[Grid-relaxation error]
\label{prop:grid_relaxation_error}
Suppose Assumptions~\ref{assumption:finite_market_boundedness}
and~\ref{assumption:strict_stationarity} hold. For any
$\lambda>0$ and every convexity grid $\Zcal_n$,
\begin{equation}\label{eq:grid_relaxation_error}
    \Ebb^\Pbb
    \left[
        \left(
            \Rscr_{t,t+1}(h_{\lambda,n})
            -
            \Rscr_{t,t+1}(h_\lambda)
        \right)^2
    \right] \;
    \lesssim \;
    R_{\lambda,n}^2\,\Delta_{\Zcal_n,\Xcal},
\end{equation}
where the implicit constant depends neither on $n$ nor on $\lambda$.
If $\Zcal_n$ consists of $n\geq2$ equally spaced points spanning
$\Xcal$, the right-hand side is bounded by a constant multiple of
$R_{\lambda,n}^2\,n^{-1}$.
\end{proposition}

Since the zero contract is feasible, $\lambda\|h_{\lambda,n}\|_{\Hscr}^2\leq1$,
so that $R_{\lambda,n}$ is bounded uniformly in $n$ for fixed $\lambda$.
When $\lambda$ decreases as the grid is refined, the dependence of the
bound on $R_{\lambda,n}$ must be taken into account.

\medskip
\noindent\textit{Regularization error.}\quad
Penalizing the RKHS norm introduces an error between the regularized and
population-optimal payoffs, which vanishes as $\lambda\downarrow0$ even if
the optimal payoff is not attained in the RKHS. For a rate, we draw on the
regularization theory of inverse problems
\citep{EnglHankeNeubauer1996,Caponnetto2006}. Let
$J_\Pbb\colon\Hscr\to L^2_\Pbb$, $J_\Pbb h=\Rscr_{t,t+1}(h)$, denote the
population payoff operator and $\Sig=J_\Pbb^*J_\Pbb$ the associated
second-moment operator (Appendix~\ref{appendix_subsec:preliminaries}). The
\emph{source condition} below controls how strongly a contract attaining
the optimal payoff loads on directions associated with small eigenvalues
of $\Sig$.

\begin{proposition}[Regularization error]
\label{prop:regularization_error}
Suppose Assumptions~\ref{assumption:finite_market_boundedness}
and~\ref{assumption:strict_stationarity} hold.
\begin{enumerate}
    \item[(i)] For any $\lambda>0$,
    \begin{equation}\label{eq:regularized_population_convergence}
        \Ebb^\Pbb
        \left[
            \left(
                \Rscr_{t,t+1}(h_\lambda)
                -
                \Rscr^\star_{t,t+1}
            \right)^2
        \right] \;
        \leq \;
        2\left\{
            \Ecal(h_\lambda)-\Ecal^\star
        \right\},
    \end{equation}
    and $\Ecal(h_\lambda)\to\Ecal^\star$ as $\lambda\downarrow0$. Hence
    $\Rscr_{t,t+1}(h_\lambda)\to\Rscr^\star_{t,t+1}$ in $L^2_\Pbb$.

    \item[(ii)] Suppose, in addition, that $\Rscr^\star_{t,t+1}$ is
    attained, that is, $\Rscr_{t,t+1}(h_0)=\Rscr^\star_{t,t+1}$ in
    $L^2_\Pbb$ for some $h_0\in\Hscr_{\mathrm{conv}}$ satisfying the
    source condition
    \begin{equation}\label{eq:source_condition}
        h_0\in\operatorname{Range}(\Sig^\nu)
        \qquad
        \text{for some }
        0<\nu<\frac12.
    \end{equation}
    Then, for every $\lambda>0$,
    \begin{equation}\label{eq:regularization_payoff_rate_main}
        \Ebb^\Pbb
        \left[
            \left(
                \Rscr_{t,t+1}(h_\lambda)
                -
                \Rscr^\star_{t,t+1}
            \right)^2
        \right] \;
        \lesssim \;
        \lambda^{2\nu+1},
    \end{equation}
    where the implicit constant is independent of $\lambda$.
\end{enumerate}
\end{proposition}

A larger $\nu$ imposes stronger regularity on the contract and yields a
faster decay of the bound. These guarantees concern the payoff, not
necessarily the contract function.

\medskip
\noindent\textit{Statistical estimation error.}\quad
Since $h_{\lambda,n}$ and $\widehat h_{\lambda,T,n}$ share the
regularization parameter and the grid, their payoff difference reflects
sampling error alone. Its bound depends on the spectrum of $\Sig$ through
the \emph{effective dimension} \citep{zhang2005effective,Caponnetto2006}
\begin{equation}\label{eq:effective_dimension_definition}
    \Ncal(\lambda)
    \isdef
    \tr\left(
        \Sig(\Sig+\lambda I_{\Hscr})^{-1}
    \right)
    =
    \sum_{j\geq1}
    \frac{\lambda_j(\Sig)}{\lambda_j(\Sig)+\lambda},
\end{equation}
where $\lambda_j(\Sig)$ are the eigenvalues of $\Sig$, counted with
multiplicity, and $I_{\Hscr}$ is the identity on $\Hscr$. It counts the
spectral directions retained by the regularized fit, as directions with
eigenvalues large relative to $\lambda$ receive nearly full weight. We
assume $\Sig\neq0$.\footnote{If $\Sig=0$, every admissible payoff vanishes
almost surely and the payoff-recovery error is identically zero.} To
account for temporal dependence, we use a lower bound
$\ell^\star(\lambda,\Zcal_n,T)$ on the \emph{effective sample size}, which
grows at the rate $T^{2\gamma_\tau/(2\gamma_\tau+1)}$ for fixed $\lambda$
and $\Zcal_n$ under Assumption~\ref{assumption:tau_mixing}, and a
\emph{sample-size threshold} $T_0(\lambda,\Zcal_n,\delta)$ above which the
bound holds with probability at least $1-\delta$
(Appendix~\ref{appendix_subsec:statistical_estimation_error}).

\begin{proposition}[Statistical estimation error]
\label{prop:statistical_estimation_error}

Suppose Assumptions~\ref{assumption:finite_market_boundedness},
\ref{assumption:strict_stationarity}
and~\ref{assumption:tau_mixing} hold. For a fixed convexity
grid $\Zcal_n$, $\lambda>0$, $\delta\in(0,1)$ and
$T\geq T_0(\lambda,\Zcal_n,\delta)$, the following bound holds
with probability at least $1-\delta$:
\begin{equation}\label{eq:statistical_estimation_error}
    \Ebb^\Pbb
    \left[
        \left(
            \Rscr_{t,t+1}(\widehat h_{\lambda,T,n})
            -
            \Rscr_{t,t+1}(h_{\lambda,n})
        \right)^2
    \right] \;
    \lesssim \;
    R_{\lambda,n}^2
    \log^2\left(\frac{4}{\delta}\right)
    \left[
        \frac{\Ncal(\lambda)}
        {\ell^\star(\lambda,\Zcal_n,T)}
        +
        \frac{\psi_{\max}^2}
        {\lambda\,\ell^\star(\lambda,\Zcal_n,T)^2}
    \right],
\end{equation}
where the implicit constant is universal.
\end{proposition}
For fixed $\lambda$, $\Zcal_n$ and $\delta$, the statistical estimation
error is thus bounded at the rate $T^{-2\gamma_\tau/(2\gamma_\tau+1)}$,
which approaches $T^{-1}$ as the mixing coefficients decay faster. The
Sobolev characterization further gives $\Ncal(\lambda)\lesssim\lambda^{-1/2}$
(Lemma~\ref{lem:effective_dimension_bound}).

\medskip
\noindent\textit{Payoff-recovery guarantee.}\quad
Combining the decomposition \eqref{eq:payoff_error_decomposition} with
the preceding propositions yields a finite-sample guarantee.

\begin{theorem}[Payoff recovery]
\label{thm:payoff_recovery}

Suppose Assumptions~\ref{assumption:finite_market_boundedness},
\ref{assumption:strict_stationarity}
and~\ref{assumption:tau_mixing} hold and that
$\Rscr^\star_{t,t+1}$ is attained by some
$h_0\in\Hscr_{\mathrm{conv}}$ satisfying the source condition
\eqref{eq:source_condition}. For a fixed convexity grid
$\Zcal_n$, $\lambda>0$, $\delta\in(0,1)$ and
$T\geq T_0(\lambda,\Zcal_n,\delta)$, the following bound holds
with probability at least $1-\delta$:
\begin{align}
    &\Ebb^\Pbb
    \left[
        \left(
            \Rscr_{t,t+1}(\widehat h_{\lambda,T,n})
            -
            \Rscr^\star_{t,t+1}
        \right)^2
    \right]
    \notag\\
    &\qquad\lesssim
    R_{\lambda,n}^2
    \log^2\left(\frac{4}{\delta}\right)
    \left[
        \frac{\Ncal(\lambda)}
        {\ell^\star(\lambda,\Zcal_n,T)}
        +
        \frac{\psi_{\max}^2}
        {\lambda\,\ell^\star(\lambda,\Zcal_n,T)^2}
    \right]
    +
    R_{\lambda,n}^2\,\Delta_{\Zcal_n,\Xcal}
    +
    \lambda^{2\nu+1}.
    \label{eq:payoff_recovery_bound}
\end{align}
The implicit constant is independent of $\lambda$, $\Zcal_n$, $T$ and
$\delta$. If $\Zcal_n$ consists of $n\geq2$ equally spaced points spanning
$\Xcal$, the term $R_{\lambda,n}^2\Delta_{\Zcal_n,\Xcal}$ can be replaced
by $R_{\lambda,n}^2/n$.
\end{theorem}
\begin{proof}
The result follows from the decomposition \eqref{eq:payoff_error_decomposition}
and Propositions~\ref{prop:grid_relaxation_error},
\ref{prop:regularization_error} and~\ref{prop:statistical_estimation_error}.
\end{proof}
Under attainment and a sufficiently dense grid relative to $\lambda$,
$R_{\lambda,n}$ remains bounded uniformly in $n$ and $\lambda$
(Lemma~\ref{lem:uniform_norm_bound}).
Appendix~\ref{appendix_subsec:payoff_guarantees} examines the resulting
leading-order bounds, whose exponents describe the guarantee rather than
exact rates of the error, and Appendix~\ref{appendix:monte_carlo_study}
studies finite-sample recovery in a Black--Scholes economy with an
augmented opportunity set, for which the optimal payoff is known in closed
form. Neither attainment nor the source condition is necessary for
consistent payoff recovery.

\begin{corollary}[Payoff consistency]
\label{cor:payoff_consistency}
Suppose Assumptions~\ref{assumption:finite_market_boundedness},
\ref{assumption:strict_stationarity}
and~\ref{assumption:tau_mixing} hold.
Let $\lambda_T>0$ and the numbers $n_T\geq2$ of equally spaced
convexity grid points spanning $\Xcal$ be deterministic sequences satisfying
\begin{equation}\label{eq:consistency_conditions}
    \lambda_T\to0,
    \qquad
    n_T\lambda_T\to\infty,
    \qquad
    \lambda_T\,T^{\frac{2\gamma_\tau}{3\gamma_\tau+2}}
    \to\infty \qquad \text{as $T\to\infty$.}
\end{equation}
Then
\begin{equation*}
    \Ebb^\Pbb
    \left[
        \left(
            \Rscr_{t,t+1}(\widehat h_{\lambda_T,T,n_T})
            -
            \Rscr^\star_{t,t+1}
        \right)^2
    \right]
    \overset{p}{\longrightarrow} 0.
\end{equation*}
\end{corollary}

\noindent The proofs are provided in
Appendix~\ref{appendix:proofs_and_supplementary_results}. If the optimal
payoff is nondegenerate, payoff consistency implies convergence of the
Sharpe ratio of the estimated strategy to the maximum of
Section~\ref{subsec:optimal_contract_design}
(Corollary~\ref{cor:sharpe_recovery}). Global convexity can be restored by
adding a suitable multiple of $q(x)=x^2/2$, which preserves payoff and
Sharpe-ratio consistency and ensures that the Sharpe ratio does not exceed
the maximum under global convexity whenever it is defined
(Appendix~\ref{appendix_subsec:payoff_guarantees}). In practice, we certify
convexity on a finer grid, using the smoothness of the kernel to bound the
decrease in curvature between adjacent points and thereby determine a
sufficient adjustment, which also accommodates numerical violations of the
grid constraints
(Appendix~\ref{appendix_subsec:finite_dimensional_representation}).

\medskip
\noindent\textit{Selection of the regularization parameter.}\quad
Related spectral considerations motivate the regularization of
high-dimensional portfolio strategies in \citet{KozakNagelSantosh2020} and
\citet{kelly2026large}. Rather than prescribing a common normalized ridge
penalty, we calibrate $\lambda$ through the empirical effective dimension
\begin{equation}\label{eq:empirical_effective_dimension}
    \widehat{\Ncal}_T(\lambda)
    \isdef
    \tr\left(
        \bs G(\bs G+\lambda T\bs I_T)^{-1}
    \right)
    =
    \sum_{j=1}^{T}
    \frac{\widehat s_j}{\widehat s_j+\lambda},
\end{equation}
where $\widehat s_j$ are the eigenvalues of $\bs G/T$, which also gives
the effective degrees of freedom of the unconstrained estimator
\citep{hastietibshirani1990gam}. Balancing the leading statistical and
regularization error bounds under weak smoothness requirements and rapidly
decaying temporal dependence motivates selecting, on each estimation
sample, the unique $\widehat\lambda_T>0$ satisfying
\begin{equation}\label{eq:effective_dimension_rule}
    \widehat{\Ncal}_T(\widehat\lambda_T)=T^{1/3},
\end{equation}
provided $T^{1/3}<\operatorname{rank}(\bs G)$. The rule depends on the
spectrum of the payoff Gram matrix rather than on the alignment of
$\bs 1_T$ with its eigenvectors, which carries information about noisy
in-sample mean payoffs, and is invariant to the scale of returns, so that
it applies unchanged across horizons. Stronger smoothness or more
persistent dependence would motivate a smaller target
(Appendix~\ref{appendix_subsec:payoff_guarantees}), so that our
calibration errs toward weaker regularization.
Appendix~\ref{appendix_subsec:regularization_by_effective_dimension}
establishes the properties and limitations of the rule, and
Appendix~\ref{appendix_subsec:robustness} examines alternative
regularization parameters, including the ridge normalization of
\citet{kelly2026large}.

\medskip\noindent\textit{Expected-shortfall optimization.}\quad
An investor concerned with severe losses may wish to penalize only
unfavorable departures from the expected payoff. For a confidence level
$\alpha\in(0,1)$, the empirical expected shortfall of the loss
$-\Rscr_{t,t+1}(h)$ admits the representation of
\citet{rockafellar2000optimization},
\begin{equation}\label{eq:es_ru}
    \widehat{\mathrm{ES}}_{\alpha,T}(h)
    =
    \min_{v\in\Rbb}
    \left\{
        v+\frac{1}{(1-\alpha)T}
        \sum_{t=0}^{T-1}
        \big(-\Rscr_{t,t+1}(h)-v\big)_+
    \right\},
\end{equation}
which is jointly convex in $(h,v)$. Since expected shortfall is
positively homogeneous, minimizing it over a cone either makes the zero
investment optimal or is unbounded. We therefore normalize the sample mean
payoff to unity and, retaining the penalty and the class $\Hscr_n$ of
\eqref{eq:grid_convex_rkhs_class}, define
\begin{equation}\label{eq:es_problem}
    \widehat h^{\mathrm{ES}}_{\lambda,T,n}
    \in
    \argmin_{h\in\Hscr_n}
    \left\{
        \widehat{\mathrm{ES}}_{\alpha,T}(h)
        +
        \frac{\lambda}{2}\|h\|_\Hscr^2
    \right\}
    \qquad
    \text{subject to}
    \qquad
    \frac{1}{T}\sum_{t=0}^{T-1}\Rscr_{t,t+1}(h)=1.
\end{equation}
This formulation examines whether the opportunities uncovered by
Sharpe-ratio maximization survive when contract design targets tail
losses. The payoff-recovery guarantees do not directly extend to it.
Computational details and results are given in
Appendices~\ref{appendix_subsec:finite_dimensional_representation}
and~\ref{appendix_subsec:robustness}.

\section{Empirical application}\label{sec:empirical_application}

We apply the framework of
Section~\ref{sec:nonparametric_estimation_and_recovery} to S\&P~500 index
options, examining the investment performance of the estimated contracts,
their allocation of variance exposure and its implications for tail-risk
transmission.

\subsection{Data and empirical design}\label{subsec:data_and_design}

The options are S\&P 500 index options from OptionMetrics. Monthly contracts
are the a.m.-settled SPX options expiring on the third Friday of each month,
so that a holding period runs from one expiration to the next (27 to 36
calendar days). Quarterly contracts follow the March, June, September and
December cycle (84 to 98 days). A holding period starts at the close of the
previous expiration day, when the option cross-section and the OptionMetrics
forward $F_t$ for the target maturity are observed, and ends at the special
opening quotation against which the options settle, on the last preceding
trading day if the expiration date is a holiday. We keep out-of-the-money puts
and calls with positive bid, ask, open interest and volume and bid not above
ask, and drop periods with fewer than ten of them. This leaves 110 monthly and
74 quarterly options on average, two-thirds of them puts. The contract is
estimated on the moneyness grid $[0.70,1.30]$ for monthly and $[0.70,1.40]$
for quarterly options, which contain 93\% and 87\% of the listed strikes. The remaining strikes and any normalized forward states outside these intervals enter the payoff through the derivatives of the fitted contract function.

For the numerical implementation, we use a representation grid of
50 equally spaced points on each interval, about 0.012 apart
for monthly and 0.014 apart for quarterly contracts. Convexity is
enforced on a finer mesh of 449 points spanning the same interval
and containing all representation points. The contract function lies in the RKHS
of the Mat\'ern-$7/2$ kernel \eqref{eq:matern_kernel}. Its lengthscale
$\theta$ is the median pairwise distance between the option moneyness points
of the training sample and is recomputed at each retraining.
Appendix~\ref{appendix_subsec:rkhs_specification} gives further
computational details.

The forward hedge in \eqref{eq:variance_swap} needs an intraday forward
path.\footnote{Here, $F(t_k,t+1)$ is the forward price at $t_k$ for the
expiration date $t+1$ and corresponds to $F_{t_k}$ in
Section~\ref{subsec:tradable_generalized_variance_swaps}.} We anchor each
trading session to the OptionMetrics forward $F_{\mathrm{OM}}(d,t+1)$ at the
close of day $d$ and move it with the front-month E-mini S\&P 500 (ES)
futures price,
\begin{align}\label{eq:hf_forward}
    F(t_k, t+1) \;=\; F_{\mathrm{OM}}(d, t+1) \;\cdot\; \frac{F_{\mathrm{ES}}(t_k)}{F_{\mathrm{ES}}(t_{\mathrm{close},d})},
\end{align}
where $t_k$ is a five-minute bar of the session that opens after the close of
day $d$. Under the cost-of-carry relation, percentage changes in the
front-month contract, which carries most of the ES volume and is rolled at
expiry, proxy for those of the target-maturity forward. Tick data from
TickData LLC are sampled at five-minute closes, overnight observations
included, which gives about 245 bars per trading session, or roughly 5{,}200
observations per monthly and 15{,}900 per quarterly holding period, keeping
the discrete payoff close to its continuous-time limit. The path is available from September 1997,
which leaves 314 monthly and 106 quarterly holding periods through December
2023. The monthly sample does not contain the two holding periods that end on
April 18, 2019 and April 14, 2022, when the options expired on the Thursday
before Good Friday.

The out-of-sample exercise is a walk-forward. The first contract is estimated
on September 1997 to July 2009, a window that spans the collapse of Long-Term
Capital Management, the dot-com crash and the financial crisis. Contracts are then re-estimated every
year on an expanding window, with the regularization parameter set by the
rule \eqref{eq:effective_dimension_rule} on each training sample, and each
contract is traded until the next retraining. The 15 retrainings produce 171
monthly and 58 quarterly out-of-sample returns from August 2009 to December
2023. Holding periods are dated by their start: the first quarterly
out-of-sample period begins in September 2009, and the last monthly and
quarterly periods settle in January and March 2024. We call the estimated strategy OptVS and compare it with the VIX and
SVIX contracts of Section~\ref{subsec:tradable_generalized_variance_swaps},
$h_{\mathrm{VIX}}(x)=-2\log x$ and $h_{\mathrm{SVIX}}(x)=x^2-1$. Unless stated
otherwise, Sharpe ratios are annualized, results refer to these 171 monthly
and 58 quarterly out-of-sample holding periods, and differences between
strategies are assessed with a paired stationary bootstrap
\citep{PolitisRomano1994} with 5{,}000 replications and mean block length
$T^{1/3}$, with $T$ the number of out-of-sample returns. A difference marked
$^{**}$ has a two-sided 95\% percentile interval that excludes zero.

\subsection{Investment performance}
\label{subsec:investment_performance}

The VIX and SVIX contracts prescribe an allocation of variance exposure
without accounting for the compensation for bearing it. Choosing this
allocation according to the investment criterion yields the most
pronounced gains for the buyer of monthly variance. Panel A of
Table~\ref{tab:oos_sharpe} shows that both conventional contracts deliver
negative Sharpe ratios, whereas long OptVS achieves 0.81 and outperforms
both benchmarks by economically substantial and statistically significant
margins. The negative variance risk premium of conventional variance swaps
thus need not extend to all allocations of variance exposure. The
quarterly long contract also significantly outperforms both benchmarks,
but excluding the two holding periods overlapping the COVID-19 crash turns
its Sharpe ratio negative, while its advantage over VIX, but not SVIX,
remains significant. For the seller of variance, OptVS underperforms both
benchmarks at both maturities, but none of the differences is significant.

\begin{table}[!ht]
\centering
\caption{Out-of-sample Sharpe ratios of variance swap strategies}
\label{tab:oos_sharpe}
\AddToHookNext{env/tabular/begin}{\normalsize\setlength{\tabcolsep}{4pt}}%
\begin{tabular}{@{}lccccc@{}}
\toprule
\multicolumn{6}{@{}l}{\textbf{Panel A: Conventional variance swaps}} \\[2pt]
& \multicolumn{3}{c}{Sharpe ratio} & \multicolumn{2}{c}{Difference} \\
\cmidrule(lr){2-4}\cmidrule(lr){5-6}
Maturity & \makebox[4.2em]{OptVS} & \makebox[4.2em]{VIX} & \makebox[4.2em]{SVIX} & OptVS $-$ VIX & OptVS $-$ SVIX \\
\midrule
\multicolumn{6}{@{}l}{\textbf{Long position}} \\[2pt]
Monthly & $\phantom{-}0.81$ & $-0.41$ & $-0.38$ & $\phantom{-}1.23^{**}$ & $\phantom{-}1.19^{**}$ \\
Quarterly & $\phantom{-}0.25$ & $-0.77$ & $-0.71$ & $\phantom{-}1.02^{**}$ & $\phantom{-}0.97^{**}$ \\
\quad Excluding COVID-19 & $-0.13$ & $-1.60$ & $-1.29$ & $\phantom{-}1.47^{**}$ & $\phantom{-}1.16\phantom{^{**}}$ \\
\midrule
\multicolumn{6}{@{}l}{\textbf{Short position}} \\[2pt]
Monthly & $\phantom{-}0.28$ & $\phantom{-}0.41$ & $\phantom{-}0.38$ & $-0.13\phantom{^{**}}$ & $-0.09\phantom{^{**}}$ \\
Quarterly & $\phantom{-}0.43$ & $\phantom{-}0.77$ & $\phantom{-}0.71$ & $-0.34\phantom{^{**}}$ & $-0.28\phantom{^{**}}$ \\
\quad Excluding COVID-19 & $\phantom{-}1.38$ & $\phantom{-}1.60$ & $\phantom{-}1.29$ & $-0.22\phantom{^{**}}$ & $\phantom{-}0.09\phantom{^{**}}$ \\
\midrule[\heavyrulewidth]
\multicolumn{6}{@{}l}{\textbf{Panel B: Cressie--Read variance swaps}} \\[2pt]
& \multicolumn{3}{c}{Sharpe ratio} & \multicolumn{2}{c}{Difference} \\
\cmidrule(lr){2-4}\cmidrule(lr){5-6}
Maturity & \makebox[4.2em]{OptVS} & \makebox[4.2em]{Tuned} & \makebox[4.2em]{Hindsight} & \multicolumn{2}{c}{OptVS $-$ Tuned} \\
\midrule
\multicolumn{6}{@{}l}{\textbf{Long position}} \\[2pt]
Monthly & $\phantom{-}0.81$ & $-0.66$ & $\phantom{-}0.18$ & \multicolumn{2}{c}{$\phantom{-}1.47^{**}$} \\
Quarterly & $\phantom{-}0.25$ & $-0.40$ & $\phantom{-}0.21$ & \multicolumn{2}{c}{$\phantom{-}0.66\phantom{^{**}}$} \\
\midrule
\multicolumn{6}{@{}l}{\textbf{Short position}} \\[2pt]
Monthly & $\phantom{-}0.28$ & $\phantom{-}0.43$ & $\phantom{-}0.66$ & \multicolumn{2}{c}{$-0.14\phantom{^{**}}$} \\
Quarterly & $\phantom{-}0.43$ & $\phantom{-}0.13$ & $\phantom{-}0.77$ & \multicolumn{2}{c}{$\phantom{-}0.30\phantom{^{**}}$} \\
\bottomrule
\end{tabular}

\begin{tablenotes}\normalsize
\textit{Notes:} The table reports annualized out-of-sample Sharpe ratios and
differences between OptVS and the respective benchmarks. The Cressie--Read parameter is selected on the
training window at each retraining under Tuned, whereas Hindsight selects the
best fixed parameter over the entire evaluation sample. Excluding COVID-19
removes the two quarterly holding periods overlapping February 20--April 30,
2020.
\end{tablenotes}
\end{table}

Could these gains be obtained within a parametric family? The
Cressie--Read contracts of \citet{Schneider2018}, with curvature
$(h_\gamma^{\mathrm{CR}})''(x)=x^{\gamma-2}$, nest VIX ($\gamma=0$) and SVIX
($\gamma=2$) up to scale and permit a monotone reweighting of the option
strip. At each retraining, we select $\gamma\in[-10,10]$ by the projection
criterion \eqref{eq:proj_loss}, with the investment scale determined
analytically and without regularization, and take no position when no
member of the family generates a positive mean training payoff. Panel B of
Table~\ref{tab:oos_sharpe} shows that the tuned contracts earn negative
Sharpe ratios for the buyer at both maturities. OptVS significantly
outperforms them at the monthly horizon, where even the best fixed
parameter selected with hindsight earns only 0.18, while for the seller
neither difference is significant. At both maturities, the tuned long
strategy takes no position in eleven of the fifteen estimation windows and
selects the upper parameter bound in the remaining four
(Table~\ref{tab:cressie_read}). In-sample estimates across subperiods also
yield positive Sharpe ratios for long OptVS at both maturities and negative
ones for the conventional contracts, although the fitted contracts exhibit
different market correlations across samples
(Table~\ref{tab:insample_performance}).

\subsection{Allocation of variance exposure}
\label{subsec:variance_exposure}

\begin{figure}[!ht]
\centering
\begin{subfigure}[t]{0.48\textwidth}
    \includegraphics[width=\linewidth]{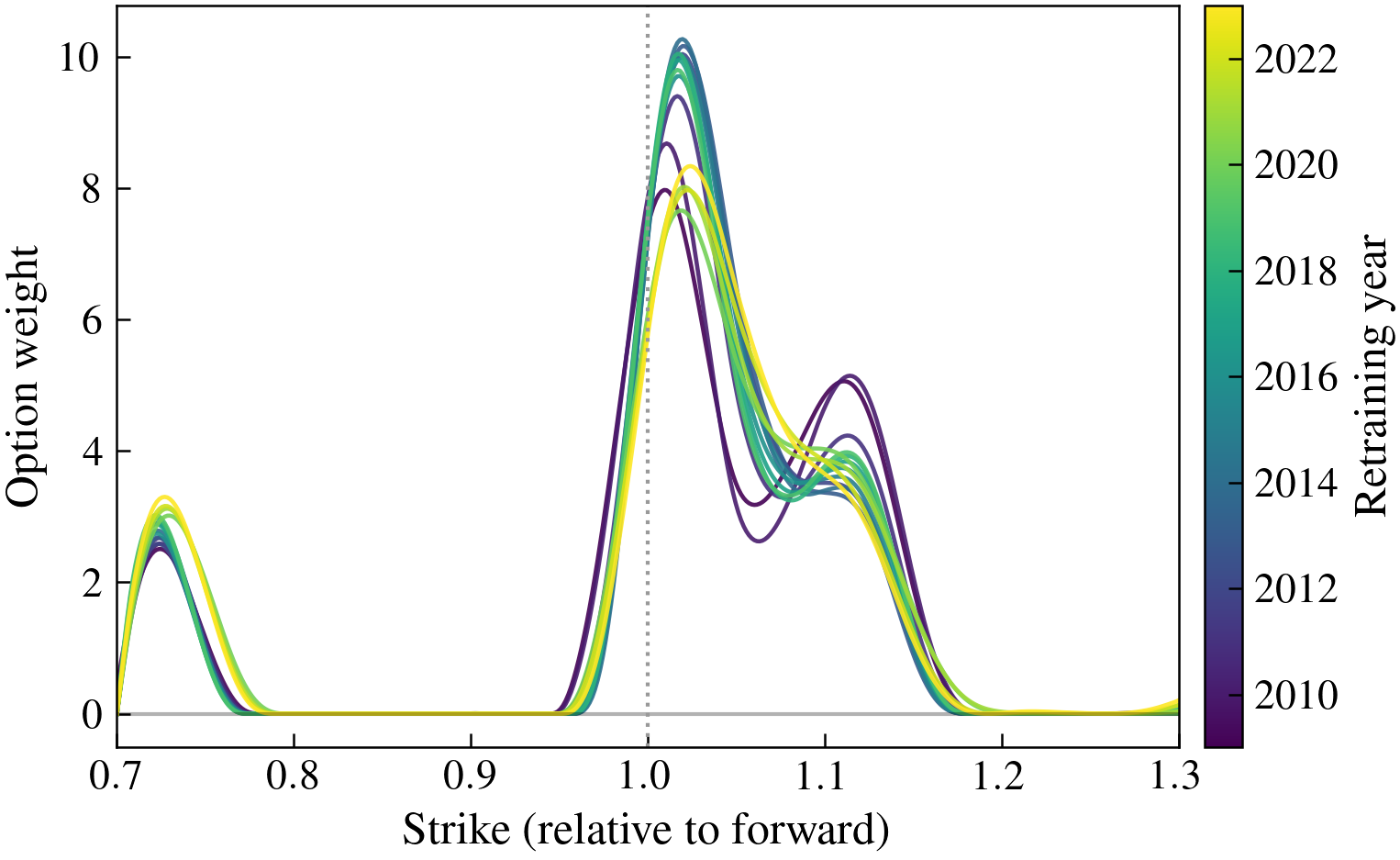}
    \caption{Long, monthly}
\end{subfigure}\hfill
\begin{subfigure}[t]{0.48\textwidth}
    \includegraphics[width=\linewidth]{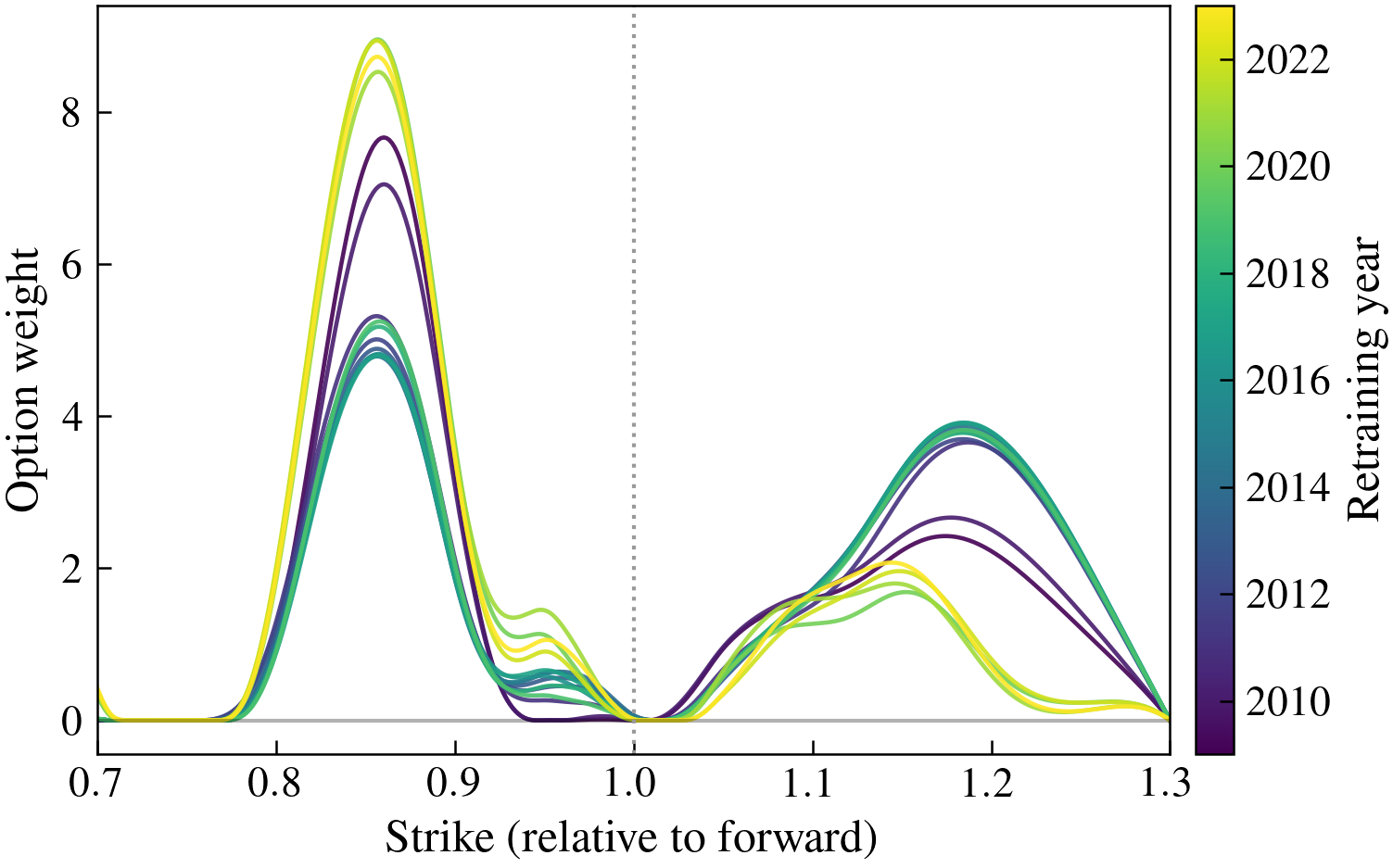}
    \caption{Short, monthly}
\end{subfigure}
\caption{\textbf{Option Weights at Each Retraining.} The figure shows
$\widehat h''(x)$ at moneyness $x$ for the monthly contracts fitted at each
of the fifteen yearly retrainings, normalized to unit area over the strike
range. Training windows start in September 1997.}
\label{fig:contract_retraining}
\end{figure}

Corridor variance swaps \citep{CarrLewis2004} confine variance exposure to
a prescribed range of market levels, whereas our approach lets the
investment criterion determine both its location and its extent.
Figure~\ref{fig:contract_retraining} shows the estimated curvature of the
monthly contracts across the fifteen retrainings, normalized to describe
the allocation of exposure rather than the size of the investment. The
long contract concentrates most of its option weight in calls with forward
moneyness between 1.0 and approximately 1.15 and retains a smaller
exposure to deep out-of-the-money puts. The short contract emphasizes puts
around 0.86 and calls between approximately 1.05 and 1.25. Relative weights
vary across estimation windows, but the regions of concentrated exposure
remain comparatively stable, and the in-sample profiles and option-strip
payoffs in Figures~\ref{fig:option_weights} and~\ref{fig:strip_payoffs}
reveal similar localization across subperiods, particularly at the monthly
horizon.

Panel A of Table~\ref{tab:oos_moneyness} decomposes the monthly returns
by forward moneyness, treating each region as a variance swap with its own
forward hedge. Most of the long strategy's average return and return
variance originate from calls between moneyness 1.0 and 1.1. Deep puts
contribute an additional premium, whereas buying variance immediately
below the forward is costly. The short strategy earns its premium mainly
from selling variance between moneyness 0.8 and 1.0, while exposures above
the forward detract from performance. The regions generating the largest
average gains are also the principal sources of losses in the five worst
holding periods. Consistent with risk premia that vary across the return
distribution \citep{AndersenFusariTodorov2015} and a distinct premium for
downside variance \citep{FeunouJahanParvarOkou2018}, buying and selling
variance thus lead to distinct allocations rather than opposite positions
in a common contract.
\begin{table}[!htbp]
\centering
\caption{Decomposition of monthly out-of-sample returns}
\label{tab:oos_moneyness}
\AddToHookNext{env/tabular*/begin}{\normalsize\setlength{\tabcolsep}{3pt}}%
\begin{tabular*}{\textwidth}{@{\extracolsep{\fill}}lccccccc@{}}
\toprule
\multicolumn{8}{@{}l}{\textbf{Panel A: By moneyness region}} \\[2pt]
& \multicolumn{3}{c}{OTM puts} & \multicolumn{3}{c}{OTM calls} & \\
\cmidrule(lr){2-4}\cmidrule(lr){5-7}
Statistic & \makebox[3.5em]{$m<0.8$} & \makebox[3.5em]{$0.8$--$0.9$} & \makebox[3.5em]{$0.9$--$1.0$} & \makebox[3.5em]{$1.0$--$1.1$} & \makebox[3.5em]{$1.1$--$1.2$} & \makebox[3.5em]{$m\geq1.2$} & \makebox[3.5em]{Total} \\
\midrule
\multicolumn{8}{@{}l}{\textbf{Long position}} \\[2pt]
Mean (\%) & $\phantom{-}6.10$ & $\phantom{0}\phantom{-}0.00$ & $\phantom{0}{-}3.67$ & $\phantom{-}18.90$ & $\phantom{0}\phantom{-}1.75$ & $-0.04$ & $23.04$ \\
Variance share & $\phantom{-}0.15$ & $\phantom{0}\phantom{-}0.00$ & $\phantom{0}\phantom{-}0.11$ & $\phantom{0}\phantom{-}0.64$ & $\phantom{0}\phantom{-}0.11$ & $\phantom{-}0.00$ & $\phantom{0}1.00$ \\
Correlation & $-0.30$ & $\phantom{0}{-}0.35$ & $\phantom{0}{-}0.28$ & $\phantom{0}\phantom{-}0.40$ & $\phantom{0}\phantom{-}0.39$ & $-0.37$ & $\phantom{0}0.20$ \\
Worst-five share & $-0.02$ & $\phantom{0}\phantom{-}0.00$ & $\phantom{0}\phantom{-}0.16$ & $\phantom{0}\phantom{-}0.85$ & $\phantom{0}\phantom{-}0.01$ & $\phantom{-}0.00$ & $\phantom{0}1.00$ \\
\midrule
\multicolumn{8}{@{}l}{\textbf{Short position}} \\[2pt]
Mean (\%) & $-0.19$ & $\phantom{-}50.21$ & $\phantom{-}11.16$ & $\phantom{0}{-}6.83$ & $-12.30$ & $-5.36$ & $36.69$ \\
Variance share & $\phantom{-}0.01$ & $\phantom{0}\phantom{-}0.71$ & $\phantom{0}\phantom{-}0.08$ & $\phantom{0}\phantom{-}0.03$ & $\phantom{0}\phantom{-}0.12$ & $\phantom{-}0.05$ & $\phantom{0}1.00$ \\
Correlation & $-0.08$ & $\phantom{0}\phantom{-}0.62$ & $\phantom{0}\phantom{-}0.75$ & $\phantom{0}{-}0.46$ & $\phantom{0}{-}0.38$ & $-0.36$ & $\phantom{0}0.41$ \\
Worst-five share & $\phantom{-}0.01$ & $\phantom{0}\phantom{-}0.52$ & $\phantom{0}\phantom{-}0.10$ & $\phantom{0}\phantom{-}0.06$ & $\phantom{0}\phantom{-}0.22$ & $\phantom{-}0.10$ & $\phantom{0}1.00$ \\
\midrule[\heavyrulewidth]
\end{tabular*}
\par\nointerlineskip
\AddToHookNext{env/tabular*/begin}{\normalsize\setlength{\tabcolsep}{3pt}}%
\begin{tabular*}{\textwidth}{@{\extracolsep{\fill}}lcccc@{}}
\multicolumn{5}{@{}l}{\textbf{Panel B: By payoff component}} \\[2pt]
Statistic & \makebox[5em]{Delta hedge} & \makebox[5em]{Put strip} & \makebox[5em]{Call strip} & \makebox[5em]{Total} \\
\midrule
\multicolumn{5}{@{}l}{\textbf{Long position}} \\[2pt]
Mean (\%) & $-12.73$ & $-15.29$ & $\phantom{-}51.05$ & $23.04$ \\
Variance share & $\phantom{0}{-}0.19$ & $\phantom{0}{-}0.04$ & $\phantom{0}\phantom{-}1.24$ & $\phantom{0}1.00$ \\
Correlation & $\phantom{0}{-}0.35$ & $\phantom{0}{-}0.80$ & $\phantom{0}\phantom{-}0.64$ & $\phantom{0}0.20$ \\
Worst-five share & $\phantom{0}\phantom{-}0.89$ & $\phantom{0}{-}0.76$ & $\phantom{0}\phantom{-}0.87$ & $\phantom{0}1.00$ \\
\midrule
\multicolumn{5}{@{}l}{\textbf{Short position}} \\[2pt]
Mean (\%) & $\phantom{-}18.34$ & $\phantom{-}54.17$ & $-35.82$ & $36.69$ \\
Variance share & $\phantom{0}{-}0.72$ & $\phantom{0}\phantom{-}1.37$ & $\phantom{0}\phantom{-}0.35$ & $\phantom{0}1.00$ \\
Correlation & $\phantom{0}{-}0.18$ & $\phantom{0}\phantom{-}0.57$ & $\phantom{0}{-}0.39$ & $\phantom{0}0.41$ \\
Worst-five share & $\phantom{0}{-}0.64$ & $\phantom{0}\phantom{-}0.98$ & $\phantom{0}\phantom{-}0.66$ & $\phantom{0}1.00$ \\
\bottomrule
\end{tabular*}

\begin{tablenotes}\normalsize
\textit{Notes:} The table shows the decomposition of monthly OptVS returns.
Panel A partitions the option weights by forward moneyness $m=K/F_t$. Each
region is a variance swap combining its option strip with the forward hedge
implied by its weights. Panel B splits the payoff into the forward (delta)
hedge and the unhedged put and call strips, which are strongly correlated and are not
separate strategies. In each panel the components sum to the strategy return.
Mean is the annualized contribution in percent. Variance share is the
covariance with the strategy return divided by its variance. Correlation is
with the S\&P 500 forward return. Worst-five share is the contribution to the
total loss in the five worst holding periods. In-sample decompositions are in
Table~\ref{tab:moneyness_decomposition} of the Appendix.
\end{tablenotes}
\end{table}
Given its correlation of 0.20 with the forward return and the forward's
Sharpe ratio of 0.85, linear market exposure accounts for only about 0.17
of the long strategy's Sharpe ratio of 0.81, despite its concentration in
near-forward calls. Panel B shows why the swap must be evaluated as a
whole. The gains from the call strip are partly offset by losses on the
put strip and the forward hedge, but in the five worst holding periods the
put strip offsets a substantial proportion of the losses elsewhere. The
regions generating the largest average returns are broadly similar in
sample (Table~\ref{tab:moneyness_decomposition}), despite differences in
the contributions of the replication components. The decomposition
identifies where profitable exposures arise, not whether the premium
compensates continuous variation, jump risk, exposure to index drift or
the demand for particular options.

\subsection{Contract curvature and tail-risk transmission}
\label{subsec:contract_curvature}

By Section~\ref{subsec:contract_curvature_and_payoff_risk}, maximal
curvature limits how much variation in the underlying can enter the
floating leg, while the location of curvature relative to the path
determines how much of this potential materializes. We compute the
realized divergence and realized variance of the normalized forward on the
five-minute grid,
\begin{equation}\label{eq:realized_floating_leg}
    \widehat{\mathrm{ID}}_t(h)
    \isdef
    \sum_{k=1}^{n_R(t)}
    \big\{
        h(r_{t,k})-h(r_{t,k-1})-h'(r_{t,k-1})\,\pi^R_{t,k}
    \big\},
    \qquad
    \mathrm{RV}_t
    \isdef
    \sum_{k=1}^{n_R(t)}\big(\pi^R_{t,k}\big)^2.
\end{equation}
For a convex contract, a second-order Taylor expansion yields
$0\leq\widehat{\mathrm{ID}}_t(h)\leq\tfrac12 L_{h,t}\,\mathrm{RV}_t$, where
$L_{h,t}\isdef\max_{x\in[\min_k r_{t,k},\,\max_k r_{t,k}]} h''(x)$ is the
maximal curvature over the range traversed by the forward. This discrete
counterpart of \eqref{eq:ID_pathwise_bound_main} motivates the scale-free
transmission ratio
\begin{equation}\label{eq:transmission_ratio}
    \tau_h
    \isdef
    \frac{
        \big(T^{-1}\sum_t \widehat{\mathrm{ID}}_t(h)^2\big)^{1/2}
    }{
        \big(T^{-1}\sum_t \tfrac14 L_{h,t}^2\,\mathrm{RV}_t^2\big)^{1/2}
    }
\end{equation}
and its holding-period counterpart
$u_t\isdef\widehat{\mathrm{ID}}_t(h)/(\tfrac12 L_{h,t}\mathrm{RV}_t)$,
which compare realized transmission with the maximum permitted by
curvature along the observed path. For convex contracts, both lie in
$[0,1]$ and equal unity under positive constant curvature, whenever
defined. We evaluate the maximal curvature numerically for the
grid-constrained estimates.

With curvature normalized to unit area, as in
Figure~\ref{fig:contract_retraining}, Table~\ref{tab:curvature} shows that
monthly long OptVS has approximately three times the maximal grid
curvature of VIX, yet less than half its transmission ratio. Whereas VIX
weights nearby forward states similarly, large movements outside the
region of concentrated OptVS curvature enter its floating leg at lower
weights, particularly in periods of high realized variance, when the
average transmission measure declines from 0.69 to 0.45. The quarterly
contracts also transmit less, and for monthly short and quarterly long
OptVS the maximal curvature along the forward paths is substantially below
the maximal grid curvature. This mechanism offers an economic
interpretation of the lower excess kurtosis of monthly long OptVS relative
to the benchmarks, although the comparison is reversed at the quarterly
horizon (Table~\ref{tab:return_inference} and Figure~\ref{fig:tail_densities}).

\begin{table}[!ht]
\centering
\caption{Curvature and tail transmission of variance swap contracts}
\label{tab:curvature}
\AddToHookNext{env/tabular/begin}{\normalsize}%
\begin{tabular}{@{}lccccc@{}}
\toprule
& \multicolumn{2}{c}{Curvature} & & \multicolumn{2}{c}{Mean $u_t$} \\
\cmidrule(lr){2-3}\cmidrule(lr){5-6}
Contract & \makebox[4em]{$L_h$} & \makebox[4em]{$\overline{L}_{h,t}$} & \makebox[4em]{$\tau_h$} & \makebox[4em]{Low RV} & \makebox[4em]{High RV} \\
\midrule[\heavyrulewidth]
\multicolumn{6}{@{}l}{\textbf{Panel A: Monthly contracts}} \\[2pt]
OptVS long & 9.24 & 9.00 & 0.38 & 0.69 & 0.45 \\
OptVS short & 6.19 & 0.80 & 0.33 & 0.28 & 0.26 \\
VIX & 3.10 & 1.62 & 0.81 & 0.95 & 0.90 \\
SVIX & 1.67 & 1.67 & 1.00 & 1.00 & 1.00 \\
CR (hindsight) & 9.73 & 0.87 & 0.44 & 0.82 & 0.68 \\
\midrule[\heavyrulewidth]
\multicolumn{6}{@{}l}{\textbf{Panel B: Quarterly contracts}} \\[2pt]
OptVS long & 6.05 & 1.04 & 0.30 & 0.29 & 0.15 \\
OptVS short & 4.43 & 2.85 & 0.42 & 0.63 & 0.50 \\
VIX & 2.86 & 1.58 & 0.77 & 0.90 & 0.83 \\
SVIX & 1.43 & 1.43 & 1.00 & 1.00 & 1.00 \\
CR (hindsight) & 2.52 & 1.57 & 0.81 & 0.92 & 0.86 \\
\bottomrule
\end{tabular}

\begin{tablenotes}\normalsize
\textit{Notes:} The table shows the curvature and the transmission ratios
of each contract, with $h''$ normalized to unit area over the estimation grid.
$L_h$ is the maximum of $h''$ over the grid. $\overline{L}_{h,t}$ is the time
average of $L_{h,t}$, the maximum of $h''$ over the range of the forward within
holding period $t$. $\tau_h$ is defined in \eqref{eq:transmission_ratio}.
$u_t=\widehat{\mathrm{ID}}_t(h)/(\tfrac12 L_{h,t}\mathrm{RV}_t)$, with
$\widehat{\mathrm{ID}}_t(h)$ and $\mathrm{RV}_t$ defined in
\eqref{eq:realized_floating_leg}, is averaged
over holding periods with $\mathrm{RV}_t$ below and above its 80th
percentile. OptVS uses the contract in force at each retraining of the
walk-forward, and $L_h$ is averaged over retrainings. CR (hindsight) is the
hindsight-best fixed member of the Cressie--Read family for the short
position (Table~\ref{tab:cressie_read}), not the chronologically tuned
contract.
\end{tablenotes}
\end{table}

\medskip \noindent \textit{Exposure to forecast tail risk.}
Motivated by the bound \eqref{eq:variance_load}, we regress squared
centered strategy returns on the product of a forecast of squared realized
variance, as a proxy for prospective tail risk, with squared realized
pathwise maximal curvature. The exercise examines an association motivated
by the bound rather than a restriction implied by it
(Appendix~\ref{appendix_subsec:tail_risk_transmission}). The estimates in
Table~\ref{tab:fourth_moment_full} are largely driven by the holding period
beginning on March 20, 2020, whose exclusion leaves no significant monthly
slope and substantially alters the quarterly relationship for the long
contract. The forecast tail state is nevertheless informative about
performance: at both maturities, long OptVS earns positive Sharpe ratios in
every forecast tercile, whereas long VIX earns negative ratios in the
middle and upper terciles.

\medskip \noindent \textit{Restricting contract curvature.}
To limit curvature concentration, we augment
\eqref{eq:relaxed_empirical_problem} with the scale-free constraints
\begin{equation}\label{eq:curvature_cap}
    h''(z_i)
    \leq
    \kappa\,
    \frac{h'(z_n)-h'(z_1)}{z_n-z_1},
    \qquad i=1,\ldots,n,
\end{equation}
for $\kappa\geq1$. Since they are linear in $h$, the representation of
Theorem~\ref{thm:finite_dimensional_representation} extends with the
additional representer $\vartheta\isdef(\phi'(z_n)-\phi'(z_1))/(z_n-z_1)$
to a quadratic program with $T+n+1$ coefficients
(Appendix~\ref{appendix_subsec:finite_dimensional_representation}). For
$\kappa\in\{1.5,2,3,5\}$ and the baseline rule
\eqref{eq:effective_dimension_rule}, Table~\ref{tab:curvature_cap} shows
that tightening the cap reduces the monthly long Sharpe ratio while
substantially increasing excess kurtosis, as the restriction redistributes
weight toward higher-strike calls. As discussed in
Section~\ref{subsec:contract_curvature_and_payoff_risk}, restricting
maximal curvature may shift exposure toward states with more frequent
extreme movements. It nevertheless improves the average return in the
five worst volatility-managed holding periods, so that different measures
of tail risk need not respond uniformly. On the short side, caps with
$\kappa\leq3$ also reduce Sharpe ratios. By concentrating exposure close to
and above the forward, the long contract thus reduces its reliance on deep
out-of-the-money puts, whose prices incorporate compensation for extreme
downside risk \citep{BollerslevTodorov2011}, while retaining some
protection against severe market declines.

\subsection{Timing of investment}
\label{subsec:investment_timing}

Panel A of Table~\ref{tab:hedging_frequency} re-estimates the contracts
under alternative hedging frequencies. Rebalancing every 30 or 60 minutes
leaves the performance of long OptVS largely unchanged, whereas daily
rebalancing reduces its Sharpe ratio to 0.23, although its advantage over
long VIX remains significant at every frequency. For the seller, coarser
hedging improves the conventional benchmarks and widens their advantage
over OptVS.

\begin{table}[!ht]
\centering
\caption{Out-of-sample performance by hedging frequency}
\label{tab:hedging_frequency}
\AddToHookNext{env/tabular*/begin}{\normalsize}%
\begin{tabular*}{\textwidth}{@{\extracolsep{\fill}}lcccc@{}}
\toprule
\multicolumn{5}{@{}l}{\textbf{Panel A: Re-estimated contracts, by hedging frequency}} \\[2pt]
& \multicolumn{3}{c}{Sharpe ratio} & \\
\cmidrule(lr){2-4}
Hedge rebalanced & \makebox[4em]{OptVS} & \makebox[4em]{VIX} & \makebox[4em]{SVIX} & OptVS $-$ VIX \\
\midrule
\multicolumn{5}{@{}l}{\textbf{Long position}} \\[2pt]
5 minutes (baseline) & $\phantom{-}0.81\phantom{^{**}}$ & $-0.41\phantom{^{**}}$ & $-0.38\phantom{^{**}}$ & $\phantom{-}1.23^{**}$ \\
30 minutes & $\phantom{-}0.81\phantom{^{**}}$ & $-0.59\phantom{^{**}}$ & $-0.63\phantom{^{**}}$ & $\phantom{-}1.40^{**}$ \\
60 minutes & $\phantom{-}0.85\phantom{^{**}}$ & $-0.54\phantom{^{**}}$ & $-0.57\phantom{^{**}}$ & $\phantom{-}1.39^{**}$ \\
Daily & $\phantom{-}0.23\phantom{^{**}}$ & $-0.63\phantom{^{**}}$ & $-0.62\phantom{^{**}}$ & $\phantom{-}0.86^{**}$ \\
\midrule
\multicolumn{5}{@{}l}{\textbf{Short position}} \\[2pt]
5 minutes (baseline) & $\phantom{-}0.28\phantom{^{**}}$ & $\phantom{-}0.41\phantom{^{**}}$ & $\phantom{-}0.38\phantom{^{**}}$ & $-0.13\phantom{^{**}}$ \\
30 minutes & $\phantom{-}0.38\phantom{^{**}}$ & $\phantom{-}0.59\phantom{^{**}}$ & $\phantom{-}0.63\phantom{^{**}}$ & $-0.21\phantom{^{**}}$ \\
60 minutes & $\phantom{-}0.16\phantom{^{**}}$ & $\phantom{-}0.54\phantom{^{**}}$ & $\phantom{-}0.57\phantom{^{**}}$ & $-0.38\phantom{^{**}}$ \\
Daily & $\phantom{-}0.15\phantom{^{**}}$ & $\phantom{-}0.63\phantom{^{**}}$ & $\phantom{-}0.62\phantom{^{**}}$ & $-0.48\phantom{^{**}}$ \\
\midrule[\heavyrulewidth]
\multicolumn{5}{@{}l}{\textbf{Panel B: Long 5-minute hedge, short coarser hedge, same contract}} \\[2pt]
& \multicolumn{3}{c}{Sharpe ratio} & \\
\cmidrule(lr){2-4}
Coarser hedge & \makebox[4em]{OptVS} & \makebox[4em]{VIX} & \makebox[4em]{SVIX} & Relative variance (OptVS) \\
\midrule
\multicolumn{5}{@{}l}{\textbf{Long position}} \\[2pt]
30 minutes & $\phantom{-}2.23^{**}$ & $\phantom{-}1.68^{**}$ & $\phantom{-}1.72^{**}$ & $0.024$ \\
60 minutes & $\phantom{-}0.99^{**}$ & $\phantom{-}1.41^{**}$ & $\phantom{-}1.47^{**}$ & $0.052$ \\
Daily & $\phantom{-}0.49^{**}$ & $\phantom{-}0.82^{**}$ & $\phantom{-}0.85^{**}$ & $0.582$ \\
\midrule
\multicolumn{5}{@{}l}{\textbf{Short position}} \\[2pt]
30 minutes & $-0.68^{**}$ & $-1.68^{**}$ & $-1.72^{**}$ & $0.018$ \\
60 minutes & $-0.43\phantom{^{**}}$ & $-1.41^{**}$ & $-1.47^{**}$ & $0.007$ \\
Daily & $-0.03\phantom{^{**}}$ & $-0.82^{**}$ & $-0.85^{**}$ & $0.075$ \\
\bottomrule
\end{tabular*}

\begin{tablenotes}\normalsize
\textit{Notes:} The table shows annualized Sharpe ratios of the monthly
contracts. Panel A re-estimates the contracts with the hedge
rebalanced at the stated frequency. Panel B holds the baseline contract of
each retraining fixed, buys it with the five-minute hedge and sells it with
the coarser hedge, so that the option legs cancel. The signs are reversed for
the short position. Relative variance is the variance of this spread return
divided by the variance of the corresponding five-minute OptVS strategy
return. Double asterisks refer to Sharpe-ratio differences in Panel A and to
the Sharpe ratios themselves in Panel B.
\end{tablenotes}
\end{table}

Panel B holds the contract fixed. By \eqref{eq:frequency_spread}, buying
the finely hedged swap and selling its coarsely hedged counterpart is a
reversal trade in the forward, which earns significantly positive Sharpe
ratios for the long contracts at every frequency. Its variance is small
relative to that of long OptVS at intraday frequencies, at most 5.2\%, but
reaches 58.2\% under daily rebalancing. Hedging frequency thus materially
affects both the performance of the estimated contracts and the measured
cost of buying conventional variance.

Option returns tend to be low over weekends \citep{JonesShemesh2018}, and
selling pressure from expiration-day rollovers may depress option prices
at the start of a holding period
\citep{Muravyev2016,GarciaAresMuravyev2025}. Table~\ref{tab:entry_day}
therefore compares entry at the expiration-day close with entry at the
next trading-day close. Delaying entry turns the Sharpe ratio of short
monthly OptVS negative, whereas long OptVS remains profitable and
significantly outperforms long VIX under both conventions and at both
maturities.

\begin{table}[!ht]
\centering
\caption{Out-of-sample Sharpe ratios by entry day}
\label{tab:entry_day}
\AddToHookNext{env/tabular*/begin}{\normalsize}%
\begin{tabular*}{\textwidth}{@{\extracolsep{\fill}}lcccccc@{}}
\toprule
& \multicolumn{3}{c}{Expiration-day close (baseline)} & \multicolumn{3}{c}{Next-trading-day close} \\
\cmidrule(lr){2-4}\cmidrule(lr){5-7}
Maturity & \makebox[3.2em]{OptVS} & \makebox[3.2em]{VIX} & OptVS $-$ VIX & \makebox[3.2em]{OptVS} & \makebox[3.2em]{VIX} & OptVS $-$ VIX \\
\midrule
\multicolumn{7}{@{}l}{\textbf{Long position}} \\[2pt]
Monthly & $0.81$ & $-0.41$ & $\phantom{-}1.23^{**}$ & $\phantom{-}0.71$ & $-0.31$ & $\phantom{-}1.02^{**}$ \\
Quarterly & $0.25$ & $-0.77$ & $\phantom{-}1.02^{**}$ & $\phantom{-}0.50$ & $-0.75$ & $\phantom{-}1.24^{**}$ \\
\midrule
\multicolumn{7}{@{}l}{\textbf{Short position}} \\[2pt]
Monthly & $0.28$ & $\phantom{-}0.41$ & $-0.13\phantom{^{**}}$ & $-0.07$ & $\phantom{-}0.31$ & $-0.39\phantom{^{**}}$ \\
Quarterly & $0.43$ & $\phantom{-}0.77$ & $-0.34\phantom{^{**}}$ & $\phantom{-}0.39$ & $\phantom{-}0.75$ & $-0.35^{**}$ \\
\bottomrule
\end{tabular*}

\begin{tablenotes}\normalsize
\textit{Notes:} The table reports annualized out-of-sample Sharpe ratios for
holding periods starting at the close of the expiration day (baseline) or of
the first subsequent trading day. Each convention uses its own data
construction and estimation.
\end{tablenotes}
\end{table}

\subsection{Robustness of contract design}
\label{subsec:contract_robustness}

Table~\ref{tab:robustness} charges progressively larger fractions of the
quoted half-spread. Under the full half-spread, the Sharpe ratio of monthly
long OptVS declines from 0.81 to 0.61, while the quarterly performance
rankings remain unchanged. The costs of rebalancing the forward hedge are
excluded, but Table~\ref{tab:hedging_frequency} indicates that the monthly
long premium does not require five-minute rebalancing.

\begin{table}[!ht]
\centering
\caption{Out-of-sample performance after option transaction costs}
\label{tab:robustness}
\AddToHookNext{env/tabular/begin}{\normalsize}%
\begin{tabular}{@{}lccccc@{}}
\toprule
& No cost & \multicolumn{4}{c}{Fraction of quoted half-spread paid} \\
\cmidrule(lr){3-6}
Strategy & \makebox[4em]{Mid} & \makebox[4em]{25\%} & \makebox[4em]{50\%} & \makebox[4em]{75\%} & \makebox[4em]{Full} \\
\midrule[\heavyrulewidth]
\multicolumn{6}{@{}l}{\textbf{Panel A: Monthly contracts}} \\[2pt]
OptVS (long) & 0.81 & 0.76 & 0.72 & 0.67 & 0.61 \\
OptVS (short) & 0.28 & 0.26 & 0.23 & 0.21 & 0.18 \\
VIX (short) & 0.41 & 0.38 & 0.34 & 0.30 & 0.27 \\
SVIX (short) & 0.38 & 0.33 & 0.29 & 0.25 & 0.20 \\
\midrule[\heavyrulewidth]
\multicolumn{6}{@{}l}{\textbf{Panel B: Quarterly contracts}} \\[2pt]
OptVS (long) & 0.25 & 0.24 & 0.23 & 0.22 & 0.21 \\
OptVS (short) & 0.43 & 0.41 & 0.39 & 0.37 & 0.35 \\
VIX (short) & 0.77 & 0.75 & 0.73 & 0.72 & 0.70 \\
SVIX (short) & 0.71 & 0.69 & 0.66 & 0.64 & 0.61 \\
\bottomrule
\end{tabular}

\begin{tablenotes}\normalsize
\textit{Notes:} The table reports annualized out-of-sample Sharpe ratios after
option transaction costs charged at entry. Mid corresponds to execution at the
midquote, while the remaining columns charge the indicated fraction of the
quoted half-spread. Under Full, long option positions execute at the ask and
short positions at the bid. The costs of rebalancing the forward hedge are not
charged.
\end{tablenotes}
\end{table}

To examine whether the performance of long OptVS depends on including the
2008 financial crisis in the initial training sample, Panel A of
Table~\ref{tab:robustness_designs} moves the start of out-of-sample trading
to 2006 and 2004. The monthly long Sharpe ratio declines to 0.56 and 0.54,
while long VIX continues to lose money, and the estimated contract gains
considerably less than VIX during the 2008 crisis in units of each
strategy's return standard deviation, suggesting that its profitability
does not merely reflect conventional crash protection. The short contract
is more sensitive, with lower Sharpe ratios and more pronounced negative
skewness and excess kurtosis. These comparisons change both the training
sample and the evaluation period. Panel B shows that quarterly retraining
leaves long OptVS essentially unchanged, a rolling twelve-year window
reduces its Sharpe ratio to 0.60, and the results survive volatility
management based on training-window standard deviations.
\begin{table}[!htbp]
\centering
\caption{Robustness of monthly out-of-sample performance to alternative estimation designs}
\label{tab:robustness_designs}
\AddToHookNext{env/tabular*/begin}{\normalsize\setlength{\tabcolsep}{3pt}}%
\begin{tabular*}{\textwidth}{@{\extracolsep{\fill}}lcccccccc@{}}
\toprule
\multicolumn{9}{@{}l}{\textbf{Panel A: Initial training window and crisis periods}} \\[2pt]
& \multicolumn{2}{c}{Sharpe ratio} & \multicolumn{2}{c}{OptVS moments} & \multicolumn{2}{c}{Sep--Oct 2008} & \multicolumn{2}{c}{Feb--Mar 2020} \\
\cmidrule(lr){2-3}\cmidrule(lr){4-5}\cmidrule(lr){6-7}\cmidrule(lr){8-9}
OOS start & OptVS & VIX & Skewness & Ex.\ kurtosis & OptVS & VIX & OptVS & VIX \\
\midrule
\multicolumn{9}{@{}l}{\textbf{Long position}} \\[2pt]
2009 (baseline) & $0.81$ & ${-}0.41$ & $\phantom{0}\phantom{-}1.83$ & $\phantom{00}7.3$ & -- & -- & $\phantom{0}\phantom{-}9.0$ & $\phantom{-}10.5$ \\
2006 & $0.56$ & ${-}0.30$ & $\phantom{0}\phantom{-}2.69$ & $\phantom{0}15.9$ & $\phantom{0}\phantom{-}4.0$ & $\phantom{-}9.0$ & $\phantom{0}\phantom{-}6.5$ & $\phantom{-}8.8$ \\
2004 & $0.54$ & ${-}0.32$ & $\phantom{0}\phantom{-}2.84$ & $\phantom{0}17.8$ & $\phantom{0}\phantom{-}4.2$ & $\phantom{-}9.5$ & $\phantom{0}\phantom{-}6.8$ & $\phantom{-}9.3$ \\
\midrule
\multicolumn{9}{@{}l}{\textbf{Short position}} \\[2pt]
2009 (baseline) & $0.28$ & $\phantom{-}0.41$ & $\phantom{0}{-}7.46$ & $\phantom{0}62.3$ & -- & -- & ${-}13.3$ & ${-}10.5$ \\
2006 & $0.14$ & $\phantom{-}0.30$ & $\phantom{0}{-}9.78$ & $121.4$ & ${-}11.5$ & ${-}9.0$ & $\phantom{0}{-}5.3$ & $\phantom{0}{-}8.8$ \\
2004 & $0.16$ & $\phantom{-}0.32$ & ${-}10.32$ & $135.6$ & ${-}12.1$ & ${-}9.5$ & $\phantom{0}{-}5.6$ & $\phantom{0}{-}9.3$ \\
\midrule[\heavyrulewidth]
\end{tabular*}
\par\nointerlineskip
\AddToHookNext{env/tabular*/begin}{\normalsize\setlength{\tabcolsep}{3pt}}%
\begin{tabular*}{\textwidth}{@{\extracolsep{\fill}}lcccc@{}}
\multicolumn{5}{@{}l}{\textbf{Panel B: Retraining frequency and estimation window}} \\[2pt]
& \multicolumn{2}{c}{Long position} & \multicolumn{2}{c}{Short position} \\
\cmidrule(lr){2-3}\cmidrule(lr){4-5}
Specification & Raw & Vol.-managed & Raw & Vol.-managed \\
\midrule
Annual, expanding (baseline) & $0.81$ & $0.84$ & $0.28$ & $0.36$ \\
Quarterly, expanding & $0.80$ & $0.84$ & $0.24$ & $0.28$ \\
Annual, rolling 12-year & $0.60$ & $0.70$ & $0.24$ & $0.29$ \\
\midrule[\heavyrulewidth]
\end{tabular*}
\par\nointerlineskip
\AddToHookNext{env/tabular*/begin}{\normalsize\setlength{\tabcolsep}{3pt}}%
\begin{tabular*}{\textwidth}{@{\extracolsep{\fill}}lcccccc@{}}
\multicolumn{7}{@{}l}{\textbf{Panel C: Alternative investment objective}} \\[2pt]
& \multicolumn{3}{c}{Sharpe ratio} & \multicolumn{3}{c}{OptVS return} \\
\cmidrule(lr){2-4}\cmidrule(lr){5-7}
Objective & OptVS & VIX & OptVS $-$ VIX & Skewness & Ex.\ kurtosis & Exp.\ shortfall \\
\midrule
\multicolumn{7}{@{}l}{\textbf{Long position}} \\[2pt]
Projection (baseline) & $0.81$ & ${-}0.41$ & $\phantom{-}1.23^{**}$ & $\phantom{-}1.83$ & $\phantom{0}7.3$ & $1.09$ \\
Expected shortfall & $0.80$ & ${-}0.41$ & $\phantom{-}1.21^{**}$ & $\phantom{-}5.93$ & $44.3$ & $0.48$ \\
\midrule
\multicolumn{7}{@{}l}{\textbf{Short position}} \\[2pt]
Projection (baseline) & $0.28$ & $\phantom{-}0.41$ & ${-}0.13\phantom{^{**}}$ & ${-}7.46$ & $62.3$ & $1.33$ \\
Expected shortfall & $0.51$ & $\phantom{-}0.41$ & $\phantom{-}0.09\phantom{^{**}}$ & ${-}8.23$ & $93.7$ & $1.06$ \\
\bottomrule
\end{tabular*}

\begin{tablenotes}\normalsize
\textit{Notes:} All Sharpe ratios are annualized. Panel A considers 171, 207
and 231 out-of-sample holding periods, respectively; crisis-period returns are
expressed in units of each strategy's return standard deviation. Panel B
scales each volatility-managed segment by its training-window standard
deviation. Panel C reports expected shortfall at the 90\% confidence level in
standard deviation units. Dashes indicate crisis periods outside
the evaluation sample. All evaluation samples end in December 2023.
\end{tablenotes}
\end{table}

At the monthly horizon, greater flexibility improves the out-of-sample
performance of the long contract but deteriorates that of the short
contract despite improving its in-sample fit
(Tables~\ref{tab:effective_dimension_target} and~\ref{tab:regularization}).
Chronological cross-validation yields Sharpe ratios of 0.65 and 0.53 for
the long and short positions but selects an effectively null long contract
at the quarterly horizon, and Appendix~\ref{appendix_subsec:robustness}
documents similar differences when regularization is expressed relative to
the spectrum of the payoff Gram matrix. Finally, Panel C of
Table~\ref{tab:robustness_designs} replaces the projection criterion by
expected shortfall at the 90\% confidence level, subject to a unit mean
training payoff. The monthly long contract retains essentially the same
Sharpe ratio and significant advantage over VIX while more than halving its
standardized expected shortfall, accompanied by greater positive skewness
and excess kurtosis. For the seller, the Sharpe ratio improves, but its
advantage over short VIX remains insignificant. The gains for the monthly
buyer of variance therefore extend beyond the projection criterion.

\FloatBarrier
\section{Conclusion}\label{sec:conclusion}

We formulate the design of a variance swap as an investment problem, a
projection onto a closed convex cone of attainable payoffs, and develop a
nonparametric estimator that consistently recovers the population-optimal
payoff and its Sharpe ratio.

Empirically, we find a marked asymmetry between long and short variance
positions. The monthly long contract earns an out-of-sample Sharpe ratio
of 0.81, whereas buying the VIX and SVIX contracts yields negative Sharpe
ratios. These gains elude the Cressie--Read family and persist under
transaction costs and alternative estimation designs. The benefits are considerably less evident for
variance sellers, and the positive Sharpe ratio of the quarterly long
contract hinges on the COVID-19 episode.

Most of the monthly long premium originates from variance exposure
immediately above the forward, while deep out-of-the-money puts provide
some protection against severe declines, and linear market exposure
explains little of its profitability. Maximal curvature alone is
insufficient to assess investment risk, since a strongly curved contract
may transmit little variation if its exposure lies where extreme price
movements are less prevalent. Indeed, capping normalized curvature
increases excess kurtosis while reducing the Sharpe ratio. For a fixed
contract, varying the hedging frequency isolates a curvature-weighted
investment in the serial dependence of the forward, and the resulting
reversal strategies are profitable before forward transaction costs.

The negative variance risk premium has long been regarded as a defining
feature of equity index option markets. Our findings suggest that it
depends critically on the instruments through which variance is traded,
through both the allocation of exposure across market states and the
timing of the dynamic hedge. How the localized premia we identify relate
to upside and downside variance premia, and whether they reflect
compensation for continuous variation, jump risk or nonlinear exposure to
the drift of the underlying, remain open questions. Understanding these
sources of compensation would bring us closer to explaining not only the
price of variance risk, but also the form in which investors should be
willing to bear it.

\newpage
\ifanonymous\else
\section*{Funding}
This work was supported by the Swiss National Science Foundation [grant number 215528].
\fi


\ifanonymous\else
\section*{Acknowledgments}
The authors are grateful to Oleg Bondarenko, J\'er\^ome Detemple, Yingying Li,
Antonio Mele, Olivier Scaillet, Fabio Trojani and the discussant Diego Hager
for helpful comments.
The authors also thank participants at the Financial Econometrics and Machine Learning (FinEML)
Conference 2026 at the University of Geneva,
the 18th Annual Meeting of the Society for Financial Econometrics
(SoFiE) 2026 at the University of Macau,
the HKUST IAS-SBM Joint Workshop on Financial Econometrics
in the Big Data Era 2025 and the SFI Research Days 2026
for valuable discussions and feedback.
\fi

\section*{Declaration of generative AI and AI-assisted technologies in the manuscript preparation process}
During the preparation of this work, we used AI-based tools (Claude, Anthropic) to assist with editing the
text, reviewing the manuscript, cross-checking the references, and writing parts of the code. We have reviewed and edited the resulting material, including all AI-assisted output, and take full responsibility for the final content of the paper.

%% file: appendix.tex

\section{Supplementary empirical results}
\label{appendix:supplementary_empirical_results}

This section supplements Section~\ref{sec:empirical_application}. Unless
stated otherwise, the design follows Section~\ref{subsec:data_and_design}:
annual expanding-window retraining, five-minute hedging and the rule
\eqref{eq:effective_dimension_rule}.

\vspace{-14pt}
\phantomsection\label{appendix_subsec:performance_comparisons}
\paragraph*{Additional performance comparisons}\mbox{}

{\setlength{\intextsep}{10pt}%
\begin{table}[!h]
\centering
\captionsetup{skip=4pt}
\setlength{\aboverulesep}{1pt}\setlength{\belowrulesep}{1pt}%
\caption{Out-of-sample return distributions and bootstrap comparisons}
\label{tab:return_inference}
\AddToHookNext{env/tabular*/begin}{\normalsize\renewcommand{\arraystretch}{1.0}}%
\begin{tabular*}{\textwidth}{@{\extracolsep{\fill}}lccccc@{}}
\toprule
& \multicolumn{3}{c}{Return moments}
& \multicolumn{2}{c}{Difference} \\
\cmidrule(lr){2-4}\cmidrule(lr){5-6}
Statistic & OptVS & VIX & SVIX
& OptVS $-$ VIX & OptVS $-$ SVIX \\
\midrule
\multicolumn{6}{@{}l}{\textbf{Panel A: Long position}} \\
\multicolumn{6}{@{}l}{\textbf{Monthly}} \\
Skewness & $\phantom{0}\phantom{-}1.83$ & $\phantom{00}\phantom{-}9.85$ & $\phantom{0}\phantom{-}8.38$ & $\phantom{00}{-}8.02\phantom{^{**}}$ & $\phantom{0}{-}6.55$ \\
Excess kurtosis & $\phantom{0}\phantom{-}7.3\phantom{0}$ & $\phantom{-}115.8\phantom{0}$ & $\phantom{-}91.3\phantom{0}$ & ${-}108.5\phantom{0}\phantom{^{**}}$ & ${-}84.0\phantom{0}$ \\
\midrule
\multicolumn{6}{@{}l}{\textbf{Quarterly}} \\
Skewness & $\phantom{0}\phantom{-}7.18$ & $\phantom{00}{-}0.81$ & $\phantom{0}\phantom{-}2.93$ & $\phantom{00}\phantom{-}7.99\phantom{^{**}}$ & $\phantom{0}\phantom{-}4.25$ \\
Excess kurtosis & $\phantom{-}53.4\phantom{0}$ & $\phantom{0}\phantom{-}17.3\phantom{0}$ & $\phantom{-}15.2\phantom{0}$ & $\phantom{0}\phantom{-}36.2\phantom{0}\phantom{^{**}}$ & $\phantom{-}38.2\phantom{0}$ \\
\midrule
\multicolumn{6}{@{}l}{\textbf{Quarterly, excluding COVID-19}} \\
Skewness & $\phantom{0}\phantom{-}2.35$ & $\phantom{00}\phantom{-}0.15$ & $\phantom{0}\phantom{-}0.60$ & $\phantom{00}\phantom{-}2.20\phantom{^{**}}$ & $\phantom{0}\phantom{-}1.75$ \\
Excess kurtosis & $\phantom{-}14.2\phantom{0}$ & $\phantom{00}\phantom{-}1.4\phantom{0}$ & $\phantom{0}\phantom{-}1.6\phantom{0}$ & $\phantom{0}\phantom{-}12.8\phantom{0}\phantom{^{**}}$ & $\phantom{-}12.6\phantom{0}$ \\
\midrule[\heavyrulewidth]
\multicolumn{6}{@{}l}{\textbf{Panel B: Short position}} \\
\multicolumn{6}{@{}l}{\textbf{Monthly}} \\
Skewness & $\phantom{0}{-}7.46$ & $\phantom{00}{-}9.85$ & $\phantom{0}{-}8.38$ & $\phantom{00}\phantom{-}2.39\phantom{^{**}}$ & $\phantom{0}\phantom{-}0.91$ \\
Excess kurtosis & $\phantom{-}62.3\phantom{0}$ & $\phantom{-}115.8\phantom{0}$ & $\phantom{-}91.3\phantom{0}$ & $\phantom{0}{-}53.5\phantom{0}\phantom{^{**}}$ & ${-}28.9\phantom{0}$ \\
\midrule
\multicolumn{6}{@{}l}{\textbf{Quarterly}} \\
Skewness & $\phantom{0}{-}3.55$ & $\phantom{00}\phantom{-}0.81$ & $\phantom{0}{-}2.93$ & $\phantom{00}{-}4.36^{**}$ & $\phantom{0}{-}0.61$ \\
Excess kurtosis & $\phantom{-}26.9\phantom{0}$ & $\phantom{0}\phantom{-}17.3\phantom{0}$ & $\phantom{-}15.2\phantom{0}$ & $\phantom{00}\phantom{-}9.7\phantom{0}\phantom{^{**}}$ & $\phantom{-}11.7\phantom{0}$ \\
\midrule
\multicolumn{6}{@{}l}{\textbf{Quarterly, excluding COVID-19}} \\
Skewness & $\phantom{0}{-}1.13$ & $\phantom{00}{-}0.15$ & $\phantom{0}{-}0.60$ & $\phantom{00}{-}0.99^{**}$ & $\phantom{0}{-}0.53$ \\
Excess kurtosis & $\phantom{0}\phantom{-}2.1\phantom{0}$ & $\phantom{00}\phantom{-}1.4\phantom{0}$ & $\phantom{0}\phantom{-}1.6\phantom{0}$ & $\phantom{00}\phantom{-}0.7\phantom{0}\phantom{^{**}}$ & $\phantom{0}\phantom{-}0.5\phantom{0}$ \\
\bottomrule
\end{tabular*}

\begin{tablenotes}\normalsize
\textit{Notes:} Skewness and excess kurtosis of out-of-sample returns and
their differences between OptVS and each benchmark. Double
asterisks indicate significance at the 5\% level based on the paired
stationary bootstrap \citep{PolitisRomano1994} of
Section~\ref{subsec:data_and_design}. The sample comprises 171 monthly and
58 quarterly holding periods from August 2009 to December 2023, or 56
quarterly periods without those overlapping February 20--April 30, 2020.
\end{tablenotes}
\end{table}}

\begin{table}[!p]
\centering
\captionsetup{skip=4pt}
\setlength{\aboverulesep}{1pt}\setlength{\belowrulesep}{1pt}%
\caption{Additional diagnostics for Cressie--Read contracts}
\label{tab:cressie_read}
\AddToHookNext{env/tabular/begin}{\normalsize\renewcommand{\arraystretch}{1.0}}%
\begin{tabular}{@{}lccccc@{}}
\toprule
& \multicolumn{2}{c}{Return moments (tuned)} & \multicolumn{3}{c}{Selected $\gamma$} \\
\cmidrule(lr){2-3}\cmidrule(lr){4-6}
Maturity & Skewness & Ex.\ kurtosis & Tuned median & Tuned range & Hindsight \\
\midrule
\multicolumn{6}{@{}l}{\textbf{Long position}} \\
Monthly & ${-}1.97$ & $10.8$ & $\phantom{-}10.0$ & $[10.0,\,10.0]$ & $\phantom{-}10.0$ \\
Quarterly & ${-}0.33$ & $\phantom{0}9.2$ & $\phantom{-}10.0$ & $[10.0,\,10.0]$ & $\phantom{-}10.0$ \\
\midrule
\multicolumn{6}{@{}l}{\textbf{Short position}} \\
Monthly & ${-}3.63$ & $78.5$ & $\phantom{0}{-}4.5$ & $[{-}6.1,\,{-}4.1]$ & $\phantom{0}{-}5.7$ \\
Quarterly & ${-}3.76$ & $17.0$ & $\phantom{0}\phantom{-}5.1$ & $[2.2,\,5.8]$ & $\phantom{0}\phantom{-}0.4$ \\
\bottomrule
\end{tabular}

\begin{tablenotes}\normalsize
\textit{Notes:} Out-of-sample return moments and selected parameters of the
Cressie--Read family, $\gamma\in[-10,10]$. Tuned parameters summarize the
non-null selections at retraining; Hindsight is the best fixed parameter over
the evaluation sample. For the long position at both maturities, the tuned
strategy is null in eleven of fifteen retrainings and selects $\gamma=10$ in
the other four. The sample comprises 171 monthly and 58 quarterly holding
periods from August 2009 to December 2023.
\end{tablenotes}

\vspace{6pt}
{\expandafter\def\csname @captype\endcsname{figure}%
\begin{subfigure}[t]{0.37\textwidth}
    \includegraphics[width=\linewidth]{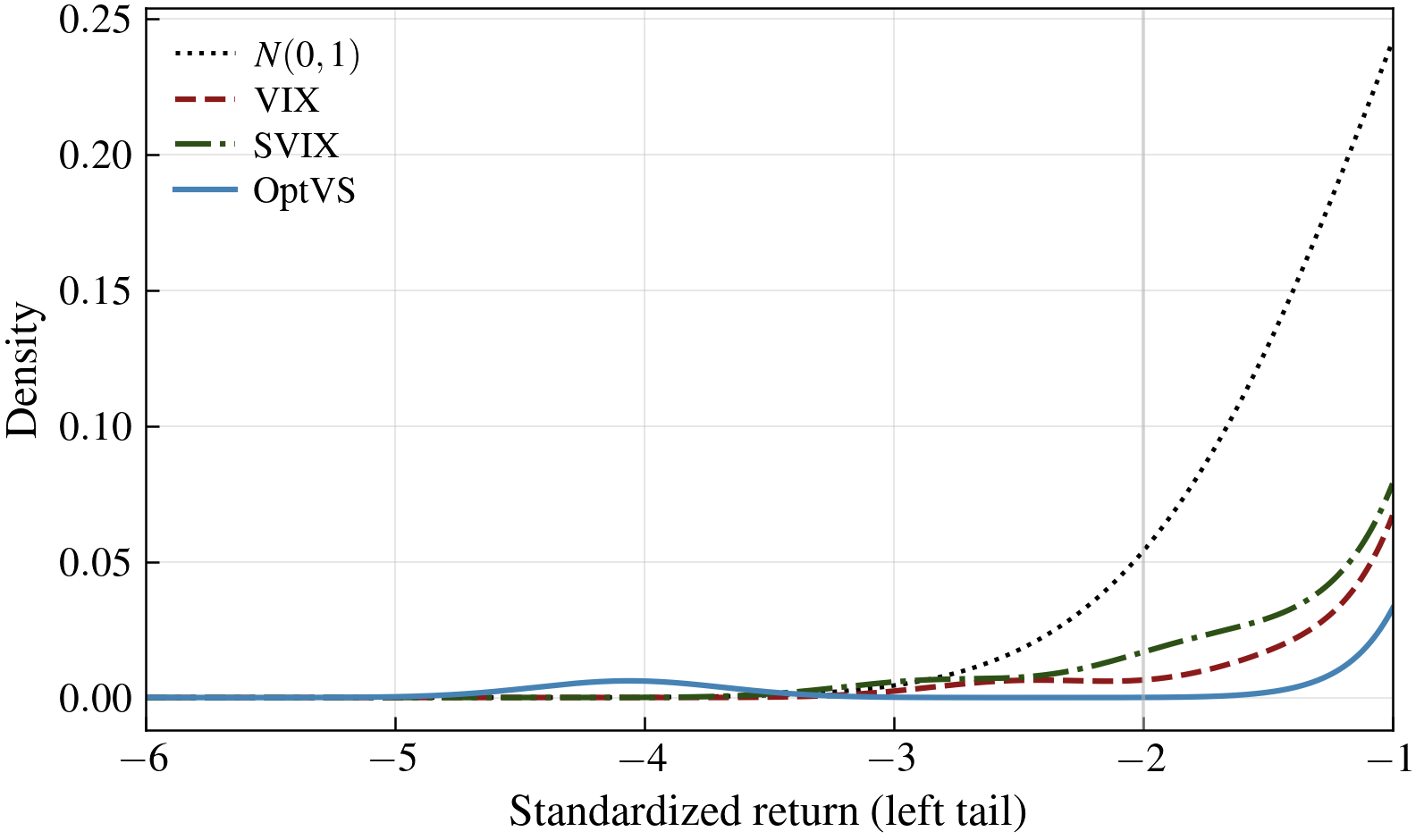}
    \caption{Short, monthly}
\end{subfigure}\hspace{0.05\textwidth}
\begin{subfigure}[t]{0.37\textwidth}
    \includegraphics[width=\linewidth]{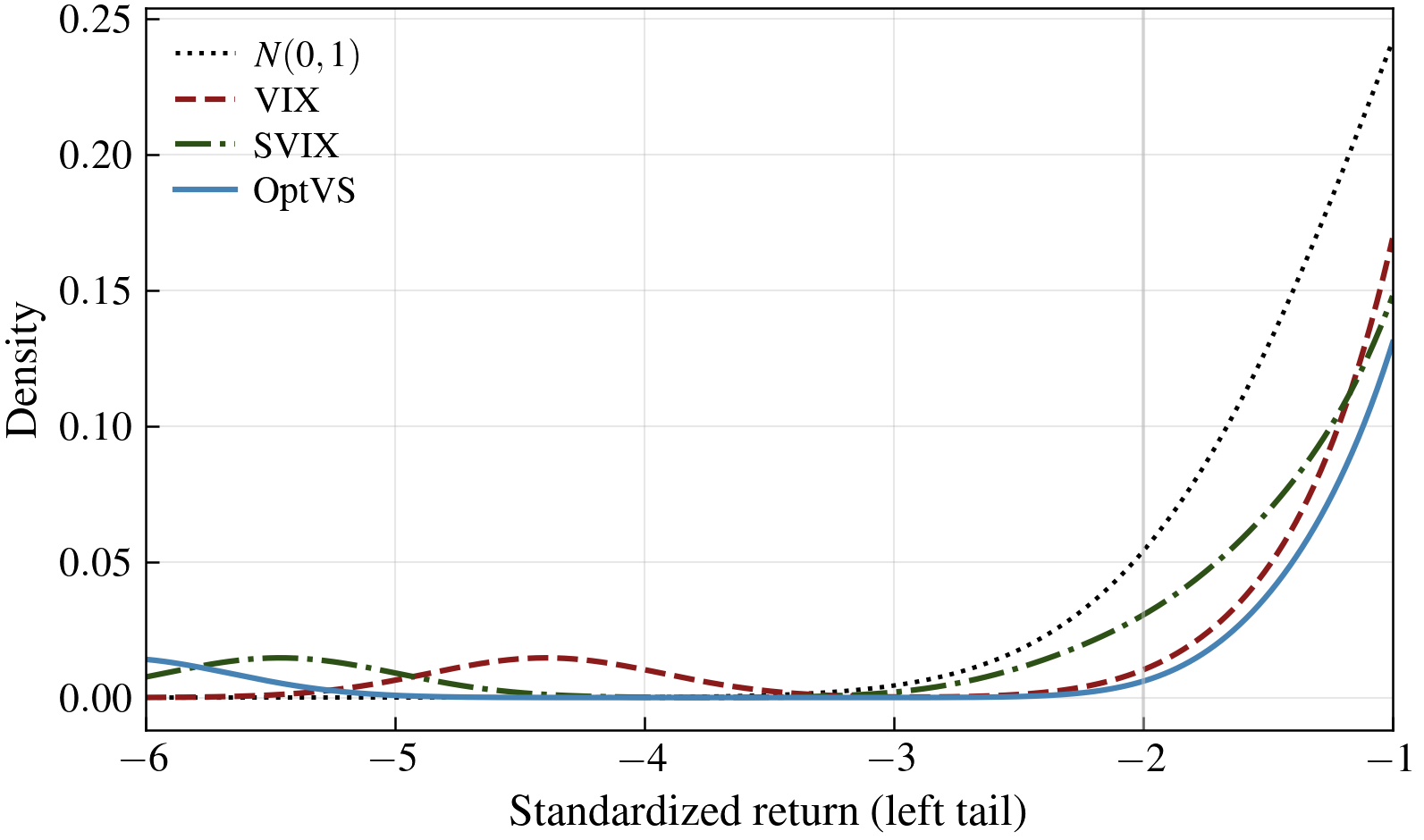}
    \caption{Short, quarterly}
\end{subfigure}

\vspace{0.3em}

\begin{subfigure}[t]{0.37\textwidth}
    \includegraphics[width=\linewidth]{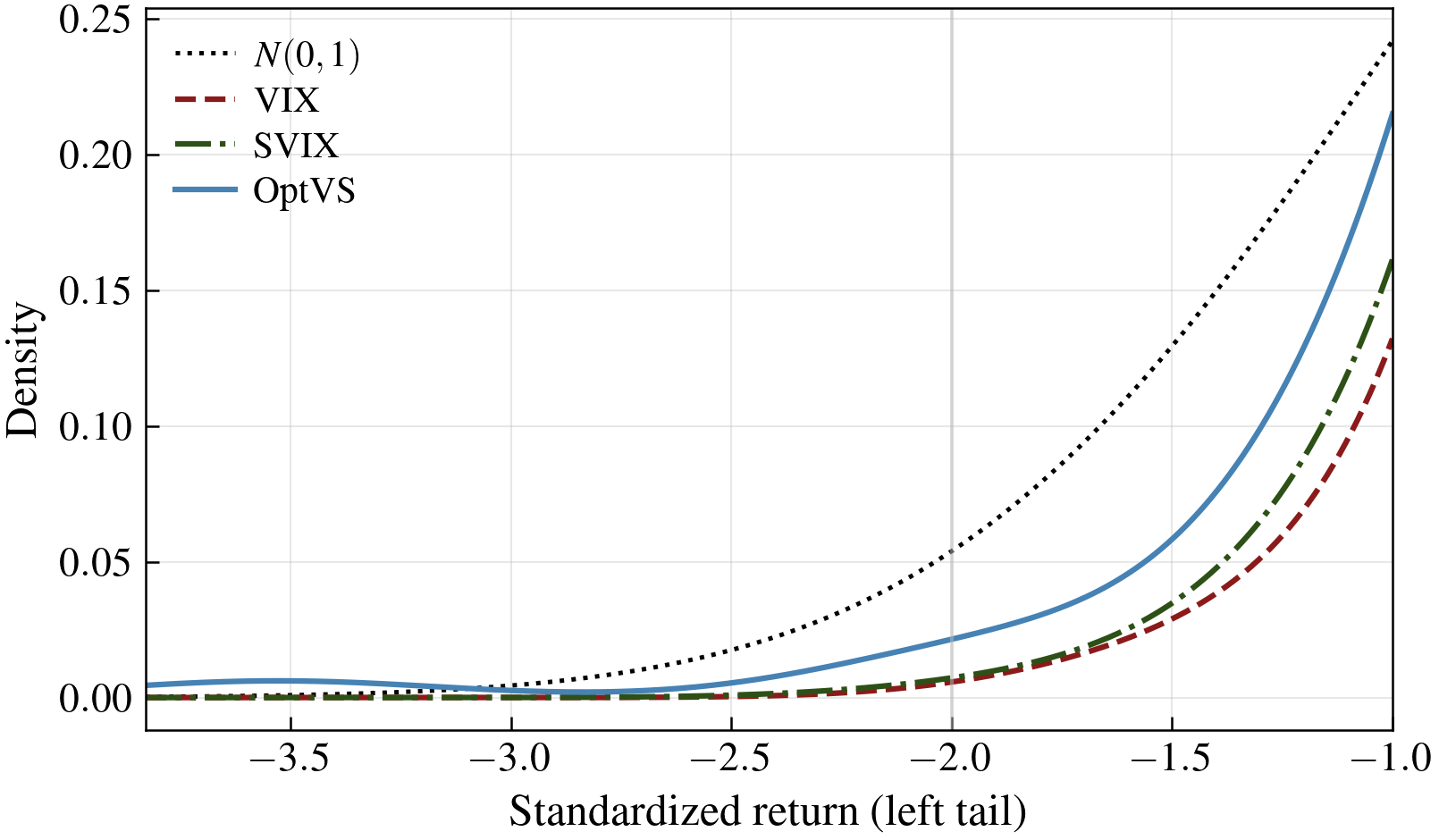}
    \caption{Long, monthly}
\end{subfigure}\hspace{0.05\textwidth}
\begin{subfigure}[t]{0.37\textwidth}
    \includegraphics[width=\linewidth]{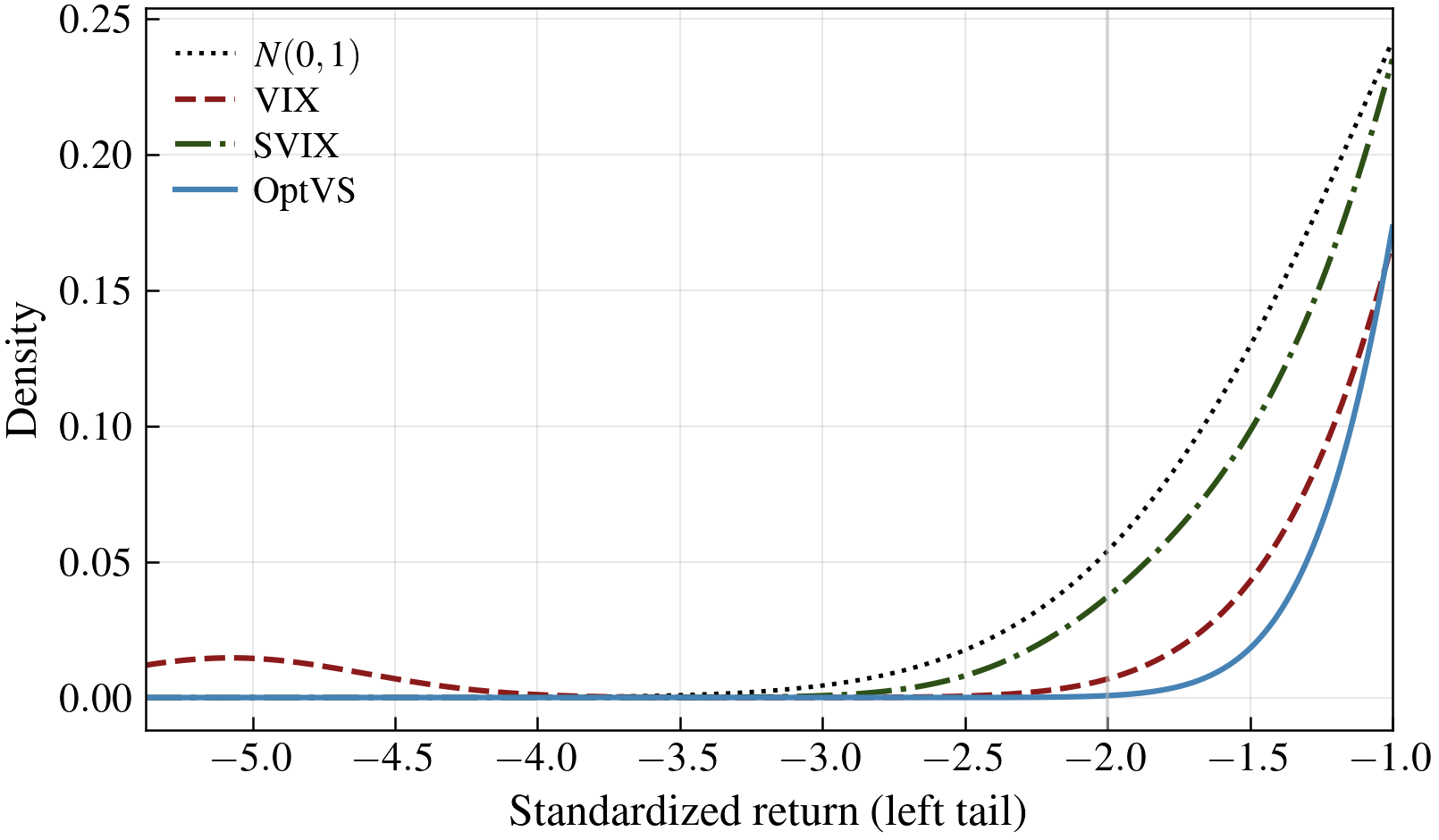}
    \caption{Long, quarterly}
\end{subfigure}

\caption{\textbf{Out-of-Sample Left-Tail Densities of Strategy Returns.}
Smoothed left-tail densities of the out-of-sample returns of OptVS, VIX and
SVIX, each standardized to zero mean and unit variance so that the comparison
reflects shape rather than scale. The dotted line is the standard normal
density. The plots extend to at most six standard deviations below the mean.
The largest standardized losses of short OptVS, VIX and SVIX are 9.4, 11.8 and
11.1 standard deviations below the mean at the monthly horizon, and 6.1, 4.4
and 5.5 at the quarterly horizon. The returns are the 171 monthly and 58
quarterly out-of-sample returns from August 2009 to December 2023.}
\label{fig:tail_densities}
}
\end{table}

\FloatBarrier
\begin{table}[!htbp]
\centering
\caption{In-sample performance and market correlations of variance swap strategies}
\label{tab:insample_performance}
\AddToHookNext{env/tabular/begin}{\normalsize}%
\begin{tabular}{@{}lcccccc@{}}
\toprule
& \multicolumn{3}{c}{Annualized Sharpe ratio}
& \multicolumn{3}{c}{Market correlation} \\
\cmidrule(lr){2-4}\cmidrule(lr){5-7}
Sample period & OptVS & VIX & SVIX & OptVS & VIX & SVIX \\
\midrule[\heavyrulewidth]
\multicolumn{7}{@{}l}{\textbf{Panel A: Long position}} \\[2pt]
\multicolumn{7}{@{}l}{\textbf{Monthly}} \\
1997--2009 & $\phantom{-}0.60$ & ${-}0.43$ & ${-}0.39$ & $\phantom{-}0.06$ & ${-}0.59$ & ${-}0.58$ \\
2009--2023 & $\phantom{-}0.92$ & ${-}0.42$ & ${-}0.38$ & $\phantom{-}0.34$ & ${-}0.66$ & ${-}0.60$ \\
Full sample & $\phantom{-}0.67$ & ${-}0.42$ & ${-}0.39$ & $\phantom{-}0.24$ & ${-}0.62$ & ${-}0.59$ \\
\midrule
\multicolumn{7}{@{}l}{\textbf{Quarterly}} \\
1997--2009 & $\phantom{-}0.24$ & ${-}0.13$ & ${-}0.22$ & ${-}0.22$ & ${-}0.69$ & ${-}0.69$ \\
2009--2023 & $\phantom{-}0.67$ & ${-}0.77$ & ${-}0.71$ & $\phantom{-}0.57$ & ${-}0.83$ & ${-}0.76$ \\
Full sample & $\phantom{-}0.29$ & ${-}0.42$ & ${-}0.43$ & $\phantom{-}0.54$ & ${-}0.75$ & ${-}0.72$ \\
\midrule[\heavyrulewidth]
\multicolumn{7}{@{}l}{\textbf{Panel B: Short position}} \\[2pt]
\multicolumn{7}{@{}l}{\textbf{Monthly}} \\
1997--2009 & $\phantom{-}1.57$ & $\phantom{-}0.43$ & $\phantom{-}0.39$ & $\phantom{-}0.45$ & $\phantom{-}0.59$ & $\phantom{-}0.58$ \\
2009--2023 & $\phantom{-}0.89$ & $\phantom{-}0.42$ & $\phantom{-}0.38$ & $\phantom{-}0.81$ & $\phantom{-}0.66$ & $\phantom{-}0.60$ \\
Full sample & $\phantom{-}0.96$ & $\phantom{-}0.42$ & $\phantom{-}0.39$ & $\phantom{-}0.62$ & $\phantom{-}0.62$ & $\phantom{-}0.59$ \\
\midrule
\multicolumn{7}{@{}l}{\textbf{Quarterly}} \\
1997--2009 & $\phantom{-}0.78$ & $\phantom{-}0.13$ & $\phantom{-}0.22$ & $\phantom{-}0.50$ & $\phantom{-}0.69$ & $\phantom{-}0.69$ \\
2009--2023 & $\phantom{-}1.02$ & $\phantom{-}0.77$ & $\phantom{-}0.71$ & $\phantom{-}0.86$ & $\phantom{-}0.83$ & $\phantom{-}0.76$ \\
Full sample & $\phantom{-}0.72$ & $\phantom{-}0.42$ & $\phantom{-}0.43$ & $\phantom{-}0.78$ & $\phantom{-}0.75$ & $\phantom{-}0.72$ \\
\bottomrule
\end{tabular}

\begin{tablenotes}\normalsize
\textit{Notes:} The table reports annualized Sharpe ratios and Pearson
correlations with the contemporaneous S\&P 500 forward return. OptVS
contracts are estimated and evaluated within each sample period, with the
regularization parameter set by the rule \eqref{eq:effective_dimension_rule}.
The sample periods are September 1997--June 2009, July 2009--December 2023
and September 1997--December 2023. The benchmark contracts are
$h_{\mathrm{VIX}}(x)=-2\log x$ and
$h_{\mathrm{SVIX}}(x)=x^2-1$ \citep{martin16}.
\end{tablenotes}
\end{table}

\clearpage
\phantomsection\label{appendix_subsec:contract_profiles}
\paragraph*{Contract profiles and return attribution}\mbox{}

\begin{figure}[!h]
\centering
\begin{subfigure}[t]{0.48\textwidth}
    \includegraphics[width=\linewidth]{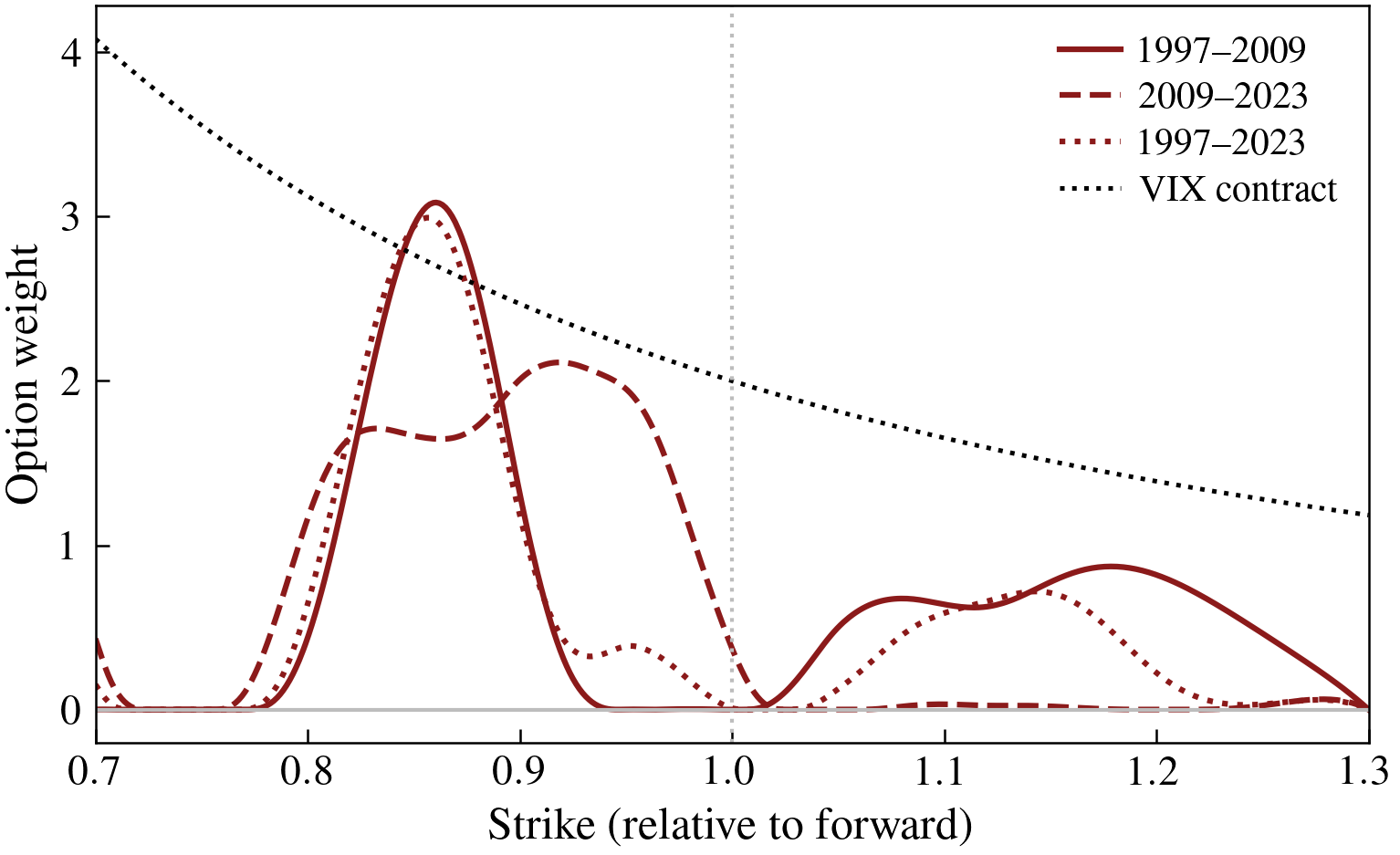}
    \caption{Short, monthly}
\end{subfigure}\hfill
\begin{subfigure}[t]{0.48\textwidth}
    \includegraphics[width=\linewidth]{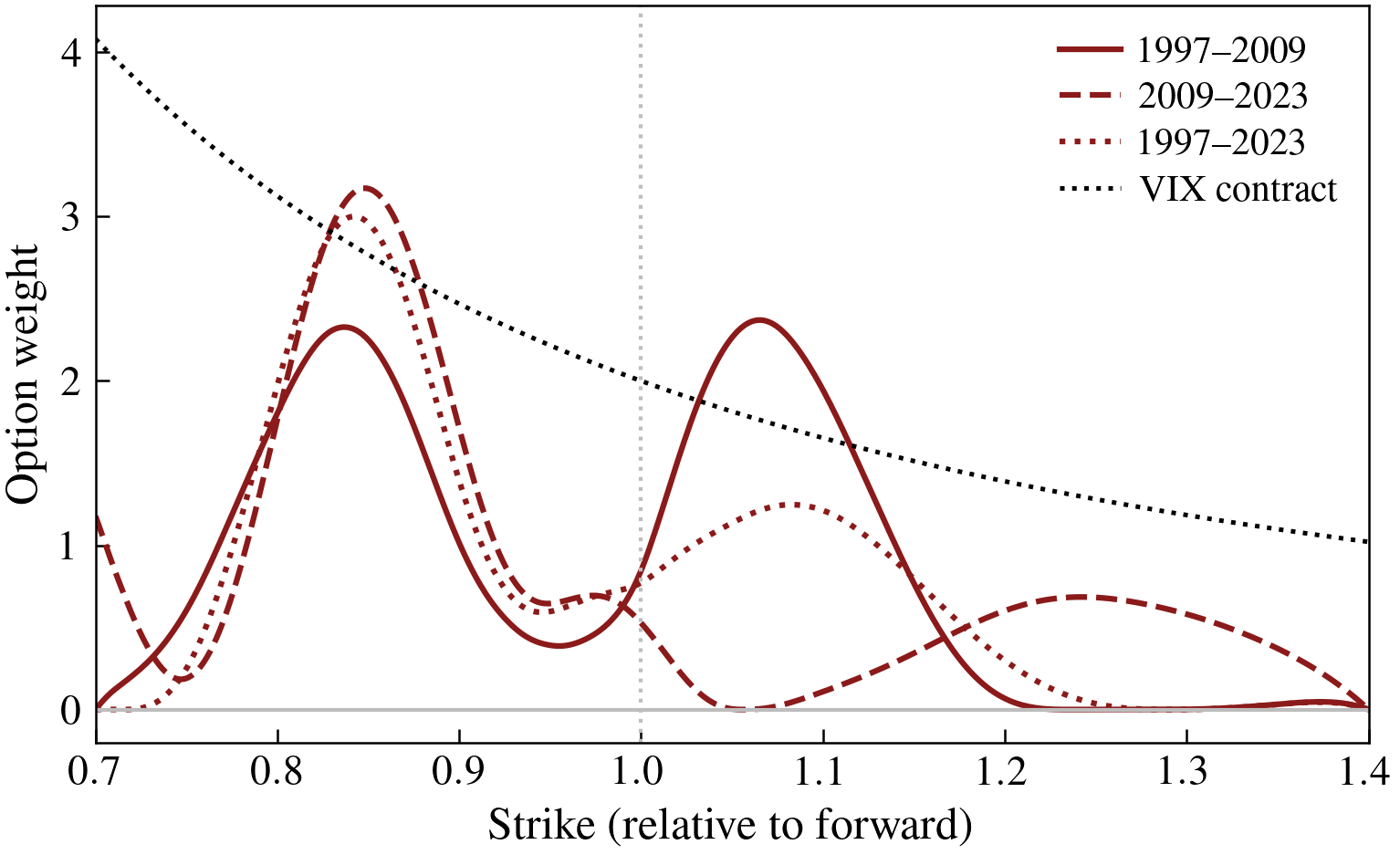}
    \caption{Short, quarterly}
\end{subfigure}

\vspace{0.8em}

\begin{subfigure}[t]{0.48\textwidth}
    \includegraphics[width=\linewidth]{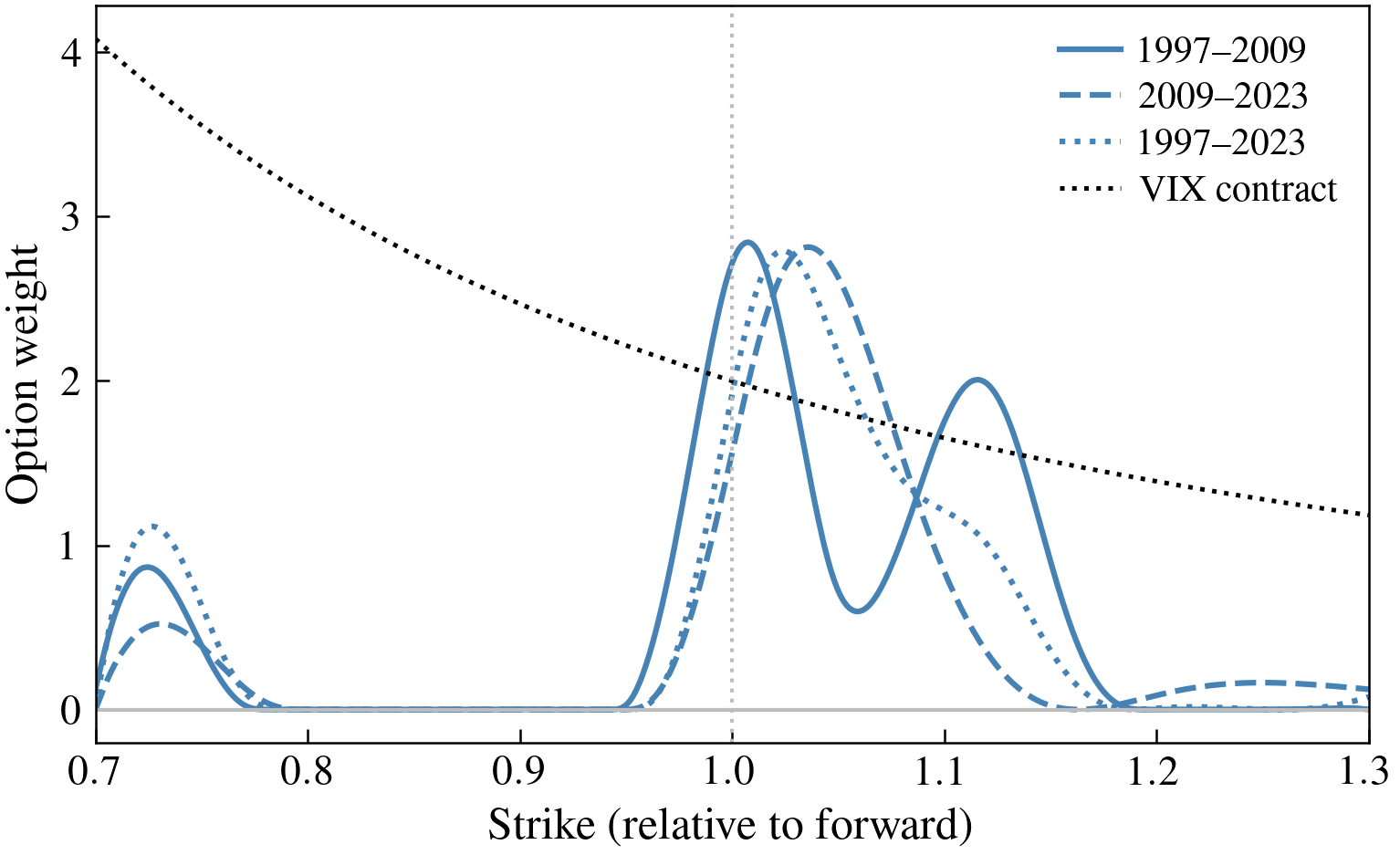}
    \caption{Long, monthly}
\end{subfigure}\hfill
\begin{subfigure}[t]{0.48\textwidth}
    \includegraphics[width=\linewidth]{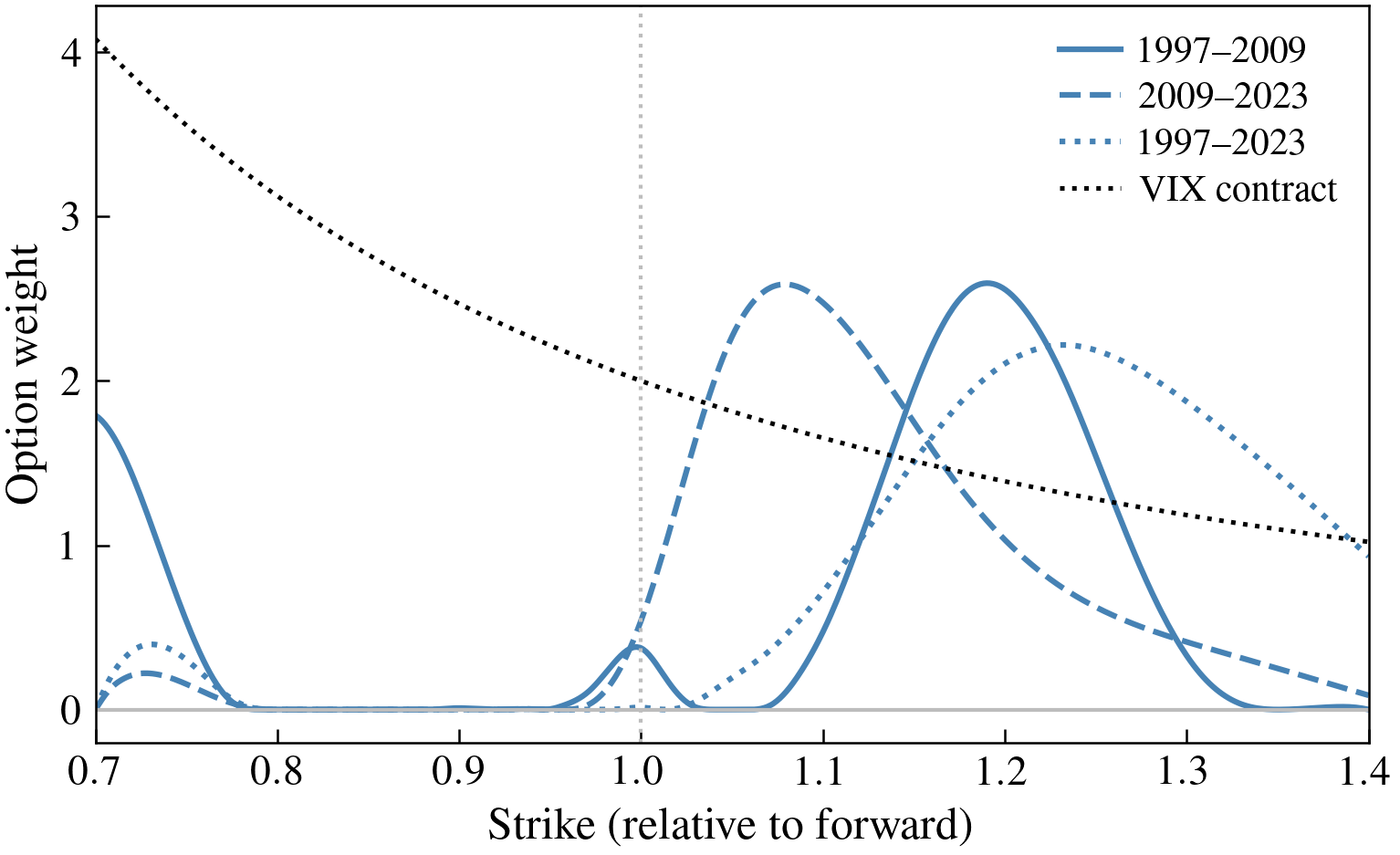}
    \caption{Long, quarterly}
\end{subfigure}

\caption{\textbf{Option Weights $\widehat{h}''(x)$ of the Estimated Contracts Across Subperiods.} The figure shows $\widehat{h}''(x)$, the weight of the
replicating option strip at forward moneyness $x = K/F_t$, with $K$ the strike and $F_t$ the
forward at the start of the holding period, on the grid on which convexity is imposed. The
top row shows the contracts for the short position and the bottom row those for the long
position, the left column monthly and the right column quarterly options. Each estimated
contract is scaled so that its option weights have the same dispersion over the grid as
$2/x^2$, the weight of the VIX log contract, which is the black dotted line. Each panel has
one curve per estimation sample (1997--2009, 2009--2023, 1997--2023), with contracts
estimated on S\&P 500 options as in Table~\ref{tab:insample_performance}.}
\label{fig:option_weights}
\end{figure}

\begin{figure}[!htbp]
\centering
\begin{subfigure}[t]{0.48\textwidth}
    \includegraphics[width=\linewidth]{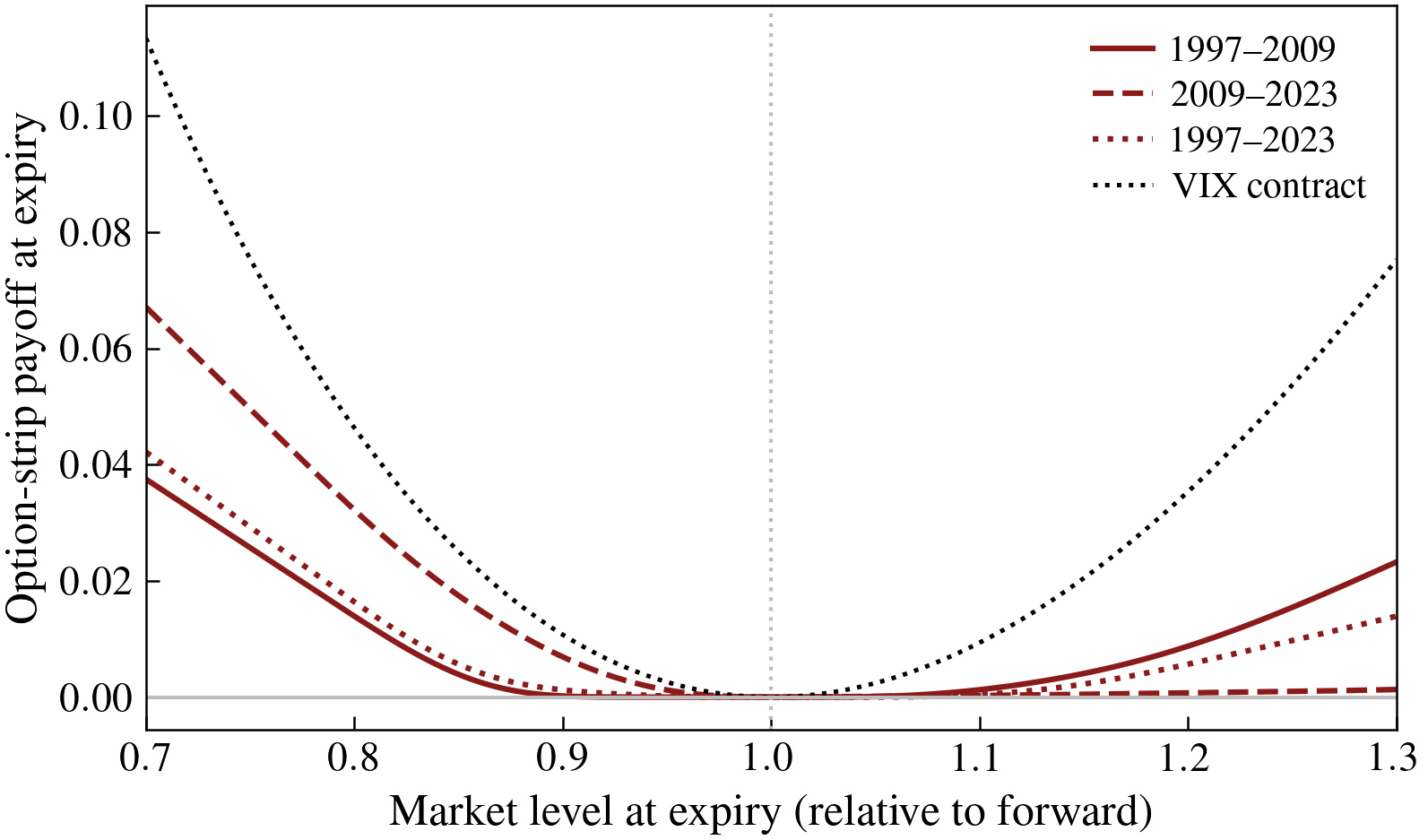}
    \caption{Short, monthly}
\end{subfigure}\hfill
\begin{subfigure}[t]{0.48\textwidth}
    \includegraphics[width=\linewidth]{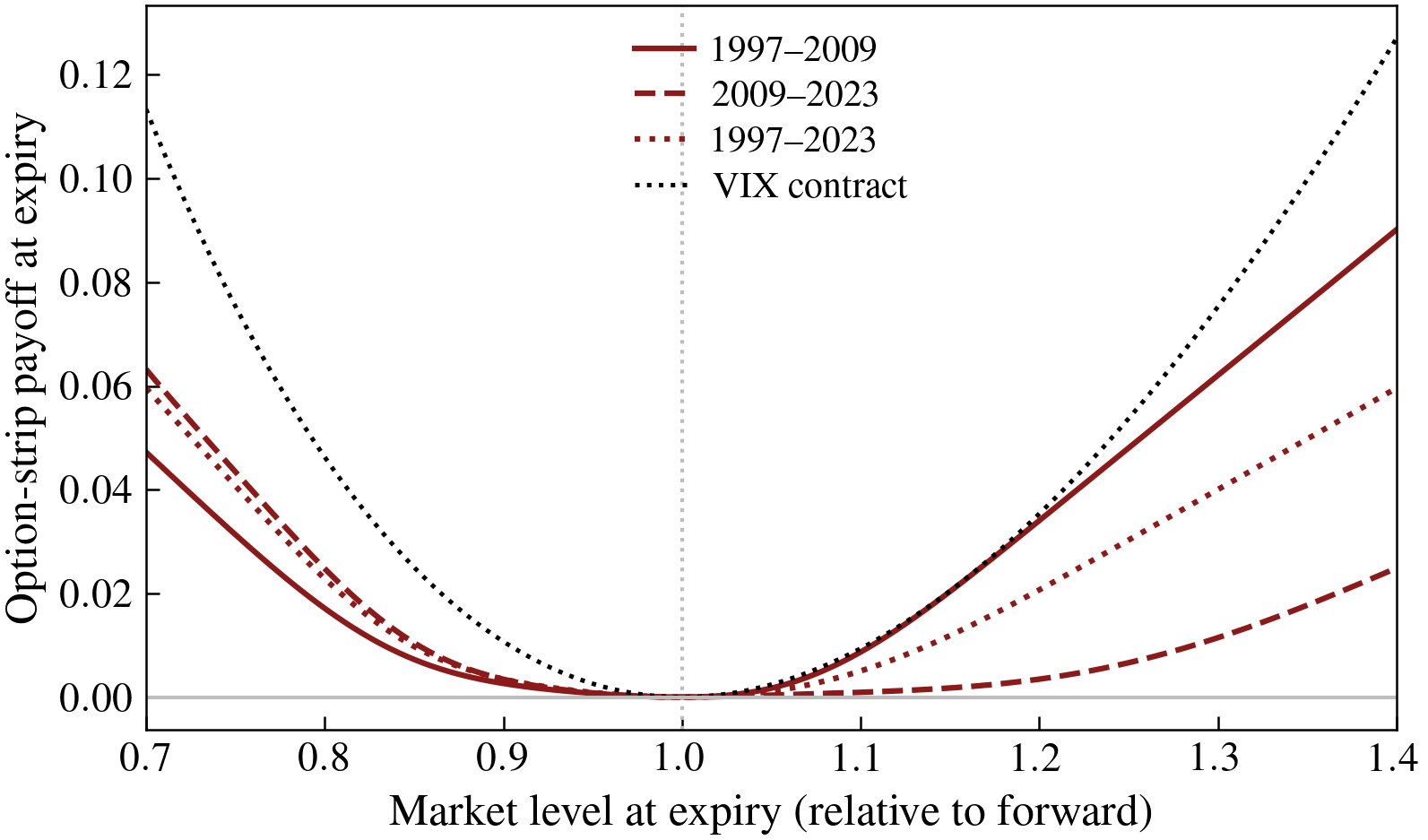}
    \caption{Short, quarterly}
\end{subfigure}

\vspace{0.8em}

\begin{subfigure}[t]{0.48\textwidth}
    \includegraphics[width=\linewidth]{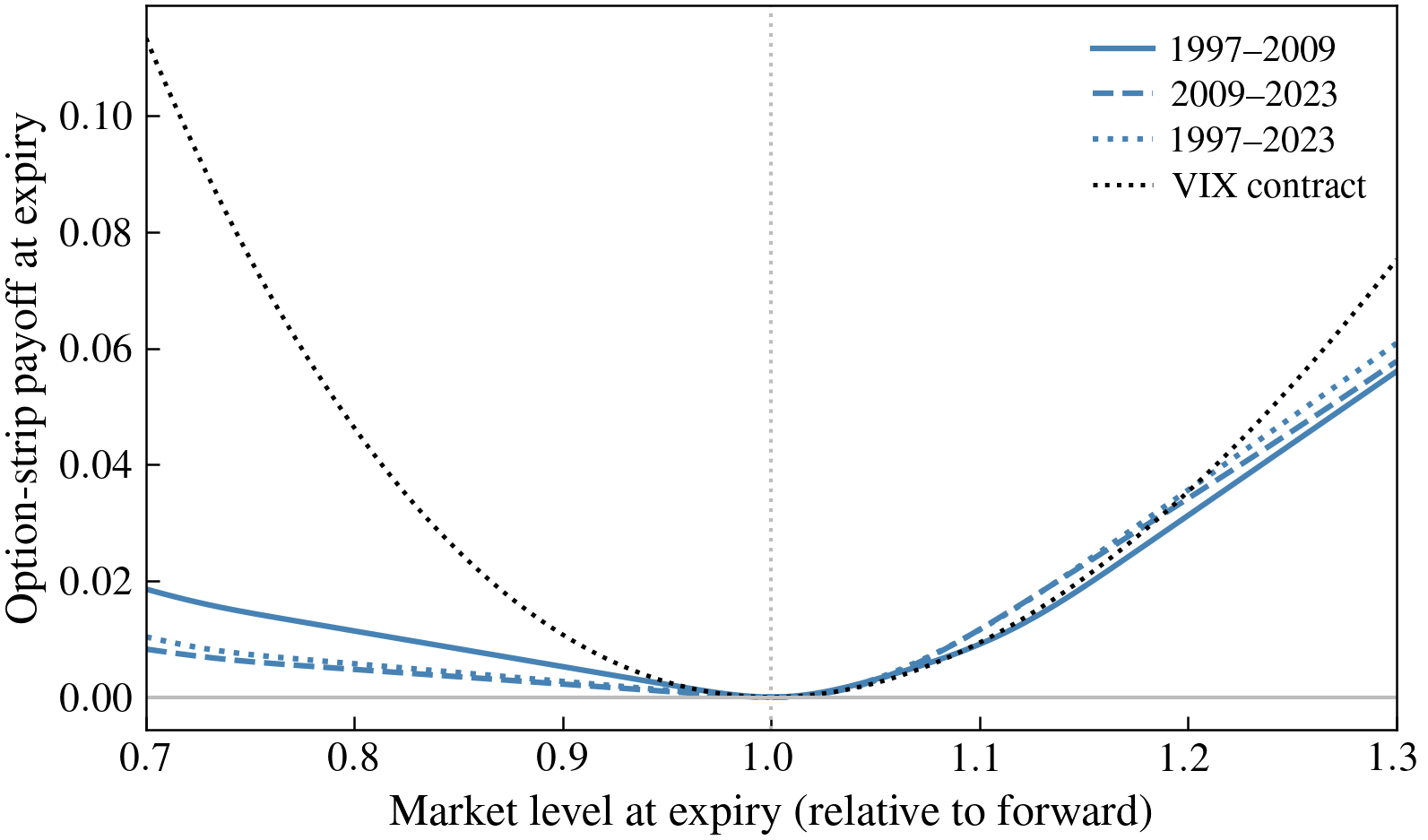}
    \caption{Long, monthly}
\end{subfigure}\hfill
\begin{subfigure}[t]{0.48\textwidth}
    \includegraphics[width=\linewidth]{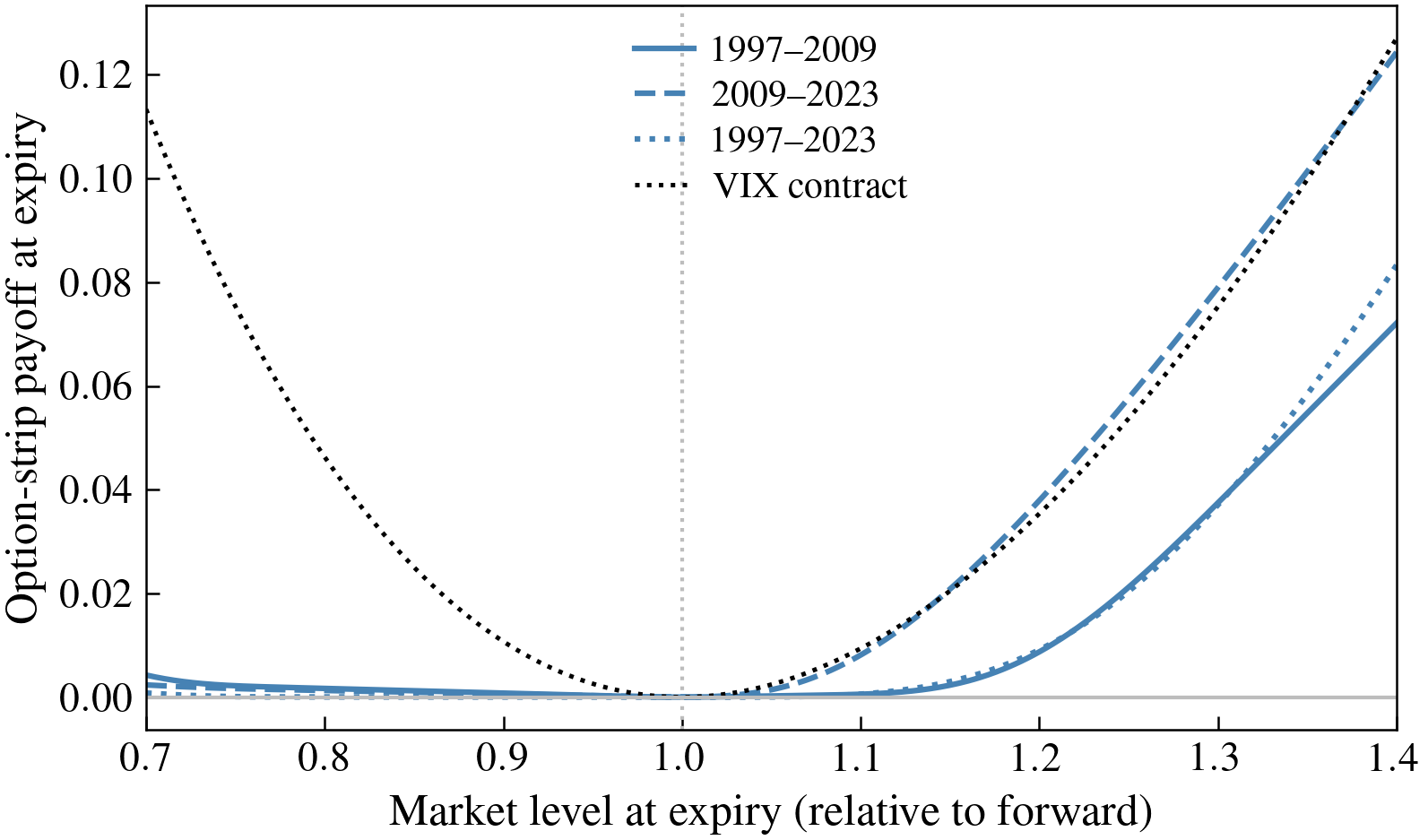}
    \caption{Long, quarterly}
\end{subfigure}

\caption{\textbf{Option-Strip Payoff of the Estimated Contracts Across Subperiods.} The figure shows $\widehat{h}(x) - \widehat h(1) - \widehat h'(1)(x-1)$,
the payoff at expiry of the option strip replicating the estimated contract, as a
function of the terminal forward relative to its initial level. The displayed payoff
excludes the dynamic forward hedge. The black dotted line
is the VIX log contract drawn in the same way, $-2\log x + 2(x-1)$. Layout, scaling,
estimation samples and data are as in Figure~\ref{fig:option_weights}.}
\label{fig:strip_payoffs}
\end{figure}

\FloatBarrier
\begin{table}[!htbp]
\centering
\caption{In-sample decomposition of monthly variance swap returns}
\label{tab:moneyness_decomposition}
\AddToHookNext{env/tabular*/begin}{\normalsize\setlength{\tabcolsep}{3pt}}%
\begin{tabular*}{\textwidth}{@{\extracolsep{\fill}}lccccccc@{}}
\toprule
\multicolumn{8}{@{}l}{\textbf{Panel A: By moneyness region}} \\[2pt]
& \multicolumn{3}{c}{OTM puts} & \multicolumn{3}{c}{OTM calls} & \\
\cmidrule(lr){2-4}\cmidrule(lr){5-7}
Statistic & \makebox[3.5em]{$m<0.8$} & \makebox[3.5em]{$0.8$--$0.9$} & \makebox[3.5em]{$0.9$--$1.0$} & \makebox[3.5em]{$1.0$--$1.1$} & \makebox[3.5em]{$1.1$--$1.2$} & \makebox[3.5em]{$m\geq1.2$} & \makebox[3.5em]{Total} \\
\midrule
\multicolumn{8}{@{}l}{\textbf{Long position}} \\[2pt]
Mean (\%) & $\phantom{-}7.96$ & $\phantom{0}\phantom{-}0.00$ & $\phantom{0}\phantom{-}1.33$ & $\phantom{-}23.46$ & $\phantom{-}1.38$ & ${-}0.09$ & $34.04$ \\
Variance share & $\phantom{-}0.09$ & $\phantom{0}\phantom{-}0.00$ & $\phantom{0}\phantom{-}0.06$ & $\phantom{0}0.81$ & $\phantom{-}0.04$ & $\phantom{-}0.00$ & $\phantom{0}1.00$ \\
Correlation & ${-}0.37$ & $\phantom{0}{-}0.49$ & $\phantom{0}{-}0.30$ & $\phantom{0}\phantom{-}0.42$ & $\phantom{-}0.36$ & ${-}0.12$ & $\phantom{0}0.24$ \\
Worst-five share & $\phantom{-}0.00$ & $\phantom{0}\phantom{-}0.00$ & $\phantom{0}\phantom{-}0.14$ & $\phantom{0}0.95$ & ${-}0.09$ & $\phantom{-}0.00$ & $\phantom{0}1.00$ \\
\midrule
\multicolumn{8}{@{}l}{\textbf{Short position}} \\[2pt]
Mean (\%) & $\phantom{-}2.79$ & $\phantom{-}63.09$ & $\phantom{-}10.11$ & $\phantom{0}{-}1.51$ & ${-}1.19$ & ${-}0.23$ & $73.06$ \\
Variance share & $\phantom{-}0.03$ & $\phantom{0}\phantom{-}0.83$ & $\phantom{0}\phantom{-}0.19$ & $\phantom{0}{-}0.03$ & ${-}0.03$ & $\phantom{-}0.00$ & $\phantom{0}1.00$ \\
Correlation & $\phantom{-}0.31$ & $\phantom{0}\phantom{-}0.55$ & $\phantom{0}\phantom{-}0.70$ & $\phantom{0}{-}0.46$ & ${-}0.37$ & ${-}0.25$ & $\phantom{0}0.62$ \\
Worst-five share & $\phantom{-}0.04$ & $\phantom{0}\phantom{-}0.80$ & $\phantom{0}\phantom{-}0.17$ & $\phantom{0}{-}0.01$ & $\phantom{-}0.00$ & $\phantom{-}0.00$ & $\phantom{0}1.00$ \\
\midrule[\heavyrulewidth]
\end{tabular*}
\par\nointerlineskip
\AddToHookNext{env/tabular*/begin}{\normalsize\setlength{\tabcolsep}{3pt}}%
\begin{tabular*}{\textwidth}{@{\extracolsep{\fill}}lcccc@{}}
\multicolumn{5}{@{}l}{\textbf{Panel B: By payoff component}} \\[2pt]
Statistic & \makebox[5em]{Delta hedge} & \makebox[5em]{Put strip} & \makebox[5em]{Call strip} & \makebox[5em]{Total} \\
\midrule
\multicolumn{5}{@{}l}{\textbf{Long position}} \\[2pt]
Mean (\%) & $\phantom{-}33.56$ & ${-}10.84$ & $\phantom{-}11.32$ & $34.04$ \\
Variance share & $\phantom{0}\phantom{-}0.57$ & $\phantom{0}{-}0.06$ & $\phantom{0}\phantom{-}0.49$ & $\phantom{0}1.00$ \\
Correlation & $\phantom{0}{-}0.30$ & $\phantom{0}{-}0.84$ & $\phantom{0}\phantom{-}0.65$ & $\phantom{0}0.24$ \\
Worst-five share & $\phantom{0}\phantom{-}0.87$ & $\phantom{0}{-}0.15$ & $\phantom{0}\phantom{-}0.27$ & $\phantom{0}1.00$ \\
\midrule
\multicolumn{5}{@{}l}{\textbf{Short position}} \\[2pt]
Mean (\%) & $\phantom{0}\phantom{-}3.75$ & $\phantom{-}68.95$ & $\phantom{0}\phantom{-}0.35$ & $73.06$ \\
Variance share & $\phantom{0}{-}0.94$ & $\phantom{0}\phantom{-}1.97$ & $\phantom{0}{-}0.03$ & $\phantom{0}1.00$ \\
Correlation & $\phantom{0}{-}0.40$ & $\phantom{0}\phantom{-}0.59$ & $\phantom{0}{-}0.34$ & $\phantom{0}0.62$ \\
Worst-five share & $\phantom{0}{-}1.36$ & $\phantom{0}\phantom{-}2.37$ & $\phantom{0}{-}0.01$ & $\phantom{0}1.00$ \\
\bottomrule
\end{tabular*}

\begin{tablenotes}\normalsize
\textit{Notes:} The table decomposes in-sample monthly OptVS returns by
forward moneyness (Panel A) and payoff component (Panel B), using the same
definitions as Table~\ref{tab:oos_moneyness}. Contracts are estimated and
evaluated over the full sample from September 1997 to December 2023.
\end{tablenotes}
\end{table}

\clearpage
\phantomsection\label{appendix_subsec:tail_risk_transmission}
\paragraph*{Curvature and tail-risk transmission}\mbox{}

\begin{table}[!h]
\centering
\captionsetup{skip=4pt}
\setlength{\aboverulesep}{1pt}\setlength{\belowrulesep}{1pt}%
\caption{Out-of-sample performance of curvature-constrained contracts}
\label{tab:curvature_cap}
\AddToHookNext{env/tabular*/begin}{\normalsize\renewcommand{\arraystretch}{1.0}}%
\begin{tabular*}{\textwidth}{@{\extracolsep{\fill}}lcccccc@{}}
\toprule
& \multicolumn{5}{c}{Curvature cap $\kappa$} & \\
\cmidrule(lr){2-6}
Statistic & 1.5 & 2 & 3 & 5 & $\infty$ (baseline) & VIX \\
\midrule[\heavyrulewidth]
\multicolumn{7}{@{}l}{\textbf{Panel A: Long position}} \\
$\max h''/\overline{h''}$ & $\phantom{0}\phantom{-}1.5\phantom{0}$ & $\phantom{0}\phantom{-}2.0\phantom{0}$ & $\phantom{0}\phantom{-}3.0\phantom{0}$ & $\phantom{0}\phantom{-}4.9\phantom{0}$ & $\phantom{0}\phantom{-}5.5\phantom{0}$ & $\phantom{00}\phantom{-}1.9\phantom{0}$ \\
Sharpe ratio & $\phantom{0}\phantom{-}0.54$ & $\phantom{0}\phantom{-}0.62$ & $\phantom{0}\phantom{-}0.76$ & $\phantom{0}\phantom{-}0.81$ & $\phantom{0}\phantom{-}0.81$ & $\phantom{00}{-}0.41$ \\
Vol.-managed Sharpe ratio & $\phantom{0}\phantom{-}0.56$ & $\phantom{0}\phantom{-}0.64$ & $\phantom{0}\phantom{-}0.78$ & $\phantom{0}\phantom{-}0.83$ & $\phantom{0}\phantom{-}0.84$ & -- \\
Skewness & $\phantom{0}\phantom{-}7.53$ & $\phantom{0}\phantom{-}8.32$ & $\phantom{0}\phantom{-}3.94$ & $\phantom{0}\phantom{-}2.16$ & $\phantom{0}\phantom{-}1.83$ & $\phantom{00}\phantom{-}9.85$ \\
Excess kurtosis & $\phantom{-}63.6\phantom{0}$ & $\phantom{-}87.8\phantom{0}$ & $\phantom{-}26.9\phantom{0}$ & $\phantom{0}\phantom{-}9.5\phantom{0}$ & $\phantom{0}\phantom{-}7.3\phantom{0}$ & $\phantom{-}115.8\phantom{0}$ \\
Worst-five mean & $\phantom{0}{-}0.78$ & $\phantom{0}{-}0.93$ & $\phantom{0}{-}1.05$ & $\phantom{0}{-}1.08$ & $\phantom{0}{-}1.08$ & $\phantom{00}{-}1.49$ \\
\midrule[\heavyrulewidth]
\multicolumn{7}{@{}l}{\textbf{Panel B: Short position}} \\
$\max h''/\overline{h''}$ & $\phantom{0}\phantom{-}1.5\phantom{0}$ & $\phantom{0}\phantom{-}2.0\phantom{0}$ & $\phantom{0}\phantom{-}3.0\phantom{0}$ & $\phantom{0}\phantom{-}3.7\phantom{0}$ & $\phantom{0}\phantom{-}3.8\phantom{0}$ & $\phantom{00}\phantom{-}1.9\phantom{0}$ \\
Sharpe ratio & $\phantom{0}\phantom{-}0.25$ & $\phantom{0}\phantom{-}0.23$ & $\phantom{0}\phantom{-}0.27$ & $\phantom{0}\phantom{-}0.28$ & $\phantom{0}\phantom{-}0.28$ & $\phantom{00}\phantom{-}0.41$ \\
Vol.-managed Sharpe ratio & $\phantom{0}\phantom{-}0.35$ & $\phantom{0}\phantom{-}0.32$ & $\phantom{0}\phantom{-}0.35$ & $\phantom{0}\phantom{-}0.36$ & $\phantom{0}\phantom{-}0.36$ & -- \\
Skewness & $\phantom{0}{-}7.36$ & $\phantom{0}{-}6.93$ & $\phantom{0}{-}7.35$ & $\phantom{0}{-}7.46$ & $\phantom{0}{-}7.46$ & $\phantom{00}{-}9.85$ \\
Excess kurtosis & $\phantom{-}67.2\phantom{0}$ & $\phantom{-}54.3\phantom{0}$ & $\phantom{-}60.7\phantom{0}$ & $\phantom{-}62.3\phantom{0}$ & $\phantom{-}62.3\phantom{0}$ & $\phantom{-}115.8\phantom{0}$ \\
Worst-five mean & $\phantom{0}{-}5.83$ & $\phantom{0}{-}6.63$ & $\phantom{0}{-}6.45$ & $\phantom{0}{-}6.36$ & $\phantom{0}{-}6.36$ & $\phantom{00}{-}4.09$ \\
\bottomrule
\end{tabular*}

\begin{tablenotes}\normalsize
\textit{Notes:} The table reports monthly out-of-sample performance under the
curvature cap \eqref{eq:curvature_cap}. The regularization parameter at each
retraining is identical to that of the baseline estimator and does not depend
on the curvature cap. The smallest cap considered is $\kappa=1.5$, since the
penalized estimator returns the null contract at $\kappa=1$. The restriction
binds at every retraining for caps of at most two. The maximum-to-average curvature ratio
is computed over the convexity grid and averaged across retrainings. Sharpe
ratios are annualized. Volatility management scales each walk-forward segment
by its training-window standard deviation. Skewness and excess kurtosis refer
to raw returns. Worst-five mean is the mean of the five lowest
volatility-managed returns. Dashes indicate statistics not reported. The
evaluation sample comprises 171 monthly holding periods from August 2009 to
December 2023.
\end{tablenotes}
\end{table}

We forecast squared realized variance $\mathrm{RV}_t^2$ by a heterogeneous
autoregression \citep{Corsi2009} on realized quarticity
\citep{BarndorffNielsenShephard2002} over the preceding one, three and twelve
months (one, two and four quarters), re-estimated on expanding windows ending
in the previous holding period. Nonpositive forecasts (53 monthly, no
quarterly) are replaced by the first percentile of $\mathrm{RV}_t^2$ over
the preceding holding periods. The
forecast $\widehat M_{4,t}$ has rank correlations of 0.48 (monthly) and 0.39
(quarterly) with $\mathrm{RV}_t^2$. We consider the regression
\begin{equation}\label{eq:fourth_moment_regression}
    \big(\Rscr_{t,t+1}(h)-\overline{\Rscr}(h)\big)^2
    =
    a_h + b\,L_{h,t}^2\,\widehat M_{4,t} + \varepsilon_{t+1}(h)
\end{equation}
for each contract and jointly with contract fixed effects, where
$\overline{\Rscr}(h)$ is the sample mean return. Returns are volatility-managed
with training-window standard deviations, each contract and its curvature
rescaled to the standard deviation of VIX. We use standard errors robust to serial and
cross-contract correlation \citep{DriscollKraay1998}, with
$\lceil T^{1/3}\rceil$ lags.

\begin{table}[!htbp]
\centering
\captionsetup{skip=4pt}
\setlength{\aboverulesep}{1pt}\setlength{\belowrulesep}{1pt}%
\caption{Fourth-moment forecasts and variance swap performance}
\label{tab:fourth_moment_full}
\AddToHookNext{env/tabular*/begin}{\normalsize\renewcommand{\arraystretch}{1.0}}%
\begin{tabular*}{\textwidth}{@{\extracolsep{\fill}}lccccccc@{}}
\toprule
& \multicolumn{2}{c}{Full sample} & \multicolumn{2}{c}{Excl.\ March 2020} & \multicolumn{3}{c}{Sharpe ratio by tercile} \\
\cmidrule(lr){2-3}\cmidrule(lr){4-5}\cmidrule(lr){6-8}
Strategy & Slope ($\times100$) & $R^2$ & Slope ($\times100$) & $R^2$ & Low & Middle & High \\
\midrule[\heavyrulewidth]
\multicolumn{8}{@{}l}{\textbf{Panel A: Monthly}} \\
OptVS (long) & $\phantom{0}\phantom{-}0.22\phantom{)}$ & $0.13$ & $\phantom{-}0.02\phantom{)}$ & $0.00$ & $\phantom{-}0.73$ & $1.02$ & $0.84$ \\
 & $\phantom{-}\phantom{0}\llap{(}0.08)$ &  & $\phantom{-}\llap{(}0.03)$ &  &  &  &  \\
OptVS (short) & $\phantom{0}\phantom{-}2.04\phantom{)}$ & $0.02$ & $\phantom{-}0.68\phantom{)}$ & $0.00$ & ${-}0.42$ & $3.56$ & $1.48$ \\
 & $\phantom{-}\phantom{0}\llap{(}0.08)$ &  & $\phantom{-}\llap{(}1.67)$ &  &  &  &  \\
VIX & $\phantom{0}{-}1.71\phantom{)}$ & $0.00$ & ${-}2.69\phantom{)}$ & $0.00$ & ${-}0.39$ & $1.65$ & $2.95$ \\
 & $\phantom{-}\phantom{0}\llap{(}1.96)$ &  & $\phantom{-}\llap{(}2.31)$ &  &  &  &  \\
SVIX & $\phantom{0}{-}0.54\phantom{)}$ & $0.00$ & ${-}1.20\phantom{)}$ & $0.00$ & ${-}0.39$ & $1.11$ & $2.17$ \\
 & $\phantom{-}\phantom{0}\llap{(}0.94)$ &  & $\phantom{-}\llap{(}1.15)$ &  &  &  &  \\
CR tuned & -- & -- & -- & -- & ${-}0.37$ & $1.78$ & $1.29$ \\
\midrule
Pooled & $\phantom{0}\phantom{-}0.24\phantom{)}$ & $0.00$ & $\phantom{-}0.02\phantom{)}$ & $0.00$ & -- & -- & -- \\
 & $\phantom{-}\phantom{0}\llap{(}0.09)$ &  & $\phantom{-}\llap{(}0.03)$ &  &  &  &  \\
\midrule[\heavyrulewidth]
\multicolumn{8}{@{}l}{\textbf{Panel B: Quarterly}} \\
OptVS (long) & $\phantom{0}\phantom{-}5.45\phantom{)}$ & $0.21$ & ${-}0.01\phantom{)}$ & $0.02$ & $\phantom{-}0.43$ & $0.37$ & $0.40$ \\
 & $\phantom{-}\phantom{0}\llap{(}2.69)$ &  & $\phantom{-}\llap{(}0.00)$ &  &  &  &  \\
OptVS (short) & $\phantom{0}\phantom{-}0.39\phantom{)}$ & $0.00$ & $\phantom{-}0.21\phantom{)}$ & $0.00$ & ${-}0.20$ & $0.91$ & $1.75$ \\
 & $\phantom{-}\phantom{0}\llap{(}0.52)$ &  & $\phantom{-}\llap{(}0.34)$ &  &  &  &  \\
VIX & $\phantom{-}11.82\phantom{)}$ & $0.02$ & $\phantom{-}5.12\phantom{)}$ & $0.01$ & ${-}0.20$ & $1.35$ & $1.34$ \\
 & $\phantom{-}\phantom{0}\llap{(}9.10)$ &  & $\phantom{-}\llap{(}3.71)$ &  &  &  &  \\
SVIX & $\phantom{0}{-}0.52\phantom{)}$ & $0.00$ & ${-}0.68\phantom{)}$ & $0.00$ & ${-}0.23$ & $0.97$ & $2.42$ \\
 & $\phantom{-}\phantom{0}\llap{(}1.03)$ &  & $\phantom{-}\llap{(}0.93)$ &  &  &  &  \\
CR tuned & -- & -- & -- & -- & ${-}0.27$ & $0.73$ & $0.30$ \\
\midrule
Pooled & $\phantom{0}\phantom{-}3.11\phantom{)}$ & $0.06$ & $\phantom{-}0.08\phantom{)}$ & $0.00$ & -- & -- & -- \\
 & $\phantom{-}\phantom{0}\llap{(}1.91)$ &  & $\phantom{-}\llap{(}0.15)$ &  &  &  &  \\
\bottomrule
\end{tabular*}

\begin{tablenotes}\normalsize
\textit{Notes:} Estimates of regression \eqref{eq:fourth_moment_regression}
and annualized Sharpe ratios across terciles of the forecast fourth moment.
Slopes and Driscoll--Kraay standard errors (in parentheses) are multiplied by
100. Pooled regressions include contract fixed effects and report
within-contract $R^2$. The restricted sample excludes the holding period
starting on March 20, 2020. This holding period is particularly influential
in the regression for monthly short OptVS, accounting for the unusually
small full-sample standard error. Sharpe ratios use volatility-managed
returns, with VIX, SVIX and CR tuned short. Dashes indicate results not
reported or not applicable. Sample: 171 monthly and 58 quarterly holding
periods, August 2009 to December 2023 (684 and 232 observations in the
pooled full-sample regressions).
\end{tablenotes}
\end{table}
\clearpage
\phantomsection\label{appendix_subsec:robustness}
\paragraph*{Robustness to estimation and investment criteria}\mbox{}

\begin{table}[!h]
\centering
\captionsetup{skip=4pt}
\setlength{\aboverulesep}{1pt}\setlength{\belowrulesep}{1pt}%
\caption{Sensitivity to the effective-dimension target}
\label{tab:effective_dimension_target}
\AddToHookNext{env/tabular/begin}{\normalsize\renewcommand{\arraystretch}{1.0}}%
\begin{tabular}{@{}lccc@{}}
\toprule
& \multicolumn{3}{c}{Effective-dimension target} \\
\cmidrule(lr){2-4}
Statistic & \makebox[6.5em]{$\tfrac12 T^{1/3}$} & \makebox[6.5em]{$T^{1/3}$ (baseline)} & \makebox[6.5em]{$2\,T^{1/3}$} \\
\midrule[\heavyrulewidth]
\multicolumn{4}{@{}l}{\textbf{Panel A: Monthly}} \\
$\widehat{\mathcal N}_T$ & $3.40$ & $6.80$ & $13.59$ \\
$\widehat\lambda_T$ & $9\times10^{-5}$ & $5\times10^{-6}$ & $\phantom{9\times}10^{-7}$ \\
\midrule
\multicolumn{4}{@{}l}{\textbf{Long position}} \\
In-sample Sharpe ratio & $0.53$ & $0.67$ & $\phantom{0}1.12$ \\
Out-of-sample Sharpe ratio & $0.68$ & $0.81$ & $\phantom{0}1.12$ \\
\midrule
\multicolumn{4}{@{}l}{\textbf{Short position}} \\
In-sample Sharpe ratio & $0.78$ & $0.96$ & $\phantom{0}1.31$ \\
Out-of-sample Sharpe ratio & $0.49$ & $0.28$ & $\phantom{0}0.19$ \\
\midrule[\heavyrulewidth]
\multicolumn{4}{@{}l}{\textbf{Panel B: Quarterly}} \\
$\widehat{\mathcal N}_T$ & $2.37$ & $4.73$ & $\phantom{0}9.47$ \\
$\widehat\lambda_T$ & $8\times10^{-4}$ & $\phantom{9\times}10^{-4}$ & $3\times10^{-6}$ \\
\midrule
\multicolumn{4}{@{}l}{\textbf{Long position}} \\
In-sample Sharpe ratio & $0.24$ & $0.29$ & $\phantom{0}0.77$ \\
Out-of-sample Sharpe ratio & $0.17$ & $0.25$ & $\phantom{0}0.51$ \\
\midrule
\multicolumn{4}{@{}l}{\textbf{Short position}} \\
In-sample Sharpe ratio & $0.53$ & $0.72$ & $\phantom{0}1.22$ \\
Out-of-sample Sharpe ratio & $0.49$ & $0.43$ & $\phantom{0}0.63$ \\
\bottomrule
\end{tabular}

\begin{tablenotes}\normalsize
\textit{Notes:} The table reports annualized Sharpe ratios under alternative
effective-dimension targets. The effective dimension and corresponding
regularization parameter are reported for the full sample of 314 monthly and
106 quarterly holding periods. Regularization parameters are recomputed at
each retraining. The out-of-sample evaluation comprises 171 monthly and 58
quarterly holding periods from August 2009 to December 2023.
\end{tablenotes}
\end{table}

We select the regularization parameter by chronological cross-validation
using the empirical projection loss. Following an initial five-year estimation
window, we construct ten consecutive validation folds, fitting the contract on
all observations preceding each fold. We minimize the average squared
deviation of the validation payoffs from one over $\lambda\in[10^{-5},10]$,
using 100 trials of the tree-structured Parzen estimator
\citep{BergstraBardenetBengioKegl2011} implemented in \texttt{Optuna}
\citep{akiba2019optuna} with a fixed seed. The estimator is subsequently
refitted on the full training window at the selected parameter.

\begin{table}[!ht]
\centering
\captionsetup{skip=4pt}
\setlength{\aboverulesep}{1pt}\setlength{\belowrulesep}{1pt}%
\caption{Regularization choice and out-of-sample performance}
\label{tab:regularization}
\AddToHookNext{env/tabular*/begin}{\normalsize\renewcommand{\arraystretch}{1.0}}%
\begin{tabular*}{\textwidth}{@{\extracolsep{\fill}}lcccc@{}}
\toprule
& \multicolumn{2}{c}{Monthly} & \multicolumn{2}{c}{Quarterly} \\
\cmidrule(lr){2-3}\cmidrule(lr){4-5}
Statistic & Long & Short & Long & Short \\
\midrule[\heavyrulewidth]
\multicolumn{5}{@{}l}{\textbf{Panel A: Effective-dimension rule (baseline)}} \\
Median $\lambda$ & \multicolumn{2}{c}{$8\times10^{-6}$} & \multicolumn{2}{c}{$10^{-4}$} \\
Range & \multicolumn{2}{c}{$[5\times10^{-6},\,3\times10^{-5}]$} & \multicolumn{2}{c}{$[10^{-4},\,4\times10^{-4}]$} \\
Sharpe ratio & $0.81$ & $0.28$ & $\phantom{-}0.25$ & $0.43$ \\
\midrule[\heavyrulewidth]
\multicolumn{5}{@{}l}{\textbf{Panel B: Cross-validation}} \\
Median $\lambda$ & $5\times10^{-5}$ & $8\times10^{-4}$ & $10^{1}$ & $8\times10^{-3}$ \\
Range & $[10^{-5},\,2]$ & $[6\times10^{-4},\,10^{-3}]$ & $[9,\,10]$ & $[4\times10^{-3},\,3\times10^{-2}]$ \\
Sharpe ratio & $0.65$ & $0.53$ & ${-}0.07$ & $0.51$ \\
\midrule[\heavyrulewidth]
\multicolumn{5}{@{}l}{\textbf{Panel C: Sharpe ratios under alternative regularization choices}} \\
$\lambda=10^{-5}$ & $0.79$ & $0.35$ & $\phantom{-}0.52$ & $0.68$ \\
$\lambda=10^{-4}$ & $0.70$ & $0.53$ & $\phantom{-}0.22$ & $0.51$ \\
$\lambda=10^{-3}$ & $0.60$ & $0.62$ & $\phantom{-}0.05$ & $0.56$ \\
$\lambda=10^{-2}$ & $0.55$ & $0.67$ & ${-}0.25$ & $0.62$ \\
$\lambda=T^{-1/2}$ & $0.58$ & $0.65$ & ${-}0.21$ & $0.60$ \\
\bottomrule
\end{tabular*}

\begin{tablenotes}\normalsize
\textit{Notes:} Regularization parameters are summarized by their median and
range across fifteen annual retrainings. The effective-dimension rule selects
the same parameter for both positions. Cross-validation searches over
$[10^{-5},10]$. Sharpe ratios are annualized and out of sample. Sample: 171
monthly and 58 quarterly holding periods, August 2009 to December 2023.
\end{tablenotes}
\end{table}

\FloatBarrier
We also examine regularization under the ridge normalization of
\citet{kelly2026large}, described in
Appendix~\ref{appendix_subsec:regularization_by_effective_dimension}. We repeat
the out-of-sample exercise for twelve normalized penalty values
$z_{\mathrm{eff}}$ between $10^{-5}$ and $3$, recomputing the corresponding
regularization parameter at each retraining. The monthly and quarterly long
contracts earn positive Sharpe ratios throughout, ranging from $0.64$ to $1.14$
and from $0.23$ to $0.56$, respectively, with maxima at normalized penalties of
$0.01$ and $0.03$. The corresponding ranges for the short contracts are
$0.07$--$0.43$ and $0.24$--$0.73$, with maxima at $3$ and $0.01$.

For the expected-shortfall estimator \eqref{eq:es_problem} of
Section~\ref{sec:nonparametric_estimation_and_recovery}, we set $\alpha=0.9$
and select the regularization parameter by chronological cross-validation over
$[10^{-9},10^{-2}]$, maximizing the ratio of the mean to the expected
shortfall of the pooled validation payoffs. The selected parameters range from
$10^{-9}$ to $10^{-3}$; lowering the lower bound of the search interval to
$10^{-12}$ yields a monthly long Sharpe ratio of $0.81$. Panel~C of
Table~\ref{tab:robustness_designs} reports the out-of-sample results.

\FloatBarrier
\section{Simulation study in a Black--Scholes economy}
\label{appendix:monte_carlo_study}

We examine the finite-sample recovery of the population-optimal
payoff in a Black--Scholes economy and assess the statistical gains
from imposing convexity. To obtain an analytically tractable
population benchmark, we augment the investment opportunity set of
Section~\ref{subsec:tradable_generalized_variance_swaps} with an
unrestricted position in the forward.

\subsection{Population-optimal payoff}
\label{appendix_subsec:attainable_benchmark}

\noindent\textit{Investment opportunity set.}\quad
Consider a single hedging interval, $n_R(t)=1$, with
$r_{t,1}=F_{t+1}/F_t$ and $\pi^R_{t,1}=r_{t,1}-1$.
A contract $h\colon(0,\infty)\to\mathbb{R}$ is admissible if it is
twice continuously differentiable and convex, with $h(r_{t,1})$
square integrable under $\Pbb$ and integrable under $\Qbb_{t+1}$.
We also assume that $r_{t,1}$ is square integrable under $\Pbb$. Since $r_{t,0}=1$, the dynamic hedge in
\eqref{eq:variance_swap} vanishes. With options available at all
strikes, \eqref{eq:options_1} and the identity
$\Ebb_t^{\Qbb_{t+1}}[\pi^R_{t,1}]=0$ yield
\begin{equation}\label{eq:bs_swap_claim}
    Z_{t,t+1}(h)
    =
    h(r_{t,1})
    -\Ebb_t^{\Qbb_{t+1}}[h(r_{t,1})]
    -h'(1)\,\pi^R_{t,1}.
\end{equation}
Combining a short variance swap with a position of $\upsilon$
units in the forward gives
\begin{equation*}
    -Z_{t,t+1}(h)+\upsilon\,\pi^R_{t,1}
    =
    \Ebb_t^{\Qbb_{t+1}}[\check h(r_{t,1})]
    -\check h(r_{t,1}),
\end{equation*}
where
\begin{equation*}
    \check h(x)
    =
    h(x)-\{h'(1)+\upsilon\}(x-1).
\end{equation*}
Conversely, every admissible convex claim $h(r_{t,1})$ can be
sold at its forward price by combining the short swap with
$\upsilon=-h'(1)$. The augmented opportunity set thus comprises
precisely the zero-cost short positions in admissible convex
claims on the forward return. Henceforth, $h$ denotes the claim
contract, whose discretized payoff is
\begin{equation}\label{eq:bs_augmented_grid}
    \Rscr_{t,t+1}(h)
    =
    -h'(1)\,\pi^R_{t,1}
    -\sum_{j=1}^{n_K(t)}
    h''(m_{t,j})\,w_{t,j}\,\pi^O_{t,j}.
\end{equation}

\medskip\noindent\textit{Population characterization.}\quad
Let $M_{t,t+1}$ denote the stochastic discount factor for payoffs
in units of the forward, satisfying
\begin{equation*}
    \Ebb_t^{\Qbb_{t+1}}[Y]
    =
    \Ebb_t^\Pbb[M_{t,t+1}Y],
    \qquad
    \Ebb_t^\Pbb[M_{t,t+1}]=1.
\end{equation*}
Suppose that the returns $r_{t,1}$ are independent and identically
distributed under $\Pbb$, independent of $\Gscr_t$, and that
\begin{equation*}
    \Ebb^\Pbb[M_{t,t+1}\mid\Gscr_t,r_{t,1}]
    =
    M(r_{t,1})
\end{equation*}
for a time-invariant function $M$.

\begin{proposition}[Population-optimal payoff]
\label{prop:bs_optimal_payoff}
Suppose that $M$ is admissible and $M(r_{t,1})$ is not almost surely
constant. Define
\begin{equation*}
    \rho=\frac{1}{\Ebb^\Pbb[M(r_{t,1})^2]}.
\end{equation*}
The population-optimal payoff in the augmented opportunity set
is attained by
\begin{equation}\label{eq:bs_optimal_contract}
    h^\star(x)=\rho\,M(x)+c,
    \qquad
    \upsilon^\star=-\rho\,M'(1),
    \qquad
    \Rscr^\star_{t,t+1}=1-\rho\,M(r_{t,1}),
\end{equation}
for any $c\in\mathbb{R}$. Furthermore,
\begin{equation*}
    \Ecal^\star=\frac{\rho}{2},
    \qquad
    \mathrm{SR}_{\max}^2
    =
    \frac{1}{\rho}-1
    =
    \Vbb^\Pbb[M(r_{t,1})].
\end{equation*}
\end{proposition}

\begin{proof}
Every square-integrable zero-cost payoff $f(r_{t,1})$ satisfies
\begin{equation*}
    \Ebb^\Pbb[M(r_{t,1})f(r_{t,1})]=0.
\end{equation*}
Since $\Ebb^\Pbb[M(r_{t,1})]=1$, the payoff
$1-\rho M(r_{t,1})$ has zero cost. Consequently,
\begin{equation*}
    \Ebb^\Pbb[(1-f(r_{t,1}))^2]
    =
    \rho+
    \Ebb^\Pbb\left[
        \left(f(r_{t,1})-1+\rho M(r_{t,1})\right)^2
    \right].
\end{equation*}
By admissibility of $M$, the minimum is attained by selling the
claim $\rho M(r_{t,1})$, whose forward price is one.
The optimal forward position follows from
$\upsilon^\star=-h^{\star\prime}(1)$.
The expression for the maximal Sharpe ratio follows from
\eqref{eq:projection_sharpe_identity}.
\end{proof}

The augmented opportunity set therefore attains the
Hansen--Jagannathan bound \citep{Hansen1991} for claims on the forward return.
If the return distribution has full support on $(0,\infty)$,
the short variance swap alone attains this bound only if
$M'(1)=0$.

\medskip\noindent\textit{Black--Scholes economy.}\quad
Consider a holding period of length $\Delta$, with drift $\mu$,
volatility $\sigma$, and a zero interest rate. Under $\Pbb$,
\begin{equation*}
    r_{t,1}
    =
    \exp\left\{
        \left(\mu-\frac{\sigma^2}{2}\right)\Delta
        +\sigma\sqrt{\Delta}\,z_{t+1}
    \right\},
\end{equation*}
where the $z_{t+1}$ are independent standard normal random
variables, independent of $\Gscr_t$.
The stochastic discount factor is
\begin{equation*}
    M_{t,t+1}
    =
    \exp\left\{
        -\frac{\mu}{\sigma}\sqrt{\Delta}\,z_{t+1}
        -\frac{\mu^2\Delta}{2\sigma^2}
    \right\}.
\end{equation*}
Expressing it as a function of the forward return gives
\begin{equation}\label{eq:bs_sdf}
    M(x)=A_\Delta\,x^{-\mu/\sigma^2},
    \qquad
    A_\Delta
    \isdef
    \exp\left(
        \frac{\mu(\mu-\sigma^2)}{2\sigma^2}\Delta
    \right).
\end{equation}
For $\mu>0$, $M$ is admissible and strictly convex.
The proposition therefore applies with
\begin{equation*}
    \rho=\exp\left(-\frac{\mu^2\Delta}{\sigma^2}\right).
\end{equation*}
Under the parametrization of
Appendix~\ref{appendix_subsec:simulation_design},
$\mu/\sigma^2=2$, so that the optimal contract has curvature
\begin{equation*}
    (h^{\star})''(m)=6\rho A_\Delta\,m^{-4}
\end{equation*}
and a long forward position of
$\upsilon^\star=2\rho A_\Delta$.

\subsection{Simulation design}
\label{appendix_subsec:simulation_design}

\noindent\textit{Data-generating process.}\quad
In the Black--Scholes economy specified above, we set the holding
period to $\Delta=1/12$, the annualized drift to $\mu=0.08$, the
volatility to $\sigma=0.20$, and the interest rate to zero.
Option prices are computed at $30$ equally spaced forward-moneyness
points on $[0.95,1.05]$, common to all holding periods.
For each sample size $T\in\{100,500,1000\}$, we generate $1{,}000$
independent samples.

\medskip\noindent\textit{Estimation.}\quad
We employ the Mat\'ern-$7/2$ kernel with the median pairwise distance
lengthscale described in Appendix~\ref{appendix_subsec:rkhs_specification}
and select the regularization parameter by the effective-dimension
rule of Section~\ref{subsec:payoff_recovery}.
Convexity is imposed at the $30$ option-moneyness points, with
trapezoidal quadrature used to approximate the option integral.
Since the payoff in \eqref{eq:bs_augmented_grid} depends on the
contract function only through its slope at unity and its curvature
at the listed strikes, the finite-dimensional representation of
Theorem~\ref{thm:finite_dimensional_representation} reduces to the
span of the $31$ derivative representers
$\phi'(1),\phi''(m_1),\ldots,\phi''(m_{30})$.
For comparison, we also estimate the contract without imposing
convexity, using the same regularization parameter.

\medskip\noindent\textit{Payoff recovery.}\quad
We evaluate recovery through the population mean squared payoff error
\begin{equation*}
    \Ebb^\Pbb\left[
        \left(\Rscr_{t,t+1}(\widehat h)-\Rscr^\star_{t,t+1}\right)^2
    \right]
    =
    2\{\Ecal(\widehat h)-\Ecal^\star\},
\end{equation*}
computed exactly using the lognormal moments of the forward and option
returns. To examine recovery across return states, we additionally
compare the estimated projection residual
$1-\Rscr_{t,t+1}(\widehat h)$ with its population counterpart
$\rho M(x)$, where $x=r_{t,1}$.
Both functions are normalized to have unit mean over $52$ equally
spaced midpoint grid points on $[0.95,1.05]$.

\subsection{Simulation results}
\label{appendix_subsec:results}

\noindent\textit{Payoff recovery.}\quad
The results in Table~\ref{tab:bs_payoff_error} demonstrate that the
proposed estimator recovers the population-optimal payoff increasingly
accurately as the sample size grows. The estimation problem is
challenging in small samples, but with $500$ observations the mean
payoff error is already substantially below that associated with
holding no position. Convexity contributes considerably to this
improvement by restricting the admissible contract functions, with
its benefits evident across all sample sizes.

\begin{table}[!htbp]
\centering
\caption{Payoff errors in the Black--Scholes economy}
\label{tab:bs_payoff_error}
\AddToHookNext{env/tabular*/begin}{\normalsize\setlength{\tabcolsep}{5pt}}%
\begin{tabular*}{\textwidth}{@{\extracolsep{\fill}}lrrrrrrr@{}}
\toprule
& \multicolumn{3}{c}{Mean} & \multicolumn{3}{c}{Median} & Convex \\
\cmidrule(lr){2-4}\cmidrule(lr){5-7}
$T$ & Unconstrained & Convex & Reduction & Unconstrained & Convex & Reduction & smaller \\
\midrule
100   & 62.9 & 40.8 & 35.1\% & 37.2 & 14.7 & 60.5\% & 94.1\% \\
500   & 16.4 &  6.0 & 63.6\% & 13.9 &  2.9 & 79.0\% & 100.0\% \\
1,000 &  9.6 &  2.4 & 74.7\% &  8.6 &  1.4 & 84.1\% & 100.0\% \\
\bottomrule
\end{tabular*}

\begin{tablenotes}\normalsize
\textit{Notes:} The table shows the mean and the median across $1{,}000$
simulated samples of the payoff error
$\Ebb^\Pbb[(\Rscr_{t,t+1}(\widehat h)-\Rscr^\star_{t,t+1})^2]$,
in units of $10^{-3}$, for the estimator
\eqref{eq:relaxed_empirical_problem} with convexity imposed at the
$30$ strikes (Convex) and without it (Unconstrained).
Both use the same $\lambda$, set by the rule
\eqref{eq:effective_dimension_rule}. Reduction is one minus the
ratio of the convex to the unconstrained statistic, computed before
rounding. Convex smaller is the share of samples in which the convex
error is below the unconstrained error in the same sample.
The error of the zero payoff is $1-\rho=13.2\times10^{-3}$.
The error includes the approximation error from spanning
$\Rscr^\star_{t,t+1}$ with $30$ strikes on $[0.95,1.05]$, which does
not vanish as $T$ grows. The design is described in
Appendix~\ref{appendix:monte_carlo_study}.
\end{tablenotes}
\end{table}

\begin{figure}[!htbp]
\centering
\begin{subfigure}[t]{0.49\textwidth}
    \includegraphics[width=\linewidth]{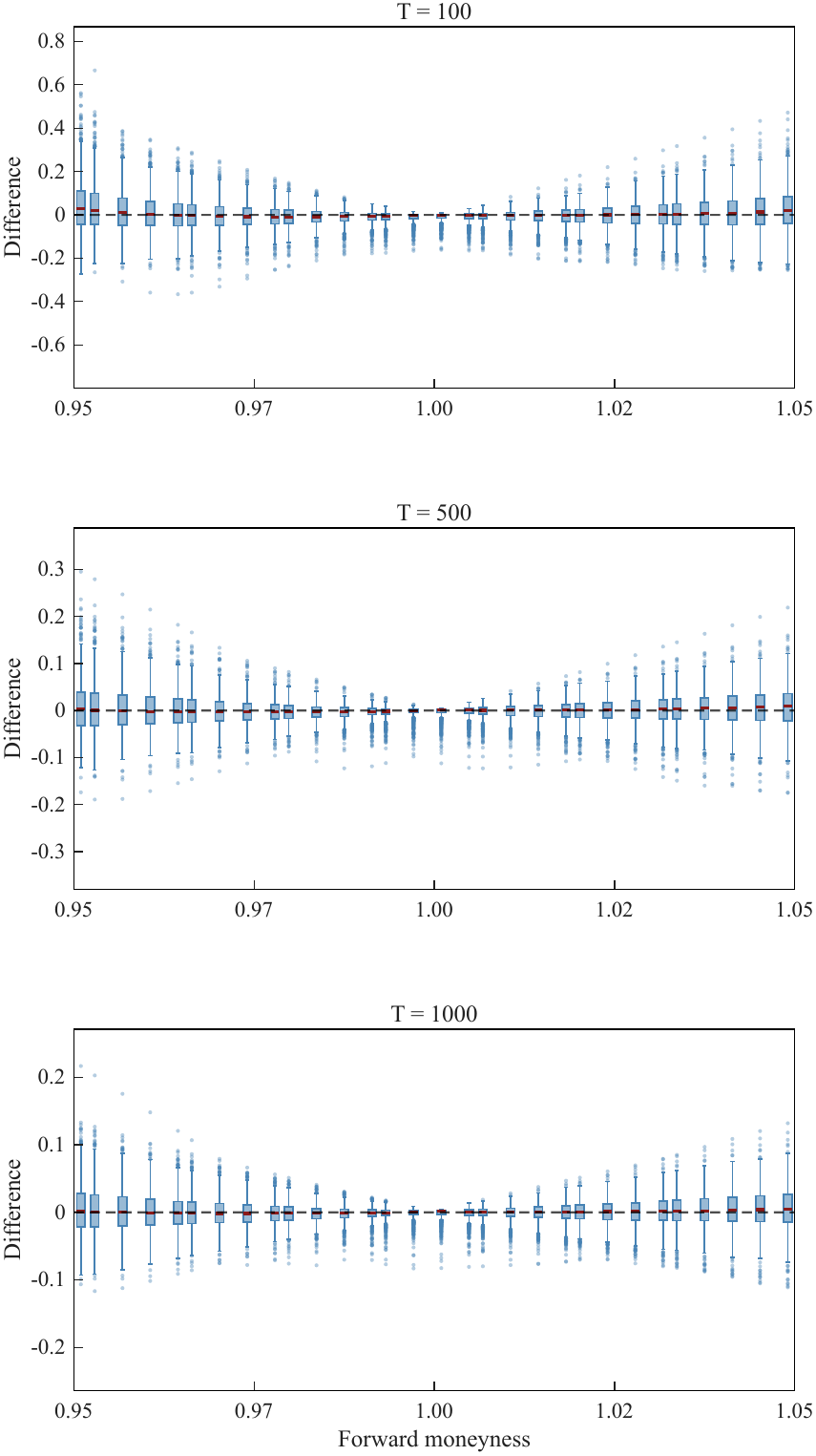}
    \caption{Convex estimator}
\end{subfigure}\hfill
\begin{subfigure}[t]{0.49\textwidth}
    \includegraphics[width=\linewidth]{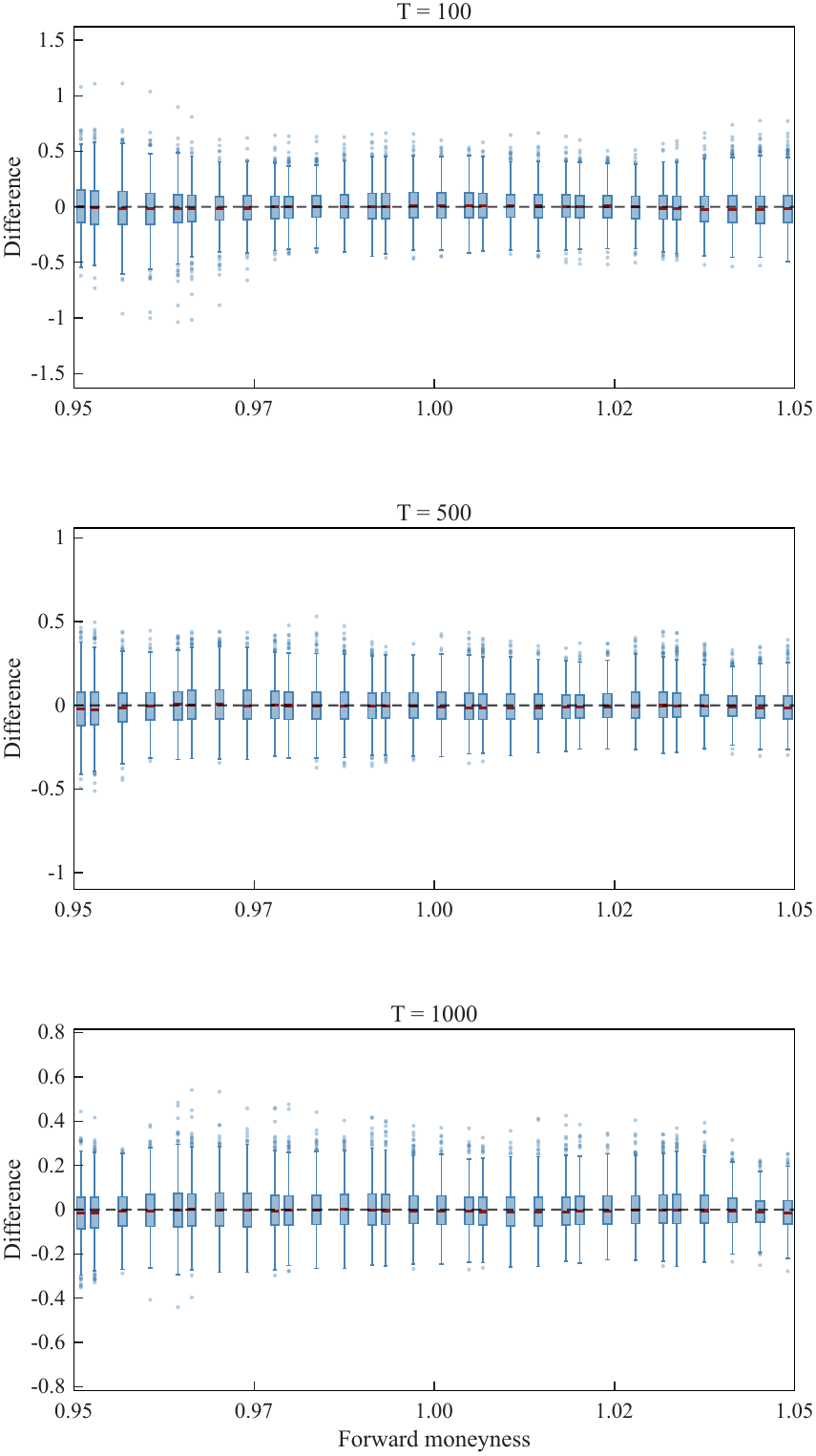}
    \caption{Unconstrained estimator}
\end{subfigure}
\caption{\textbf{Pointwise recovery of the projection residual in
the Black--Scholes economy.} The figure shows boxplots, across
$1{,}000$ simulated samples, of the pointwise differences between
the estimated projection residual $1-\Rscr_{t,t+1}(\widehat h)$
and its population counterpart $\rho M(x)$ as functions of the
realized forward return $x$, for $T=100$, $500$ and $1{,}000$
from top to bottom. Both functions are normalized to have unit
mean over $52$ equally spaced midpoint grid points on
$[0.95,1.05]$ before computing the differences. Panel (a) imposes
convexity at the $30$ strikes and panel (b) does not, with the
same $\lambda$, set by the rule
\eqref{eq:effective_dimension_rule}. Vertical scales differ
across panels.}
\label{fig:bs_recovery}
\end{figure}

\medskip\noindent\textit{Pointwise recovery.}\quad
Figure~\ref{fig:bs_recovery} demonstrates the accuracy with which
the proposed estimator recovers the shape of the population
projection residual. Even at the smallest sample size, the median
errors are close to zero throughout the moneyness domain, with
particularly precise recovery near the forward. The dispersion
decreases markedly with sample size. The substantially wider
distribution of errors in the absence of convexity illustrates
the statistical value of incorporating this restriction into
the estimation procedure.

\medskip\noindent\textit{Scope of the experiment.}\quad
The experiment concerns an augmented investment opportunity set
with a single hedging interval and an unrestricted forward
position, as described in
Appendix~\ref{appendix_subsec:attainable_benchmark}.
The payoff error incorporates a nonvanishing approximation error
due to the finite strike grid, while the normalized pointwise
errors characterize local shape recovery rather than recovery
of the level or tail behavior of the projection residual.


\section{Sharpe ratios and tail-risk bounds}\label{appendix:proofs_and_derivations}

This section contains the proofs of Proposition~\ref{prop:population_projection},
Proposition~\ref{prop:second_moment} and Corollary~\ref{cor:variance_bound}
of the main text.

\begin{proof}[Proof of Proposition~\ref{prop:population_projection}]
For any $h\in\Fcal$, the payoff
$\Rscr_{t,t+1}(h)\in\Pscr_\Fcal$. By the definition of
$\Rscr^\star_{t,t+1}$ as the metric projection of $1$ onto
$\overline{\Pscr_\Fcal}$, see
\eqref{eq:payoff_projection_target}, the projection theorem in
Hilbert spaces\footnote{See \citet[Theorem~3.16]{Bauschke2017}.} gives
\begin{equation}\label{eq:payoff_projection_inequality}
    \left\langle
    1-\Rscr^\star_{t,t+1},
    \Rscr_{t,t+1}(h)-\Rscr^\star_{t,t+1}
    \right\rangle_{L^2_\Pbb}
    \; \leq \; 0.
\end{equation}
Expanding the population loss around $\Rscr^\star_{t,t+1}$ and using
\eqref{eq:payoff_projection_inequality},
\begin{align*}
    \Ecal(h)
    =
    \tfrac{1}{2}
    \left\|1-\Rscr_{t,t+1}(h)\right\|_{L^2_\Pbb}^2
    &=
    \tfrac{1}{2}
    \left\|1-\Rscr^\star_{t,t+1}\right\|_{L^2_\Pbb}^2
    -
    \left\langle
    1-\Rscr^\star_{t,t+1},
    \Rscr_{t,t+1}(h)-\Rscr^\star_{t,t+1}
    \right\rangle_{L^2_\Pbb}
    \\
    &\qquad
    +
    \tfrac{1}{2}
    \left\|
    \Rscr_{t,t+1}(h)-\Rscr^\star_{t,t+1}
    \right\|_{L^2_\Pbb}^2
    \\
    &\geq
    \tfrac{1}{2}
    \left\|1-\Rscr^\star_{t,t+1}\right\|_{L^2_\Pbb}^2
    +
    \tfrac{1}{2}
    \left\|
    \Rscr_{t,t+1}(h)-\Rscr^\star_{t,t+1}
    \right\|_{L^2_\Pbb}^2.
\end{align*}
Rearranging and using the definition of $\Ecal^\star$ gives
\eqref{eq:main_projection_inequality}. Since $\overline{\Pscr_\Fcal}$ is a closed convex cone, the projection
residual is orthogonal to the projected payoff,
\begin{equation*}
    \left\langle
    1-\Rscr^\star_{t,t+1},
    \Rscr^\star_{t,t+1}
    \right\rangle_{L^2_\Pbb}
    =0.
\end{equation*}
Hence,
\begin{equation*}
    \Ebb^\Pbb[\Rscr^\star_{t,t+1}]
    =
    \Ebb^\Pbb[(\Rscr^\star_{t,t+1})^2],
    \qquad
    \Ebb^\Pbb[\Rscr^\star_{t,t+1}]
    =
    1-2\Ecal^\star.
\end{equation*}
It follows that
\begin{equation}\label{eq:sr_projection_derivation}
    \mathrm{SR}^2(\Rscr_{t,t+1}^\star)
    =
    \frac{\Ebb^\Pbb[\Rscr^\star_{t,t+1}]^2}
    {\Vbb^\Pbb[\Rscr^\star_{t,t+1}]}
    =
    \frac{\Ebb^\Pbb[\Rscr^\star_{t,t+1}]}
    {1-\Ebb^\Pbb[\Rscr^\star_{t,t+1}]}
    =
    \frac{1}{2\Ecal^\star}-1.
\end{equation}
It remains to verify the maximum-Sharpe claim. Let
$\Rscr\in\overline{\Pscr_\Fcal}$ be nondegenerate. The projection
inequality \eqref{eq:payoff_projection_inequality}, together with the orthogonality above, gives
\begin{equation*}
    \Ebb^\Pbb[\Rscr] \; 
    \leq \; 
    \Ebb^\Pbb[\Rscr^\star_{t,t+1}\Rscr].
\end{equation*}
Therefore,
\begin{equation*}
    \left(
    1-\Ebb^\Pbb[\Rscr^\star_{t,t+1}]
    \right)
    \Ebb^\Pbb[\Rscr] \; 
    \leq \; 
    \operatorname{Cov}^\Pbb
    \left(
    \Rscr^\star_{t,t+1},\Rscr
    \right).
\end{equation*}
If $\Ebb^\Pbb[\Rscr]\geq0$, the Cauchy--Schwarz inequality yields
\begin{equation*}
    \mathrm{SR}(\Rscr) \; 
    \leq \; 
    \frac{
    \sqrt{\Vbb^\Pbb[\Rscr^\star_{t,t+1}]}
    }{
    1-\Ebb^\Pbb[\Rscr^\star_{t,t+1}]
    } \; 
    = \; 
    \mathrm{SR}(\Rscr^\star_{t,t+1}),
\end{equation*}
where the equality uses
$ \Ebb^\Pbb[\Rscr^\star_{t,t+1}]
=
\Ebb^\Pbb[(\Rscr^\star_{t,t+1})^2]$.
If $\Ebb^\Pbb[\Rscr]<0$, then
$\mathrm{SR}(\Rscr)<0<\mathrm{SR}(\Rscr^\star_{t,t+1})$.
Thus $\Rscr^\star_{t,t+1}$ maximizes the Sharpe ratio over the
nondegenerate payoffs in $\overline{\Pscr_\Fcal}$. Finally, since $\Pscr_\Fcal$ is dense in
$\overline{\Pscr_\Fcal}$ and the Sharpe ratio is continuous in the
$L^2_\Pbb$ norm at a nondegenerate payoff, the same value is the
supremum over $\Pscr_\Fcal$.
\end{proof}

\begin{proof}[Proof of Proposition~\ref{prop:second_moment}]
Convexity of $h$ implies that the continuous and jump components of
$\mathrm{ID}_{t,t+1}^h(X)$ are nonnegative. At every jump time
$s\in(t,t+1]$, Taylor's theorem with Lagrange remainder gives
\begin{equation*}
    h(X_s)-h(X_{s-})-h'(X_{s-})\Delta X_s
    =
    \frac{1}{2}h''(\xi_s)(\Delta X_s)^2
    \leq
    \frac{L_h}{2}(\Delta X_s)^2
\end{equation*}
for some $\xi_s$ between $X_{s-}$ and $X_s$. Together with
$0\leq h''(X_s)\leq L_h$ and
$[X,X]_s=[X,X]^c_s+\sum_{u\leq s}(\Delta X_u)^2$, this proves
\eqref{eq:ID_pathwise_bound_main}. Hence
\begin{equation*}
    \Ebb_t^\Pbb[\mathrm{ID}_{t,t+1}^h(X)^2]
    \leq
    \frac{L_h^2}{4}\,
    \Ebb_t^\Pbb\!\left[
        \big([X,X]_{t+1}-[X,X]_t\big)^2
    \right].
\end{equation*}
Since $B$ is continuous and of finite variation, $[X,X]=[N,N]$.
By the lower side of the Burkholder--Davis--Gundy inequality with $p=4$, see
\citet[Theorem~IV.48]{protter2005stochastic}, and Doob's $L^4$ maximal
inequality, see \citet[Theorem~II.1.7]{revuz1999continuous},\footnote{The corresponding conditional inequalities follow by applying the unconditional inequalities to $\mathbbm{1}_A(N_s-N_t)$ for events $A\in\Gscr_t$ on which the conditional fourth moment of $N_{t+1}$ is bounded, and using the defining property of conditional expectation.}
there exists a universal constant $C_1>0$ such that
\begin{equation*}
    \Ebb_t^\Pbb\!\left[
        \big([N,N]_{t+1}-[N,N]_t\big)^2
    \right] 
    \; 
    \leq \; 
    C_1 \, \Ebb_t^\Pbb\!\left[
        \sup_{t\leq s\leq t+1}|N_s|^4
    \right] \; 
    \leq \; 
    C_1\left(\frac{4}{3}\right)^4\,\Ebb_t^\Pbb[N_{t+1}^4].
\end{equation*}
Absorbing the constants into a universal $C>0$ gives
\eqref{eq:bdg_bound}.
\end{proof}

\begin{proof}[Proof of Corollary~\ref{cor:variance_bound}]
Since the time-$t$ swap price is $\Gscr_t$-measurable, using
$N_{t+1}=(X_{t+1}-1)-B_{t+1}$ and
$|a-b|^4\leq8(a^4+b^4)$,
\begin{align*}
    \Vbb_t^\Pbb[\Rscr_{t,t+1}(h)] \;
    &= \;
    \Vbb_t^\Pbb[\mathrm{ID}_{t,t+1}^h(X)] \; 
    \leq \; 
    \Ebb_t^\Pbb[\mathrm{ID}_{t,t+1}^h(X)^2] \;
    \\[5pt]
    &\leq \; 
    \frac{C L_h^2}{4}\,\Ebb_t^\Pbb[N_{t+1}^4] \; 
    \leq \;  
    2C L_h^2
    \left\{
        \Ebb_t^\Pbb[(X_{t+1}-1)^4]
        +
        \Ebb_t^\Pbb[B_{t+1}^4]
    \right\}.
\end{align*}
This proves \eqref{eq:variance_load}. Under the stated sign and
nondegeneracy conditions, \eqref{eq:sr_lower_OA} follows immediately
from the definition of $\mathrm{SR}_t$.
\end{proof}

\begin{remark}[Martingale case]\label{rem:moments}
If $B\equiv0$ on $[t,t+1]$, then $N_{t+1}=X_{t+1}-1$, and
Proposition~\ref{prop:second_moment} gives
\begin{equation*}
    \Vbb_t^\Pbb[\Rscr_{t,t+1}(h)] \;
    \leq \;
    \Ebb_t^\Pbb\left[\mathrm{ID}_{t,t+1}^h(X)^2\right] \;
    \leq \;
    \frac{C L_h^2}{4} \,
    \Ebb_t^\Pbb\left[(X_{t+1}-1)^4\right].
\end{equation*}
Hence, whenever
$\Ebb_t^\Pbb[\Rscr_{t,t+1}(h)]\geq0$ and
$\Vbb_t^\Pbb[\Rscr_{t,t+1}(h)]>0$,
\begin{equation*}
    \mathrm{SR}_t(\Rscr_{t,t+1}(h)) \;
    \geq \;
    \frac{2\,\Ebb_t^\Pbb[\Rscr_{t,t+1}(h)]}
    {L_h\sqrt{C\,\Ebb_t^\Pbb[(X_{t+1}-1)^4]}}.
\end{equation*}
\end{remark}


\section{Computational details}\label{appendix:computational_details}
This section specifies the function space in which the contract is modeled
and computes the estimator. Appendix~\ref{appendix_subsec:rkhs_specification}
specifies the RKHS and its derivative regularity,
Appendix~\ref{appendix_subsec:finite_dimensional_representation} reduces the estimator to a
finite-dimensional quadratic program, and
Appendix~\ref{appendix_subsec:regularization_by_effective_dimension} states the rule for the
regularization parameter.


\subsection{RKHS specification and derivative regularity}
\label{appendix_subsec:rkhs_specification}
As in Section~\ref{subsec:nonparametric_contract_representation}, $\Hscr$ is a
reproducing kernel Hilbert space (RKHS) on $\Xcal$
\citep{Aronszajn1950,RKHS_book,pau_rag_16}, with reproducing property
$h(x)=\langle h,\phi(x)\rangle_{\Hscr}$ for $x\in\Xcal$ and $h\in\Hscr$, and
reproducing kernel $\Kcal(x,x')=\langle\phi(x),\phi(x')\rangle_{\Hscr}$.

\medskip \noindent \textit{Choice of kernel.}\quad
 In choosing the kernel, we seek to ensure the existence and boundedness of the derivatives up to order three, as required by the payoff representation
\eqref{eq:payoff_representer} and by the approximation arguments of
Appendix~\ref{appendix:proofs_and_supplementary_results}. The Mat\'ern family is particularly convenient in this respect, since the associated
RKHSs are norm-equivalent to Sobolev spaces whose order of smoothness is determined by
the Mat\'ern smoothness parameter \citep[Chapter 10]{Wen05}. Among the Mat\'ern
kernels with half-integer smoothness parameters, the Mat\'ern-$7/2$ is the least smooth
whose RKHS, for scalar inputs, consists entirely of thrice continuously differentiable functions. We thus set the reproducing kernel to be 
\begin{equation}\label{eq:matern_kernel}
\Kcal(x,x') \; \isdef \;
\exp\left(-\tfrac{|x-x'|}{\theta}\right)
\left(
1+\tfrac{|x-x'|}{\theta}+\tfrac{2}{5}\left(\tfrac{|x-x'|}{\theta}\right)^2+\tfrac{1}{15}\left(\tfrac{|x-x'|}{\theta}\right)^3
\right),
\end{equation}
where $\theta>0$ is the lengthscale. \eqref{eq:matern_kernel} is the Mat\'ern kernel with smoothness parameter
$7/2$ \citep{genton2002,Matern2024}. Following a common practice in kernel-based statistical learning \citep{Pfister2017}, 
$\theta$ is set equal to the sample median of the pairwise distances between the option moneyness points in the estimation sample. This choice, known as the \emph{median heuristic}, adapts the lengthscale to the scale of the observed covariates without reference to the response variable.
\begin{definition}[Spaces of continuously differentiable functions
and Sobolev spaces]\label{def:sobolev-spaces}
Let $\Dcal\subset\Rbb$ be a domain. For any nonnegative integer $s$, let $\Ccal^s(\Dcal)$ denote the vector space consisting of all functions $f$ which, together with all their derivatives $f^{(j)}$ of orders $j \leq s$, are continuous on $\Dcal$. If $f \in \Ccal(\Dcal)$
is bounded and uniformly continuous on $\Dcal$, then it possesses a unique, bounded,
continuous extension to the closure $\overline{\Dcal}$ of $\Dcal$. We define the vector space $\Ccal^s(\overline{\Dcal})$ to
consist of all those functions $f\in \Ccal^s(\Dcal)$ for which $f^{(j)}$ is bounded and uniformly
continuous on $\Dcal$ for $0 \leq j \leq s$. $\Ccal^s(\overline{\Dcal})$ is a Banach space with the norm 
\begin{equation*}
    \|f\|_{\Ccal^s(\overline{\Dcal})}
    \isdef
    \max_{0\leq j\leq s}
    \sup_{x\in\Dcal}|f^{(j)}(x)|.
\end{equation*}
The Sobolev space of order $s$ is defined by $H^s(\Dcal)
    \isdef
    \left\{
        f\in L^2(\Dcal):
        f^{(j)}\in L^2(\Dcal),\ 0\leq j\leq s
    \right\},$ where the derivatives $f^{(j)}$ are understood in the weak (distributional) sense. The space $H^s(\Dcal)$ is equipped with the Sobolev norm
\begin{equation*}
    \|f\|_{H^s(\Dcal)}
    \isdef
    \left(
        \sum_{j=0}^{s}
        \|f^{(j)}\|_{L^2(\Dcal)}^2
    \right)^{1/2}.
\end{equation*}
Equivalently, $H^s(\Dcal)$ is the completion of $\left\{f\in \Ccal^s(\Dcal): \|f\|_{H^s(\Dcal)}<\infty\right\}$
with respect to the above norm. $H^s(\Dcal)$ is a separable Hilbert space with inner product 
\begin{equation*}
    \langle f, g\rangle_{H^s(\Dcal)} \isdef \underset{0\leq j \leq s}{\sum} \int_{\Dcal} f^{(j)}(x)\, g^{(j)}(x) \d x
\end{equation*}
\end{definition}
For the standard definitions and properties of these spaces, see \citet{Adams_book}.

\begin{lemma}[Sobolev characterization and derivative regularity of $\Hscr$]
\label{lem:matern_kernel_smoothness}
The RKHS $\Hscr$ induced by $\Kcal$ satisfies
\begin{equation}\label{eq:matern_sobolev_equivalence}
\Hscr\simeq H^4(\Xcal)
\end{equation}
with equivalent norms. Moreover, the embedding $\Hscr \hookrightarrow \Ccal^3(\Xcal)$ is continuous, and thus, for each integer $s$ with $0 \leq s \leq 3$  and
$x\in\Xcal$, the derivative-evaluation functional $f \mapsto f^{(s)}(x)$ is bounded on $\Hscr$.
\end{lemma}

\begin{proof}
Define the function
\begin{equation*}
\upphi(r)
\isdef
\exp\left(-\tfrac{|r|}{\theta}\right)
\left(
1+\tfrac{|r|}{\theta}
+\tfrac{2}{5}\left(\tfrac{|r|}{\theta}\right)^2
+\tfrac{1}{15}\left(\tfrac{|r|}{\theta}\right)^3
\right),
\qquad r\in\Rbb,
\end{equation*}
so that
$\Kcal(x,x')=\upphi(x-x')$.
Using the Fourier-transform convention
\begin{equation}\label{eq:fourier_convention}
(\Fscr f)(\omega)
\isdef
\frac{1}{\sqrt{2\pi}}
\int_{\Rbb}e^{-i\omega x}f(x)\,\d x,
\end{equation}
we obtain
\begin{equation*}
(\Fscr \upphi)(\omega)
=
\sqrt{\frac{2}{\pi}}\,
\frac{16\theta}
{5(1+\theta^2\omega^2)^4}.
\end{equation*}
Hence, there exist finite constants $c_1,c_2>0$, depending only on
$\theta$, such that
\begin{equation*}
c_1(1+\omega^2)^{-4}
\; \leq \;
(\Fscr \upphi)(\omega)
\; \leq \;
c_2(1+\omega^2)^{-4}.
\end{equation*}
Since the compact interval $\Xcal$ has a Lipschitz boundary,
\citet[Corollary~10.48]{Wen05} implies that the native space induced by
$\upphi$ on $\Xcal$ is norm-equivalent to $H^4(\Xcal)$, which is
\eqref{eq:matern_sobolev_equivalence}. The Sobolev embedding theorem of
\citet[Theorem~4.12]{Adams_book} gives the continuous inclusion
$H^4(\Xcal)\hookrightarrow\Ccal^3(\Xcal)$ for the bounded interval $\Xcal$.
Together with \eqref{eq:matern_sobolev_equivalence}, it yields a finite
constant $c>0$ such that
\begin{equation}\label{eq:matern_derivative_norm_bound}
\underset{x\in \Xcal}{\sup}\left|
f^{(s)}(x)
\right|
\leq
c\,\|f\|_{\Hscr}, \qquad f \in \Hscr, \quad s = 0,1,2,3.
\end{equation}
\end{proof}

\noindent By the Riesz representation theorem, each of these functionals has a
representer in $\Hscr$. For $s\leq2$, the representers are identified by
\citet[Theorem~1]{Zhou2008}, applied to the kernel
\eqref{eq:matern_kernel}, and they are uniformly bounded on $\Xcal$.

\begin{lemma}[Derivative reproducing property]
\label{lem:derivative_reproducing_property}
For each $s\in\{0,1,2\}$ and $x\in\Xcal$, define
\begin{equation*}
\phi^{(s)}(x)
\isdef
\partial_1^s \Kcal(x,\cdot),
\end{equation*}
with $\partial_1^s$ the $s$-th partial derivative in the first argument.
Then $\phi^{(s)}(x)\in\Hscr$ and, for every $h\in\Hscr$, the \emph{derivative reproducing property} holds, $h^{(s)}(x)
=
\left\langle h,\phi^{(s)}(x)\right\rangle_{\Hscr}.$ Moreover,
\begin{equation}\label{eq:derivative_representer_bound}
\sup_{x\in\Xcal}
\left\|
\phi^{(s)}(x)
\right\|_{\Hscr}
<\infty,
\qquad
s\in\{0,1,2\}.
\end{equation}
\end{lemma}

\begin{proof}
The bound $(\Fscr \upphi)(\omega)\lesssim(1+\omega^2)^{-4}$ in the proof of
Lemma~\ref{lem:matern_kernel_smoothness} implies that $\upphi$ is six times
continuously differentiable. Hence $\Kcal\in\Ccal^6(\Xcal\times\Xcal)$, so that
$\Kcal$ satisfies the smoothness condition $\Kcal\in\Ccal^{2s}(\Xcal\times\Xcal)$
of \citet[Theorem~1]{Zhou2008} for every $s\leq3$. That theorem gives
$\partial_1^s\Kcal(x,\cdot)\in\Hscr$ and the derivative reproducing property
for $s\in\{0,1,2\}$. Moreover,
\begin{equation*}
\left\|
\phi^{(s)}(x)
\right\|_{\Hscr}^2
=
\partial_1^s\partial_2^s
\Kcal(x,x).
\end{equation*}
The right-hand side is continuous in $x$ on the compact set $\Xcal$, which
proves \eqref{eq:derivative_representer_bound}.
\end{proof}


\subsection{Finite-dimensional representation and quadratic program}
\label{appendix_subsec:finite_dimensional_representation}

With the empirical payoff operator $\widehat J_T$ and the curvature-evaluation
operator $D_n$ of
\eqref{eq:empirical_payoff_operator}--\eqref{eq:grid_curvature_operator},
the grid-relaxed empirical problem \eqref{eq:relaxed_empirical_problem} takes
the form \eqref{eq:grid_empirical_operator_problem}.

\begin{proof}[Proof of Theorem~\ref{thm:finite_dimensional_representation}]
The objective function in \eqref{eq:relaxed_empirical_problem} is continuous
and $\lambda$-strongly convex on $\Hscr$. The feasible set $\Hscr_n$ (see \eqref{eq:grid_convex_rkhs_class}),
being an intersection of finitely many closed half-spaces containing
the zero function, is nonempty, closed and convex. Adding the
indicator function of $\Hscr_n$ to the objective therefore yields
a proper, lower semicontinuous, strongly convex functional on
$\Hscr$. By \citet[Corollary~11.17]{Bauschke2017}, the problem
admits a unique minimizer over $\Hscr$. Define
\begin{equation}\label{eq:finite_dimensional_range}
\Vcal_{T,n}
\isdef
\operatorname{Range}(\widehat J_T^\ast)
+
\operatorname{Range}(D_n^\ast),
\end{equation}
which is a finite-dimensional, and hence closed, subspace of $\Hscr$.
Let $P_{T,n}$ denote the orthogonal projection onto $\Vcal_{T,n}$.
For any $h\in\Hscr$,
$h-P_{T,n}h \perp \Vcal_{T,n}$. Therefore, for every
$\bs a\in\Rbb^T$,
\begin{equation*}
\left\langle
\widehat J_T(h-P_{T,n}h),\bs a
\right\rangle_{\Rbb^T}
=
\left\langle
h-P_{T,n}h,\widehat J_T^\ast\bs a
\right\rangle_{\Hscr}
=
0.
\end{equation*}
Hence, $\widehat J_TP_{T,n}h
=
\widehat J_T h.$ Similarly, for every $\bs b\in\Rbb^n$,
\begin{equation*}
\left\langle
D_n(h-P_{T,n}h),\bs b
\right\rangle_{\Rbb^n}
=
\left\langle
h-P_{T,n}h,D_n^\ast\bs b
\right\rangle_{\Hscr}
=
0,
\end{equation*}
so that $D_n P_{T,n}h
=
D_n h.$ The projection $P_{T,n}$ thus preserves the empirical payoff vector and
the grid curvature evaluations, and
\begin{equation*}
\|P_{T,n}h\|_{\Hscr}^2
=
\|h\|_{\Hscr}^2-\|h-P_{T,n}h\|_{\Hscr}^2.
\end{equation*}
If $\widehat h_{\lambda,T,n}\notin\Vcal_{T,n}$, then
$P_{T,n}\widehat h_{\lambda,T,n}$ would be feasible, with the same empirical
loss and a strictly smaller RKHS norm, contradicting optimality. Hence
$\widehat h_{\lambda,T,n}\in\Vcal_{T,n}$. By \eqref{eq:empirical_payoff_operator} and
\eqref{eq:grid_curvature_operator}, this implies 
\eqref{eq:finite_dimensional_representer_expansion}.
\end{proof}

\medskip\noindent\textit{Curvature cap.}\quad
The additional constraints in \eqref{eq:curvature_cap}
involve the average curvature of the contract over $[z_1,z_n]$.
By the fundamental theorem of calculus and the derivative
reproducing property in
Lemma~\ref{lem:derivative_reproducing_property},
\begin{equation*}
    \frac{1}{z_n-z_1}\int_{z_1}^{z_n}h''(x)\,\d x
    =
    \frac{h'(z_n)-h'(z_1)}{z_n-z_1}
    =
    \langle h,\vartheta\rangle_{\Hscr},
\end{equation*}
where
$\vartheta=(\phi'(z_n)-\phi'(z_1))/(z_n-z_1)\in\Hscr$
is the representer of the bounded linear functional that
evaluates the average curvature. Although \eqref{eq:curvature_cap} introduces $n$ additional
inequality constraints, they all involve the same additional
representer $\vartheta$. The empirical loss and the constraints
depend on $h$ only through its inner products with $\psi_t$,
$\phi''(z_i)$ and $\vartheta$. Hence, the projection argument
in the proof of
Theorem~\ref{thm:finite_dimensional_representation},
with $\Vcal_{T,n}$ replaced by
$\Vcal_{T,n}+\operatorname{span}\{\vartheta\}$,
shows that only one additional coefficient is required.
The optimization remains a quadratic program with $T+n+1$
coefficients, and the joint Gram matrix $\bs H$ is augmented
by the row and column of inner products with $\vartheta$.

The globally convex repair established in Proposition~\ref{prop:convex_repair}
also preserves the curvature cap \eqref{eq:curvature_cap}.
Indeed, adding $\varepsilon q$, where $q(x)=x^2/2$ and
$\varepsilon\geq0$, increases both the curvature at every
grid point and the average curvature by $\varepsilon$.
Since $\langle q,\vartheta\rangle_{\Hscr}=1$, if $h$ satisfies
\eqref{eq:curvature_cap}, then
\begin{align*}
    (h+\varepsilon q)''(z_i)=
    h''(z_i)+\varepsilon\leq
    \kappa\langle h,\vartheta\rangle_{\Hscr}+\varepsilon\leq
    \kappa\langle h+\varepsilon q,\vartheta\rangle_{\Hscr},
\end{align*}
where the last inequality follows from $\kappa\geq1$.
Thus, the repaired contract $h+\varepsilon q$ is convex throughout $\Xcal$ for any $\varepsilon$ satisfying the condition of
Proposition~\ref{prop:convex_repair}, while preserving the curvature cap \eqref{eq:curvature_cap}.

\medskip\noindent\textit{Computing the Gram matrices.}\quad
The blocks of $\bs H$ consist of
inner products of derivative representers, which are given by mixed partial
derivatives of the kernel. For $p,q\in\{1,2\}$, write
\begin{equation*}
\Kcal^{(p,q)}(x,x')
\isdef
\left.
\partial_u^p \, \partial_v^q \,
\Kcal(u,v)
\right|_{(u,v)=(x,x')}.
\end{equation*}
By Lemma~\ref{lem:derivative_reproducing_property},
\begin{equation}
\left\langle
\phi^{(p)}(x),
\phi^{(q)}(x')
\right\rangle_{\Hscr}
=
\Kcal^{(p,q)}(x,x').
\label{eq:kernel_derivative_inner_product}
\end{equation}
For the kernel in \eqref{eq:matern_kernel}, the derivatives
required below are (when $x\neq x'$)
\begin{equation}\label{eq:kernel_derivatives}
    \begin{aligned}
        \Kcal^{(1,1)}(x,x')
&=\frac{1}{5\theta^2}
\exp\left(-\tfrac{|x-x'|}{\theta}\right)
\left(
1+\tfrac{|x-x'|}{\theta}
-\tfrac{1}{3}
\left(\tfrac{|x-x'|}{\theta}\right)^3
\right),\\[10pt]
\Kcal^{(1,2)}(x,x')
&=
-\frac{1}{5\theta^4}
\exp\left(-\tfrac{|x-x'|}{\theta}\right) (x - x')
\left(
\tfrac{1}{3}
\left(\tfrac{|x-x'|}{\theta}\right)^2
-\tfrac{|x-x'|}{\theta}
-1
\right), \\[10pt]
\Kcal^{(2,2)}(x,x')
&=
\frac{1}{5\theta^4}
\exp\left(-\tfrac{|x-x'|}{\theta}\right)
\left(
1+\tfrac{|x-x'|}{\theta}
-2\left(\tfrac{|x-x'|}{\theta}\right)^2
+\tfrac{1}{3}
\left(\tfrac{|x-x'|}{\theta}\right)^3
\right),
    \end{aligned}
\end{equation}
with $\Kcal^{(2,1)}(x,x')=\Kcal^{(1,2)}(x',x).$ Along the diagonal, 
\begin{equation}\label{eq:kernel_derivative_diagonal}
\Kcal^{(1,1)}(x,x)=\frac{1}{5\theta^2},
\qquad
\Kcal^{(1,2)}(x,x)=0,
\qquad
\Kcal^{(2,2)}(x,x)=\frac{1}{5\theta^4}.
\end{equation}
Each $\psi_t$ in \eqref{eq:psi_t} is a linear combination of
first-derivative representers at the forward states and second-derivative
representers at the moneyness points. Set
\begin{equation*}
N_R
\isdef
1+\sum_{t=0}^{T-1}n_R(t),
\qquad
N_K
\isdef
\sum_{t=0}^{T-1}n_K(t),
\qquad
N\isdef N_R+N_K.
\end{equation*}
Here and below,
$t,s=0,\ldots,T-1$ index holding periods. For each $t$ (respectively $s$),
$k=1,\ldots,n_R(t)$ (respectively $\ell=1,\ldots,n_R(s)$) indexes the
normalized forward-price states $r_{t,k-1}$ entering the dynamic hedge, and
$j=1,\ldots,n_K(t)$ (respectively $i=1,\ldots,n_K(s)$) indexes the
observed option moneyness points $m_{t,j}$.
Define the row vectors of derivative
representers
\begin{equation*}
\bs\Phi_R
\isdef
\left[
\phi'(1),
\left(\phi'(r_{t,k-1})\right)_{t,k}
\right],
\qquad
\bs\Phi_M
\isdef
\left[
\left(\phi''(m_{t,j})\right)_{t,j}
\right], \qquad \bs\Phi
\isdef
\left[
\bs\Phi_R, \, \bs\Phi_M
\right].
\end{equation*}
Their Gram matrix has the block form
\begin{equation*}
\bs K
\isdef
\left\langle
\bs\Phi^\top,\bs\Phi
\right\rangle_{\Hscr}
=
\begin{pmatrix}
\bs K_{RR} & \bs K_{RM}\\
\bs K_{RM}^\top & \bs K_{MM}
\end{pmatrix}
\in\Rbb^{N\times N}.
\end{equation*}
By \eqref{eq:kernel_derivative_inner_product}, the first-derivative block is
\begin{equation*}
\bs K_{RR}
=
\begin{pmatrix}
\Kcal^{(1,1)}(1,1)
&
\left[
\Kcal^{(1,1)}(1,r_{s,\ell-1})
\right]_{s,\ell}
\\[1mm]
\left[
\Kcal^{(1,1)}(r_{t,k-1},1)
\right]_{t,k}
&
\left[
\Kcal^{(1,1)}
(r_{t,k-1},r_{s,\ell-1})
\right]_{(t,k),(s,\ell)}
\end{pmatrix} \in \Rbb^{N_R \times N_R},
\end{equation*}
the off-diagonal block is
\begin{equation*}
\bs K_{RM}
=
\begin{pmatrix}
\left[
\Kcal^{(1,2)}(1,m_{s,i})
\right]_{s,i}
\\[1mm]
\left[
\Kcal^{(1,2)}
(r_{t,k-1},m_{s,i})
\right]_{(t,k),(s,i)}
\end{pmatrix} \in \Rbb^{N_R \times N_K},
\end{equation*}
and the second-derivative block is
\begin{equation*}
\bs K_{MM}
=
\left[
\Kcal^{(2,2)}
(m_{t,j},m_{s,i})
\right]_{(t,j),(s,i)} \in \Rbb^{N_K \times N_K}.
\end{equation*}
Let
$\bs A\in\Rbb^{N \times T}$
denote the coefficient matrix whose $t$-th column contains the coefficients multiplying the derivative representers in $\psi_t$. In particular, the $t$-th column contains the forward-hedge coefficients $\pi^R_{t,k}$ on the corresponding $\phi'(r_{t,k-1})$ terms, the coefficient $-\sum_k\pi^R_{t,k}$ on $\phi'(1)$, and the option coefficients $-w_{t,j}\pi^O_{t,j}$ on the corresponding $\phi''(m_{t,j})$ terms. Then, by construction, 
\begin{equation*}
\bs\Psi
=
\bs\Phi\bs A,
\end{equation*}
and the Gram matrix of the payoff representers is
\begin{equation*}
\bs G
=
\left\langle
\bs\Psi^\top,\bs\Psi
\right\rangle_{\Hscr}
=
\bs A^\top\bs K\bs A.
\end{equation*}
The inner products with the grid representers are collected in the
cross-kernel matrix
\begin{equation*}
\bs K_{\Zcal}
\isdef
\left\langle
\bs\Phi^\top,\bs\Phi_{\Zcal}
\right\rangle_{\Hscr}
=
\begin{pmatrix}
\left[
\Kcal^{(1,2)}(1,z_q)
\right]_{q}
\\[1mm]
\left[
\Kcal^{(1,2)}(r_{t,k-1}, \, z_q)
\right]_{(t,k), \, q}
\\[1mm]
\left[
\Kcal^{(2,2)}(m_{t,j}, \, z_q)
\right]_{(t,j),\, q}
\end{pmatrix}
\in\Rbb^{N\times n},
\end{equation*}
where $q=1,\ldots,n$, so that
\begin{equation*}
\bs C
=
\left\langle
\bs\Psi^\top,\bs\Phi_{\Zcal}
\right\rangle_{\Hscr}
=
\bs A^\top\bs K_{\Zcal},
\qquad
\bs G_{\Zcal}
=
\left[
\Kcal^{(2,2)}(z_q,z_{q'})
\right]_{q,q'=1}^{n}.
\end{equation*}
Thus, $\bs H$ is exactly computable from the observed payoff
coefficients and the kernel derivatives in
\eqref{eq:kernel_derivatives}--\eqref{eq:kernel_derivative_diagonal}. Under
the curvature cap, the additional column of inner products with $\vartheta$ is
computed in the same way from $\Kcal^{(1,1)}$ and $\Kcal^{(1,2)}$.

\medskip\noindent\textit{Numerical certification of global convexity.}\quad
To implement the repair of Proposition~\ref{prop:convex_repair}, we
construct a computable upper bound on the curvature modulus using an
auxiliary certification grid distinct from the estimation grid. Let
$x_1<\cdots<x_M$ be $M\geq2$ equally spaced certification points in $\Xcal$,
including both endpoints, so that every $x\in\Xcal$ satisfies
$|x-x_j|\leq\operatorname{diam}(\Xcal)/(2M-2)$ for some $j$. Set
$\omega_M\isdef\sup\{\|\phi''(x)-\phi''(y)\|_\Hscr:x,y\in\Xcal,\ |x-y|\leq\operatorname{diam}(\Xcal)/(2M-2)\}$.
By the derivative reproducing property and the Cauchy--Schwarz inequality,
$\|h\|_\Hscr\omega_M$ bounds the curvature variation between any point and
its nearest certification point. By
\eqref{eq:kernel_derivative_inner_product}, the mixed kernel derivatives
above give
$\|\phi''(x)-\phi''(y)\|_\Hscr^2=2\Kcal^{(2,2)}(x,x)-2\Kcal^{(2,2)}(x,y)$,
which depends on $|x-y|$ only. For the Mat\'ern-$7/2$ kernel, this distance
is strictly increasing in $|x-y|$ on $[0,(9-\sqrt{21})\theta/2]$, where
$(9-\sqrt{21})/2\approx2.21$, so that $\omega_M$ equals the distance at
$|x-y|=\operatorname{diam}(\Xcal)/(2M-2)$ whenever this half-spacing is at
most $(9-\sqrt{21})\theta/2$. The RKHS norm is directly available from the
fitted coefficients and the joint Gram matrix,
$\|\widehat h_{\lambda,T,n}\|_\Hscr=(\widehat{\bs c}_{\lambda,T,n}^\top\bs H\,\widehat{\bs c}_{\lambda,T,n})^{1/2}$.

A sufficient adjustment based on the convexity grid follows from the
triangle inequality in $\Hscr$, which gives the upper bound
\begin{equation}\label{eq:certified_modulus}
\eta_{\Zcal_n}
\leq
\bar\eta_{\Zcal_n}
\isdef
\max_{1\leq j\leq M}\min_{1\leq i\leq n}
\left\|\phi''(x_j)-\phi''(z_i)\right\|_\Hscr
+
\omega_M
\end{equation}
on the curvature modulus \eqref{eq:curvature_modulus}. This upper bound
provides a computable sufficient adjustment for restoring global convexity
whenever the estimated contract satisfies the original grid convexity
constraints exactly. In that case $\widehat h_{\lambda,T,n}\in\Hscr_n$, and
the repair constant
$\varepsilon=\bar\eta_{\Zcal_n}\|\widehat h_{\lambda,T,n}\|_\Hscr$ satisfies
$\varepsilon\geq\eta_{\Zcal_n}\|\widehat h_{\lambda,T,n}\|_\Hscr$, so that
Proposition~\ref{prop:convex_repair}(i) guarantees that
$\widehat h_{\lambda,T,n}+\varepsilon q$ is convex on all of $\Xcal$.

The preceding adjustment uses a uniform bound on curvature variation rather
than the actual curvature of the estimated contract. A potentially smaller
adjustment can be obtained by evaluating the estimated curvature at the
certification points and accounting only for the maximum possible decrease in
curvature between these points. Since
$|h''(x)-h''(x_j)|\leq\|h\|_\Hscr\,\omega_M$ whenever
$|x-x_j|\leq\operatorname{diam}(\Xcal)/(2M-2)$,
\begin{equation}\label{eq:sharp_repair}
\varepsilon^{\mathrm{sharp}}
\isdef
\max\left\{0,\;-\min_{1\leq j\leq M}\widehat h_{\lambda,T,n}''(x_j)
+\|\widehat h_{\lambda,T,n}\|_\Hscr\,\omega_M\right\}
\end{equation}
makes $\widehat h_{\lambda,T,n}+\varepsilon^{\mathrm{sharp}}q$ convex on
$\Xcal$. This adjustment guarantees global convexity even when the numerical
solution does not satisfy the original grid convexity constraints exactly.
When those constraints are satisfied exactly, the adjustment is no larger
than the preceding sufficient adjustment: the reproducing property gives
$\widehat h_{\lambda,T,n}''(x_j)\geq-\|\widehat h_{\lambda,T,n}\|_\Hscr
\min_i\|\phi''(x_j)-\phi''(z_i)\|_\Hscr$, so that
$\varepsilon^{\mathrm{sharp}}\leq\bar\eta_{\Zcal_n}\|\widehat h_{\lambda,T,n}\|_\Hscr$.
Appendix~\ref{appendix_subsec:payoff_guarantees} bounds the payoff error of
both repairs.

\medskip \noindent \textit{Expected-shortfall estimator.}\quad
The objective and constraints of the expected-shortfall problem
\eqref{eq:es_problem} depend on the contract function only through the payoff
evaluations $\langle h,\psi_t\rangle_\Hscr$ and the curvature evaluations
$\langle h,\phi''(z_i)\rangle_\Hscr$, as for the projection estimator. The
argument of Theorem~\ref{thm:finite_dimensional_representation} therefore
applies unchanged, and the solution belongs to
$\operatorname{Range}(\bs\Psi)+\operatorname{Range}(\bs\Phi_\Zcal)$.
Introducing slack variables for the positive parts in the representation
\eqref{eq:es_ru} of \citet{rockafellar2000optimization} yields
a convex quadratic program in the $T+n$ contract coefficients of
\eqref{eq:finite_dimensional_representer_expansion} and $T+1$ additional
variables. For $\lambda>0$, the estimated contract is unique whenever the
problem is feasible. Feasibility requires the existence of a grid-convex
contract generating a positive sample mean payoff. Without the penalty, mean
and expected shortfall are both positively homogeneous, and the argument of
\citet{charnes1962programming} shows that \eqref{eq:es_problem} maximizes the
ratio of the mean payoff to its expected shortfall over the grid-convex
contracts, whenever the minimal expected shortfall is positive. The globally
convex repair applies unchanged, since it moves every payoff by
$\varepsilon\Rscr_{t,t+1}(q)$ and the ratio of mean to expected shortfall is
invariant to the subsequent rescaling of the mean to one.

The unit-mean constraint fixes the investment scale, so the regularization
parameter must be calibrated separately from that of the projection estimator.
Moreover, the payoff-recovery guarantees established for the projection
criterion do not directly extend to expected-shortfall minimization. We
therefore employ this objective as a complementary empirical specification,
with its calibration and investment performance reported in
Appendix~\ref{appendix_subsec:robustness} and
Section~\ref{subsec:contract_robustness}, respectively.


\subsection{Regularization by effective-dimension targeting}
\label{appendix_subsec:regularization_by_effective_dimension}

To understand what the empirical effective dimension in \eqref{eq:empirical_effective_dimension} represents, consider the estimator obtained by dropping the convexity constraint. The projection argument in the
proof of Theorem~\ref{thm:finite_dimensional_representation},
with only the payoff representers, and the first-order condition
give the fitted contract $\bs\Psi\bs a$ with
$\bs a=(\bs G+\lambda T\bs I_T)^{-1}\bs 1_T$.
The fitted payoff vector
$\bs G\bs a=\bs G(\bs G+\lambda T\bs I_T)^{-1}\bs 1_T$
is therefore a linear smoother of the target $\bs 1_T$, whose
effective degrees of freedom in the sense of
\citet{hastietibshirani1990gam} are given by
$\widehat{\Ncal}_T(\lambda)$.

The nonzero eigenvalues of $\bs G/T$ coincide with those of the
empirical second-moment operator $\widehat\Sig_T$ defined in
\eqref{eq:empirical_moments_T}. Thus,
\begin{equation*}
    \widehat{\Ncal}_T(\lambda)
    =
    \tr\left(
        \widehat\Sig_T
        (\widehat\Sig_T+\lambda I_{\Hscr})^{-1}
    \right),
\end{equation*}
which establishes that $\widehat{\Ncal}_T(\lambda)$ is the
empirical counterpart of the population effective dimension
$\Ncal(\lambda)$ in \eqref{eq:effective_dimension_definition}.

If $\bs G\neq0$, the function $\lambda\mapsto\widehat{\Ncal}_T(\lambda)$ is
continuous and strictly decreasing on $(0,\infty)$, with limits
$\operatorname{rank}(\bs G)$ as $\lambda\downarrow0$ and zero as
$\lambda\to\infty$, and $\widehat{\Ncal}_T(\lambda)<\operatorname{rank}(\bs G)$
for every $\lambda>0$. Hence, whenever $T^{1/3}<\operatorname{rank}(\bs G)$,
there is a unique $\widehat\lambda_T>0$ satisfying
\eqref{eq:effective_dimension_rule}. If $T^{1/3}\geq\operatorname{rank}(\bs G)$, which includes
$\bs G=0$ and is equivalent to the payoff representers of the estimation window
spanning a subspace of dimension at most $T^{1/3}$, no positive regularization
parameter attains the target. Since $\bs G$
is invariant under a change of sign of all payoff representers, the rule
assigns the same regularization parameter to the long and the short contract.
Replacing every $\psi_t$ by $c\psi_t$ for some $c>0$ multiplies $\bs G$ and
$\widehat\lambda_T$ by $c^2$ and leaves the fitted payoffs, with or without the
convexity constraint, unchanged. The rule is therefore invariant to the scale
of returns, which differs across horizons, and to the amplitude of the kernel.

The rule has three limitations. The effective dimension is that of the
unconstrained fit, whereas the convexity constraint is imposed with the same
$\widehat\lambda_T$. The regularization parameter and the lengthscale $\theta$
of Appendix~\ref{appendix_subsec:rkhs_specification} are data-dependent, whereas
Theorem~\ref{thm:payoff_recovery} holds for fixed values. Finally, the argument
of Appendix~\ref{appendix_subsec:payoff_guarantees} motivates the exponent of the target
but not the constant multiplying $T^{1/3}$, which is set to one.

\medskip \noindent \textit{Relation to ridge regularization in factor models.}\quad
Without the convexity constraint, our estimator has the ridge representation
of Theorem~1 in \citet{kelly2026large}, with the payoff Gram matrix $\bs G$ as
kernel matrix. Their normalization expresses the regularization parameter
relative to the average eigenvalue of $\bs G/T$, yielding
$z_{\mathrm{eff}}=\lambda T^{2}/\operatorname{tr}(\bs G)$. Under this
normalization, the rule \eqref{eq:effective_dimension_rule} selects penalties
between $0.6$ and $0.9$ at the monthly horizon and between $1.1$ and $1.5$ at
the quarterly horizon. The spectrum of the payoff Gram matrix is relatively
concentrated: its largest eigenvalue accounts for 50\% to 60\% of the trace,
and its participation ratio, defined as
$(\operatorname{tr}\bs G)^2/\operatorname{tr}(\bs G^2)$, lies between $2.3$
and $2.4$. The supplementary empirical evidence in
Appendix~\ref{appendix_subsec:robustness} examines the sensitivity of
investment performance to this alternative normalization.


\section{Proofs and supplementary results for Section~\ref{sec:nonparametric_estimation_and_recovery}}
\label{appendix:proofs_and_supplementary_results}

This section establishes the payoff guarantees of
Section~\ref{subsec:payoff_recovery} for the grid-constrained regularized
estimator. Appendix~\ref{appendix_subsec:preliminaries} introduces the payoff
operators and shows that the RKHS class preserves the attainable payoff class,
Appendix~\ref{appendix_subsec:regularized_optimizers} characterizes the three
regularized optimizers,
Appendices~\ref{appendix_subsec:deterministic_payoff_errors}
and~\ref{appendix_subsec:statistical_estimation_error} bound the deterministic
and statistical terms of the decomposition
\eqref{eq:payoff_error_decomposition}, and
Appendix~\ref{appendix_subsec:payoff_guarantees} derives payoff consistency,
Sharpe-ratio recovery and the rate analysis underlying the choice of the
regularization parameter.

\subsection{Payoff operators and population approximation}
\label{appendix_subsec:preliminaries}

For $s\in\Nbb_0$, the spaces $\Ccal^s(\Xcal)$ and $H^s(\Xcal)$ together with their norms retain their usual notions as in Definition~\ref{def:sobolev-spaces}. We write $a\lesssim b$ when $a$ is
bounded by a finite constant times $b$, uniformly in the variables relevant to
the displayed bound, and $a\asymp b$ if $a\lesssim b$ and $b\lesssim a$.
For positive self-adjoint operators, inequalities such as $A\leq B$ are
understood in the L\"owner order.\footnote{For standard Hilbert-space and
operator facts, see \citet{ReedSimon}, \citet{Sch60} and \citet{Konig}.} Throughout this section, $\Xcal\subset\mathbb R$ is the compact interval of
Section~\ref{subsec:optimal_contract_design}, and
Assumptions~\ref{assumption:finite_market_boundedness}
and~\ref{assumption:strict_stationarity} of
Section~\ref{subsec:payoff_recovery} hold. The polynomial
$\tau$-mixing condition of Assumption~\ref{assumption:tau_mixing} is
used only for the statistical estimation error in
Appendix~\ref{appendix_subsec:statistical_estimation_error}.

\begin{lemma}[Payoff continuity and boundedness of payoff representers]
\label{lem:payoff_continuity}

Suppose Assumption~\ref{assumption:finite_market_boundedness} holds.
Then, almost surely for every $t$:
\begin{enumerate}
    \item[(i)] The payoff functional $\Rscr_{t,t+1}$ is Lipschitz
    continuous on $\Ccal^2(\Xcal)$, with
    \begin{equation}\label{eq:payoff_lipschitz_C2}
        |\Rscr_{t,t+1}(f)-\Rscr_{t,t+1}(g)|
        \leq
        \Pi\,\|f-g\|_{\Ccal^2(\Xcal)},
        \qquad f,g\in\Ccal^2(\Xcal),
    \end{equation}
    where
    $\Pi\isdef2\bar n_R\bar\pi_R+
    \operatorname{diam}(\Xcal)\bar\pi_O$.

    \item[(ii)] The payoff representers are bounded:
    \begin{equation}\label{eq:kappa_definition}
        \|\psi_t\|_{\Hscr}\leq\psi_{\max},
        \qquad
        \psi_{\max}\isdef c\,\Pi,
    \end{equation}
    where $c$ is the constant in
    \eqref{eq:matern_derivative_norm_bound}.
\end{enumerate}
\end{lemma}

\begin{proof}
(i) Since the strikes are ordered and the $w_{t,j}$ are composite
trapezoidal weights, 
\begin{equation*}
    w_{t,j}\geq0, \qquad \sum_{j=1}^{n_K(t)} w_{t,j}=m_{t,n_K(t)}-m_{t,1}
\leq\operatorname{diam}(\Xcal).
\end{equation*}
Since
$|(f-g)'(1)-(f-g)'(r_{t,k-1})|
\leq2\|f-g\|_{\Ccal^2(\Xcal)}$,
\eqref{eq:variance_swap}, \eqref{eq:strategy} and
Assumption~\ref{assumption:finite_market_boundedness} give
\begin{equation*}
\begin{split}
    |\Rscr_{t,t+1}(f)-\Rscr_{t,t+1}(g)|
    &\leq
    \Bigg(
    2\sum_{k=1}^{n_R(t)}|\pi^R_{t,k}|
    +
    \sum_{j=1}^{n_K(t)}w_{t,j}|\pi^O_{t,j}|
    \Bigg)
    \|f-g\|_{\Ccal^2(\Xcal)}
    \\
    &\leq
    \Pi\,\|f-g\|_{\Ccal^2(\Xcal)}.
\end{split}
\end{equation*}

\noindent
(ii) By Lemma~\ref{lem:matern_kernel_smoothness} and
\eqref{eq:matern_derivative_norm_bound},
$\|h\|_{\Ccal^2(\Xcal)}\leq\|h\|_{\Ccal^3(\Xcal)}
\leq c\|h\|_{\Hscr}$ for $h\in\Hscr$.
Hence, using \eqref{eq:payoff_representer} and
\eqref{eq:payoff_lipschitz_C2} with $g=0$, we obtain
\begin{equation*}
    \|\psi_t\|_{\Hscr}
    =
    \sup_{\|h\|_{\Hscr}\leq1}
    |\langle h,\psi_t\rangle_{\Hscr}|
    =
    \sup_{\|h\|_{\Hscr}\leq1}
    |\Rscr_{t,t+1}(h)|
    \leq c\,\Pi.
\end{equation*}
\end{proof}
Recall the population payoff operator introduced in
Section~\ref{subsec:payoff_recovery}, defined for a fixed $t$ by
\begin{equation}\label{eq:population_payoff_operator}
    J_\Pbb
    \colon
    \Hscr
    \to
    L^2_\Pbb,
    \qquad
    J_\Pbb h
    =
    \Rscr_{t,t+1}(h)
    =
    \langle h,\psi_t\rangle_{\Hscr}.
\end{equation}
By $(ii)$ of Lemma~\ref{lem:payoff_continuity}, $J_\Pbb$ is Hilbert--Schmidt, with adjoint
$J_\Pbb^\ast U=\Ebb^\Pbb[U\psi_t]$ for $U\in L^2_\Pbb$
\citep{Steinwart2012}, since
$\langle J_\Pbb h,U\rangle_{L^2_\Pbb}=\Ebb^\Pbb[U\langle h,\psi_t\rangle_{\Hscr}]=\langle h,\Ebb^\Pbb[U\psi_t]\rangle_{\Hscr}$. The population first moment and second-moment operator
of the payoff representer are
\begin{equation}\label{eq:population_moments}
    \mu
    \isdef
    J_\Pbb^\ast 1
    =
    \Ebb^\Pbb[\psi_t],
    \qquad
    \Sig
    =
    J_\Pbb^\ast J_\Pbb,
\end{equation}
where $\mu$ and $\Sig$ do not depend on $t$ by
Assumption~\ref{assumption:strict_stationarity}, and
$\langle f,\Sig g\rangle_{\Hscr}=\Ebb^\Pbb[\Rscr_{t,t+1}(f)\Rscr_{t,t+1}(g)]$
for $f,g\in\Hscr$. Since $J_\Pbb$ is Hilbert--Schmidt, $\Sig=J_\Pbb^\ast J_\Pbb$
is positive, self-adjoint and trace class, with
\begin{equation*}
    \tr(\Sig)
    =
    \Ebb^\Pbb\|\psi_t\|_{\Hscr}^2
    \leq\psi_{\max}^2.
\end{equation*}
Moreover, the payoff-norm identity
\begin{equation}\label{eq:payoff_norm_identity}
    \|J_\Pbb h\|_{L^2_\Pbb}^2
    =
    \langle h,\Sig h\rangle_{\Hscr}
    =
    \|\Sig^{1/2}h\|_{\Hscr}^2,
    \qquad
    h\in\Hscr,
\end{equation}
expresses the $L^2_\Pbb$ norm of the payoff of $h$ through the population
second-moment operator. With the empirical payoff operator $\widehat J_T$ of
\eqref{eq:empirical_payoff_operator}, the empirical moments are
\begin{equation} \label{eq:empirical_moments_T}
    \widehat\mu_T
    \isdef
    \frac{1}{T}
    \widehat J_T^\ast \, \bs 1_T
    =
    \frac{1}{T}
    \sum_{t=0}^{T-1}\psi_t,
    \qquad
    \widehat\Sig_T
    \isdef
    \frac{1}{T}
    \widehat J_T^\ast\widehat J_T,
\end{equation}
so that $ \langle f,\widehat\Sig_T g\rangle_{\Hscr}=\tfrac{1}{T}\sum_{t=0}^{T-1}\Rscr_{t,t+1}(f)\Rscr_{t,t+1}(g).$ For $\lambda>0$ and with $I_\Hscr$ the identity on $\Hscr$, the regularized
second-moment operators are
\begin{equation}\label{eq:regularized_second_moment}
    \Sig_\lambda \isdef \Sig +\lambda I_\Hscr, \qquad \widehat \Sig_{\lambda, T} \isdef \widehat \Sig_T + \lambda I_\Hscr,
\end{equation}
with operator norms
\begin{equation}\label{eq:bounded_second_moment_regularized}
    \|\Sig_\lambda\|_{\op} \; \leq \; \|\Sig\|_{\op} + \lambda, \qquad \|\widehat \Sig_{\lambda,T}\|_{\op} \; \leq \; \|\widehat\Sig_T\|_{\op} + \lambda.
\end{equation}

\begin{proof}[Proof of Proposition~\ref{prop:rkhs_approximation}]

$(i)$ Let $h\in\Fcal$ and write $\Xcal=[a,b]$. Since $h\in\Ccal^2(\Xcal)$ is convex, $h''$ is
continuous and nonnegative, so that $\sqrt{h''}\in\Ccal(\Xcal)$. By the
Weierstrass approximation theorem, there are polynomials $(p_m)_{m\in\Nbb}$
with $p_m\to\sqrt{h''}$ uniformly on $\Xcal$, so that $p_m^2\geq0$ and
$p_m^2\to h''$ uniformly. Let $h_m$ be the polynomial satisfying
\begin{equation*}
    h_m''=p_m^2,
    \qquad
    h_m(a)=h(a),
    \qquad
    h_m'(a)=h'(a).
\end{equation*}
Then $h_m$ is a convex polynomial, and $h_m\in\Hscr_{\mathrm{conv}}$ by
Lemma~\ref{lem:matern_kernel_smoothness}. By the fundamental theorem of calculus,
\begin{align*}
    h_m'(x)-h'(x)
    =\int_a^x (h_m''(u)-h''(u))\,\d u, \qquad 
    h_m(x)-h(x)
    =\int_a^x (h_m'(u)-h'(u))\,\d u.
\end{align*}
Hence, the uniform convergence of $h_m''$ to $h''$ implies the
uniform convergence of $h_m'$ to $h'$ and of $h_m$ to $h$.
As a result, $\|h_m-h\|_{\Ccal^2(\Xcal)}\to0$. Since the constant $\Pi$ in
\eqref{eq:payoff_lipschitz_C2} does not depend on $t$,
\begin{equation*}
    \sup_t
    \left\|
        \Rscr_{t,t+1}(h_m)-\Rscr_{t,t+1}(h)
    \right\|_{L^2_\Pbb}
    \leq
    \Pi\,
    \|h_m-h\|_{\Ccal^2(\Xcal)}
    \to0.
\end{equation*}
Hence, for every $t$,
$\overline{\Pscr_{\Fcal}}
\subseteq
\overline{\Pscr_{\Hscr_{\mathrm{conv}}}}$, and the reverse inclusion follows
from $\Hscr_{\mathrm{conv}} = \Hscr \cap \Fcal \subseteq\Fcal$. 

$(ii)$ For any $h\in\Fcal$, let $(h_m)_{m\in\Nbb}$ be the sequence constructed
in part $(i)$. By Assumption~\ref{assumption:strict_stationarity},
the payoff $\Rscr_{t,t+1}(h_m)=\langle h_m,\psi_t\rangle_{\Hscr}$
has the same law in every period. Since
$\Rscr_{t,t+1}(h_m)\to\Rscr_{t,t+1}(h)$ in $L^2_\Pbb$ and
the loss functional $\Rscr\mapsto\frac12\Ebb^\Pbb[(1-\Rscr)^2]$
is continuous on $L^2_\Pbb$, the population criterion $\Ecal(h)$
does not depend on $t$. Hence neither does $\Ecal^\star$.
By the same continuity argument, the payoff-class equivalence
\eqref{eq:rkhs_payoff_equivalence} implies
\eqref{eq:rkhs_approximation_zero}.

Now choose a sequence $(g_m)_{m\in\Nbb}$ in $\Hscr_{\mathrm{conv}}$ such that
$\Ecal(g_m)\leq\Ecal^\star+1/m$. By time invariance of the
population criterion, the same sequence can be used for every $t$.
Applying \eqref{eq:main_projection_inequality} gives
\begin{equation*}
    \Ebb^\Pbb\left[
    (\Rscr_{t,t+1}(g_m)-\Rscr^\star_{t,t+1})^2
    \right]
    \leq \frac{2}{m}
\end{equation*}
for every $t$, completing the proof.
\end{proof}

\subsection{Regularized optimizers}
\label{appendix_subsec:regularized_optimizers}

By the payoff-representer identity~\eqref{eq:payoff_representer}
and the population moments \eqref{eq:population_moments},
\begin{equation}\label{eq:quadratic_rep}
    \Ecal_\lambda(h)
    =
    \frac12
    +
    \frac12
    \left\langle h,\Sig_\lambda h\right\rangle_{\Hscr}
    -
    \left\langle h,\mu\right\rangle_{\Hscr} = \frac12
    +
    \frac12 \left\langle h,\Sig_\lambda h - 2\mu\right\rangle_{\Hscr}.
\end{equation}
Similarly, by the empirical moments \eqref{eq:empirical_moments_T},
\begin{equation*}
    \widehat{\Ecal}_{\lambda,T}(h)
    =
    \frac12
    +
    \frac12
    \left\langle h,\widehat\Sig_{\lambda,T}h\right\rangle_{\Hscr}
    -
    \left\langle h,\widehat\mu_T\right\rangle_{\Hscr} =  \frac12
    +
    \frac12
    \left\langle h ,\widehat\Sig_{\lambda,T}h - 2\widehat\mu_T\right\rangle_{\Hscr}.
\end{equation*}
The following lemma characterizes the regularized optimizers
by variational inequalities.

\begin{lemma}[Variational characterization of the regularized optimizers]
\label{lem:variational_regularized_optimizers}
Let $\lambda>0$. Then $\Hscr_{\mathrm{conv}}$ and $\Hscr_n$ are nonempty
closed convex subsets of $\Hscr$. Moreover, the regularized objectives
$\Ecal_\lambda$ and $\widehat{\Ecal}_{\lambda,T}$ are Fr\'echet
differentiable on $\Hscr$, with
\begin{equation}\label{eq:regularized_gradients}
    \nabla\Ecal_\lambda(h)
    =
    \Sig_\lambda h-\mu,
    \qquad
    \nabla\widehat{\Ecal}_{\lambda,T}(h)
    =
    \widehat\Sig_{\lambda,T}h-\widehat\mu_T.
\end{equation}
Each of the problems \eqref{eq:population_problem},
\eqref{eq:grid_population_problem} and \eqref{eq:relaxed_empirical_problem}
has a unique solution. These solutions satisfy
\begin{align}
    \big\langle
        \Sig_\lambda h_\lambda-\mu,
        h-h_\lambda
    \big\rangle_{\Hscr} \;
    &\geq \; 0,
    \qquad \text{for any   } h\in\Hscr_{\mathrm{conv}},
    \label{eq:vi_global_population}
    \\[5pt]
    \big\langle
        \Sig_\lambda h_{\lambda,n}-\mu,
        h-h_{\lambda,n}
    \big\rangle_{\Hscr} \;
    &\geq \; 0,
    \qquad \text{for any   } h\in\Hscr_n,
    \label{eq:vi_grid_population}
    \\[5pt]
    \big\langle
        \widehat\Sig_{\lambda,T}\widehat h_{\lambda,T,n}
        -\widehat\mu_T,
        h-\widehat h_{\lambda,T,n}
    \big\rangle_{\Hscr} \;
    &\geq \; 0,
    \qquad \text{for any   } h\in\Hscr_n.
    \label{eq:vi_grid_empirical}
\end{align}
\end{lemma}

\begin{proof}
By Lemma~\ref{lem:derivative_reproducing_property}, $h''(x)=\left\langle h,\phi''(x)\right\rangle_{\Hscr}$ for $x\in \Xcal$ and $h \in \Hscr$. Hence,
\begin{equation*}
    \Hscr_{\mathrm{conv}}
    =
    \bigcap_{x\in\Xcal}
    \left\{
        h\in\Hscr:
        \left\langle
            h,\phi''(x)
        \right\rangle_{\Hscr}
        \geq0
    \right\}, \qquad \Hscr_n
    =
    \bigcap_{i=1}^{n}
    \left\{
        h\in\Hscr:
        \left\langle
            h,\phi''(z_i)
        \right\rangle_{\Hscr}
        \geq0
    \right\}.
\end{equation*}
As intersections of closed half-spaces, both sets are closed and convex, and
they contain the zero function. Since $\Sig_\lambda$ and $\widehat\Sig_{\lambda,T}$ are positive bounded
self-adjoint operators, \citet[Example~2.59]{Bauschke2017} shows that the
quadratic functional in \eqref{eq:quadratic_rep} and its empirical counterpart are Fr\'echet differentiable with derivatives
\eqref{eq:regularized_gradients}. Since $\lambda>0$, both objectives are
continuous and $\lambda$-strongly convex, so that, extended by the indicator
functions of $\Hscr_{\mathrm{conv}}$ and $\Hscr_n$, they are proper, lower
semicontinuous and strongly convex. Each of the three problems therefore has a
unique solution by \citet[Corollary~11.17]{Bauschke2017}; for
\eqref{eq:relaxed_empirical_problem}, existence and uniqueness are also part of
Theorem~\ref{thm:finite_dimensional_representation}. Finally, since both
objectives are G\^ateaux differentiable with full domain, a point of a
nonempty closed convex set minimizes either objective over that set if and
only if it satisfies the corresponding variational inequality, see
\citet[Proposition~27.8]{Bauschke2017}. Applied to $\Ecal_\lambda$ over
$\Hscr_{\mathrm{conv}}$, this gives \eqref{eq:vi_global_population}, and
applied to $\Ecal_\lambda$ and $\widehat{\Ecal}_{\lambda,T}$ over $\Hscr_n$, it
gives \eqref{eq:vi_grid_population} and \eqref{eq:vi_grid_empirical}.
\end{proof}

Two consequences of Lemma~\ref{lem:variational_regularized_optimizers} are
used repeatedly. First, the zero contract
is feasible in all three problems and has objective value
$\Ecal_\lambda(0)=\widehat{\Ecal}_{\lambda,T}(0)=\frac12$. Comparing each
optimizer with it gives, for every $\lambda>0$, every convexity grid
$\Zcal_n$ and every realization of the sample,
\begin{equation}\label{eq:a_priori_norm_bound}
    \lambda\,\|h_\lambda\|_{\Hscr}^2\leq1,
    \qquad
    \lambda\,\|h_{\lambda,n}\|_{\Hscr}^2\leq1,
    \qquad
    \lambda\,\|\widehat h_{\lambda,T,n}\|_{\Hscr}^2\leq1.
\end{equation}
Second, \eqref{eq:quadratic_rep} gives, for all $h,g\in\Hscr$, the exact
expansion
\begin{equation}\label{eq:quadratic_expansion}
    \Ecal_\lambda(g)-\Ecal_\lambda(h)
    =
    \big\langle\Sig_\lambda h-\mu,g-h\big\rangle_{\Hscr}
    +
    \frac12
    \big\langle g-h,\Sig_\lambda(g-h)\big\rangle_{\Hscr},
\end{equation}
which also holds for $\Ecal$, with $\Sig$ in place of $\Sig_\lambda$. For
$h=h_{\lambda,n}$ and $g\in\Hscr_n$, the first term is nonnegative by
\eqref{eq:vi_grid_population}, so that $h_{\lambda,n}$ satisfies the
quadratic-growth inequality
\begin{equation}\label{eq:quadratic_growth}
    \Ecal_\lambda(g)-\Ecal_\lambda(h_{\lambda,n})
    \geq
    \frac12
    \big\|\Sig_\lambda^{1/2}(g-h_{\lambda,n})\big\|_{\Hscr}^2,
    \qquad
    g\in\Hscr_n.
\end{equation}

\subsection{Deterministic payoff errors}
\label{appendix_subsec:deterministic_payoff_errors}

For a given kernel, regularization parameter and convexity grid, the grid-relaxation and regularization errors are deterministic, as they involve only population quantities.

\medskip\noindent\textit{Grid-relaxation error.}\quad
The set $\Hscr_n$ restricts the curvature of a contract only at the points of
$\Zcal_n$, whose density in $\Xcal$ is measured by the fill distance
\eqref{eq:fill_distance}. For $h\in\Hscr_n$, $x\in\Xcal$ and every grid point $z_i$,
the derivative reproducing property gives
$h''(x)=h''(z_i)+\langle h,\phi''(x)-\phi''(z_i)\rangle_{\Hscr}$. Negative
curvature of $h$ is therefore controlled uniformly on $\Xcal$ by
$\|h\|_{\Hscr}$ and the curvature modulus
\begin{equation}\label{eq:curvature_modulus}
    \eta_{\Zcal_n}
    \isdef
    \sup_{x\in\Xcal}\,\min_{1\leq i\leq n}
    \left\|\phi''(x)-\phi''(z_i)\right\|_{\Hscr},
\end{equation}
the supremum over $x\in\Xcal$ of the smallest RKHS distance between
$\phi''(x)$ and the grid representers $\phi''(z_i)$. By
\eqref{eq:matern_derivative_norm_bound} with $s=3$ and the mean value
theorem,
\begin{equation}\label{eq:modulus_fill_bound}
 \|\phi''(x)-\phi''(z)\|_{\Hscr}=\sup_{\|f\|_{\Hscr}\leq1}|f''(x)-f''(z)|\leq c\,|x-z| \implies   \eta_{\Zcal_n}\leq c\,\Delta_{\Zcal_n,\Xcal}.
\end{equation}
Recall that the constant-curvature contract $q(x)=x^2/2$
belongs to $\Hscr$ by Lemma~\ref{lem:matern_kernel_smoothness}
and satisfies $q''\equiv1$. Adding a
sufficiently large multiple of $q$ to an element of $\Hscr_n$ therefore yields
a contract that is convex on $\Xcal$.

\begin{proposition}[Globally convex repair]
\label{prop:convex_repair}
Let $h\in\Hscr_n$ and $\varepsilon\geq\eta_{\Zcal_n}\|h\|_{\Hscr}$. Then
$\widetilde h\isdef h+\varepsilon q$ satisfies \begin{enumerate}
    \item[(i)] $\widetilde h\in\Hscr_{\mathrm{conv}}$;
    \item[(ii)] $\Rscr_{t,t+1}(\widetilde h)=\Rscr_{t,t+1}(h)+\varepsilon\,\Rscr_{t,t+1}(q)$
    and
    $|\Rscr_{t,t+1}(\widetilde h)-\Rscr_{t,t+1}(h)|
    \leq\varepsilon\,\psi_{\max}\,\|q\|_{\Hscr}$
    almost surely for every $t$.
\end{enumerate}
\end{proposition}

\begin{proof}
$(i)$ Fix $x\in\Xcal$. By the definition of $\eta_{\Zcal_n}$ in \eqref{eq:curvature_modulus},
\begin{equation*}
    \min_{1\leq i\leq n}
    \|\phi''(x)-\phi''(z_i)\|_{\Hscr}
    \leq\eta_{\Zcal_n}.
\end{equation*}
Choose $z_i\in\Zcal_n$ attaining this minimum.
Since $h''(z_i)\geq0$, the derivative reproducing property
and the Cauchy--Schwarz inequality give
\begin{align*}
    h''(x)
    =
    h''(z_i)
    +\left\langle h,\phi''(x)-\phi''(z_i)\right\rangle_{\Hscr}
    \geq
    -\|h\|_{\Hscr}\,
    \|\phi''(x)-\phi''(z_i)\|_{\Hscr}\geq
    -\|h\|_{\Hscr}\,\eta_{\Zcal_n}.
\end{align*}
Since $q''\equiv1$ and
$\varepsilon\geq\|h\|_{\Hscr}\eta_{\Zcal_n}$, we obtain
$\widetilde h''(x)=h''(x)+\varepsilon\geq0$.
As $x$ was arbitrary, $\widetilde h$ is convex on $\Xcal$,
which proves the claim.

$(ii)$ Linearity of the payoff functional,
the payoff-representer identity and \eqref{eq:kappa_definition}
give
\begin{equation*}
    |\Rscr_{t,t+1}(\widetilde h)-\Rscr_{t,t+1}(h)|=
    \varepsilon|\Rscr_{t,t+1}(q)|=
    \varepsilon|\langle q,\psi_t\rangle_{\Hscr}|\leq
    \varepsilon\,\|q\|_{\Hscr}\,\psi_{\max}
    \quad\text{almost surely}.
\end{equation*}
\end{proof}

\begin{proof}[Proof of Proposition~\ref{prop:grid_relaxation_error}]
We start by defining
\begin{equation*}
    \varepsilon_{\lambda,n}
    \isdef c\,\|h_{\lambda,n}\|_{\Hscr}\,\Delta_{\Zcal_n,\Xcal},
    \qquad
    \widetilde h_{\lambda,n}
    \isdef h_{\lambda,n}+\varepsilon_{\lambda,n}q.
\end{equation*}
By \eqref{eq:modulus_fill_bound},
$\varepsilon_{\lambda,n}\geq
\eta_{\Zcal_n}\|h_{\lambda,n}\|_{\Hscr}$, so that
$\widetilde h_{\lambda,n}\in\Hscr_{\mathrm{conv}}$ by
Proposition~\ref{prop:convex_repair}(i). Now, since $\Sig\leq\Sig_\lambda$ and
$h_\lambda\in\Hscr_{\mathrm{conv}}\subseteq\Hscr_n$,
the payoff-norm identity \eqref{eq:payoff_norm_identity}
and the quadratic-growth inequality \eqref{eq:quadratic_growth} give
\begin{align*}
    \Ebb^\Pbb
    \left[
        \left(
            \Rscr_{t,t+1}(h_{\lambda,n})
            -
            \Rscr_{t,t+1}(h_\lambda)
        \right)^2
    \right]
    \leq
    \big\|\Sig_\lambda^{1/2}
    (h_\lambda-h_{\lambda,n})\big\|_{\Hscr}^2
    \leq
    2\left\{
        \Ecal_\lambda(h_\lambda)
        -
        \Ecal_\lambda(h_{\lambda,n})
    \right\}.
\end{align*}
Since $\widetilde h_{\lambda,n}\in\Hscr_{\mathrm{conv}}$,
optimality of $h_\lambda$ over $\Hscr_{\mathrm{conv}}$ implies
$\Ecal_\lambda(h_\lambda)\leq
\Ecal_\lambda(\widetilde h_{\lambda,n})$.
So,
\begin{equation}\label{eq:grid_relaxation_upper_bound}
    \Ebb^\Pbb
    \left[
        \left(
            \Rscr_{t,t+1}(h_{\lambda,n})
            -
            \Rscr_{t,t+1}(h_\lambda)
        \right)^2
    \right]
    \leq
    2\left\{
        \Ecal_\lambda(\widetilde h_{\lambda,n})
        -
        \Ecal_\lambda(h_{\lambda,n})
    \right\}.
\end{equation}
The expansion \eqref{eq:quadratic_expansion} with
$g-h=\varepsilon_{\lambda,n}q$, the Cauchy--Schwarz inequality and
\eqref{eq:bounded_second_moment_regularized} give
\begin{equation}\label{eq:grid_repair_objective_bound}
    \Ecal_\lambda(\widetilde h_{\lambda,n})
    -
    \Ecal_\lambda(h_{\lambda,n})
    \leq
    \Big(
        \big(\|\Sig\|_{\op}+\lambda\big)\|h_{\lambda,n}\|_{\Hscr}
        +
        \|\mu\|_{\Hscr}
    \Big)
    \varepsilon_{\lambda,n}\|q\|_{\Hscr}
    +
    \frac12
    \big(\|\Sig\|_{\op}+\lambda\big)
    \varepsilon_{\lambda,n}^2\|q\|_{\Hscr}^2.
\end{equation}
By \eqref{eq:a_priori_norm_bound},
\begin{equation*}
    \lambda\,\|h_{\lambda,n}\|_{\Hscr}\,\varepsilon_{\lambda,n}=c\lambda\,\|h_{\lambda,n}\|_{\Hscr}^2\,\Delta_{\Zcal_n,\Xcal}\leq c\,\Delta_{\Zcal_n,\Xcal}, \qquad \lambda\varepsilon_{\lambda,n}^2\leq c^2\,\Delta_{\Zcal_n,\Xcal}^2.
\end{equation*}
Since
$\Delta_{\Zcal_n,\Xcal}\leq\operatorname{diam}(\Xcal)$ and by
\eqref{eq:R_lambda_n},
$1+\|h_{\lambda,n}\|_{\Hscr}+\|h_{\lambda,n}\|_{\Hscr}^2\leq(1+\psi_{\max}^{-1}+\psi_{\max}^{-2})R_{\lambda,n}^2$,
the right-hand side of \eqref{eq:grid_repair_objective_bound} is at most
$CR_{\lambda,n}^2\Delta_{\Zcal_n,\Xcal}$, where $C$ depends only on
$\psi_{\max}$, $\|\Sig\|_{\op}$, $\|\mu\|_{\Hscr}$ and the kernel. Combined with
\eqref{eq:grid_relaxation_upper_bound}, this proves
\eqref{eq:grid_relaxation_error}. For $n\geq2$ equally spaced points spanning $\Xcal$,
$\Delta_{\Zcal_n,\Xcal}\lesssim n^{-1}$ by \citet[Proposition~14.1]{Wen05}.
\end{proof}

\medskip\noindent\textit{Regularization error.}\quad
\begin{proof}[Proof of Proposition~\ref{prop:regularization_error}]
$(i)$ The inequality \eqref{eq:regularized_population_convergence}
follows directly from \eqref{eq:main_projection_inequality}.
Since $\Hscr_{\mathrm{conv}}\subseteq\Fcal$ and $h_\lambda$
minimizes $\Ecal_\lambda$ over $\Hscr_{\mathrm{conv}}$,
for every $g\in\Hscr_{\mathrm{conv}}$ we have
\begin{equation*}
    \Ecal^\star
    \leq \Ecal(h_\lambda)
    \leq \Ecal_\lambda(h_\lambda)
    \leq \Ecal(g)+\frac{\lambda}{2}\|g\|_{\Hscr}^2.
\end{equation*}
Taking the limit superior as $\lambda\downarrow0$ and then
the infimum over $g\in\Hscr_{\mathrm{conv}}$, we obtain
\begin{equation*}
    \Ecal^\star
    \leq
    \liminf_{\lambda\downarrow0}\Ecal(h_\lambda)
    \leq
    \limsup_{\lambda\downarrow0}\Ecal(h_\lambda)
    \leq
    \inf_{g\in\Hscr_{\mathrm{conv}}}\Ecal(g)
    =\Ecal^\star,
\end{equation*}
where the last equality follows from
\eqref{eq:rkhs_approximation_zero}.
Hence $\Ecal(h_\lambda)\to\Ecal^\star$, and
\eqref{eq:regularized_population_convergence} gives the
desired payoff convergence.

\medskip
\noindent
$(ii)$ Set $d_\lambda\isdef h_\lambda-h_0$.
Since $\Rscr_{t,t+1}(h_0)=\Rscr^\star_{t,t+1}$ in
$L^2_\Pbb$, linearity of the payoff functional and
\eqref{eq:payoff_norm_identity} give
\begin{equation*}
    \Ebb^\Pbb
    \left[
        \left(
            \Rscr_{t,t+1}(h_\lambda)
            -
            \Rscr^\star_{t,t+1}
        \right)^2
    \right]
    =
    \|\Sig^{1/2}d_\lambda\|_{\Hscr}^2.
\end{equation*}
Lemma~\ref{lem:variational_regularized_optimizers}, applied with $h=h_0$, gives $ \left\langle
        \Sig_\lambda h_\lambda-\mu,-d_\lambda
    \right\rangle_{\Hscr}\geq0$. Since $\Hscr_{\mathrm{conv}}\subseteq\Fcal$ and
$\Rscr_{t,t+1}(h_0)=\Rscr^\star_{t,t+1}$ in $L^2_\Pbb$,
$h_0$ minimizes $\Ecal$ over $\Hscr_{\mathrm{conv}}$.
The first-order optimality condition used in the proof of
Lemma~\ref{lem:variational_regularized_optimizers} therefore gives $ \left\langle
        \Sig h_0-\mu,d_\lambda
    \right\rangle_{\Hscr}\geq0.$ Adding these inequalities and using
$\Sig_\lambda=\Sig+\lambda I_{\Hscr}$ gives $ \|\Sig_\lambda^{1/2}d_\lambda\|_{\Hscr}^2
    \leq
    -\lambda\langle h_0,d_\lambda\rangle_{\Hscr}.$ By the source condition, there exists $w\in\Hscr$ such
that $h_0=\Sig^\nu w$. For $0<\nu<1/2$, the \emph{interpolation
inequality}\footnote{The inequality holds for fractional powers
of positive self-adjoint operators; see
\citet[Eq.~(2.49), p.~47]{EnglHankeNeubauer1996}.}
gives
\begin{align*}
    \|\Sig^\nu d_\lambda\|_{\Hscr}\leq
    \|\Sig^{1/2}d_\lambda\|_{\Hscr}^{2\nu} \; 
    \|d_\lambda\|_{\Hscr}^{1-2\nu}\leq
    \lambda^{\nu-1/2}\,
    \|\Sig_\lambda^{1/2}d_\lambda\|_{\Hscr},
\end{align*}
where the last inequality follows from
$\Sig\leq\Sig_\lambda$ and
$\lambda I_{\Hscr}\leq\Sig_\lambda$. By self-adjointness of $\Sig^\nu$ and
the Cauchy--Schwarz inequality,
\begin{align*}
    \|\Sig_\lambda^{1/2}d_\lambda\|_{\Hscr}^2\leq
    -\lambda\,\langle w,\Sig^\nu d_\lambda\rangle_{\Hscr}\leq
    \lambda^{\nu+1/2}\,\|w\|_{\Hscr} \; 
    \|\Sig_\lambda^{1/2}d_\lambda\|_{\Hscr}.
\end{align*}
It follows that
$\|\Sig_\lambda^{1/2}d_\lambda\|_{\Hscr}
\leq\lambda^{\nu+1/2}\|w\|_{\Hscr}$.
Therefore,
\begin{equation*}
    \|\Sig^{1/2}d_\lambda\|_{\Hscr}^2
    \leq
    \|\Sig_\lambda^{1/2}d_\lambda\|_{\Hscr}^2
    \leq
    \lambda^{2\nu+1}\,\|w\|_{\Hscr}^2,
\end{equation*}
which establishes \eqref{eq:regularization_payoff_rate_main}.
\end{proof}

Under attainment and a sufficiently dense convexity grid relative to
$\lambda$, the residual bound $R_{\lambda,n}$ entering
Propositions~\ref{prop:grid_relaxation_error}
and~\ref{prop:statistical_estimation_error} can be bounded uniformly in
$\lambda$ and $n$.

\begin{lemma}[Uniform bound on $R_{\lambda,n}$]
\label{lem:uniform_norm_bound}
Suppose that there exists $h_0\in\Hscr_{\mathrm{conv}}$
such that $\Rscr_{t,t+1}(h_0)=\Rscr^\star_{t,t+1}$ in $L^2_\Pbb$.
There is a constant $c_0>0$, which depends on $\|\Sig\|_{\op}$,
$\|\mu\|_{\Hscr}$ and the kernel but neither on $n$ nor on $\lambda$, such
that $\Delta_{\Zcal_n,\Xcal}\leq c_0\lambda$ implies
\begin{equation*}
    \|h_{\lambda,n}\|_{\Hscr}
    \leq
    1+\sqrt2\,\|h_0\|_{\Hscr}
    \qquad\text{and}\qquad
    R_{\lambda,n}
    \leq
    1+\psi_{\max}\left(1+\sqrt2\,\|h_0\|_{\Hscr}\right).
\end{equation*}
If $\Zcal_n$ consists of $n\geq2$ equally spaced points spanning
$\Xcal$, the condition holds whenever $n\lambda$ exceeds a constant
that depends neither on $n$ nor on $\lambda$.
\end{lemma}

\begin{proof}
Write $\Delta=\Delta_{\Zcal_n,\Xcal}$, and
let $\widetilde h_{\lambda,n}=h_{\lambda,n}+\varepsilon_{\lambda,n}q$
be the repaired contract of the proof of
Proposition~\ref{prop:grid_relaxation_error}, with
$\varepsilon_{\lambda,n}=c\|h_{\lambda,n}\|_{\Hscr}\Delta$.
Since $h_0\in\Hscr_{\mathrm{conv}}\subseteq\Hscr_n$ and
$h_{\lambda,n}$ minimizes $\Ecal_\lambda$ over $\Hscr_n$, and since
$\widetilde h_{\lambda,n}\in\Hscr_{\mathrm{conv}}$ and $h_0$ minimizes
$\Ecal$ over $\Hscr_{\mathrm{conv}}$,
\begin{equation*}
    \Ecal(h_{\lambda,n})
    +\frac{\lambda}{2}\|h_{\lambda,n}\|_{\Hscr}^2
    \leq
    \Ecal(h_0)+\frac{\lambda}{2}\|h_0\|_{\Hscr}^2
    \leq
    \Ecal(\widetilde h_{\lambda,n})
    +\frac{\lambda}{2}\|h_0\|_{\Hscr}^2.
\end{equation*}
The expansion \eqref{eq:quadratic_expansion} for $\Ecal$, the
Cauchy--Schwarz inequality and $\Delta\leq\operatorname{diam}(\Xcal)$
give
\begin{equation*}
\begin{split}
    \Ecal(\widetilde h_{\lambda,n})-\Ecal(h_{\lambda,n})
    &\leq
    \left(
        \|\Sig\|_{\op}\,\|h_{\lambda,n}\|_{\Hscr}
        +\|\mu\|_{\Hscr}
    \right)
    \varepsilon_{\lambda,n}\,\|q\|_{\Hscr}
    +\frac12\|\Sig\|_{\op}\,
    \varepsilon_{\lambda,n}^2\,\|q\|_{\Hscr}^2
    \\
    &\leq
    A\,\|h_{\lambda,n}\|_{\Hscr}^2\,\Delta
    +B\,\|h_{\lambda,n}\|_{\Hscr}\,\Delta,
\end{split}
\end{equation*}
where $A,B>0$ depend on $\|\Sig\|_{\op}$, $\|\mu\|_{\Hscr}$ and
the kernel but neither on $n$ nor on $\lambda$. Combining the two
inequalities above gives
\begin{equation*}
    \frac{\lambda}{2}\|h_{\lambda,n}\|_{\Hscr}^2
    \leq
    A\,\|h_{\lambda,n}\|_{\Hscr}^2\,\Delta
    +B\,\|h_{\lambda,n}\|_{\Hscr}\,\Delta
    +\frac{\lambda}{2}\|h_0\|_{\Hscr}^2.
\end{equation*}
If $\Delta\leq c_0\lambda$ with $c_0\isdef1/(4\max\{A,B\})$, then
$A\|h_{\lambda,n}\|_{\Hscr}^2\Delta
\leq\lambda\|h_{\lambda,n}\|_{\Hscr}^2/4$ and
$B\|h_{\lambda,n}\|_{\Hscr}\Delta
\leq\lambda\|h_{\lambda,n}\|_{\Hscr}/4$, so that
\begin{equation*}
    \|h_{\lambda,n}\|_{\Hscr}^2
    \leq
    \|h_{\lambda,n}\|_{\Hscr}+2\|h_0\|_{\Hscr}^2.
\end{equation*}
Solving this quadratic inequality gives
\begin{equation*}
    \|h_{\lambda,n}\|_{\Hscr}
    \leq
    \frac12+\left(\frac14+2\|h_0\|_{\Hscr}^2\right)^{1/2}
    \leq
    1+\sqrt2\,\|h_0\|_{\Hscr}.
\end{equation*}
The bound on $R_{\lambda,n}$ follows from \eqref{eq:R_lambda_n}.
For $n\geq2$ equally spaced points spanning $\Xcal$, the bound
$\Delta\lesssim n^{-1}$ established in the proof of
Proposition~\ref{prop:grid_relaxation_error} gives the last claim.
\end{proof}

\subsection{Statistical estimation error}
\label{appendix_subsec:statistical_estimation_error}

We adopt the definition of $\tau$-mixing given in
\citet[Definition~2.2 and Example~2.3]{BlanchardZadorozhnyi2019}, formulated
with conditioning on the infinite past of the process. Let $\Vscr\isdef(V_t)_{t\in\Zbb}$ be a
stochastic process, define
$\Sscr_{-\infty}^{j}(\Vscr)\isdef\sigma(V_t:t\le j)$, and let $\Vcal$ be a
subset of a Banach space $(\Bcal,\|\cdot\|)$. Denote by
$\Cscr_b^{0,1}(\Vcal)$ the space of bounded real-valued Lipschitz functions on
$\Vcal$. For $f\in\Cscr_b^{0,1}(\Vcal)$, set
\begin{equation*}
    |f|_{\Cscr^{0,1}}
    \isdef
    \sup_{\substack{x,y\in\Vcal\\x\ne y}}
    \frac{|f(x)-f(y)|}{\|x-y\|},
    \qquad
    \|f\|_{\Cscr^{0,1}}
    \isdef
    \|f\|_\infty+|f|_{\Cscr^{0,1}},
\end{equation*}
and let $\Cscr_1^{0,1}(\Vcal)\isdef\left\{
f\in\Cscr_b^{0,1}(\Vcal):|f|_{\Cscr^{0,1}}\le1\right\}$. A strictly
stationary process $\Vscr$ taking values in $\Vcal$ is
\emph{$\tau$-mixing} if $\tau_\Vscr(m)\to0$ as $m\to\infty$, where
\begin{equation}\label{eq:tau_mixing_coefficient}
    \tau_\Vscr(m)
    \isdef
    \sup_{f\in\Cscr_1^{0,1}(\Vcal)}
    \left\|
        \Ebb^\Pbb\!\left[
            f(V_m)
            \,\middle|\,
            \Sscr_{-\infty}^{0}(\Vscr)
        \right]
        -
        \Ebb^\Pbb\!\left[f(V_m)\right]
    \right\|_\infty,
    \qquad m\in\Nbb.
\end{equation}
It is \emph{polynomially $\tau$-mixing} if $\tau_\Vscr(m)\le cm^{-\gamma}$
for some constants $c\ge0$, $\gamma>0$ and all $m\in\Nbb$. In
Assumption~\ref{assumption:tau_mixing}, $\tau_\psi(m)$ is
\eqref{eq:tau_mixing_coefficient} for $\Vscr=(\psi_t)_{t\in\Zbb}$ and
$\Vcal=\Bcal=\Hscr$.

In \eqref{eq:effective_dimension_definition}, the eigenvalues
$\lambda_1(\Sig)\geq\lambda_2(\Sig)\geq\cdots\geq0$ of $\Sig$ are ordered
nonincreasingly, and the effective dimension also satisfies
$\Ncal(\lambda)=\Ebb^\Pbb\|\Sig_\lambda^{-1/2}\psi_t\|_{\Hscr}^2$. Its growth as $\lambda\downarrow0$ is determined by the decay of the
eigenvalues of $\Sig$, which we bound through the approximation numbers of
$J_\Pbb$. For a compact operator $L$ between
Hilbert spaces, the $j$-th \emph{approximation number} $a_j(L)$ is the operator-norm
distance from $L$ to the operators of rank less than $j$. In Hilbert spaces it
coincides with the $j$-th singular value \citep{Konig}, so that
\begin{equation}\label{eq:approximation_number_eigenvalue}
    \lambda_j(L^\ast L)
    =
    a_j(L)^2.
\end{equation}

\begin{lemma}[Effective-dimension bound]
\label{lem:effective_dimension_bound}
Suppose Assumptions~\ref{assumption:finite_market_boundedness}
and~\ref{assumption:strict_stationarity} hold. Then, for every
$\lambda>0$,
\begin{equation*}
    \Ncal(\lambda)\lesssim\lambda^{-1/2},
\end{equation*}
where the implicit constant depends only on the kernel, the domain
$\Xcal$ and the constant $\Pi$ in \eqref{eq:payoff_lipschitz_C2},
but not on $\lambda$.
\end{lemma}

\begin{proof}
By Lemma~\ref{lem:matern_kernel_smoothness}, the identification
$E\colon\Hscr\to H^4(\Xcal)$ is bounded. The Sobolev embedding theorem of
\citet[Theorem~4.12]{Adams_book} implies that the embedding
$S\colon H^3(\Xcal)\hookrightarrow\Ccal^2(\Xcal)$ is bounded, and
\citet[Theorem~3.3.4]{Edmunds1996} implies that the embedding
$I_{4,3}\colon H^4(\Xcal)\hookrightarrow H^3(\Xcal)$ is compact with
$a_j(I_{4,3})\lesssim j^{-1}$.\footnote{This is the special case
$p_1=p_2=q_1=q_2=2$, $s_1=4$, $s_2=3$, $d=1$ of that theorem, using that the
Triebel--Lizorkin space $F^s_{2,2}(\Xcal)$ equals $H^s(\Xcal)$.}
By \eqref{eq:payoff_lipschitz_C2}, applied to $h$ and the zero function,
$\|\Rscr_{t,t+1}(h)\|_{L^2_\Pbb}\leq\Pi\|h\|_{\Ccal^2(\Xcal)}$. The
population payoff operator therefore factors through bounded maps as
\begin{equation*}
    J_\Pbb \colon \Hscr
    \xrightarrow{\,E\,}
    H^4(\Xcal)
    \xrightarrow{\,I_{4,3}\,}
    H^3(\Xcal)
    \xrightarrow{\,S\,}
    \Ccal^2(\Xcal)
    \longrightarrow
    L^2_\Pbb,
\end{equation*}
where the last map is $h\mapsto\Rscr_{t,t+1}(h)$. By the ideal property of
approximation numbers \citep{Konig},
\begin{equation*}
    a_j(J_\Pbb)
    \lesssim
    a_j(I_{4,3})
    \lesssim
    j^{-1}.
\end{equation*}
Since $\Sig=J_\Pbb^\ast J_\Pbb$, \eqref{eq:approximation_number_eigenvalue}
yields $\lambda_j(\Sig)=a_j(J_\Pbb)^2\leq Cj^{-2}$ for some finite $C>0$.
With the change of variable $u = \lambda C^{-1} t^2$,
\begin{equation*}
      \Ncal(\lambda)
    \leq
    \sum_{j=1}^{\infty}
    \frac{1}{1+\lambda C^{-1} j^2}
    \leq \int_0^\infty
    \frac{\d t}{1+\lambda C^{-1}t^2} = \frac{1}{2}\lambda^{-1/2} \, C^{1/2}
    \int_0^\infty
    \frac{u^{-1/2}}{1+u}\d u  \lesssim \lambda^{-1/2}.
\end{equation*}
\end{proof}

Under the maintained convention $\Sig\neq0$ of
Section~\ref{subsec:payoff_recovery}, and with $R_{\lambda,n}$ as in
\eqref{eq:R_lambda_n}, following \citet{BlanchardZadorozhnyi2019} and \citet{sen2025}, define
\begin{equation}\label{eq:effective_sample_size_OVS}
    \ell^\star(\lambda,\Zcal_n,T)
    \isdef
    \min\left\{
    \left\lfloor
    \left(
        \frac{
            R_{\lambda,n}
            \sqrt{\lambda\Ncal(\lambda)}
        }{
            (\psi_{\max}+2R_{\lambda,n})c_\tau
        }
    \right)^{\frac{2}{2\gamma_\tau+1}}
    \left(
        \frac{T}{2}
    \right)^{\frac{2\gamma_\tau}{2\gamma_\tau+1}}
    \right\rfloor,\;
    T
    \right\}.
\end{equation}
For $\delta\in(0,1)$, let
\begin{equation}\label{eq:effective_sample_threshold_OVS}
    \ell_0(\lambda,\delta)
    \isdef
    \frac{900\psi_{\max}^2}{\lambda}
    \max\{\Ncal(\lambda),1\}
    \log^2\left(\frac{4}{\delta}\right),
\end{equation}
and
\begin{equation}\label{eq:sample_size_threshold_OVS}
    T_0(\lambda,\Zcal_n,\delta)
    \isdef
    \max\left\{
    \left\lceil
        2
        \left\lceil
            \ell_0(\lambda,\delta)
        \right\rceil^{\frac{2\gamma_\tau+1}{2\gamma_\tau}}
        \left(
            \frac{
                (\psi_{\max}+2R_{\lambda,n})c_\tau
            }{
                R_{\lambda,n}
                \sqrt{\lambda\Ncal(\lambda)}
            }
        \right)^{1/\gamma_\tau}
    \right\rceil,\;
    \left\lceil
        \ell_0(\lambda,\delta)
    \right\rceil
    \right\}.
\end{equation}
The quantity $\ell^\star(\lambda,\Zcal_n,T)$ is an explicit lower bound on
the effective sample size, in the sense of
\citet[equation~(3.2)]{BlanchardZadorozhnyi2019}, of the centered process that
enters the proof of Proposition~\ref{prop:statistical_estimation_error}. The quantity $\ell_0(\lambda,\delta)$ is
an effective sample size sufficient for the empirical regularized
second-moment operator to be a stable perturbation of $\Sig_\lambda$ with high
probability, and $T_0(\lambda,\Zcal_n,\delta)$ is the corresponding sufficient
sample-size condition. By construction, $T\geq T_0(\lambda,\Zcal_n,\delta)$
implies $\ell^\star(\lambda,\Zcal_n,T)\geq\lceil\ell_0(\lambda,\delta)\rceil\geq1$.

\begin{proof}[Proof of Proposition~\ref{prop:statistical_estimation_error}]
Set
$d_{\lambda,T,n}\isdef
\widehat h_{\lambda,T,n}-h_{\lambda,n}$.
Since $h_{\lambda,n}, \, \widehat h_{\lambda,T,n} \in \Hscr_n$, applying
\eqref{eq:vi_grid_population} with $h=\widehat h_{\lambda,T,n}$ and
\eqref{eq:vi_grid_empirical} with $h=h_{\lambda,n}$ gives
\begin{equation*}
    \big\langle
        \Sig_\lambda h_{\lambda,n}-\mu,
        d_{\lambda,T,n}
    \big\rangle_{\Hscr} \;
    \geq \; 0,
    \qquad
     \big\langle
        \widehat\Sig_{\lambda,T}\widehat h_{\lambda,T,n}
        -\widehat\mu_T,
        -d_{\lambda,T,n}
    \big\rangle_{\Hscr} \;
    \geq \; 0.
\end{equation*}
Adding these inequalities, using
$\widehat h_{\lambda,T,n}=h_{\lambda,n}+d_{\lambda,T,n}$ and noting that $\widehat \Sig_{\lambda,T} -\Sig_\lambda =\widehat \Sig_T -\Sig$, gives
\begin{equation}\label{eq:constrained_basic_inequality}
 \left\langle
        \widehat\Sig_{\lambda,T}d_{\lambda,T,n},
        d_{\lambda,T,n}
    \right\rangle_{\Hscr}
    \leq
    \left\langle
        (\widehat\mu_T-\mu)
        -
       (\widehat\Sig_T-\Sig)h_{\lambda,n},
        d_{\lambda,T,n}
    \right\rangle_{\Hscr}.
\end{equation}
By linearity of the payoff and the norm identity \eqref{eq:payoff_norm_identity},
\begin{equation}  \label{eq:statistical_payoff_weighted_bound}
    \Ebb^\Pbb
    \left[
        \left(
            \Rscr_{t,t+1}(\widehat h_{\lambda,T,n})
            -
            \Rscr_{t,t+1}(h_{\lambda,n})
        \right)^2
    \right]=
    \left\|
        \Sig^{1/2}d_{\lambda,T,n}
    \right\|_{\Hscr}^2
    \leq
    \left\|
        \Sig_\lambda^{1/2}d_{\lambda,T,n}
    \right\|_{\Hscr}^2.
\end{equation}
Suppose that
\begin{equation}\label{eq:relative_covariance_bound_OVS}
    \left\|
        \Sig_\lambda^{-1/2}
        (\widehat\Sig_T-\Sig)
        \Sig_\lambda^{-1/2}
    \right\|_{\op}
    \leq
    \frac{1}{2}.
\end{equation}
Then
$\widehat\Sig_{\lambda,T}=\Sig_\lambda+(\widehat\Sig_T-\Sig)\geq\frac{1}{2}\Sig_\lambda$,
and \eqref{eq:constrained_basic_inequality} gives
\begin{equation*}
\begin{split}
  \left\|
        \Sig_\lambda^{1/2}d_{\lambda,T,n}
    \right\|_{\Hscr}^2 \;
    &\leq \;
    2\left\langle
        \widehat\Sig_{\lambda,T}d_{\lambda,T,n},
        d_{\lambda,T,n}
    \right\rangle_{\Hscr}
    \\
    &\leq \;
    2\left\langle
        \Sig_\lambda^{-1/2}
        \big(
            (\widehat\mu_T-\mu)
            -
            (\widehat\Sig_T-\Sig)h_{\lambda,n}
        \big),
        \Sig_\lambda^{1/2}d_{\lambda,T,n}
    \right\rangle_{\Hscr}.
\end{split}
\end{equation*}
The Cauchy--Schwarz inequality then gives
\begin{equation}\label{eq:constrained_whitened_bound}
  \left\|
        \Sig_\lambda^{1/2}d_{\lambda,T,n}
    \right\|_{\Hscr} \;
    \leq \;
    2
    \left\|
        \Sig_\lambda^{-1/2}
        \big(
            (\widehat\mu_T-\mu)
            -
            (\widehat\Sig_T-\Sig)h_{\lambda,n}
        \big)
    \right\|_{\Hscr}.
\end{equation}
For the fixed population optimizer $h_{\lambda,n}$, define
\begin{equation*}
    W_t\isdef
    \Sig_\lambda^{-1/2}\psi_t
    \big(1-\langle h_{\lambda,n},\psi_t\rangle_{\Hscr}\big),
    \qquad
    \xi_t\isdef W_t-\Ebb^\Pbb[W_t].
\end{equation*}
Since $\Ebb^\Pbb[W_t]=
\Sig_\lambda^{-1/2}(\mu-\Sig h_{\lambda,n})$,
the definitions of the population and empirical moments give
\begin{equation*}
    \Sig_\lambda^{-1/2}
    \big(
        (\widehat\mu_T-\mu)
        -
        (\widehat\Sig_T-\Sig)h_{\lambda,n}
    \big)
    =
    \frac1T\sum_{t=0}^{T-1}\xi_t.
\end{equation*}
The process $(\xi_t)$ is centered and strictly stationary.
Moreover, the arguments in the proof of
\citet[Lemma~C.1]{sen2025}, applied with $Y_t\equiv1$ and
with $\psi_{\max}$, $h_{\lambda,n}$ and $R_{\lambda,n}$
in place of $\kappa$, $h_\lambda$ and $R_\lambda$,
respectively, give
\begin{equation*}
    \|\xi_t\|_{\Hscr}
    \leq\frac{2\psi_{\max}R_{\lambda,n}}{\sqrt{\lambda}}
    \quad\text{almost surely},
    \qquad
    \Ebb^\Pbb\|\xi_t\|_{\Hscr}^2
    \leq R_{\lambda,n}^2\,\Ncal(\lambda).
\end{equation*}
The same arguments show that $(\xi_t)$ is $\tau$-mixing with
\begin{equation*}
    \tau_\xi(m)
    \leq
    \frac{(\psi_{\max}+2R_{\lambda,n})c_\tau}
    {\sqrt{\lambda}}\,
    m^{-\gamma_\tau}.
\end{equation*}
Following the proof of \citet[Theorem~3.1]{sen2025},
these bounds imply that the effective sample size of
$(\xi_t)$ is bounded below by
$\ell^\star(\lambda,\Zcal_n,T)$. Applying the concentration
inequality of \citet[Corollary~3.7]{BlanchardZadorozhnyi2019}
therefore gives, with probability at least $1-\delta/2$,
\begin{equation}\label{eq:centered_score_bound_OVS}
    \left\|
        \frac1T\sum_{t=0}^{T-1}\xi_t
    \right\|_{\Hscr}
    \leq
    R_{\lambda,n}
    \log\left(\frac{4}{\delta}\right)
    \left[
        13\sqrt{
            \frac{\Ncal(\lambda)}
            {\ell^\star(\lambda,\Zcal_n,T)}
        }
        +
        \frac{42\psi_{\max}}
        {\sqrt{\lambda}\,
         \ell^\star(\lambda,\Zcal_n,T)}
    \right].
\end{equation}
For the empirical second-moment operator, the proof of
\citet[Proposition~C.2]{sen2025} applies since
\begin{equation*}
    \frac{R_{\lambda,n}}
    {\psi_{\max}+2R_{\lambda,n}}
    \leq\frac12.
\end{equation*}
Hence \eqref{eq:relative_covariance_bound_OVS} holds with
probability at least $1-\delta/2$ whenever
$\ell^\star(\lambda,\Zcal_n,T)\geq\ell_0(\lambda,\delta)$,
which is ensured by $T\geq T_0(\lambda,\Zcal_n,\delta)$. By the union bound, \eqref{eq:relative_covariance_bound_OVS}
and \eqref{eq:centered_score_bound_OVS} hold simultaneously
with probability at least $1-\delta$. Combining
\eqref{eq:statistical_payoff_weighted_bound},
\eqref{eq:constrained_whitened_bound} and
\eqref{eq:centered_score_bound_OVS}, and using
$(a+b)^2\leq2(a^2+b^2)$, gives
\eqref{eq:statistical_estimation_error}.
\end{proof}

The bound \eqref{eq:statistical_estimation_error} simplifies when
$\Ncal(\lambda)\geq\frac12$, which holds for every
$\lambda\leq\|\Sig\|_{\op}$ since the summand corresponding to the
largest eigenvalue in \eqref{eq:effective_dimension_definition}
is then at least $\frac12$.
Under the conditions of Proposition~\ref{prop:statistical_estimation_error}
and $\Ncal(\lambda)\geq\frac12$, with probability at least $1-\delta$,
\begin{equation}\label{eq:statistical_rate_bound}
    \Ebb^\Pbb
    \left[
        \left(
            \Rscr_{t,t+1}(\widehat h_{\lambda,T,n})
            -
            \Rscr_{t,t+1}(h_{\lambda,n})
        \right)^2
    \right]
    \lesssim
    R_{\lambda,n}^2
    \log^2\left(\frac{4}{\delta}\right)
    \Ncal(\lambda)^{\frac{2\gamma_\tau}{2\gamma_\tau+1}}\,
    \lambda^{-\frac{1}{2\gamma_\tau+1}}\,
    T^{-\frac{2\gamma_\tau}{2\gamma_\tau+1}},
\end{equation}
where the implicit constant depends only on $\psi_{\max}$,
$c_\tau$ and $\gamma_\tau$.

To establish this bound, write
$\ell^\star=\ell^\star(\lambda,\Zcal_n,T)$.
Since $\ell^\star\geq\ell_0(\lambda,\delta)$ and
$\Ncal(\lambda)\geq\frac12$, the second term in the bracket of
\eqref{eq:statistical_estimation_error} satisfies
\begin{equation*}
    \frac{\psi_{\max}^2}{\lambda\ell^{\star2}}
    \leq
    \frac{1}{900\max\{\Ncal(\lambda),1\}\ell^\star}
    \leq
    \frac{2\Ncal(\lambda)}{900\ell^\star}.
\end{equation*}
Let $A$ denote the argument of the floor function in
\eqref{eq:effective_sample_size_OVS}, so that
$\ell^\star=\min\{\lfloor A\rfloor,T\}$.
Since $\ell^\star\geq1$, we have $A\geq1$ and hence
$\ell^\star\geq\min\{A/2,T\}$.
Moreover, since $R_{\lambda,n}\geq1$,
\begin{equation*}
    \frac{1}{\psi_{\max}+2}
    \leq
    \frac{R_{\lambda,n}}{\psi_{\max}+2R_{\lambda,n}}
    \leq
    \frac12.
\end{equation*}
The upper bound on this ratio and
$\lambda\Ncal(\lambda)\leq\tr(\Sig)\leq\psi_{\max}^2$
imply $A\lesssim T$, so that $\ell^\star\gtrsim A$.
Using the lower bound on the ratio, we therefore obtain
\begin{equation*}
    \ell^\star
    \gtrsim
    \big(\lambda\Ncal(\lambda)\big)^{\frac{1}{2\gamma_\tau+1}}\,
    T^{\frac{2\gamma_\tau}{2\gamma_\tau+1}},
\end{equation*}
where the implicit constant depends only on $\psi_{\max}$,
$c_\tau$ and $\gamma_\tau$.
Substituting these bounds into \eqref{eq:statistical_estimation_error}
gives \eqref{eq:statistical_rate_bound}.

The sample-size threshold \eqref{eq:sample_size_threshold_OVS}
also simplifies for small $\lambda$.
Fix $\delta\in(0,1)$ and suppose
$0<\lambda\leq\min\{1,\|\Sig\|_{\op}\}$.
Then $\Ncal(\lambda)\geq\frac12$, and the definition of
$\ell_0(\lambda,\delta)$ gives
$\lceil\ell_0(\lambda,\delta)\rceil
\lesssim\Ncal(\lambda)/\lambda$.
Using this bound and
$(\psi_{\max}+2R_{\lambda,n})/R_{\lambda,n}\leq\psi_{\max}+2$
in \eqref{eq:sample_size_threshold_OVS}, we obtain
\begin{equation*}
\begin{split}
    T_0(\lambda,\Zcal_n,\delta)
    &\lesssim
    \left(\frac{\Ncal(\lambda)}{\lambda}\right)^{
        \frac{2\gamma_\tau+1}{2\gamma_\tau}}\,
    \big(\lambda\Ncal(\lambda)\big)^{-\frac{1}{2\gamma_\tau}}
    +
    \frac{\Ncal(\lambda)}{\lambda}
    \\
    &\lesssim
    \Ncal(\lambda)\,\lambda^{-\frac{\gamma_\tau+1}{\gamma_\tau}},
\end{split}
\end{equation*}
where the last inequality uses $\lambda\leq1$.
By Lemma~\ref{lem:effective_dimension_bound},
$\Ncal(\lambda)\lesssim\lambda^{-1/2}$, so that
\begin{equation}\label{eq:sample_size_threshold_simplified}
    T_0(\lambda,\Zcal_n,\delta)
    \lesssim
    \Ncal(\lambda)\,\lambda^{-\frac{\gamma_\tau+1}{\gamma_\tau}}
    \lesssim
    \lambda^{-\frac{3\gamma_\tau+2}{2\gamma_\tau}},
\end{equation}
where the implicit constant depends on $\delta$, $\psi_{\max}$,
$c_\tau$, $\gamma_\tau$, the kernel and $\Xcal$, but not on
$\lambda$ or $\Zcal_n$.

\subsection{Payoff-recovery guarantees}
\label{appendix_subsec:payoff_guarantees}

\begin{proof}[Proof of Corollary~\ref{cor:payoff_consistency}]
Fix $\delta\in(0,1)$. Since $\lambda_T\to0$, for all sufficiently
large $T$, we have $0<\lambda_T\leq\min\{1,\|\Sig\|_{\op}\}$ and hence
\begin{equation*}
    \frac12\leq\Ncal(\lambda_T)\lesssim\lambda_T^{-1/2},
    \qquad
    R_{\lambda_T,n_T}\lesssim\lambda_T^{-1/2},
\end{equation*}
by Lemma~\ref{lem:effective_dimension_bound} and
\eqref{eq:a_priori_norm_bound}.
By \eqref{eq:sample_size_threshold_simplified} and the third
condition in \eqref{eq:consistency_conditions},
\begin{equation*}
    \frac{T_0(\lambda_T,\Zcal_{n_T},\delta)}{T}
    \lesssim
    \left(
        \lambda_T T^{\frac{2\gamma_\tau}{3\gamma_\tau+2}}
    \right)^{-\frac{3\gamma_\tau+2}{2\gamma_\tau}}
    \to0.
\end{equation*}
Thus, the statistical error bound
\eqref{eq:statistical_rate_bound} applies for all sufficiently
large $T$ and gives, with probability at least $1-\delta$,
\begin{align*}
    \Ebb^\Pbb
    \left[
        \left(
            \Rscr_{t,t+1}(\widehat h_{\lambda_T,T,n_T})
            -
            \Rscr_{t,t+1}(h_{\lambda_T,n_T})
        \right)^2
    \right] \lesssim
    \lambda_T^{-\frac{3\gamma_\tau+2}{2\gamma_\tau+1}}\,
    T^{-\frac{2\gamma_\tau}{2\gamma_\tau+1}}
    =
    \left(
        \lambda_T T^{\frac{2\gamma_\tau}{3\gamma_\tau+2}}
    \right)^{-\frac{3\gamma_\tau+2}{2\gamma_\tau+1}}
    \to0,
\end{align*}
where the implicit constant may depend on $\delta$ but is
independent of $T$. By Proposition~\ref{prop:grid_relaxation_error},
\begin{align*}
    \Ebb^\Pbb
    \left[
        \left(
            \Rscr_{t,t+1}(h_{\lambda_T,n_T})
            -
            \Rscr_{t,t+1}(h_{\lambda_T})
        \right)^2
    \right]\lesssim
    R_{\lambda_T,n_T}^2\, n_T^{-1}
    \lesssim
    (n_T\lambda_T)^{-1}
    \to0.
\end{align*}
Finally, since $\lambda_T\to0$,
Proposition~\ref{prop:regularization_error}(i) gives
that the regularization error tends to zero.
Combining these three bounds with the payoff-error
decomposition \eqref{eq:payoff_error_decomposition}
and noting that $\delta$ is arbitrary yields the desired
convergence in probability.
\end{proof}

\noindent The proof uses the grid only through
$\Delta_{\Zcal_{n_T},\Xcal}/\lambda_T\to0$, so the conclusion holds for any
deterministic convexity grids with this property.

\medskip\noindent\textit{Payoff consistency under global convexity.}\quad
We establish that the convexity repair of
Proposition~\ref{prop:convex_repair} preserves payoff consistency.
Define the repaired estimator
\begin{equation*}
    \widetilde h_{\lambda,T,n}\isdef
    \widehat h_{\lambda,T,n}+\varepsilon_{\lambda,T,n}q,
    \qquad
    \varepsilon_{\lambda,T,n}\isdef
    \eta_{\Zcal_n}\|\widehat h_{\lambda,T,n}\|_{\Hscr}.
\end{equation*}
By Proposition~\ref{prop:convex_repair}(i),
$\widetilde h_{\lambda,T,n}\in\Hscr_{\mathrm{conv}}$.
Moreover, part $(ii)$ of the same proposition bounds the absolute payoff difference between
the original and repaired estimators by
$\varepsilon_{\lambda,T,n}\psi_{\max}\|q\|_{\Hscr}$ almost surely.
Combining \eqref{eq:a_priori_norm_bound} and
\eqref{eq:modulus_fill_bound} gives
$\varepsilon_{\lambda,T,n}\leq
c\,\Delta_{\Zcal_n,\Xcal}\lambda^{-1/2}$.
The inequality $(a+b)^2\leq2(a^2+b^2)$ then gives
\begin{equation}\label{eq:repair_error}
\begin{split}
    &\Ebb^\Pbb
    \left[
        \left(
            \Rscr_{t,t+1}(\widetilde h_{\lambda,T,n})
            -
            \Rscr^\star_{t,t+1}
        \right)^2
    \right]
    \\
    &\qquad\leq
    2\,\Ebb^\Pbb
    \left[
        \left(
            \Rscr_{t,t+1}(\widehat h_{\lambda,T,n})
            -
            \Rscr^\star_{t,t+1}
        \right)^2
    \right]
    +
    \frac{2\psi_{\max}^2\|q\|_{\Hscr}^2c^2}{\lambda}
    \Delta_{\Zcal_n,\Xcal}^2.
\end{split}
\end{equation}
Under the conditions of Corollary~\ref{cor:payoff_consistency},
the additional term is $O((n_T^2\lambda_T)^{-1})$ and therefore
vanishes as $T\to\infty$. As a result, the repaired estimator
retains payoff consistency. Moreover, for $n\geq2$ equally spaced
points spanning $\Xcal$, if $n\lambda$ is bounded away from zero,
the additional term is of order at most $n^{-1}$, and hence at most
of the order of the term $R_{\lambda,n}^2\Delta_{\Zcal_n,\Xcal}$
in \eqref{eq:payoff_recovery_bound}, since $R_{\lambda,n}\geq1$.
The finite-sample payoff-recovery bound of
Theorem~\ref{thm:payoff_recovery} therefore retains the same order
after the repair.

In the numerical implementation of
Appendix~\ref{appendix_subsec:finite_dimensional_representation},
the repair constant is computed from the upper bound
$\bar\eta_{\Zcal_n}$ in \eqref{eq:certified_modulus} or as
$\varepsilon^{\mathrm{sharp}}$ in \eqref{eq:sharp_repair}.
If the grid constraints hold exactly, both constants are bounded
above by
\begin{equation*}
    \bar\eta_{\Zcal_n}\,\|\widehat h_{\lambda,T,n}\|_{\Hscr}
    \leq
    (\eta_{\Zcal_n}+\omega_M)\,
    \|\widehat h_{\lambda,T,n}\|_{\Hscr}.
\end{equation*}
For either choice
$\varepsilon\in\left\{
\bar\eta_{\Zcal_n}\|\widehat h_{\lambda,T,n}\|_{\Hscr},
\varepsilon^{\mathrm{sharp}}\right\}$,
the argument leading to \eqref{eq:repair_error} gives
\begin{equation*}
\begin{split}
    &\Ebb^\Pbb
    \left[
        \left(
            \Rscr_{t,t+1}
            (\widehat h_{\lambda,T,n}+\varepsilon q)
            -
            \Rscr^\star_{t,t+1}
        \right)^2
    \right]
    \\
    &\qquad\leq
    2\,\Ebb^\Pbb
    \left[
        \left(
            \Rscr_{t,t+1}(\widehat h_{\lambda,T,n})
            -
            \Rscr^\star_{t,t+1}
        \right)^2
    \right]
    +
    \frac{2\psi_{\max}^2\|q\|_{\Hscr}^2}{\lambda}
    \big(c\,\Delta_{\Zcal_n,\Xcal}+\omega_M\big)^2,
\end{split}
\end{equation*}
where $\omega_M\leq c\operatorname{diam}(\Xcal)/(2M-2)$
by the Lipschitz bound in \eqref{eq:modulus_fill_bound}.
A sufficient condition for the contribution of the certification
grid to this bound to vanish is $\omega_M^2/\lambda\to0$,
which holds when $M\lambda^{1/2}\to\infty$.
For a fixed certification grid, the bound does not imply payoff
consistency of the numerically repaired estimator.

\medskip\noindent\textit{Sharpe-ratio recovery.}\quad
The preceding payoff-error bounds also enable us to obtain bounds on the squared Sharpe-ratio error.

\begin{corollary}[Sharpe-ratio recovery]
\label{cor:sharpe_recovery}
Suppose that $\Rscr^\star_{t,t+1}$ is nondegenerate.
Let $h\in\Hscr$ satisfy
\begin{equation*}
    \Ebb^\Pbb\left[
        \left(\Rscr_{t,t+1}(h)-\Rscr^\star_{t,t+1}\right)^2
    \right]
    \leq
    \frac14\,\Vbb^\Pbb[\Rscr^\star_{t,t+1}].
\end{equation*}
Then $\Rscr_{t,t+1}(h)$ is nondegenerate and
\begin{equation}\label{eq:sharpe_recovery}
\begin{split}
    \left(
        \mathrm{SR}(\Rscr_{t,t+1}(h))
        -
        \mathrm{SR}(\Rscr^\star_{t,t+1})
    \right)^2\leq
    \frac{4\big(1+\mathrm{SR}(\Rscr^\star_{t,t+1})\big)^2}
    {\Vbb^\Pbb[\Rscr^\star_{t,t+1}]}
    \Ebb^\Pbb\left[
        \left(\Rscr_{t,t+1}(h)-\Rscr^\star_{t,t+1}\right)^2
    \right].
\end{split}
\end{equation}
\end{corollary}

\begin{proof}
By the Cauchy--Schwarz inequality and the reverse triangle inequality
for the standard deviation seminorm, the squared differences between
the means and between the standard deviations of the two payoffs
are each bounded by
$\Ebb^\Pbb[(\Rscr_{t,t+1}(h)-\Rscr^\star_{t,t+1})^2]$.
Hence, by assumption,
\begin{equation*}
    \Vbb^\Pbb[\Rscr_{t,t+1}(h)]^{1/2}
    \geq
    \frac12\,\Vbb^\Pbb[\Rscr^\star_{t,t+1}]^{1/2}>0.
\end{equation*}
Subtracting the two Sharpe ratios and using these bounds, together
with the nonnegativity of $\mathrm{SR}(\Rscr^\star_{t,t+1})$
established in the proof of
Proposition~\ref{prop:population_projection}, gives
\begin{equation*}
\begin{split}
    \left(
        \mathrm{SR}(\Rscr_{t,t+1}(h))
        -
        \mathrm{SR}(\Rscr^\star_{t,t+1})
    \right)^2\leq
    \frac{\big(1+\mathrm{SR}(\Rscr^\star_{t,t+1})\big)^2}
    {\Vbb^\Pbb[\Rscr_{t,t+1}(h)]}
    \Ebb^\Pbb\left[
        \left(\Rscr_{t,t+1}(h)-\Rscr^\star_{t,t+1}\right)^2
    \right],
\end{split}
\end{equation*}
which, by the preceding lower bound on the standard deviation,
implies \eqref{eq:sharpe_recovery}.
\end{proof}

Together with Corollary~\ref{cor:payoff_consistency} and the
payoff-error bound \eqref{eq:repair_error}, this result establishes
Sharpe-ratio consistency for both the original and repaired
estimators. Since the repaired estimator belongs to
$\Hscr_{\mathrm{conv}}\subseteq\Fcal$, its population Sharpe ratio,
whenever defined, cannot exceed the maximum characterized in
Proposition~\ref{prop:population_projection}.

\medskip\noindent\textit{Rate analysis and regularization.}\quad
Under the conditions of Theorem~\ref{thm:payoff_recovery}, suppose that
$\Zcal_n$ consists of $n\geq2$ equally spaced points spanning $\Xcal$,
that $\Delta_{\Zcal_n,\Xcal}\leq c_0\lambda$ with $c_0$ the constant of
Lemma~\ref{lem:uniform_norm_bound}, and that $\Ncal(\lambda)\geq\frac12$,
which holds for all sufficiently small $\lambda$ under the maintained
convention $\Sig\neq0$. By Lemma~\ref{lem:uniform_norm_bound},
$R_{\lambda,n}$ is then bounded independently of $\lambda$ and $n$.
Combining \eqref{eq:payoff_recovery_bound} for equally spaced grid points with
\eqref{eq:statistical_rate_bound} and the effective-dimension bound of
Lemma~\ref{lem:effective_dimension_bound} gives, with probability at
least $1-\delta$,
\begin{equation}\label{eq:leading_payoff_error}
    \Ebb^\Pbb
    \left[
        \left(
            \Rscr_{t,t+1}(\widehat h_{\lambda,T,n})
            -
            \Rscr^\star_{t,t+1}
        \right)^2
    \right]
    \lesssim
    \lambda^{-\frac{\gamma_\tau+1}{2\gamma_\tau+1}}\,
    T^{-\frac{2\gamma_\tau}{2\gamma_\tau+1}}
    +
    n^{-1}
    +
    \lambda^{2\nu+1},
\end{equation}
where the implicit constant is independent of $\lambda$, $n$ and $T$.

Consider sequences $\lambda_T\to0$ and $n_T\to\infty$.
The grid-relaxation term is of smaller order than the regularization
term whenever $n_T\lambda_T^{2\nu+1}\to\infty$. This condition also
implies $n_T\lambda_T\to\infty$, so that the fill-distance condition
of Lemma~\ref{lem:uniform_norm_bound} holds for all sufficiently
large $T$.

The statistical and regularization terms in
\eqref{eq:leading_payoff_error} are of the same order for
\begin{equation*}
    \lambda_T
    \asymp
    T^{-\frac{2\gamma_\tau}
    {(2\nu+1)(2\gamma_\tau+1)+\gamma_\tau+1}},
\end{equation*}
whose exponent tends to $-2/(4\nu+3)$ as $\gamma_\tau\to\infty$.
As established in the proof of Corollary~\ref{cor:payoff_consistency},
the sample-size condition of Theorem~\ref{thm:payoff_recovery}
holds for all sufficiently large $T$ if
$\lambda_T T^{2\gamma_\tau/(3\gamma_\tau+2)}\to\infty$.
The balancing sequence satisfies this condition because
$(2\nu+1)(2\gamma_\tau+1)+\gamma_\tau+1>3\gamma_\tau+2$
for $\nu>0$.

With $\lambda_T$ and $n_T$ chosen as above, the payoff-error bound
is of order at most $\lambda_T^{2\nu+1}$, a power of $T$ whose
exponent tends to $-2(2\nu+1)/(4\nu+3)$ as
$\gamma_\tau\to\infty$. A larger $\nu$ permits stronger
regularization and yields a faster rate for the upper bound,
whereas stronger temporal dependence, corresponding to a smaller
$\gamma_\tau$, yields a slower rate. At the balancing sequence,
Lemma~\ref{lem:effective_dimension_bound} gives
\begin{equation*}
    \Ncal(\lambda_T)
    \lesssim
    T^{\frac{\gamma_\tau}
    {(2\nu+1)(2\gamma_\tau+1)+\gamma_\tau+1}}.
\end{equation*}
The exponent tends to $1/(4\nu+3)$ as $\gamma_\tau\to\infty$,
is strictly smaller than $1/3$ for every $\nu>0$ and
$\gamma_\tau>0$, and approaches $1/3$ only in the joint limit
$\nu\downarrow0$ and $\gamma_\tau\to\infty$.

This limiting exponent motivates the empirical effective-dimension
target in \eqref{eq:effective_dimension_rule}. If
$\widehat{\Ncal}_T(\lambda_T)$ satisfies the same upper bound as
$\Ncal(\lambda_T)$, then
$\widehat{\Ncal}_T(\lambda_T)<T^{1/3}$ for all sufficiently large
$T$. Provided that the empirical effective-dimension equation
admits a positive solution, monotonicity of $\widehat{\Ncal}_T$
then implies $\widehat\lambda_T<\lambda_T$.

The argument is heuristic in three respects.
Lemma~\ref{lem:effective_dimension_bound} provides only an upper
bound on the population effective dimension. The rule replaces
the population effective dimension with its empirical counterpart,
without establishing their proximity at the selected penalty.
Finally, the rate analysis motivates the exponent of $T$ but
does not determine the multiplicative constant in the target.
These considerations motivate the regularization rule of
Appendix~\ref{appendix_subsec:regularization_by_effective_dimension}
rather than establish its optimality.

%% file: main.bbl
\begin{thebibliography}{32}
\newcommand{\enquote}[1]{``#1''}
\expandafter\ifx\csname natexlab\endcsname\relax\def\natexlab#1{#1}\fi

\bibitem[\protect\citeauthoryear{Adams and Fournier}{Adams and Fournier}{2003}]{Adams_book}
\textsc{Adams, R. and J.~Fournier} (2003): \emph{Sobolev spaces}, Elsevier, 2nd ed.
\url{https://doi.org/10.1016/s0079-8169(03)x8001-0}

\bibitem[\protect\citeauthoryear{Akiba, Sano, Yanase, Ohta, and Koyama}{Akiba et~al.}{2019}]{akiba2019optuna}
\textsc{Akiba, T., S.~Sano, T.~Yanase, T.~Ohta, and M.~Koyama} (2019): \enquote{Optuna: a next-generation hyperparameter optimization framework,} in \emph{Proceedings of the 25th ACM SIGKDD International Conference on Knowledge Discovery and Data Mining}, 2623--2631.
\url{https://doi.org/10.1145/3292500.3330701}

\bibitem[\protect\citeauthoryear{Aronszajn}{Aronszajn}{1950}]{Aronszajn1950}
\textsc{Aronszajn, N.} (1950): \enquote{Theory of reproducing kernels,} \emph{Transactions of the American Mathematical Society}, 68, 337--404.
\url{https://doi.org/10.1090/s0002-9947-1950-0051437-7}

\bibitem[\protect\citeauthoryear{Barndorff-Nielsen and Shephard}{Barndorff-Nielsen and Shephard}{2002}]{BarndorffNielsenShephard2002}
\textsc{Barndorff-Nielsen, O.~E. and N.~Shephard} (2002): \enquote{Econometric analysis of realized volatility and its use in estimating stochastic volatility models,} \emph{Journal of the Royal Statistical Society: Series B (Statistical Methodology)}, 64, 253--280.
\url{https://doi.org/10.1111/1467-9868.00336}

\bibitem[\protect\citeauthoryear{Bauschke and Combettes}{Bauschke and Combettes}{2017}]{Bauschke2017}
\textsc{Bauschke, H.~H. and P.~L. Combettes} (2017): \emph{Convex analysis and monotone operator theory in {H}ilbert spaces}, CMS Books in Mathematics, Springer International Publishing, 2nd ed.
\url{https://doi.org/10.1007/978-3-319-48311-5}

\bibitem[\protect\citeauthoryear{Bergstra, Bardenet, Bengio, and K{\'e}gl}{Bergstra et~al.}{2011}]{BergstraBardenetBengioKegl2011}
\textsc{Bergstra, J., R.~Bardenet, Y.~Bengio, and B.~K{\'e}gl} (2011): \enquote{Algorithms for hyper-parameter optimization,} in \emph{Advances in Neural Information Processing Systems 24}, 2546--2554.

\bibitem[\protect\citeauthoryear{Berlinet and Thomas-Agnan}{Berlinet and Thomas-Agnan}{2004}]{RKHS_book}
\textsc{Berlinet, A. and C.~Thomas-Agnan} (2004): \emph{Reproducing kernel {H}ilbert spaces in probability and statistics}, Springer US.
\url{https://doi.org/10.1007/978-1-4419-9096-9}

\bibitem[\protect\citeauthoryear{Blanchard and Zadorozhnyi}{Blanchard and Zadorozhnyi}{2019}]{BlanchardZadorozhnyi2019}
\textsc{Blanchard, G. and O.~Zadorozhnyi} (2019): \enquote{Concentration of weakly dependent {B}anach-valued sums and applications to statistical learning methods,} \emph{Bernoulli}, 25, 3421--3458.
\url{https://doi.org/10.3150/18-bej1095}

\bibitem[\protect\citeauthoryear{Charnes and Cooper}{Charnes and Cooper}{1962}]{charnes1962programming}
\textsc{Charnes, A. and W.~W. Cooper} (1962): \enquote{Programming with linear fractional functionals,} \emph{Naval Research Logistics Quarterly}, 9, 181--186.
\url{https://doi.org/10.1002/nav.3800090303}

\bibitem[\protect\citeauthoryear{Corsi}{Corsi}{2009}]{Corsi2009}
\textsc{Corsi, F.} (2009): \enquote{A simple approximate long-memory model of realized volatility,} \emph{Journal of Financial Econometrics}, 7, 174--196.
\url{https://doi.org/10.1093/jjfinec/nbp001}

\bibitem[\protect\citeauthoryear{Driscoll and Kraay}{Driscoll and Kraay}{1998}]{DriscollKraay1998}
\textsc{Driscoll, J.~C. and A.~C. Kraay} (1998): \enquote{Consistent covariance matrix estimation with spatially dependent panel data,} \emph{The Review of Economics and Statistics}, 80, 549--560.
\url{https://doi.org/10.1162/003465398557825}

\bibitem[\protect\citeauthoryear{Edmunds and Triebel}{Edmunds and Triebel}{1996}]{Edmunds1996}
\textsc{Edmunds, D.~E. and H.~Triebel} (1996): \emph{Function spaces, entropy numbers, differential operators}, vol. 120 of \emph{Cambridge Tracts in Mathematics}, Cambridge University Press.
\url{https://doi.org/10.1017/cbo9780511662201}

\bibitem[\protect\citeauthoryear{Engl, Hanke, and Neubauer}{Engl et~al.}{1996}]{EnglHankeNeubauer1996}
\textsc{Engl, H.~W., M.~Hanke, and A.~Neubauer} (1996): \emph{Regularization of inverse problems}, vol. 375 of \emph{Mathematics and Its Applications}, Dordrecht: Kluwer Academic Publishers.
\url{https://doi.org/10.1007/978-94-009-1740-8}

\bibitem[\protect\citeauthoryear{Genton}{Genton}{2002}]{genton2002}
\textsc{Genton, M.~G.} (2002): \enquote{Classes of kernels for machine learning: a statistics perspective,} \emph{Journal of Machine Learning Research}, 2, 299--312.

\bibitem[\protect\citeauthoryear{Hansen and Jagannathan}{Hansen and Jagannathan}{1991}]{Hansen1991}
\textsc{Hansen, L.~P. and R.~Jagannathan} (1991): \enquote{Implications of security market data for models of dynamic economies,} \emph{Journal of Political Economy}, 99, 225--262.
\url{https://doi.org/10.1086/261749}

\bibitem[\protect\citeauthoryear{Hastie and Tibshirani}{Hastie and Tibshirani}{1990}]{hastietibshirani1990gam}
\textsc{Hastie, T. and R.~Tibshirani} (1990): \emph{Generalized additive models}, London: Chapman and Hall.

\bibitem[\protect\citeauthoryear{Kelly, Kuznetsov, Malamud, Xu, and Zhang}{Kelly et~al.}{2026}]{kelly2026large}
\textsc{Kelly, B.~T., B.~Kuznetsov, S.~Malamud, T.~A. Xu, and Y.~Zhang} (2026): \enquote{Large and deep factor models,} Working paper, SSRN 6225778.
\url{https://doi.org/10.2139/ssrn.6225778}

\bibitem[\protect\citeauthoryear{Konig}{Konig}{1986}]{Konig}
\textsc{Konig, H.} (1986): \emph{Eigenvalue distribution of compact operators}, Birkh{\"a}user.
\url{https://doi.org/10.1007/978-3-0348-6278-3}

\bibitem[\protect\citeauthoryear{Martin}{Martin}{2016}]{martin16}
\textsc{Martin, I.} (2016): \enquote{What is the expected return on the market?} \emph{The Quarterly Journal of Economics}, 132, 367--433.
\url{https://doi.org/10.1093/qje/qjw034}

\bibitem[\protect\citeauthoryear{Paulsen and Raghupathi}{Paulsen and Raghupathi}{2016}]{pau_rag_16}
\textsc{Paulsen, V.~I. and M.~Raghupathi} (2016): \emph{An introduction to the theory of reproducing kernel {H}ilbert spaces}, vol. 152 of \emph{Cambridge Studies in Advanced Mathematics}, Cambridge University Press, Cambridge.
\url{https://doi.org/10.1017/cbo9781316219232}

\bibitem[\protect\citeauthoryear{Pfister, B\"{u}hlmann, Sch\"{o}lkopf, and Peters}{Pfister et~al.}{2017}]{Pfister2017}
\textsc{Pfister, N., P.~B\"{u}hlmann, B.~Sch\"{o}lkopf, and J.~Peters} (2017): \enquote{Kernel-based tests for joint independence,} \emph{Journal of the Royal Statistical Society: Series B (Statistical Methodology)}, 80, 5--31.
\url{https://doi.org/10.1111/rssb.12235}

\bibitem[\protect\citeauthoryear{Politis and Romano}{Politis and Romano}{1994}]{PolitisRomano1994}
\textsc{Politis, D.~N. and J.~P. Romano} (1994): \enquote{The stationary bootstrap,} \emph{Journal of the American Statistical Association}, 89, 1303--1313.
\url{https://doi.org/10.1080/01621459.1994.10476870}

\bibitem[\protect\citeauthoryear{Porcu, Bevilacqua, Schaback, and Oates}{Porcu et~al.}{2024}]{Matern2024}
\textsc{Porcu, E., M.~Bevilacqua, R.~Schaback, and C.~J. Oates} (2024): \enquote{The {M}at{\'e}rn model: a journey through statistics, numerical analysis and machine learning,} \emph{Statistical Science}, 39, 469--492.
\url{https://doi.org/10.1214/24-STS923}

\bibitem[\protect\citeauthoryear{Protter}{Protter}{2005}]{protter2005stochastic}
\textsc{Protter, P.~E.} (2005): \emph{Stochastic integration and differential equations}, vol.~21 of \emph{Stochastic Modelling and Applied Probability}, Berlin: Springer-Verlag, 2 ed.
\url{https://doi.org/10.1007/978-3-662-10061-5}

\bibitem[\protect\citeauthoryear{Reed and Simon}{Reed and Simon}{1981}]{ReedSimon}
\textsc{Reed, M. and B.~Simon} (1981): \emph{Functional analysis: {V}olume {I}}, Methods of Modern Mathematical Physics, Academic Press.

\bibitem[\protect\citeauthoryear{Revuz and Yor}{Revuz and Yor}{1999}]{revuz1999continuous}
\textsc{Revuz, D. and M.~Yor} (1999): \emph{Continuous martingales and {B}rownian motion}, vol. 293 of \emph{Grundlehren der mathematischen Wissenschaften}, Berlin: Springer-Verlag, 3 ed.
\url{https://doi.org/10.1007/978-3-662-06400-9}

\bibitem[\protect\citeauthoryear{Rockafellar and Uryasev}{Rockafellar and Uryasev}{2000}]{rockafellar2000optimization}
\textsc{Rockafellar, R.~T. and S.~Uryasev} (2000): \enquote{Optimization of conditional value-at-risk,} \emph{The Journal of Risk}, 2, 21--41.
\url{https://doi.org/10.21314/jor.2000.038}

\bibitem[\protect\citeauthoryear{Schatten}{Schatten}{1960}]{Sch60}
\textsc{Schatten, R.} (1960): \emph{Norm ideals of completely continuous operators}, Berlin-G{\"o}ttingen-Heidelberg: Springer.
\url{https://doi.org/10.1007/978-3-642-87652-3}

\bibitem[\protect\citeauthoryear{Sen}{Sen}{2025}]{sen2025}
\textsc{Sen, R.} (2025): \enquote{Kernel-based nonparametric tests for shape constraints,} Working paper, arXiv:2510.16745.
\url{https://doi.org/10.48550/arXiv.2510.16745}

\bibitem[\protect\citeauthoryear{Steinwart and Scovel}{Steinwart and Scovel}{2012}]{Steinwart2012}
\textsc{Steinwart, I. and C.~Scovel} (2012): \enquote{{M}ercer's theorem on general domains: on the interaction between measures, kernels, and {RKHS},} \emph{Constructive Approximation}, 35, 363--417.
\url{https://doi.org/10.1007/s00365-012-9153-3}

\bibitem[\protect\citeauthoryear{Wendland}{Wendland}{2005}]{Wen05}
\textsc{Wendland, H.} (2005): \emph{Scattered data approximation}, vol.~17, Cambridge: Cambridge University Press.
\url{https://doi.org/10.1017/cbo9780511617539}

\bibitem[\protect\citeauthoryear{Zhou}{Zhou}{2008}]{Zhou2008}
\textsc{Zhou, D.-X.} (2008): \enquote{Derivative reproducing properties for kernel methods in learning theory,} \emph{Journal of Computational and Applied Mathematics}, 220, 456--463.
\url{https://doi.org/10.1016/j.cam.2007.08.023}

\end{thebibliography}


\begin{thebibliography}{109}
\newcommand{\enquote}[1]{``#1''}
\expandafter\ifx\csname natexlab\endcsname\relax\def\natexlab#1{#1}\fi

\bibitem[\protect\citeauthoryear{A{\"i}t-Sahalia and Brandt}{A{\"i}t-Sahalia and Brandt}{2001}]{AitSahaliaBrandt2001}
\textsc{A{\"i}t-Sahalia, Y. and M.~W. Brandt} (2001): \enquote{Variable selection for portfolio choice,} \emph{The Journal of Finance}, 56, 1297--1351.
\url{https://doi.org/10.1111/0022-1082.00369}

\bibitem[\protect\citeauthoryear{A{\"i}t-Sahalia and Duarte}{A{\"i}t-Sahalia and Duarte}{2003}]{AitSahaliaDuarte2003}
\textsc{A{\"i}t-Sahalia, Y. and J.~Duarte} (2003): \enquote{Nonparametric option pricing under shape restrictions,} \emph{Journal of Econometrics}, 116, 9--47.
\url{https://doi.org/10.1016/s0304-4076(03)00102-7}

\bibitem[\protect\citeauthoryear{A{\"i}t-Sahalia, Karaman, and Mancini}{A{\"i}t-Sahalia et~al.}{2020}]{AitSahaliaKaramanMancini2020}
\textsc{A{\"i}t-Sahalia, Y., M.~Karaman, and L.~Mancini} (2020): \enquote{The term structure of equity and variance risk premia,} \emph{Journal of Econometrics}, 219, 204--230.
\url{https://doi.org/10.1016/j.jeconom.2020.03.002}

\bibitem[\protect\citeauthoryear{A{\"i}t-Sahalia and Lo}{A{\"i}t-Sahalia and Lo}{2000}]{AitSahaliaLo2000}
\textsc{A{\"i}t-Sahalia, Y. and A.~W. Lo} (2000): \enquote{Nonparametric risk management and implied risk aversion,} \emph{Journal of Econometrics}, 94, 9--51.
\url{https://doi.org/10.1016/s0304-4076(99)00016-0}

\bibitem[\protect\citeauthoryear{Andersen, Bollerslev, Diebold, and Labys}{Andersen et~al.}{2003}]{AndersenBollerslevDieboldLabys2003}
\textsc{Andersen, T.~G., T.~Bollerslev, F.~X. Diebold, and P.~Labys} (2003): \enquote{Modeling and forecasting realized volatility,} \emph{Econometrica}, 71, 579--625.
\url{https://doi.org/10.1111/1468-0262.00418}

\bibitem[\protect\citeauthoryear{Andersen and Bondarenko}{Andersen and Bondarenko}{2007}]{AndersenBondarenko2007}
\textsc{Andersen, T.~G. and O.~Bondarenko} (2007): \enquote{Construction and interpretation of model-free implied volatility,} in \emph{Volatility as an Asset Class}, ed. by I.~Nelken, London: Risk Books, 141--181.

\bibitem[\protect\citeauthoryear{Andersen, Bondarenko, and Gonzalez-Perez}{Andersen et~al.}{2015{\natexlab{a}}}]{AndersenBondarenkoGonzalezPerez2015}
\textsc{Andersen, T.~G., O.~Bondarenko, and M.~T. Gonzalez-Perez} (2015{\natexlab{a}}): \enquote{Exploring return dynamics via corridor implied volatility,} \emph{The Review of Financial Studies}, 28, 2902--2945.
\url{https://doi.org/10.1093/rfs/hhv033}

\bibitem[\protect\citeauthoryear{Andersen, Bondarenko, Todorov, and Tauchen}{Andersen et~al.}{2015{\natexlab{b}}}]{AndersenBondarenkoTodorovTauchen2015}
\textsc{Andersen, T.~G., O.~Bondarenko, V.~Todorov, and G.~Tauchen} (2015{\natexlab{b}}): \enquote{The fine structure of equity-index option dynamics,} \emph{Journal of Econometrics}, 187, 532--546.
\url{https://doi.org/10.1016/j.jeconom.2015.02.037}

\bibitem[\protect\citeauthoryear{Andersen, Dobrev, and Schaumburg}{Andersen et~al.}{2012}]{AndersenDobrevSchaumburg2012}
\textsc{Andersen, T.~G., D.~Dobrev, and E.~Schaumburg} (2012): \enquote{Jump-robust volatility estimation using nearest neighbor truncation,} \emph{Journal of Econometrics}, 169, 75--93.
\url{https://doi.org/10.1016/j.jeconom.2012.01.011}

\bibitem[\protect\citeauthoryear{Andersen, Fusari, and Todorov}{Andersen et~al.}{2015{\natexlab{c}}}]{AndersenFusariTodorov2015}
\textsc{Andersen, T.~G., N.~Fusari, and V.~Todorov} (2015{\natexlab{c}}): \enquote{The risk premia embedded in index options,} \emph{Journal of Financial Economics}, 117, 558--584.
\url{https://doi.org/10.1016/j.jfineco.2015.06.005}

\bibitem[\protect\citeauthoryear{Andersen, Todorov, and Ubukata}{Andersen et~al.}{2021}]{AndersenTodorovUbukata2021}
\textsc{Andersen, T.~G., V.~Todorov, and M.~Ubukata} (2021): \enquote{Tail risk and return predictability for the {J}apanese equity market,} \emph{Journal of Econometrics}, 222, 344--363.
\url{https://doi.org/10.1016/j.jeconom.2020.07.005}

\bibitem[\protect\citeauthoryear{Aronszajn}{Aronszajn}{1950}]{Aronszajn1950}
\textsc{Aronszajn, N.} (1950): \enquote{Theory of reproducing kernels,} \emph{Transactions of the American Mathematical Society}, 68, 337--404.
\url{https://doi.org/10.1090/s0002-9947-1950-0051437-7}

\bibitem[\protect\citeauthoryear{Aubin-Frankowski and Szab{\'o}}{Aubin-Frankowski and Szab{\'o}}{2022}]{AubinFrankowskiSzabo2022}
\textsc{Aubin-Frankowski, P.-C. and Z.~Szab{\'o}} (2022): \enquote{Handling hard affine {SDP} shape constraints in {RKHS}s,} \emph{Journal of Machine Learning Research}, 23, 1--54.

\bibitem[\protect\citeauthoryear{Bakshi and Kapadia}{Bakshi and Kapadia}{2003}]{BakshiKapadia2003}
\textsc{Bakshi, G. and N.~Kapadia} (2003): \enquote{Delta-hedged gains and the negative market volatility risk premium,} \emph{The Review of Financial Studies}, 16, 527--566.
\url{https://doi.org/10.1093/rfs/hhg002}

\bibitem[\protect\citeauthoryear{Bakshi, Madan, and Panayotov}{Bakshi et~al.}{2010}]{BakshiMadanPanayotov2010}
\textsc{Bakshi, G., D.~Madan, and G.~Panayotov} (2010): \enquote{Returns of claims on the upside and the viability of {U}-shaped pricing kernels,} \emph{Journal of Financial Economics}, 97, 130--154.
\url{https://doi.org/10.1016/j.jfineco.2010.03.009}

\bibitem[\protect\citeauthoryear{Baltussen, Da, Lammers, and Martens}{Baltussen et~al.}{2021}]{BaltussenEtAl2021}
\textsc{Baltussen, G., Z.~Da, S.~Lammers, and M.~Martens} (2021): \enquote{Hedging demand and market intraday momentum,} \emph{Journal of Financial Economics}, 142, 377–403.
\url{https://doi.org/10.1016/j.jfineco.2021.04.029}

\bibitem[\protect\citeauthoryear{Bandi and Ren{\`o}}{Bandi and Ren{\`o}}{2012}]{BandiReno2012}
\textsc{Bandi, F.~M. and R.~Ren{\`o}} (2012): \enquote{Time-varying leverage effects,} \emph{Journal of Econometrics}, 169, 94--113.
\url{https://doi.org/10.1016/j.jeconom.2012.01.010}

\bibitem[\protect\citeauthoryear{Bandi and Ren{\`o}}{Bandi and Ren{\`o}}{2016}]{BandiReno2016}
---\hspace{-.1pt}---\hspace{-.1pt}--- (2016): \enquote{Price and volatility co-jumps,} \emph{Journal of Financial Economics}, 119, 107--146.
\url{https://doi.org/10.1016/j.jfineco.2015.05.007}

\bibitem[\protect\citeauthoryear{Bandi and Russell}{Bandi and Russell}{2008}]{BandiRussell2008}
\textsc{Bandi, F.~M. and J.~R. Russell} (2008): \enquote{Microstructure noise, realized variance, and optimal sampling,} \emph{The Review of Economic Studies}, 75, 339--369.
\url{https://doi.org/10.1111/j.1467-937x.2008.00474.x}

\bibitem[\protect\citeauthoryear{Bandi and Russell}{Bandi and Russell}{2011}]{BandiRussell2011}
---\hspace{-.1pt}---\hspace{-.1pt}--- (2011): \enquote{Market microstructure noise, integrated variance estimators, and the accuracy of asymptotic approximations,} \emph{Journal of Econometrics}, 160, 145--159.
\url{https://doi.org/10.1016/j.jeconom.2010.03.027}

\bibitem[\protect\citeauthoryear{Bates}{Bates}{2000}]{Bates2000}
\textsc{Bates, D.~S.} (2000): \enquote{Post-'87 crash fears in the {S\&P} 500 futures option market,} \emph{Journal of Econometrics}, 94, 181--238.
\url{https://doi.org/10.1016/s0304-4076(99)00021-4}

\bibitem[\protect\citeauthoryear{Bauschke and Combettes}{Bauschke and Combettes}{2017}]{Bauschke2017}
\textsc{Bauschke, H.~H. and P.~L. Combettes} (2017): \emph{Convex analysis and monotone operator theory in {H}ilbert spaces}, CMS Books in Mathematics, Springer International Publishing, 2nd ed.
\url{https://doi.org/10.1007/978-3-319-48311-5}

\bibitem[\protect\citeauthoryear{Bertsimas, Kogan, and Lo}{Bertsimas et~al.}{2000}]{BertsimasKoganLo2000}
\textsc{Bertsimas, D., L.~Kogan, and A.~W. Lo} (2000): \enquote{When is time continuous?} \emph{Journal of Financial Economics}, 55, 173--204.
\url{https://doi.org/10.1016/s0304-405x(99)00049-5}

\bibitem[\protect\citeauthoryear{Birke and Pilz}{Birke and Pilz}{2009}]{BirkePilz2009}
\textsc{Birke, M. and K.~F. Pilz} (2009): \enquote{Nonparametric option pricing with no-arbitrage constraints,} \emph{Journal of Financial Econometrics}, 7, 53--76.
\url{https://doi.org/10.1093/jjfinec/nbn016}

\bibitem[\protect\citeauthoryear{Blanchard and M\"{u}cke}{Blanchard and M\"{u}cke}{2017}]{BlanchardMucke2018}
\textsc{Blanchard, G. and N.~M\"{u}cke} (2017): \enquote{Optimal rates for regularization of statistical inverse learning problems,} \emph{Foundations of Computational Mathematics}, 18, 971–1013.
\url{https://doi.org/10.1007/s10208-017-9359-7}

\bibitem[\protect\citeauthoryear{Blanchard and Zadorozhnyi}{Blanchard and Zadorozhnyi}{2019}]{BlanchardZadorozhnyi2019}
\textsc{Blanchard, G. and O.~Zadorozhnyi} (2019): \enquote{Concentration of weakly dependent {B}anach-valued sums and applications to statistical learning methods,} \emph{Bernoulli}, 25, 3421--3458.
\url{https://doi.org/10.3150/18-bej1095}

\bibitem[\protect\citeauthoryear{Bollerslev, Gibson, and Zhou}{Bollerslev et~al.}{2011}]{BollerslevGibsonZhou2011}
\textsc{Bollerslev, T., M.~Gibson, and H.~Zhou} (2011): \enquote{Dynamic estimation of volatility risk premia and investor risk aversion from option-implied and realized volatilities,} \emph{Journal of Econometrics}, 160, 235--245.
\url{https://doi.org/10.1016/j.jeconom.2010.03.033}

\bibitem[\protect\citeauthoryear{Bollerslev, Patton, and Quaedvlieg}{Bollerslev et~al.}{2016}]{BollerslevPattonQuaedvlieg2016}
\textsc{Bollerslev, T., A.~J. Patton, and R.~Quaedvlieg} (2016): \enquote{Exploiting the errors: a simple approach for improved volatility forecasting,} \emph{Journal of Econometrics}, 192, 1--18.
\url{https://doi.org/10.1016/j.jeconom.2015.10.007}

\bibitem[\protect\citeauthoryear{Bollerslev, Tauchen, and Zhou}{Bollerslev et~al.}{2009}]{BollerslevTauchenZhou2009}
\textsc{Bollerslev, T., G.~Tauchen, and H.~Zhou} (2009): \enquote{Expected stock returns and variance risk premia,} \emph{The Review of Financial Studies}, 22, 4463--4492.
\url{https://doi.org/10.1093/rfs/hhp008}

\bibitem[\protect\citeauthoryear{Bollerslev and Todorov}{Bollerslev and Todorov}{2011}]{BollerslevTodorov2011}
\textsc{Bollerslev, T. and V.~Todorov} (2011): \enquote{Tails, fears, and risk premia,} \emph{The Journal of Finance}, 66, 2165--2211.
\url{https://doi.org/10.1111/j.1540-6261.2011.01695.x}

\bibitem[\protect\citeauthoryear{Bollerslev, Todorov, and Xu}{Bollerslev et~al.}{2015}]{BollerslevTodorovXu2015}
\textsc{Bollerslev, T., V.~Todorov, and L.~Xu} (2015): \enquote{Tail risk premia and return predictability,} \emph{Journal of Financial Economics}, 118, 113--134.
\url{https://doi.org/10.1016/j.jfineco.2015.02.010}

\bibitem[\protect\citeauthoryear{Bondarenko}{Bondarenko}{2003}]{Bondarenko2003}
\textsc{Bondarenko, O.} (2003): \enquote{Estimation of risk-neutral densities using positive convolution approximation,} \emph{Journal of Econometrics}, 116, 85--112.
\url{https://doi.org/10.1016/s0304-4076(03)00104-0}

\bibitem[\protect\citeauthoryear{Bondarenko}{Bondarenko}{2014{\natexlab{a}}}]{BONDARENKO201481}
---\hspace{-.1pt}---\hspace{-.1pt}--- (2014{\natexlab{a}}): \enquote{Variance trading and market price of variance risk,} \emph{Journal of Econometrics}, 180, 81--97.
\url{https://doi.org/10.1016/j.jeconom.2014.02.001}

\bibitem[\protect\citeauthoryear{Bondarenko}{Bondarenko}{2014{\natexlab{b}}}]{Bondarenko2014puts}
---\hspace{-.1pt}---\hspace{-.1pt}--- (2014{\natexlab{b}}): \enquote{Why are put options so expensive?} \emph{The Quarterly Journal of Finance}, 04, 1450015.
\url{https://doi.org/10.1142/s2010139214500153}

\bibitem[\protect\citeauthoryear{Boudabsa and Filipovi{\'c}}{Boudabsa and Filipovi{\'c}}{2022}]{BoudabsaFilipovic2022}
\textsc{Boudabsa, L. and D.~Filipovi{\'c}} (2022): \enquote{Machine learning with kernels for portfolio valuation and risk management,} \emph{Finance and Stochastics}, 26, 131--172.
\url{https://doi.org/10.1007/s00780-021-00465-4}

\bibitem[\protect\citeauthoryear{Brandt}{Brandt}{1999}]{Brandt1999}
\textsc{Brandt, M.~W.} (1999): \enquote{Estimating portfolio and consumption choice: a conditional Euler equations approach,} \emph{The Journal of Finance}, 54, 1609–1645.
\url{https://doi.org/10.1111/0022-1082.00162}

\bibitem[\protect\citeauthoryear{Brandt, Santa-Clara, and Valkanov}{Brandt et~al.}{2009}]{BrandtSantaClaraValkanov2009}
\textsc{Brandt, M.~W., P.~Santa-Clara, and R.~Valkanov} (2009): \enquote{Parametric portfolio policies: exploiting characteristics in the cross-section of equity returns,} \emph{The Review of Financial Studies}, 22, 3411--3447.
\url{https://doi.org/10.1093/rfs/hhp003}

\bibitem[\protect\citeauthoryear{Breeden and Litzenberger}{Breeden and Litzenberger}{1978}]{BreedenLitzenberger1978}
\textsc{Breeden, D.~T. and R.~H. Litzenberger} (1978): \enquote{Prices of state-contingent claims implicit in option prices,} \emph{The Journal of Business}, 51, 621--651.
\url{https://doi.org/10.1086/296025}

\bibitem[\protect\citeauthoryear{Bregman}{Bregman}{1967}]{BREGMAN1967}
\textsc{Bregman, L.} (1967): \enquote{The relaxation method of finding the common point of convex sets and its application to the solution of problems in convex programming,} \emph{USSR Computational Mathematics and Mathematical Physics}, 7, 200--217.
\url{https://doi.org/10.1016/0041-5553(67)90040-7}

\bibitem[\protect\citeauthoryear{Britten-Jones}{Britten-Jones}{1999}]{BrittenJones1999}
\textsc{Britten-Jones, M.} (1999): \enquote{The sampling error in estimates of mean-variance efficient portfolio weights,} \emph{The Journal of Finance}, 54, 655--671.
\url{https://doi.org/10.1111/0022-1082.00120}

\bibitem[\protect\citeauthoryear{Britten-Jones and Neuberger}{Britten-Jones and Neuberger}{2000}]{britten2000option}
\textsc{Britten-Jones, M. and A.~Neuberger} (2000): \enquote{Option prices, implied price processes, and stochastic volatility,} \emph{The Journal of Finance}, 55, 839--866.
\url{https://doi.org/10.1111/0022-1082.00228}

\bibitem[\protect\citeauthoryear{Broadie, Chernov, and Johannes}{Broadie et~al.}{2009}]{BroadieChernovJohannes2009UnderstandingIndexOptionReturns}
\textsc{Broadie, M., M.~Chernov, and M.~Johannes} (2009): \enquote{Understanding index option returns,} \emph{The Review of Financial Studies}, 22, 4493--4529.
\url{https://doi.org/10.1093/rfs/hhp032}

\bibitem[\protect\citeauthoryear{Caponnetto and De~Vito}{Caponnetto and De~Vito}{2007}]{Caponnetto2006}
\textsc{Caponnetto, A. and E.~De~Vito} (2007): \enquote{Optimal rates for the regularized least-squares algorithm,} \emph{Foundations of Computational Mathematics}, 7, 331--368.
\url{https://doi.org/10.1007/s10208-006-0196-8}

\bibitem[\protect\citeauthoryear{Carr, Jin, and Madan}{Carr et~al.}{2001}]{CarrJinMadan2001}
\textsc{Carr, P., X.~Jin, and D.~B. Madan} (2001): \enquote{Optimal investment in derivative securities,} \emph{Finance and Stochastics}, 5, 33--59.
\url{https://doi.org/10.1007/s007800000023}

\bibitem[\protect\citeauthoryear{Carr and Lee}{Carr and Lee}{2009}]{CarrLee2009}
\textsc{Carr, P. and R.~Lee} (2009): \enquote{Volatility derivatives,} \emph{Annual Review of Financial Economics}, 1, 319--339.
\url{https://doi.org/10.1146/annurev.financial.050808.114304}

\bibitem[\protect\citeauthoryear{Carr and Lewis}{Carr and Lewis}{2004}]{CarrLewis2004}
\textsc{Carr, P. and K.~Lewis} (2004): \enquote{Corridor variance swaps,} \emph{Risk}, 17, 67--72.

\bibitem[\protect\citeauthoryear{Carr and Madan}{Carr and Madan}{1998}]{CarrMadan1998}
\textsc{Carr, P. and D.~Madan} (1998): \enquote{Towards a theory of volatility trading,} in \emph{Volatility: New Estimation Techniques for Pricing Derivatives}, ed. by R.~A. Jarrow, Risk Publications, 417--427.

\bibitem[\protect\citeauthoryear{Carr and Wu}{Carr and Wu}{2009}]{carrwu08}
\textsc{Carr, P. and L.~Wu} (2009): \enquote{Variance risk premiums,} \emph{The Review of Financial Studies}, 22, 1311--1341.
\url{https://doi.org/10.1093/rfs/hhn038}

\bibitem[\protect\citeauthoryear{Carrasco}{Carrasco}{2012}]{Carrasco2012}
\textsc{Carrasco, M.} (2012): \enquote{A regularization approach to the many instruments problem,} \emph{Journal of Econometrics}, 170, 383--398.
\url{https://doi.org/10.1016/j.jeconom.2012.05.012}

\bibitem[\protect\citeauthoryear{Carrasco, Chernov, Florens, and Ghysels}{Carrasco et~al.}{2007{\natexlab{a}}}]{CarrascoChernovFlorensGhysels2007}
\textsc{Carrasco, M., M.~Chernov, J.-P. Florens, and E.~Ghysels} (2007{\natexlab{a}}): \enquote{Efficient estimation of general dynamic models with a continuum of moment conditions,} \emph{Journal of Econometrics}, 140, 529--573.
\url{https://doi.org/10.1016/j.jeconom.2006.07.013}

\bibitem[\protect\citeauthoryear{Carrasco and Florens}{Carrasco and Florens}{2000}]{CarrascoFlorens2000}
\textsc{Carrasco, M. and J.-P. Florens} (2000): \enquote{Generalization of {GMM} to a continuum of moment conditions,} \emph{Econometric Theory}, 16, 797--834.
\url{https://doi.org/10.1017/s0266466600166010}

\bibitem[\protect\citeauthoryear{Carrasco and Florens}{Carrasco and Florens}{2014}]{CarrascoFlorens2014}
---\hspace{-.1pt}---\hspace{-.1pt}--- (2014): \enquote{On the asymptotic efficiency of {GMM},} \emph{Econometric Theory}, 30, 372--406.
\url{https://doi.org/10.1017/S0266466613000340}

\bibitem[\protect\citeauthoryear{Carrasco, Florens, and Renault}{Carrasco et~al.}{2007{\natexlab{b}}}]{CarrascoFlorensRenault2007}
\textsc{Carrasco, M., J.-P. Florens, and E.~Renault} (2007{\natexlab{b}}): \enquote{Linear inverse problems in structural econometrics estimation based on spectral decomposition and regularization,} in \emph{Handbook of econometrics}, Elsevier, vol.~6, 5633--5751, {P}art B.
\url{https://doi.org/10.1016/s1573-4412(07)06077-1}

\bibitem[\protect\citeauthoryear{Carrasco, Florens, and Renault}{Carrasco et~al.}{2014}]{CarrascoFlorensRenault2014}
---\hspace{-.1pt}---\hspace{-.1pt}--- (2014): \enquote{Asymptotic normal inference in linear inverse problems,} in \emph{The Oxford Handbook of Applied Nonparametric and Semiparametric Econometrics and Statistics}, ed. by J.~S. Racine, L.~Su, and A.~Ullah, Oxford University Press, 65--96.
\url{https://doi.org/10.1093/oxfordhb/9780199857944.013.003}

\bibitem[\protect\citeauthoryear{Carrasco and Kotchoni}{Carrasco and Kotchoni}{2017}]{CarrascoKotchoni2017}
\textsc{Carrasco, M. and R.~Kotchoni} (2017): \enquote{Efficient estimation using the characteristic function,} \emph{Econometric Theory}, 33, 479--526.
\url{https://doi.org/10.1017/s0266466616000025}

\bibitem[\protect\citeauthoryear{Carrasco and Nokho}{Carrasco and Nokho}{2025}]{CarrascoNokho2025}
\textsc{Carrasco, M. and C.~Nokho} (2025): \enquote{{H}ansen-{J}agannathan Distance with Many Assets,} Working paper, SSRN 5078000.
\url{https://doi.org/10.2139/ssrn.5078000}

\bibitem[\protect\citeauthoryear{Chen and Teboulle}{Chen and Teboulle}{1993}]{ChenTeboulle1993}
\textsc{Chen, G. and M.~Teboulle} (1993): \enquote{Convergence analysis of a proximal-like minimization algorithm using {B}regman functions,} \emph{SIAM Journal on Optimization}, 3, 538--543.
\url{https://doi.org/10.1137/0803026}

\bibitem[\protect\citeauthoryear{Chen and Christensen}{Chen and Christensen}{2015}]{ChenChristensen2015}
\textsc{Chen, X. and T.~M. Christensen} (2015): \enquote{Optimal uniform convergence rates and asymptotic normality for series estimators under weak dependence and weak conditions,} \emph{Journal of Econometrics}, 188, 447--465.
\url{https://doi.org/10.1016/j.jeconom.2015.03.010}

\bibitem[\protect\citeauthoryear{Chetverikov, Santos, and Shaikh}{Chetverikov et~al.}{2018}]{ChetverikovSantosShaikh2018}
\textsc{Chetverikov, D., A.~Santos, and A.~M. Shaikh} (2018): \enquote{The econometrics of shape restrictions,} \emph{Annual Review of Economics}, 10, 31--63.
\url{https://doi.org/10.1146/annurev-economics-080217-053417}

\bibitem[\protect\citeauthoryear{Christensen, Oomen, and Ren{\`o}}{Christensen et~al.}{2022}]{ChristensenOomenReno2022}
\textsc{Christensen, K., R.~Oomen, and R.~Ren{\`o}} (2022): \enquote{The drift burst hypothesis,} \emph{Journal of Econometrics}, 227, 461--497.
\url{https://doi.org/10.1016/j.jeconom.2020.11.004}

\bibitem[\protect\citeauthoryear{Corsi, Pirino, and Ren{\`o}}{Corsi et~al.}{2010}]{CorsiPirinoReno2010}
\textsc{Corsi, F., D.~Pirino, and R.~Ren{\`o}} (2010): \enquote{Threshold bipower variation and the impact of jumps on volatility forecasting,} \emph{Journal of Econometrics}, 159, 276--288.
\url{https://doi.org/10.1016/j.jeconom.2010.07.008}

\bibitem[\protect\citeauthoryear{Coval and Shumway}{Coval and Shumway}{2001}]{CovalShumway2001}
\textsc{Coval, J.~D. and T.~Shumway} (2001): \enquote{Expected option returns,} \emph{The Journal of Finance}, 56, 983–1009.
\url{https://doi.org/10.1111/0022-1082.00352}

\bibitem[\protect\citeauthoryear{Cressie and Read}{Cressie and Read}{1984}]{CressieRead1984}
\textsc{Cressie, N. and T.~R.~C. Read} (1984): \enquote{Multinomial goodness-of-fit tests,} \emph{Journal of the Royal Statistical Society. Series B (Methodological)}, 46, 440--464.
\url{https://doi.org/10.1111/j.2517-6161.1984.tb01318.x}

\bibitem[\protect\citeauthoryear{Demeterfi, Derman, Kamal, and Zou}{Demeterfi et~al.}{1999}]{DKKZ99}
\textsc{Demeterfi, K., E.~Derman, M.~Kamal, and J.~Zou} (1999): \enquote{A guide to volatility and variance swaps,} \emph{The Journal of Derivatives}, 6, 9--32.
\url{https://doi.org/10.3905/jod.1999.319129}

\bibitem[\protect\citeauthoryear{Egloff, Leippold, and Wu}{Egloff et~al.}{2010}]{EgloffLeippoldWu2010}
\textsc{Egloff, D., M.~Leippold, and L.~Wu} (2010): \enquote{The term structure of variance swap rates and optimal variance swap investments,} \emph{Journal of Financial and Quantitative Analysis}, 45, 1279--1310.
\url{https://doi.org/10.1017/s0022109010000463}

\bibitem[\protect\citeauthoryear{Engl, Hanke, and Neubauer}{Engl et~al.}{1996}]{EnglHankeNeubauer1996}
\textsc{Engl, H.~W., M.~Hanke, and A.~Neubauer} (1996): \emph{Regularization of inverse problems}, vol. 375 of \emph{Mathematics and Its Applications}, Dordrecht: Kluwer Academic Publishers.
\url{https://doi.org/10.1007/978-94-009-1740-8}

\bibitem[\protect\citeauthoryear{Faias and Santa-Clara}{Faias and Santa-Clara}{2017}]{FaiasSantaClara2017}
\textsc{Faias, J.~A. and P.~Santa-Clara} (2017): \enquote{Optimal option portfolio strategies: deepening the puzzle of index option mispricing,} \emph{Journal of Financial and Quantitative Analysis}, 52, 277--303.
\url{https://doi.org/10.1017/s0022109016000831}

\bibitem[\protect\citeauthoryear{Fengler and Hin}{Fengler and Hin}{2015}]{FenglerHin2015}
\textsc{Fengler, M.~R. and L.-Y. Hin} (2015): \enquote{Semi-nonparametric estimation of the call-option price surface under strike and time-to-expiry no-arbitrage constraints,} \emph{Journal of Econometrics}, 184, 242--261.
\url{https://doi.org/10.1016/j.jeconom.2014.09.003}

\bibitem[\protect\citeauthoryear{Feunou, Jahan-Parvar, and Okou}{Feunou et~al.}{2018}]{FeunouJahanParvarOkou2018}
\textsc{Feunou, B., M.~R. Jahan-Parvar, and C.~Okou} (2018): \enquote{Downside variance risk premium,} \emph{Journal of Financial Econometrics}, 16, 341--383.
\url{https://doi.org/10.1093/jjfinec/nbx020}

\bibitem[\protect\citeauthoryear{Filipovi{\'c}, Gourier, and Mancini}{Filipovi{\'c} et~al.}{2016}]{FilipovicGourierMancini2016}
\textsc{Filipovi{\'c}, D., E.~Gourier, and L.~Mancini} (2016): \enquote{Quadratic variance swap models,} \emph{Journal of Financial Economics}, 119, 44--68.
\url{https://doi.org/10.1016/j.jfineco.2015.08.015}

\bibitem[\protect\citeauthoryear{Filipovi{\'c}, Pelger, and Ye}{Filipovi{\'c} et~al.}{2026}]{FilipovicPelgerYe2026}
\textsc{Filipovi{\'c}, D., M.~Pelger, and Y.~Ye} (2026): \enquote{Shrinking the term structure,} \emph{Review of Finance}, rfag033.
\url{https://doi.org/10.1093/rof/rfag033}

\bibitem[\protect\citeauthoryear{Filipovi{\'c} and Schneider}{Filipovi{\'c} and Schneider}{2024}]{FilipovicSchneider2024}
\textsc{Filipovi{\'c}, D. and P.~G. Schneider} (2024): \enquote{Conditional moment kernels: joint modeling of expected returns and covariances in unbalanced panels,} Working paper, arXiv:2410.21858.
\url{https://doi.org/10.48550/arXiv.2410.21858}

\bibitem[\protect\citeauthoryear{Garcia-Ares and Muravyev}{Garcia-Ares and Muravyev}{2025}]{GarciaAresMuravyev2025}
\textsc{Garcia-Ares, P.~A. and D.~Muravyev} (2025): \enquote{Option returns: a tale of the expiration rollover day,} Working paper.

\bibitem[\protect\citeauthoryear{Goetzmann, Ingersoll, Spiegel, and Welch}{Goetzmann et~al.}{2007}]{GoetzmannIngersollSpiegelWelch2007}
\textsc{Goetzmann, W., J.~Ingersoll, M.~Spiegel, and I.~Welch} (2007): \enquote{Portfolio performance manipulation and manipulation-proof performance measures,} \emph{The Review of Financial Studies}, 20, 1503--1546.
\url{https://doi.org/10.1093/rfs/hhm025}

\bibitem[\protect\citeauthoryear{Hang and Steinwart}{Hang and Steinwart}{2017}]{HangSteinwart2017}
\textsc{Hang, H. and I.~Steinwart} (2017): \enquote{A {B}ernstein-type inequality for some mixing processes and dynamical systems with an application to learning,} \emph{The Annals of Statistics}, 45, 708--743.
\url{https://doi.org/10.1214/16-aos1465}

\bibitem[\protect\citeauthoryear{Hansen and Jagannathan}{Hansen and Jagannathan}{1991}]{Hansen1991}
\textsc{Hansen, L.~P. and R.~Jagannathan} (1991): \enquote{Implications of security market data for models of dynamic economies,} \emph{Journal of Political Economy}, 99, 225--262.
\url{https://doi.org/10.1086/261749}

\bibitem[\protect\citeauthoryear{Hansen and Richard}{Hansen and Richard}{1987}]{hansen1987conditioning}
\textsc{Hansen, L.~P. and S.~F. Richard} (1987): \enquote{The role of conditioning information in deducing testable restrictions implied by dynamic asset pricing models,} \emph{Econometrica}, 55, 587--613.
\url{https://doi.org/10.2307/1913601}

\bibitem[\protect\citeauthoryear{Hastie and Tibshirani}{Hastie and Tibshirani}{1990}]{hastietibshirani1990gam}
\textsc{Hastie, T. and R.~Tibshirani} (1990): \emph{Generalized additive models}, London: Chapman and Hall.

\bibitem[\protect\citeauthoryear{Horowitz and Lee}{Horowitz and Lee}{2017}]{HorowitzLee2017}
\textsc{Horowitz, J.~L. and S.~Lee} (2017): \enquote{Nonparametric estimation and inference under shape restrictions,} \emph{Journal of Econometrics}, 201, 108--126.
\url{https://doi.org/10.1016/j.jeconom.2017.06.019}

\bibitem[\protect\citeauthoryear{Jagannathan and Ma}{Jagannathan and Ma}{2003}]{JagannathanMa2003}
\textsc{Jagannathan, R. and T.~Ma} (2003): \enquote{Risk reduction in large portfolios: why imposing the wrong constraints helps,} \emph{The Journal of Finance}, 58, 1651--1683.
\url{https://doi.org/10.1111/1540-6261.00580}

\bibitem[\protect\citeauthoryear{Jones and Shemesh}{Jones and Shemesh}{2018}]{JonesShemesh2018}
\textsc{Jones, C.~S. and J.~Shemesh} (2018): \enquote{Option mispricing around nontrading periods,} \emph{The Journal of Finance}, 73, 861--900.
\url{https://doi.org/10.1111/jofi.12603}

\bibitem[\protect\citeauthoryear{Kelly, Kuznetsov, Malamud, Xu, and Zhang}{Kelly et~al.}{2026}]{kelly2026large}
\textsc{Kelly, B.~T., B.~Kuznetsov, S.~Malamud, T.~A. Xu, and Y.~Zhang} (2026): \enquote{Large and deep factor models,} Working paper, SSRN 6225778.
\url{https://doi.org/10.2139/ssrn.6225778}

\bibitem[\protect\citeauthoryear{Kilic and Shaliastovich}{Kilic and Shaliastovich}{2019}]{Kilic2019}
\textsc{Kilic, M. and I.~Shaliastovich} (2019): \enquote{Good and bad variance premia and expected eeturns,} \emph{Management Science}, 65, 2522–2544.
\url{https://doi.org/10.1287/mnsc.2017.2890}

\bibitem[\protect\citeauthoryear{Kozak, Nagel, and Santosh}{Kozak et~al.}{2020}]{KozakNagelSantosh2020}
\textsc{Kozak, S., S.~Nagel, and S.~Santosh} (2020): \enquote{Shrinking the cross-section,} \emph{Journal of Financial Economics}, 135, 271--292.
\url{https://doi.org/10.1016/j.jfineco.2019.06.008}

\bibitem[\protect\citeauthoryear{Kozhan, Neuberger, and Schneider}{Kozhan et~al.}{2013}]{KozhanNeubergerSchneider2013}
\textsc{Kozhan, R., A.~Neuberger, and P.~Schneider} (2013): \enquote{The skew risk premium in the equity index market,} \emph{The Review of Financial Studies}, 26, 2174--2203.
\url{https://doi.org/10.1093/rfs/hht039}

\bibitem[\protect\citeauthoryear{Ledoit and Wolf}{Ledoit and Wolf}{2008}]{LedoitWolf2008}
\textsc{Ledoit, O. and M.~Wolf} (2008): \enquote{Robust performance hypothesis testing with the {S}harpe ratio,} \emph{Journal of Empirical Finance}, 15, 850--859.
\url{https://doi.org/10.1016/j.jempfin.2008.03.002}

\bibitem[\protect\citeauthoryear{Lee}{Lee}{2010}]{Lee2010weighted}
\textsc{Lee, R.} (2010): \enquote{Weighted variance swap,} in \emph{Encyclopedia of Quantitative Finance}, ed. by R.~Cont, Chichester: Wiley.
\url{https://doi.org/10.1002/9780470061602.eqf07045}

\bibitem[\protect\citeauthoryear{Liu, Patton, and Sheppard}{Liu et~al.}{2015}]{LiuPattonSheppard2015}
\textsc{Liu, L.~Y., A.~J. Patton, and K.~Sheppard} (2015): \enquote{Does anything beat 5-minute {RV}? {A} comparison of realized measures across multiple asset classes,} \emph{Journal of Econometrics}, 187, 293--311.
\url{https://doi.org/10.1016/j.jeconom.2015.02.008}

\bibitem[\protect\citeauthoryear{Lo and MacKinlay}{Lo and MacKinlay}{1988}]{LoMacKinlay1988}
\textsc{Lo, A.~W. and A.~C. MacKinlay} (1988): \enquote{Stock market prices do not follow random walks: evidence from a simple specification test,} \emph{The Review of Financial Studies}, 1, 41--66.
\url{https://doi.org/10.1093/rfs/1.1.41}

\bibitem[\protect\citeauthoryear{Luzzi, Schneider, and Sen}{Luzzi et~al.}{2025}]{Luzzi2025}
\textsc{Luzzi, E., P.~G. Schneider, and R.~Sen} (2025): \enquote{Tradable Recovery,} Working paper, SSRN 5634612.
\url{https://doi.org/10.2139/ssrn.5634612}

\bibitem[\protect\citeauthoryear{Mammen and Thomas-Agnan}{Mammen and Thomas-Agnan}{1999}]{MammenThomasAgnan1999}
\textsc{Mammen, E. and C.~Thomas-Agnan} (1999): \enquote{Smoothing splines and shape restrictions,} \emph{Scandinavian Journal of Statistics}, 26, 239--252.
\url{https://doi.org/10.1111/1467-9469.00147}

\bibitem[\protect\citeauthoryear{Martin}{Martin}{2016}]{martin16}
\textsc{Martin, I.} (2016): \enquote{What is the expected return on the market?} \emph{The Quarterly Journal of Economics}, 132, 367--433.
\url{https://doi.org/10.1093/qje/qjw034}

\bibitem[\protect\citeauthoryear{Muravyev}{Muravyev}{2016}]{Muravyev2016}
\textsc{Muravyev, D.} (2016): \enquote{Order flow and expected option returns,} \emph{The Journal of Finance}, 71, 673--708.
\url{https://doi.org/10.1111/jofi.12380}

\bibitem[\protect\citeauthoryear{Neuberger}{Neuberger}{1994}]{neuberger1994log}
\textsc{Neuberger, A.} (1994): \enquote{The log contract,} \emph{The Journal of Portfolio Management}, 20, 74--80.
\url{https://doi.org/10.3905/jpm.1994.409478}

\bibitem[\protect\citeauthoryear{Neuberger}{Neuberger}{2012}]{Neuberger2012}
---\hspace{-.1pt}---\hspace{-.1pt}--- (2012): \enquote{Realized skewness,} \emph{The Review of Financial Studies}, 25, 3423--3455.
\url{https://doi.org/10.1093/rfs/hhs101}

\bibitem[\protect\citeauthoryear{Parzen}{Parzen}{1970}]{Parzen1970}
\textsc{Parzen, E.} (1970): \enquote{Statistical inference on time series by {RKHS} methods,} in \emph{Proceedings of the Twelfth Biennial Seminar of the {C}anadian {M}athematical {C}ongress}, ed. by R.~Pyke, Montreal: Canadian Mathematical Congress, 1--37.

\bibitem[\protect\citeauthoryear{Patton}{Patton}{2011}]{Patton2011}
\textsc{Patton, A.~J.} (2011): \enquote{Data-based ranking of realised volatility estimators,} \emph{Journal of Econometrics}, 161, 284--303.
\url{https://doi.org/10.1016/j.jeconom.2010.12.010}

\bibitem[\protect\citeauthoryear{Patton and Sheppard}{Patton and Sheppard}{2015}]{PattonSheppard2015}
\textsc{Patton, A.~J. and K.~Sheppard} (2015): \enquote{Good volatility, bad volatility: signed jumps and the persistence of volatility,} \emph{The Review of Economics and Statistics}, 97, 683--697.
\url{https://doi.org/10.1162/rest_a_00503}

\bibitem[\protect\citeauthoryear{Politis and Romano}{Politis and Romano}{1994}]{PolitisRomano1994}
\textsc{Politis, D.~N. and J.~P. Romano} (1994): \enquote{The stationary bootstrap,} \emph{Journal of the American Statistical Association}, 89, 1303--1313.
\url{https://doi.org/10.1080/01621459.1994.10476870}

\bibitem[\protect\citeauthoryear{Rockafellar and Uryasev}{Rockafellar and Uryasev}{2000}]{rockafellar2000optimization}
\textsc{Rockafellar, R.~T. and S.~Uryasev} (2000): \enquote{Optimization of conditional value-at-risk,} \emph{The Journal of Risk}, 2, 21--41.
\url{https://doi.org/10.21314/jor.2000.038}

\bibitem[\protect\citeauthoryear{Schneider and Trojani}{Schneider and Trojani}{2019}]{Schneider2018}
\textsc{Schneider, P. and F.~Trojani} (2019): \enquote{Divergence and the price of uncertainty,} \emph{Journal of Financial Econometrics}, 17, 341--396.
\url{https://doi.org/10.1093/jjfinec/nby021}

\bibitem[\protect\citeauthoryear{Sen}{Sen}{2025}]{sen2025}
\textsc{Sen, R.} (2025): \enquote{Kernel-based nonparametric tests for shape constraints,} Working paper, arXiv:2510.16745.
\url{https://doi.org/10.48550/arXiv.2510.16745}

\bibitem[\protect\citeauthoryear{Todorov}{Todorov}{2010}]{Todorov2010}
\textsc{Todorov, V.} (2010): \enquote{Variance risk-premium dynamics: the role of jumps,} \emph{The Review of Financial Studies}, 23, 345--383.
\url{https://doi.org/10.1093/rfs/hhp035}

\bibitem[\protect\citeauthoryear{Villalobos and Wahba}{Villalobos and Wahba}{1987}]{VillalobosWahba1987}
\textsc{Villalobos, M. and G.~Wahba} (1987): \enquote{Inequality-constrained multivariate smoothing splines with application to the estimation of posterior probabilities,} \emph{Journal of the American Statistical Association}, 82, 239--248.
\url{https://doi.org/10.1080/01621459.1987.10478426}

\bibitem[\protect\citeauthoryear{Wahba}{Wahba}{1990}]{Wahba1990}
\textsc{Wahba, G.} (1990): \emph{Spline models for observational data}, vol.~59 of \emph{CBMS-NSF Regional Conference Series in Applied Mathematics}, Philadelphia: SIAM.
\url{https://doi.org/10.1137/1.9781611970128}

\bibitem[\protect\citeauthoryear{Wendland}{Wendland}{2005}]{Wen05}
\textsc{Wendland, H.} (2005): \emph{Scattered data approximation}, vol.~17, Cambridge: Cambridge University Press.
\url{https://doi.org/10.1017/cbo9780511617539}

\bibitem[\protect\citeauthoryear{Yatchew and H{\"a}rdle}{Yatchew and H{\"a}rdle}{2006}]{YatchewHardle2006}
\textsc{Yatchew, A. and W.~H{\"a}rdle} (2006): \enquote{Nonparametric state price density estimation using constrained least squares and the bootstrap,} \emph{Journal of Econometrics}, 133, 579--599.
\url{https://doi.org/10.1016/j.jeconom.2005.06.031}

\bibitem[\protect\citeauthoryear{Zhang}{Zhang}{2005}]{zhang2005effective}
\textsc{Zhang, T.} (2005): \enquote{Learning bounds for kernel regression using effective data dimensionality,} \emph{Neural Computation}, 17, 2077--2098.
\url{https://doi.org/10.1162/0899766054323008}

\bibitem[\protect\citeauthoryear{Zhou}{Zhou}{2008}]{Zhou2008}
\textsc{Zhou, D.-X.} (2008): \enquote{Derivative reproducing properties for kernel methods in learning theory,} \emph{Journal of Computational and Applied Mathematics}, 220, 456--463.
\url{https://doi.org/10.1016/j.cam.2007.08.023}

\end{thebibliography}
